\documentclass{article}
\usepackage{microtype}
\usepackage{graphicx}
\usepackage{booktabs}
\usepackage{multirow}
\usepackage{array}
\usepackage{hyperref}

\usepackage[preprint]{preprint}
\usepackage{amsmath,amssymb,amsthm,mathtools}
\usepackage{enumitem}
\setlist[enumerate]{nosep,leftmargin=1.4em,topsep=2pt}
\setlist[itemize]{nosep,leftmargin=1.4em,topsep=2pt}
\usepackage{xcolor}

\theoremstyle{plain}
\newtheorem{theorem}{Theorem}[section]
\newtheorem{proposition}[theorem]{Proposition}
\newtheorem{lemma}[theorem]{Lemma}
\newtheorem{corollary}[theorem]{Corollary}

\theoremstyle{definition}

\theoremstyle{remark}
\newtheorem{remark}[theorem]{Remark}

\newcommand{\R}{\mathbb{R}}
\newcommand{\C}{\mathbb{C}}
\newcommand{\HH}{\mathbb{H}}
\newcommand{\OO}{\mathbb{O}}
\newcommand{\norm}[1]{\lVert #1 \rVert}
\newcommand{\Norm}[1]{\left\lVert #1 \right\rVert}
\newcommand{\abs}[1]{\lvert #1 \rvert}
\newcommand{\ip}[2]{\langle #1, #2 \rangle}
\newcommand{\F}{\mathrm{F}}
\newcommand{\T}{\top}
\newcommand{\tr}{\operatorname{tr}}
\newcommand{\dist}{\operatorname{dist}}
\newcommand{\offd}{\operatorname{off}}
\newcommand{\eps}{\varepsilon}
\newcommand{\Mat}{\mathbb{M}}
\newcommand{\Ten}{\mathbb{T}}
\newcommand{\rk}{\operatorname{rank}}
\newcommand{\Tmm}[1]{T_{\langle #1\rangle}}
\newcommand{\method}{vacancy catalysis}
\newcommand{\Method}{Vacancy catalysis}

\newcommand{\RepoURL}{https://github.com/wenkaihan-n/fast-so3}

\pdfinfoomitdate=1 \pdfsuppressptexinfo=-1 \pdftrailerid{}
\usepackage{algorithm}
\usepackage{algorithmic}
\usepackage{float}
\newcommand{\PDruns}{21{,}120}
\newcommand{\PDsat}{92\% ($589/640$ for $10\le W\le32$, $\sigma\le3\cdot10^{-5}$)}
\newcommand{\StdSumLam}{8.30}
\newcommand{\StdSumLamByScale}{over the widths $W\ge16$ the median sum is between $8.24$ and $8.34$ at $\sigma=0.05$; $8.38$ and $8.72$ at $\sigma=0.1$; $8.81$ and $12.09$ at $\sigma=0.2$ (the largest at $W=128$)}
\newcommand{\StdSumLamAll}{between $8.2$ and $11.4$ in $90\%$ of the $2{,}688$ runs with $\sigma\ge0.05$ and $W\ge16$}
\newcommand{\FiniteStats}{The last two rows replace the population loss by its average over a fixed training set of $64$ or $256$ standard Gaussian input pairs, drawn once per run (full-batch gradient descent, step $0.01$, no weight decay). The dichotomy is the same: at $\sigma=0.05$, $251$ of $256$ runs end in the basin of the tight rule and $5$ in that of a $7$-product algorithm; at $\sigma=10^{-3}$, $236$ of $256$ end at $7$ products ($7$ had not converged within the budget; at $\sigma=2\cdot10^{-4}$, $W=10$ with $64$ pairs, $17$ of $64$ had not, and none of the others is at $8$ products). The fraction at $7$ products is higher than with the population loss at the same scale ($162$ of $256$ in the first row of each block). A possible reason is that the plateaus of the ladder are critical points of the population loss but not of a sampled one, so they are left sooner; we did not examine this.}
\newcommand{\GFagree}{$439$ of $448$}
\newcommand{\LRagree}{$888$ of $896$}
\newcommand{\GFdiffer}{Of the $9$ runs in which the flow and step $0.05$ differ, $7$ are runs in which step $0.05$ ends at $7$ products while the solution of the flow still has seven active units at the end of its budget but has not converged (loss between $1.4\cdot10^{-4}$ and $2.0\cdot10^{-4}$, amplitudes summing to $156$--$303$ against $12.07$ for the minimal Strassen decomposition); $7$ of the $9$ are at the smallest scale of the table, $\sigma=2\cdot10^{-4}$. Likewise $4$ of the $8$ runs in which step $0.0125$ differs from step $0.05$ are unconverged runs with seven units. In these two rows the runs not counted at $7$ are therefore not all at $8$ products, and we have no solution of the flow below $\sigma=2\cdot10^{-4}$.}
\newcommand{\ProtoRawSeven}{96\%}
\newcommand{\ProtoBalDev}{0.006}
\newcommand{\WsevenBig}{1244/1280}
\newcommand{\WsevenSmall}{73/128}
\newcommand{\EmergeStats}{when the loss has first fallen by a tenth ($W=24$, $\sigma=10^{-3}$, $16$ seeds), $24$ of the $24$ units have an amplitude above a fifth of the largest under \texttt{Adam}, against $1.25$ on average under gradient descent}
\newcommand{\EmergeShort}{when the loss has fallen by a tenth, $24$ of $24$ units are above a fifth of the largest amplitude, against a mean of $1.25$ under gradient descent}
\newcommand{\DepthShort}{the fraction of runs ending at $7$ products rises from $0/64$ ($\tau=0.5$) to $64/64$ ($\tau=0.1$) for $L=6$ and from $0/64$ ($\tau=0.7$) to $64/64$ ($\tau=0.38$) for $L=12$}
\newcommand{\DepthOtherTable}{\begin{tabular}{@{}lrrrl@{}}
\toprule
Target & $L$ & $W$ & $\tau$ & products:runs (x: not converged or inexact) \\
\midrule
group $D_4$ & 6 & 16 & 0.3 & 12:16 \\
group $D_4$ & 6 & 16 & 0.2 & 12:16 \\
group $D_4$ & 6 & 16 & 0.14 & 12:16 \\
group $D_4$ & 6 & 16 & 0.1 & 12:7 x:9 \\
group $D_4$ & 12 & 16 & 0.6 & 12:15 x:1 \\
group $D_4$ & 12 & 16 & 0.5 & 12:16 \\
group $D_4$ & 12 & 16 & 0.42 & 12:16 \\
group $D_4$ & 12 & 16 & 0.36 & 12:9 x:7 \\
group $D_4$ & 12 & 24 & 0.5 & 12:16 \\
group $D_4$ & 12 & 24 & 0.42 & 12:16 \\
CG $(2,2\to3)$ & 12 & 28 & 0.5 & 12:1 13:13 x:2 \\
CG $(2,2\to3)$ & 12 & 28 & 0.42 & 12:2 13:6 x:8 \\
$2\times2$ matmul & 6 & 8 & 0.1 & 7:54 8:1 x:9 \\
$2\times2$ matmul & 6 & 16 & 0.1 & 7:63 8:1 \\
$2\times2$ matmul & 6 & 48 & 0.1 & 7:60 8:4 \\
$2\times2$ matmul & 12 & 8 & 0.4 & 7:41 x:23 \\
$2\times2$ matmul & 12 & 16 & 0.4 & 7:63 8:1 \\
$2\times2$ matmul & 12 & 48 & 0.4 & 7:58 8:6 \\
$3\times3$ matmul & 12 & 25 & 0.5 & 24:2 x:14 \\
$3\times3$ matmul & 12 & 25 & 0.42 & 24:1 x:15 \\
$3\times3$ matmul & 12 & 28 & 0.5 & 24:3 25:2 x:11 \\
$3\times3$ matmul & 12 & 28 & 0.42 & 25:2 x:14 \\
\bottomrule
\end{tabular}}
\newcommand{\DepthOther}{So far this holds for $2\times2$ only: on $D_4$ the same units end at $12$ products in all $143$ converged runs (Table~\ref{tab:depth_other})}
\newcommand{\TasksTable}{\begin{tabular}{@{}lccc@{\hspace{6pt}}c@{\hspace{6pt}}c@{}}
\toprule
Target & $K$ & $R^*$ & $\Delta_*$ & standard & small \\
\midrule
$2\times2$ matmul & 8 & 7 & 50.8 & 8 (0/128) & 7 (61/64) \\
$3\times3$ matmul & 27 & 23 & 72.4 & 27 (0/16) & 24 (16/80) \\
$\langle2,2,3\rangle$ matmul & 12 & 11 & 33.9 & 12 (0/32) & 11 (32/32) \\
$\langle2,3,3\rangle$ matmul & 18 & 15 & 80.5 & 18 (0/32) & 16 (5/32) \\
$\langle2,2,4\rangle$ matmul & 16 & 14 & 50.8 & 16 (0/32) & 14 (25/32) \\
$\langle2,2,5\rangle$ matmul & 20 & 18 & 40.7 & -- & 18 (14/16) \\
$\langle2,3,4\rangle$ matmul & 24 & 20 & 79.2 & 24 (0/32) & 21 (3/32) \\
$\langle2,4,4\rangle$ matmul & 32 & 26 & 128.6 & -- & 27 (1/16) \\
$\langle3,3,4\rangle$ matmul & 36 & 29 & -- & -- & 31 (0/16) \\
group $D_4$ & 12 & 11 & 29.8 & 12 (0/16) & 11 (50/80) \\
octonions $\OO$ & 32$^\dagger$ & 25 & 38.9 & 30 (0/16) & 26 (1/16) \\
\midrule
CG $(1,1\to1)$ & 6 & 5 & 19.9 & 6 (0/32) & 5 (64/64) \\
CG $(1,2\to2)$ & 9 & 8 & 4.5 & 9 (13/32) & 8 (64/64) \\
CG $(1,2\to3)$ & 11 & 9 & 26.0 & 11 (0/32) & 9 (64/64) \\
CG $(2,2\to2)$ & 11 & 10 & 22.9 & 11 (0/32) & 10 (64/64) \\
CG $(2,2\to3)$ & 14 & 12 & 9.4 & 14 (0/32) & 12 (4/32) \\
CG $(2,2\to4)$ & 16 & 12 & 65.8 & 16 (0/32) & 12 (64/64) \\
\midrule
group $Q_8$ & 12 & 12 & 0 & 12 (16/16) & 12 (16/16) \\
quaternions $\HH$ & 8 & 8 & 0 & 8 (31/32) & 8 (32/32) \\
\bottomrule
\end{tabular}}
\newcommand{\OtherStats}{$23$ products for $3\times3$ matrix multiplication in $16/80$ runs of the best cell (most often $24$, against $27$); the best known rank for the matrix formats $\langle2,2,3\rangle$, $\langle2,2,4\rangle$, $\langle2,2,5\rangle$, $\langle2,3,3\rangle$, $\langle2,3,4\rangle$, $\langle2,4,4\rangle$ (and $30$ against $29$ for $\langle3,3,4\rangle$); $11$ for $D_4$ in $50/80$; $25$ for the octonions, the best known upper bound \citep{jain2026octonion}, in $1/16$ (most often $26$).}

\newcommand{\LibraryTable}{\begin{tabular}{@{}lrrl@{}}
\toprule
Target & weight decay & $W$ & products:runs \\
\midrule
$2\times2$ matmul & none & 8 & 8:64 \\
$2\times2$ matmul & none & 16 & 8:64 \\
$2\times2$ matmul & none & 32 & 8:64 \\
$2\times2$ matmul & none & 64 & 8:64 \\
$2\times2$ matmul & none & 128 & 8:64 \\
$2\times2$ matmul & $10^{-3}$ & 8 & 8:64 \\
$2\times2$ matmul & $10^{-3}$ & 16 & 8:64 \\
$2\times2$ matmul & $10^{-3}$ & 32 & 8:64 \\
$2\times2$ matmul & $10^{-3}$ & 64 & 8:64 \\
$2\times2$ matmul & $10^{-3}$ & 128 & 8:64 \\
$3\times3$ matmul & none & 32 & 27:16 \\
$3\times3$ matmul & none & 64 & 27:16 \\
$3\times3$ matmul & $10^{-3}$ & 32 & 27:16 \\
$3\times3$ matmul & $10^{-3}$ & 64 & 27:16 \\
group $D_4$ & none & 24 & 12:16 \\
group $D_4$ & none & 48 & 12:16 \\
group $D_4$ & $10^{-3}$ & 24 & 12:16 \\
group $D_4$ & $10^{-3}$ & 48 & 12:16 \\
CG $(2,2\to4)$ & none & 32 & 15:1 16:15 \\
CG $(2,2\to4)$ & $10^{-3}$ & 32 & 15:1 16:15 \\
\bottomrule
\end{tabular}}
\newcommand{\ComputeHours}{570}
\newcommand{\StdAlign}{In $16$ runs at $\sigma=0.05$, $W=24$ without weight decay (\texttt{code/std\_align.py}), the amplitude-weighted misalignment $\sum_r\lambda_r\eps(x_r)/\sum_r\lambda_r$, recorded when the loss first falls below $3.5$, $3$, $2$, $1$, $0.5$, $0.1$ and at convergence, has medians between $0.010$ and $0.035$ and is at most $0.056$ in every run; the share of the amplitude carried by units with misalignment below $0.1$ has a median of at least $0.94$ at each of these moments (in a single run it is never below $0.83$); the median number of units with amplitude above $0.05$ grows from $2.5$ to $12$. At $\sigma=0.2$ the units are less aligned: the weighted misalignment falls from $0.46$ to $0.10$ along the run, and $21$ units end above $0.05$.}
\newcommand{\StdFifth}{When the loss has first fallen by a tenth, a median of $2$ of the $24$ units have an amplitude above a fifth of the largest at $\sigma=0.05$ (between $1$ and $9$ in the $16$ runs), $5$ at $\sigma=0.1$ ($2$ to $16$) and $16$ at $\sigma=0.2$ ($8$ to $20$)}
\newcommand{\DepthNote}{When all $L$ factors of a unit start at scale $\tau$ its amplitude starts near $\tau^L$ and the time before it grows increases like $\tau^{-(L-2)}$, so very small $\tau$ is expensive; cells marked $^\ddagger$ ran out of steps.}
\newcommand{\LadderAppendix}{Before the measurement above we had examined two other candidates in a separate set of runs. For every run we record the \emph{rungs} (the plateaus of the body, with an earlier operational definition): stages at which the loss equals $\tfrac12(8-k)$ to within $5\cdot10^{-3}$ with exactly $k$ units of amplitude $1\pm0.03$ and all other amplitudes below $0.02$. For each rung we keep the snapshot in which the units are closest to aligned, measured by the largest ratio of second to first singular value among the $3k$ factor matrices (``misalignment''), and we compute $\min_w\sum_{r\le k}\ip{w}{v_r}^2$ over real unit product vectors $w$, which vanishes iff a further rung exists (Lemma~\ref{lem:extend}); it is $0.081$ for the Shifts basis. Table~\ref{tab:ladder} reports the last rung reached, the misalignment there, and in how many runs no further rung existed (minimum above $0.02$). These runs are separate from those of Table~\ref{tab:phase} ($128$ seeds per cell, no weight decay).

\begin{table}[H]
\centering
\caption{\textbf{Where runs leave the ladder} ($2\times2$, plain gradient descent, no weight decay). Misalignment: median over runs.}
\label{tab:ladder}
\vspace{3pt}
\small
\resizebox{\textwidth}{!}{%
\begin{tabular}{@{}rrr@{\hspace{14pt}}rrrrr@{\hspace{14pt}}rr@{\hspace{14pt}}rrr@{}}
\toprule
 & & & \multicolumn{7}{c}{runs ending at 7 products} & \multicolumn{3}{c}{runs ending at 8 products} \\
 & & & \multicolumn{5}{c}{last rung $k$ reached} & \multicolumn{2}{c}{at that rung} & & all 8 & median \\
$W$ & $\sigma$ & runs & $\le2$ & 3 & 4 & 5 & $\ge6$ & misalign. & no rung left & runs & rungs & misalign. \\
\midrule
8 & $10^{-5}$ & 128 & 0 & 19 & 41 & 27 & 19 & 0.05 & 1/106 & 1 & 1 & 0.05 \\
8 & $10^{-4}$ & 128 & 0 & 16 & 40 & 37 & 24 & 0.07 & 1/117 & 3 & 3 & 0.06 \\
10 & $10^{-5}$ & 128 & 0 & 17 & 59 & 33 & 9 & 0.06 & 1/118 & 9 & 9 & 0.05 \\
10 & $10^{-4}$ & 128 & 1 & 13 & 46 & 34 & 23 & 0.08 & 0/117 & 11 & 11 & 0.06 \\
16 & $10^{-5}$ & 128 & 1 & 17 & 51 & 35 & 17 & 0.05 & 1/121 & 7 & 7 & 0.06 \\
16 & $10^{-4}$ & 128 & 0 & 11 & 41 & 34 & 25 & 0.07 & 2/111 & 17 & 14 & 0.06 \\
24 & $10^{-4}$ & 128 & 0 & 4 & 42 & 34 & 22 & 0.08 & 0/102 & 26 & 24 & 0.07 \\
\bottomrule
\end{tabular}
}
\end{table}

Two candidate explanations for the departures fail. First, the departure is not forced by an unextendible product basis: a further rung existed at the last rung in all but 6 of the 792 runs that ended at seven products. Second, the units at the last rung are not visibly worse aligned than in runs that complete the ladder: the median misalignment at the last rung is $0.07$, and in the runs that end at eight products the largest misalignment over the eight rungs has median $0.06$. Neither is needed: the departures are the work of the plateau's own units, as shown above.}
\newcommand{\BasinAppendix}{Theorems~\ref{thm:trap} and~\ref{thm:strassen_trap} are local. To measure the basins we start plain gradient descent (depth 3, $W=10$, weight decay $\gamma=10^{-3}$) at each trap plus an isotropic Gaussian perturbation of prescribed Euclidean norm applied to all $120$ parameters, including the dead units; the trap itself has parameter norm $4.9$ (schoolbook) or $5.5$ (Strassen). Table~\ref{tab:basin} reports how many of the runs return.

\begin{table}[H]
\centering
\caption{\textbf{Basins of the two traps.} Runs returning to the trap they started from / runs.}
\label{tab:basin}
\vspace{3pt}
\small
\resizebox{\textwidth}{!}{%
\begin{tabular}{@{}lcccccccccccc@{}}
\toprule
perturbation norm & 0.05 & 0.1 & 0.2 & 0.3 & 0.45 & 0.6 & 0.8 & 1 & 1.3 & 1.7 & 2.2 & 3 \\
\midrule
from schoolbook: back to 8 products & 64/64 & 64/64 & 64/64 & 64/64 & 64/64 & 64/64 & 64/64 & 64/64 & 64/64 & 64/64 & 64/64 & 64/64 \\
from Strassen: back to 7 products & 64/64 & 64/64 & 64/64 & 64/64 & 64/64 & 64/64 & 64/64 & 64/64 & 64/64 & 64/64 & 62/64 & 26/64 \\
\bottomrule
\end{tabular}
}
\end{table}}
\newcommand{\BasinSentence}{gradient descent with weight decay returns to the schoolbook rule from all $64$ random perturbations of every norm we tried, up to $3$ (the rule itself has parameter norm $4.9$), and to Strassen's rule from all perturbations of norm up to $1.7$}
\newcommand{\TargetTables}{\noindent\textbf{$3\times3$ matmul} ($K=27$, $R^*=23$)\\[2pt]
{\scriptsize\resizebox{\ifdim\width>\textwidth\textwidth\else\width\fi}{!}{\begin{tabular}{@{}rlllllll@{}}
\toprule
$W\backslash\sigma$ & $5\cdot10^{-2}$ & $10^{-2}$ & $2\cdot10^{-3}$ & $10^{-3}$ & $4\cdot10^{-4}$ & $10^{-4}$ & $3\cdot10^{-5}$ \\
\midrule
24 & 24:12 x:4 & 24:14 x:2 & 23:2 24:8 x:6 & -- & 23:6 24:25 x:17 & 23:3 24:5 x:8 & -- \\
25 & 25:14 x:2 & 24:3 25:13 & 23:1 24:9 25:4 x:2 & 23:9 24:34 25:20 x:1 & 23:10 24:34 25:32 x:4 & 23:16 24:34 25:27 x:3 & 23:2 24:5 25:7 x:2 \\
28 & 26:1 27:15 & 25:7 26:8 27:1 & 24:3 25:11 26:1 x:1 & 23:7 24:34 25:14 26:8 x:1 & 23:12 24:33 25:30 26:3 x:2 & 23:16 24:25 25:33 26:4 x:2 & 23:3 24:5 25:6 26:1 x:1 \\
32 & -- & -- & -- & 23:5 24:35 25:18 26:4 x:2 & 23:9 24:31 25:20 26:2 x:2 & 23:10 24:27 25:20 26:4 x:3 & -- \\
36 & 27:16 & 26:6 27:9 x:1 & 24:3 25:8 26:4 x:1 & -- & 23:3 24:7 25:6 & 23:1 24:7 25:7 26:1 & -- \\
54 & 27:16 & 27:16 & 24:2 25:6 26:6 27:2 & -- & 24:7 25:8 x:1 & 24:6 25:8 26:2 & -- \\
\bottomrule
\end{tabular}}}
\par\medskip

\noindent\textbf{$\langle2,2,3\rangle$ matmul} ($K=12$, $R^*=11$)\\[2pt]
{\scriptsize\resizebox{\ifdim\width>\textwidth\textwidth\else\width\fi}{!}{\begin{tabular}{@{}rlllll@{}}
\toprule
$W\backslash\sigma$ & $5\cdot10^{-2}$ & $10^{-2}$ & $2\cdot10^{-3}$ & $4\cdot10^{-4}$ & $10^{-4}$ \\
\midrule
12 & 11:7 12:25 & 11:22 12:9 x:1 & 11:29 12:3 & 11:32 & 11:31 12:1 \\
14 & 11:1 12:31 & 11:10 12:22 & 11:28 12:4 & 11:28 12:3 x:1 & 11:31 12:1 \\
24 & 12:32 & 11:2 12:30 & 11:15 12:17 & 11:27 12:5 & 11:28 12:4 \\
\bottomrule
\end{tabular}}}
\par\medskip

\noindent\textbf{$\langle2,3,3\rangle$ matmul} ($K=18$, $R^*=15$)\\[2pt]
{\scriptsize\resizebox{\ifdim\width>\textwidth\textwidth\else\width\fi}{!}{\begin{tabular}{@{}rlllll@{}}
\toprule
$W\backslash\sigma$ & $5\cdot10^{-2}$ & $10^{-2}$ & $2\cdot10^{-3}$ & $4\cdot10^{-4}$ & $10^{-4}$ \\
\midrule
17 & 16:1 17:30 x:1 & 15:1 16:12 17:18 x:1 & 15:3 16:16 17:11 x:2 & 15:3 16:18 17:9 x:2 & 15:4 16:16 17:9 x:3 \\
20 & 18:32 & 16:3 17:22 18:7 & 15:2 16:17 17:12 18:1 & 15:2 16:18 17:12 & 15:4 16:19 17:8 18:1 \\
36 & 18:32 & 17:3 18:29 & 16:4 17:24 18:4 & 15:2 16:18 17:11 18:1 & 15:5 16:14 17:11 18:2 \\
\bottomrule
\end{tabular}}}
\par\medskip

\noindent\textbf{$\langle2,2,4\rangle$ matmul} ($K=16$, $R^*=14$)\\[2pt]
{\scriptsize\resizebox{\ifdim\width>\textwidth\textwidth\else\width\fi}{!}{\begin{tabular}{@{}rlllll@{}}
\toprule
$W\backslash\sigma$ & $5\cdot10^{-2}$ & $10^{-2}$ & $2\cdot10^{-3}$ & $4\cdot10^{-4}$ & $10^{-4}$ \\
\midrule
16 & 15:10 16:22 & 14:4 15:18 16:10 & 14:15 15:17 & 14:22 15:10 & 14:25 15:6 16:1 \\
18 & 16:32 & 15:15 16:17 & 14:13 15:15 16:4 & 14:20 15:10 16:1 x:1 & 14:25 15:5 16:2 \\
32 & 16:32 & 15:4 16:28 & 14:4 15:18 16:10 & 14:14 15:13 16:5 & 14:21 15:7 16:4 \\
\bottomrule
\end{tabular}}}
\par\medskip

\noindent\textbf{$\langle2,2,5\rangle$ matmul} ($K=20$, $R^*=18$)\\[2pt]
{\scriptsize\resizebox{\ifdim\width>\textwidth\textwidth\else\width\fi}{!}{\begin{tabular}{@{}rlll@{}}
\toprule
$W\backslash\sigma$ & $10^{-3}$ & $4\cdot10^{-4}$ & $10^{-4}$ \\
\midrule
20 & 18:14 19:2 & 18:14 19:2 & 18:12 19:3 x:1 \\
24 & 18:11 19:3 20:2 & 18:13 19:3 & 18:13 19:3 \\
\bottomrule
\end{tabular}}}
\par\medskip

\noindent\textbf{$\langle2,3,4\rangle$ matmul} ($K=24$, $R^*=20$)\\[2pt]
{\scriptsize\resizebox{\ifdim\width>\textwidth\textwidth\else\width\fi}{!}{\begin{tabular}{@{}rlllll@{}}
\toprule
$W\backslash\sigma$ & $5\cdot10^{-2}$ & $10^{-2}$ & $2\cdot10^{-3}$ & $4\cdot10^{-4}$ & $10^{-4}$ \\
\midrule
22 & 22:32 & 21:4 22:24 x:4 & 21:11 22:17 x:4 & 20:1 21:11 22:16 x:4 & 20:1 21:15 22:12 x:4 \\
26 & 23:1 24:31 & 22:5 23:17 24:10 & 21:8 22:18 23:4 24:2 & 20:2 21:20 22:10 & 20:2 21:15 22:13 23:1 24:1 \\
48 & 24:32 & 24:32 & 21:2 22:6 23:16 24:8 & 21:10 22:14 23:4 24:4 & 20:3 21:13 22:11 23:1 24:4 \\
\bottomrule
\end{tabular}}}
\par\medskip

\noindent\textbf{$\langle2,4,4\rangle$ matmul} ($K=32$, $R^*=26$)\\[2pt]
{\scriptsize\resizebox{\ifdim\width>\textwidth\textwidth\else\width\fi}{!}{\begin{tabular}{@{}rlll@{}}
\toprule
$W\backslash\sigma$ & $10^{-3}$ & $4\cdot10^{-4}$ & $10^{-4}$ \\
\midrule
28 & 27:2 28:7 x:7 & 27:4 28:6 x:6 & 26:1 27:2 28:2 x:11 \\
32 & 27:1 28:3 29:6 30:1 31:1 32:4 & 27:1 28:7 29:2 30:1 31:2 32:3 & 27:1 28:6 29:2 30:2 32:5 \\
\bottomrule
\end{tabular}}}
\par\medskip

\noindent\textbf{$\langle3,3,4\rangle$ matmul} ($K=36$, $R^*=29$)\\[2pt]
{\scriptsize\resizebox{\ifdim\width>\textwidth\textwidth\else\width\fi}{!}{\begin{tabular}{@{}rlll@{}}
\toprule
$W\backslash\sigma$ & $10^{-3}$ & $4\cdot10^{-4}$ & $10^{-4}$ \\
\midrule
31 & 30:2 31:5 x:9 & 30:2 31:5 x:9 & 30:1 31:4 x:11 \\
36 & 32:6 33:6 34:4 & 31:4 32:5 33:4 34:3 & 31:3 32:5 33:5 34:2 x:1 \\
\bottomrule
\end{tabular}}}
\par\medskip

\noindent\textbf{group $D_4$} ($K=12$, $R^*=11$)\\[2pt]
{\scriptsize\resizebox{\ifdim\width>\textwidth\textwidth\else\width\fi}{!}{\begin{tabular}{@{}rllllll@{}}
\toprule
$W\backslash\sigma$ & $5\cdot10^{-2}$ & $10^{-2}$ & $2\cdot10^{-3}$ & $4\cdot10^{-4}$ & $10^{-4}$ & $3\cdot10^{-5}$ \\
\midrule
12 & 12:13 x:3 & 11:7 12:7 x:2 & 11:10 12:5 x:1 & 12:2 x:14 &  x:16 & -- \\
13 & 11:1 12:15 & 11:2 12:14 & 11:9 12:7 & 11:34 12:27 x:19 & 11:27 12:19 x:66 & 11:4 12:8 x:52 \\
16 & 12:16 & 11:3 12:13 & 11:12 12:4 & 11:42 12:29 x:9 & 11:42 12:25 x:45 & 11:9 12:11 x:44 \\
24 & 12:16 & 12:16 & 11:5 12:11 & 11:50 12:30 & 11:60 12:32 x:20 & 11:17 12:11 x:36 \\
48 & 12:16 & 12:16 & 11:4 12:12 & 11:5 12:11 & 11:10 12:6 & -- \\
\bottomrule
\end{tabular}}}
\par\medskip

\noindent\textbf{octonions $\OO$} ($K=32$$^\dagger$, $R^*=25$)\\[2pt]
{\scriptsize\resizebox{\ifdim\width>\textwidth\textwidth\else\width\fi}{!}{\begin{tabular}{@{}rllllll@{}}
\toprule
$W\backslash\sigma$ & $5\cdot10^{-2}$ & $10^{-2}$ & $2\cdot10^{-3}$ & $4\cdot10^{-4}$ & $10^{-4}$ & $3\cdot10^{-5}$ \\
\midrule
27 & -- & -- & -- & 26:26 x:6 & 25:3 26:42 x:19 & -- \\
30 & -- & -- & -- & 26:27 27:2 x:3 & 25:1 26:50 x:13 & 26:6 x:10 \\
33 & 29:7 30:9 & 27:1 28:7 29:7 30:1 & 26:3 27:12 28:1 & 26:75 27:4 x:1 & 26:33 27:4 x:11 & 25:1 26:8 x:7 \\
40 & 29:10 30:6 & 28:3 29:12 30:1 & 27:13 28:3 & 26:10 27:6 & 26:14 27:1 x:1 & -- \\
64 & 29:7 30:9 & 29:5 30:11 & 27:4 28:10 29:2 & 26:10 27:5 28:1 & 26:15 27:1 & -- \\
\bottomrule
\end{tabular}}}
\par\medskip

\noindent\textbf{group $Q_8$} ($K=12$, $R^*=12$)\\[2pt]
{\scriptsize\resizebox{\ifdim\width>\textwidth\textwidth\else\width\fi}{!}{\begin{tabular}{@{}rlllll@{}}
\toprule
$W\backslash\sigma$ & $5\cdot10^{-2}$ & $10^{-2}$ & $2\cdot10^{-3}$ & $4\cdot10^{-4}$ & $10^{-4}$ \\
\midrule
13 & 12:16 & 12:16 & 12:16 & 12:15 x:1 & 12:16 \\
16 & 12:16 & 12:16 & 12:16 & 12:16 & 12:16 \\
24 & 12:16 & 12:16 & 12:15 x:1 & 12:16 & 12:16 \\
48 & 12:16 & 12:16 & 12:15 x:1 & 12:16 & 12:15 x:1 \\
\bottomrule
\end{tabular}}}
\par\medskip

\noindent\textbf{quaternions $\HH$} ($K=8$, $R^*=8$)\\[2pt]
{\scriptsize\resizebox{\ifdim\width>\textwidth\textwidth\else\width\fi}{!}{\begin{tabular}{@{}rlllllll@{}}
\toprule
$W\backslash\sigma$ & $10^{-1}$ & $3\cdot10^{-2}$ & $10^{-2}$ & $3\cdot10^{-3}$ & $10^{-3}$ & $3\cdot10^{-4}$ & $10^{-4}$ \\
\midrule
9 & 8:32 & 8:32 & 8:32 & 8:32 & 8:32 & 8:32 & 8:32 \\
12 & 8:32 & 8:32 & 8:32 & 8:32 & 8:32 & 8:32 & 8:32 \\
16 & 8:32 & 8:32 & 8:32 & 8:32 & 8:32 & 8:32 & 8:32 \\
32 & 8:31 10:1 & 8:32 & 8:32 & 8:32 & 8:32 & 8:32 & 8:32 \\
\bottomrule
\end{tabular}}}
\par\medskip

\noindent\textbf{complex $\C$} ($K=3$, $R^*=3$)\\[2pt]
{\scriptsize\resizebox{\ifdim\width>\textwidth\textwidth\else\width\fi}{!}{\begin{tabular}{@{}rlllllll@{}}
\toprule
$W\backslash\sigma$ & $10^{-1}$ & $3\cdot10^{-2}$ & $10^{-2}$ & $3\cdot10^{-3}$ & $10^{-3}$ & $3\cdot10^{-4}$ & $10^{-4}$ \\
\midrule
4 & 3:32 & 3:32 & 3:32 & 3:32 & 3:32 & 3:32 & 3:31 x:1 \\
6 & 3:32 & 3:32 & 3:32 & 3:32 & 3:32 & 3:32 & 3:32 \\
12 & 3:32 & 3:32 & 3:32 & 3:32 & 3:32 & 3:32 & 3:32 \\
\bottomrule
\end{tabular}}}
\par\medskip

\noindent\textbf{Karatsuba} ($K=3$, $R^*=3$)\\[2pt]
{\scriptsize\resizebox{\ifdim\width>\textwidth\textwidth\else\width\fi}{!}{\begin{tabular}{@{}rlllllll@{}}
\toprule
$W\backslash\sigma$ & $10^{-1}$ & $3\cdot10^{-2}$ & $10^{-2}$ & $3\cdot10^{-3}$ & $10^{-3}$ & $3\cdot10^{-4}$ & $10^{-4}$ \\
\midrule
4 & 3:32 & 3:32 & 3:32 & 3:32 & 3:32 & 3:32 & 3:31 x:1 \\
6 & 3:32 & 3:32 & 3:32 & 3:32 & 3:32 & 3:32 & 3:32 \\
12 & 3:32 & 3:32 & 3:32 & 3:32 & 3:32 & 3:32 & 3:32 \\
\bottomrule
\end{tabular}}}
\par\medskip

\noindent\textbf{\boldmath$\mathrm{Conv}_3$\unboldmath} ($K=4$, $R^*=4$)\\[2pt]
{\scriptsize\resizebox{\ifdim\width>\textwidth\textwidth\else\width\fi}{!}{\begin{tabular}{@{}rlllllll@{}}
\toprule
$W\backslash\sigma$ & $10^{-1}$ & $3\cdot10^{-2}$ & $10^{-2}$ & $3\cdot10^{-3}$ & $10^{-3}$ & $3\cdot10^{-4}$ & $10^{-4}$ \\
\midrule
5 & 4:32 & 4:32 & 4:32 & 4:32 & 4:32 & 4:32 & 4:32 \\
8 & 4:32 & 4:32 & 4:32 & 4:32 & 4:32 & 4:32 & 4:32 \\
16 & 4:32 & 4:32 & 4:32 & 4:32 & 4:32 & 4:32 & 4:32 \\
\bottomrule
\end{tabular}}}
\par\medskip

\noindent\textbf{CG $(1,1\to1)$} ($K=6$, $R^*=5$)\\[2pt]
{\scriptsize\resizebox{\ifdim\width>\textwidth\textwidth\else\width\fi}{!}{\begin{tabular}{@{}rllllllll@{}}
\toprule
$W\backslash\sigma$ & $10^{-1}$ & $3\cdot10^{-2}$ & $10^{-2}$ & $3\cdot10^{-3}$ & $10^{-3}$ & $3\cdot10^{-4}$ & $10^{-4}$ & $3\cdot10^{-5}$ \\
\midrule
6 & 5:19 6:13 & 5:31 6:1 & 5:32 & 5:32 & 5:32 & 5:31 x:1 & 5:30 x:2 & -- \\
8 & 5:4 6:28 & 5:20 6:12 & 5:32 & 5:32 & 5:31 6:1 & 5:32 & 5:64 & 5:31 x:1 \\
12 & 5:1 6:31 & 5:12 6:20 & 5:25 6:7 & 5:31 6:1 & 5:30 6:2 & 5:32 & 5:64 & 5:32 \\
24 & 6:32 & 5:3 6:29 & 5:15 6:17 & 5:32 & 5:31 6:1 & 5:32 & 5:32 & -- \\
\bottomrule
\end{tabular}}}
\par\medskip

\noindent\textbf{CG $(1,1\to2)$} ($K=6$, $R^*=6$)\\[2pt]
{\scriptsize\resizebox{\ifdim\width>\textwidth\textwidth\else\width\fi}{!}{\begin{tabular}{@{}rllllllll@{}}
\toprule
$W\backslash\sigma$ & $10^{-1}$ & $3\cdot10^{-2}$ & $10^{-2}$ & $3\cdot10^{-3}$ & $10^{-3}$ & $3\cdot10^{-4}$ & $10^{-4}$ & $3\cdot10^{-5}$ \\
\midrule
7 & 6:32 & 6:32 & 6:32 & 6:32 & 6:32 & 6:32 & 6:28 x:4 & -- \\
9 & -- & -- & -- & -- & -- & -- & 6:32 & 6:32 \\
12 & 6:32 & 6:32 & 6:32 & 6:32 & 6:32 & 6:32 & 6:64 & 6:32 \\
24 & 6:32 & 6:32 & 6:32 & 6:32 & 6:32 & 6:32 & 6:32 & -- \\
\bottomrule
\end{tabular}}}
\par\medskip

\noindent\textbf{CG $(1,2\to2)$} ($K=9$, $R^*=8$)\\[2pt]
{\scriptsize\resizebox{\ifdim\width>\textwidth\textwidth\else\width\fi}{!}{\begin{tabular}{@{}rllllllll@{}}
\toprule
$W\backslash\sigma$ & $10^{-1}$ & $3\cdot10^{-2}$ & $10^{-2}$ & $3\cdot10^{-3}$ & $10^{-3}$ & $3\cdot10^{-4}$ & $10^{-4}$ & $3\cdot10^{-5}$ \\
\midrule
9 & 8:26 9:6 & 8:32 & 8:32 & 8:32 & 8:32 & 8:32 & 8:23 x:9 & -- \\
12 & 8:20 9:12 & 8:28 9:4 & 8:29 9:3 & 8:32 & 8:32 & 8:32 & 8:95 x:1 & 8:32 \\
18 & 8:14 9:18 & 8:23 9:9 & 8:30 9:2 & 8:31 9:1 & 8:32 & 8:32 & 8:64 & 8:32 \\
36 & 8:13 9:19 & 8:19 9:13 & 8:24 9:8 & 8:30 9:2 & 8:31 9:1 & 8:32 & 8:32 & -- \\
\bottomrule
\end{tabular}}}
\par\medskip

\noindent\textbf{CG $(1,2\to3)$} ($K=11$, $R^*=9$)\\[2pt]
{\scriptsize\resizebox{\ifdim\width>\textwidth\textwidth\else\width\fi}{!}{\begin{tabular}{@{}rllllllll@{}}
\toprule
$W\backslash\sigma$ & $10^{-1}$ & $3\cdot10^{-2}$ & $10^{-2}$ & $3\cdot10^{-3}$ & $10^{-3}$ & $3\cdot10^{-4}$ & $10^{-4}$ & $3\cdot10^{-5}$ \\
\midrule
10 & 9:11 10:21 & 9:26 10:6 & 9:32 & 9:32 & 9:31 10:1 & 9:32 & 9:24 x:8 & -- \\
12 & 10:15 11:17 & 9:15 10:16 11:1 & 9:29 10:3 & 9:28 10:4 & 9:32 & 9:31 10:1 & 9:94 10:1 x:1 & 9:30 x:2 \\
22 & 10:1 11:31 & 10:11 11:21 & 9:16 10:14 11:2 & 9:29 10:3 & 9:31 10:1 & 9:32 & 9:64 & 9:32 \\
44 & 11:32 & 10:4 11:28 & 9:3 10:20 11:9 & 9:23 10:9 & 9:26 10:6 & 9:30 10:2 & 9:30 10:2 & -- \\
\bottomrule
\end{tabular}}}
\par\medskip

\noindent\textbf{CG $(2,2\to2)$} ($K=11$, $R^*=10$)\\[2pt]
{\scriptsize\resizebox{\ifdim\width>\textwidth\textwidth\else\width\fi}{!}{\begin{tabular}{@{}rllllllll@{}}
\toprule
$W\backslash\sigma$ & $10^{-1}$ & $3\cdot10^{-2}$ & $10^{-2}$ & $3\cdot10^{-3}$ & $10^{-3}$ & $3\cdot10^{-4}$ & $10^{-4}$ & $3\cdot10^{-5}$ \\
\midrule
11 & 11:32 & 10:13 11:19 & 10:28 11:4 & 10:31 11:1 & 10:32 & 10:27 11:1 x:4 & 10:14 x:18 & -- \\
13 & 11:32 & 10:3 11:29 & 10:22 11:10 & 10:29 11:3 & 10:32 & 10:31 x:1 & 10:91 x:5 & 10:20 x:12 \\
22 & 11:32 & 11:32 & 10:5 11:27 & 10:19 11:13 & 10:31 11:1 & 10:30 11:2 & 10:64 & 10:32 \\
44 & 11:32 & 11:32 & 11:32 & 10:14 11:18 & 10:27 11:5 & 10:30 11:2 & 10:32 & -- \\
\bottomrule
\end{tabular}}}
\par\medskip

\noindent\textbf{CG $(2,2\to3)$} ($K=14$, $R^*=12$)\\[2pt]
{\scriptsize\resizebox{\ifdim\width>\textwidth\textwidth\else\width\fi}{!}{\begin{tabular}{@{}rllllllll@{}}
\toprule
$W\backslash\sigma$ & $10^{-1}$ & $3\cdot10^{-2}$ & $10^{-2}$ & $3\cdot10^{-3}$ & $10^{-3}$ & $3\cdot10^{-4}$ & $10^{-4}$ & $3\cdot10^{-5}$ \\
\midrule
14 & 13:2 14:30 & 13:17 14:15 & 13:23 14:9 & 13:26 14:2 x:4 & 12:2 13:9 x:21 & 12:1 x:31 & 12:2 x:30 & -- \\
16 & 14:32 & 13:7 14:25 & 12:1 13:12 14:19 & 13:27 14:4 x:1 & 12:1 13:15 14:1 x:15 & 12:5 13:27 x:32 & 12:1 13:1 x:62 & 12:1 x:31 \\
28 & 14:32 & 14:32 & 13:3 14:29 & 13:15 14:17 & 12:2 13:22 14:6 x:2 & 13:43 14:3 x:18 & 12:6 13:41 14:3 x:46 & 12:3 x:29 \\
56 & 14:32 & 14:32 & 13:2 14:30 & 13:12 14:20 & 12:1 13:22 14:9 & 12:1 13:18 14:6 x:7 & 12:5 13:48 x:43 & 12:4 13:3 x:25 \\
\bottomrule
\end{tabular}}}
\par\medskip

\noindent\textbf{CG $(2,2\to4)$} ($K=16$, $R^*=12$)\\[2pt]
{\scriptsize\resizebox{\ifdim\width>\textwidth\textwidth\else\width\fi}{!}{\begin{tabular}{@{}rllllllll@{}}
\toprule
$W\backslash\sigma$ & $10^{-1}$ & $3\cdot10^{-2}$ & $10^{-2}$ & $3\cdot10^{-3}$ & $10^{-3}$ & $3\cdot10^{-4}$ & $10^{-4}$ & $3\cdot10^{-5}$ \\
\midrule
13 & 13:32 & 12:8 13:24 & 12:23 13:9 & 12:27 13:4 x:1 & 12:32 & 12:32 & 12:60 x:4 & 12:20 x:12 \\
18 & 14:9 15:16 16:7 & 13:5 14:21 15:6 & 12:3 13:22 14:7 & 12:17 13:14 14:1 & 12:22 13:8 14:2 & 12:31 13:1 & 12:93 13:3 & 12:32 \\
32 & 15:6 16:26 & 14:11 15:13 16:8 & 13:4 14:24 15:4 & 12:7 13:18 14:7 & 12:20 13:9 14:3 & 12:27 13:5 & 12:64 & 12:32 \\
64 & 15:4 16:28 & 14:1 15:12 16:19 & 13:2 14:16 15:13 16:1 & 12:3 13:17 14:12 & 12:13 13:16 14:3 & 12:28 13:4 & 12:30 13:2 & -- \\
\bottomrule
\end{tabular}}}
\par\medskip}

\newcommand{\CatalysisAppendix}{A width-$W$ network is trained with \texttt{Adam} (step $3\cdot10^{-3}$, $15{,}000$ steps, penalty $\gamma\sum_r\lambda_r^{2/L}$ with $\gamma$ annealed from $5\cdot10^{-3}$ to $10^{-5}$) at $\sigma=0.05$; \textsc{Refit} is \texttt{L-BFGS} \citep{liu1989limited} on the amplitude form $F_{2/L}$ of the objective \eqref{eq:Fp} with $\gamma=10^{-3}$ and the penalty smoothed as $(\lambda_r^2+10^{-12})^{1/L}$ (so the depth enters through the exponent $2/L$ only and need not be an integer; where the text says $H_L$ for this loop, this is the function meant); a deletion is accepted iff it falls by more than $\epsilon=10^{-9}$. Table~\ref{tab:catalysis_ours} lists the number of products of the final exact algorithm (``products:runs''; x: the final point is not an exact algorithm; $10$ seeds, $8$ for $3\times3$).

\begin{table}[H]
\centering
\caption{\textbf{\Method: products of the final algorithm.}}
\label{tab:catalysis_ours}
\vspace{3pt}
\small
\begin{tabular}{@{}lcclll@{}}
\toprule
Target & $K$ & $R^*$ & $L=3$, weakest first & $L=12$, weakest first & $L=12$, random order \\
\midrule
$2\times2$ matmul & 8 & 7 & 8:10 & 7:9 8:1 & 7:9 8:1 \\
$3\times3$ matmul & 27 & 23 & -- & 23:1 24:4 25:3 & -- \\
group $D_4$ & 12 & 11 & 12:10 & 11:10 & 11:10 \\
CG $(1,1\to1)$ & 6 & 5 & 6:10 & 5:10 & 5:10 \\
CG $(1,2\to2)$ & 9 & 8 & 8:10 & 8:10 & 8:10 \\
CG $(1,2\to3)$ & 11 & 9 & 10:10 & 9:10 & 9:10 \\
CG $(2,2\to2)$ & 11 & 10 & 11:10 & 10:10 & 10:10 \\
CG $(2,2\to3)$ & 14 & 12 & 14:10 & 12:3 13:7 & 12:3 13:7 \\
CG $(2,2\to4)$ & 16 & 12 & 14:10 & 12:10 & 12:10 \\
group $Q_8$ & 12 & 12 & 12:10 & 12:10 & 12:10 \\
quaternions $\HH$ & 8 & 8 & 8:10 & 8:10 & 8:10 \\
CG $(1,1\to2)$ & 6 & 6 & 6:10 & 6:10 & 6:10 \\
complex $\C$ & 3 & 3 & 3:10 & 3:10 & 3:10 \\
Karatsuba & 3 & 3 & 3:10 & 3:10 & 3:10 \\
$\mathrm{Conv}_3$ & 4 & 4 & 4:10 & 4:10 & 4:10 \\
\bottomrule
\end{tabular}
\end{table}

\noindent\textbf{Around the critical depth.} Theorem~\ref{thm:gate} predicts that the test accepts $8\to7$ exactly when $L>L^*=7.854$. We ran the loop on $2\times2$ ($W=24$, $20$ seeds, weakest unit first) at $L=7, 7.7, 7.8, 7.9, 8$: it ends at $7$ products in $0$, $0$, $0$, $18$, $17$ of $20$ runs, respectively. The margin predicted by the energies, $\gamma\,(8-E^*_L(7))$ with $\gamma=10^{-3}$, is $-13.3$, $-2.2$, $-0.8$, $+0.6$, $+2.0$ in units of $10^{-5}$, far above the tolerance; the median decrease of the objective in the accepted runs is $+0.7$, $+2.0$ in the same units at the two depths above $L^*$. The trained networks all refit to the same value of the objective, that of the schoolbook configuration, so the twenty runs at a depth differ in the noise and in the order of the deletions, not in the starting value. For $L<L^*$ and small $\gamma$ every configuration with at most seven units costs more than the schoolbook one (Theorem~\ref{thm:gate}), so there the rejection is forced; the test of the refit is at $L=7.9$ and $8$, where a local refit from seven of the eight units has to find a configuration near the minimal Strassen decomposition.}

\newcommand{\PrimRuns}{3{,}584}
\newcommand{\PrimStd}{$576$ of $576$ runs with $\sigma\ge0.05$ and $W\ge16$, and $0$ at $7$}
\newcommand{\PrimSmall}{$56/64$, $56/64$, $56/64$, $55/64$ of the runs for $W=10,16,24,48$}
\newcommand{\PrimBest}{87\%}
\newcommand{\PrimPooled}{$223$ of $256$ runs ($95\%$ interval $82$--$91\%$)}

\newcommand{\PrimEightOffApp}{Of the $2{,}265$ end points with $8$ units, $8$ are not tight at the last iterate, in the sense that their amplitudes sum to more than $8.05$ ($8.16$--$11.85$; $16$ exceed $8.01$); the certification moves them to a tight rule.}
\newcommand{\GammaCheck}{At $\sigma=5\cdot10^{-4}$, where both $\gamma=10^{-4}$ (the protocol) and $\gamma=10^{-5}$ can be used, the number of runs ending at $7$ products with the smaller decay is $54$ against $54$ of $64$ at $W=10$, $49$ against $48$ of $64$ at $W=16$, $40$ against $41$ of $64$ at $W=24$, $40$ against $41$ of $64$ at $W=48$; the outcome is the same for $253$ of $256$ seeds.}
\newcommand{\DfourKSmall}{$21$ of $26$}
\newcommand{\DfourKRange}{$32.3$ to $35.2$}
\renewcommand{\TasksTable}{\begin{tabular}[t]{@{}l@{\hspace{5pt}}r@{\hspace{5pt}}r@{\hspace{5pt}}r@{\hspace{8pt}}c@{\hspace{7pt}}c@{\hspace{7pt}}r@{}}
\toprule
Target & $K$ & $R^*$ & $W$ & $\sigma=5\cdot10^{-2}$ & $\sigma=5\cdot10^{-4}$ & best \\
\midrule
$2\times2$ & 8 & 7 & 16 & 0/0/32/0 & 22/0/10/0 & 7 \\
$3\times3$ & 27 & 23 & 54 & 0/0/27/5 & 1/29/1/1 & 23 \\
$\langle2,2,3\rangle$ & 12 & 11 & 24 & 0/0/32/0 & 26/0/6/0 & 11 \\
$\langle2,2,4\rangle$ & 16 & 14 & 32 & 0/0/30/2 & 10/17/5/0 & 14 \\
$\langle2,2,5\rangle$ & 20 & 18 & 40 & 0/0/29/3 & 20/10/2/0 & 18 \\
$\langle2,3,3\rangle$ & 18 & 15 & 36 & 0/0/30/2 & 3/26/3/0 & 15 \\
$\langle2,3,4\rangle$ & 24 & 20 & 48 & 0/0/29/3 & 0/28/4/0 & 20 \\
$\langle2,4,4\rangle$ & 32 & 26 & 40 & 0/0/31/1 & 0/29/3/0 & 26 \\
\quad step $0.02$ & & & & 0/0/31/1 & 0/29/3/0 & \\
$\langle3,3,4\rangle$ & 36 & 29 & 45 & 0/0/27/5 & 0/32/0/0 & 30 \\
\midrule
$D_4$ & 12 & 11 & 24 & 0/0/32/0 & 0/0/26/6$^\ddagger$ & 11 \\
\quad step $0.02$ & & & & 0/0/32/0 & 26/0/6/0 & \\
$\OO$ & 32$^\dagger$ & 25 & 64 & 0/0/0/32 & 0/32/0/0 & 25 \\
\quad step $0.02$ & & & & 0/0/0/32 & 1/29/0/2 & \\
\bottomrule
\end{tabular}
\hfill
\begin{tabular}[t]{@{}l@{\hspace{5pt}}r@{\hspace{5pt}}r@{\hspace{5pt}}r@{\hspace{8pt}}c@{\hspace{7pt}}c@{\hspace{7pt}}r@{}}
\toprule
Target & $K$ & $R^*$ & $W$ & $\sigma=5\cdot10^{-2}$ & $\sigma=5\cdot10^{-4}$ & best \\
\midrule
$(1,1{\to}1)$ & 6 & 5 & 12 & 4/0/28/0 & 32/0/0/0 & 5 \\
$(1,2{\to}2)$ & 9 & 8 & 18 & 15/0/14/3 & 32/0/0/0 & 8 \\
$(1,2{\to}3)$ & 11 & 9 & 22 & 0/5/25/2 & 30/2/0/0 & 9 \\
$(2,2{\to}2)$ & 11 & 10 & 22 & 0/0/10/22 & 32/0/0/0 & 10 \\
$(2,2{\to}3)$ & 14 & 12 & 28 & 0/0/29/3 & 11/16/1/4 & 12 \\
$(2,2{\to}4)$ & 16 & 12 & 32 & 0/11/9/12 & 24/8/0/0 & 12 \\
\midrule
$Q_8$ & 12 & 12 & 24 & 26/0/0/6 & 32/0/0/0 & 12 \\
$\HH$ & 8 & 8 & 16 & 20/0/0/12 & 32/0/0/0 & 8 \\
$(1,1{\to}2)$ & 6 & 6 & 12 & 32/0/0/0 & 32/0/0/0 & 6 \\
\bottomrule
\end{tabular}}

\newcommand{\OtherStatsShort}{Of the sixteen targets whose best known algorithm is not tight, at $\sigma=0.05$ fewer than a quarter of the runs end below $K$ products on fourteen, and at $\sigma=5\cdot10^{-4}$ more than half of the runs end below $K$ on fifteen and some run ends at $R^*$ on eleven.}
\newcommand{\SharpNotLimit}{$5$ runs on the octonions and $1$ on $\langle2,4,4\rangle$}
\newcommand{\BigNone}{no run reaches it on $\langle2,3,4\rangle$, $\langle2,4,4\rangle$ and $\langle3,3,4\rangle$}

\renewcommand{\OtherStats}{Of the sixteen targets whose best known algorithm is not tight, at $\sigma=0.05$ fewer than a quarter of the runs end below $K$ products on fourteen, and at $\sigma=5\cdot10^{-4}$ more than half of the runs end below $K$ on fifteen and some run ends at $R^*$ on eleven. For $3\times3${,} over all sweeps $23$ is reached in $123$ of $1{,}232$ runs; the best known number is never reached for $\langle3,3,4\rangle$.}
\newcommand{\StepStats}{Without weight decay the picture is the same (Table~\ref{tab:step}): step $0.1$ ends at $7$ products in $133$ of $256$ runs, as often as step $0.05$ ($275$ of $512$), and step $0.2$ in $0$ of $256$, of which $69$ diverge.}
\newcommand{\StepThr}{The runs confirm it. With weight decay on, where a $7$-unit end point is the minimal Strassen decomposition itself, $109$ to $110$ of $256$ runs end at $7$ products at each of the five steps from $0.05$ to $0.118$, and none at the five steps from $0.122$ to $0.2$; just above the limit the runs keep seven units and oscillate without converging ($109$ runs at $0.122$, $32$ at $0.15$; Table~\ref{tab:stepthr}).}
\newcommand{\AdamOld}{With an annealed amplitude penalty in place of weight decay the result is the same (sweeps not tabulated here; the stored runs are available in the code repository): $0$ of $1{,}728$ runs at $7$ products for the exponent $2/3$ and $12$ of $1{,}728$ for $2/12$, which favors Strassen's rule.}
\newcommand{\AdamCtlApp}{Sign descent (step $10^{-3}$) and RMSprop without momentum (step $3\cdot10^{-3}$) were run for $40{,}000$ steps with a constant step, under which their loss stays between $10^{-4}$ and $10^{-3}$, so most of these runs fail the criterion ``loss below $10^{-4}$'' of our protocol and are marked x in Table~\ref{tab:adam} (sign descent passes it in $53$ of $192$ runs and RMSprop in $0$ of $192$). Read as basins, with that criterion relaxed to $2\cdot10^{-3}$, the end points lie in the basin of the tight rule in $192$ of $192$ runs of sign descent and $192$ of $192$ of RMSprop, and in that of a $7$-product algorithm in $0$.}
\newcommand{\AdamProtApp}{Under the same protocol (the same weight decay, raw end point; step constant for the first half of the run, then decreased linearly to zero), \texttt{Adam} \citep{kingma2015adam} ends at $7$ products in $0$ of $640$ runs and at exactly $8$ in $640$, over both widths and five scales from $0.05$ to $10^{-4}$; RMSprop in $0$ of $640$ ($633$ at $8$); sign descent in $0$ of $640$, but it ends at $8$ products in only $4$: $636$ of its end points fit with $9$ to $24$ active units, and minimizing $H_3$ from them leads to the tight rule in $636$. Raising \texttt{Adam}'s constant $\epsilon$ from $10^{-8}$ to $10^{-2}$, which makes the update proportional to the gradient while the gradient is small, brings about half of the effect of the scale back: $7$ products in $150$ of $384$ runs at $\sigma\le10^{-3}$, against $0$ of $384$ (Table~\ref{tab:adamprot}; gradient descent in the same cells: $285$ of $384$, Table~\ref{tab:prim}).}

\newcommand{\FixedStats}{reaches $R^*$ in $708$ of $1{,}248$ runs over thirteen targets and three scales, and in $19$ of $96$ for $3\times3$ at $W=23$}
\newcommand{\DfourSmallBoth}{the last iterate has eleven units in $26$ of $32$ runs, and $27$ end points lie in the basin of an $11$-product algorithm}
\newcommand{\SmallStepStats}{With step $0.02$ in the sweep without weight decay ($\sigma=4\cdot10^{-4}$), the last iterate is an algorithm with the best known number of products in $26$ of $32$ runs on $D_4$ (against $0$ of $80$ with step $0.05$, although $50$ of those end points lie in the basin of an $11$-product algorithm) and in $11$ of $32$ on the octonions (against $0$ of $80$), but in $0$ of $32$ on $\langle2,4,4\rangle$; on $3\times3$, where step $0.05$ is below the limit, the rate does not rise ($2$ of $32$ against $12$ of $80$).}
\newcommand{\SharpStrassen}{$16.65$}
\newcommand{\SharpStep}{0.12}
\newcommand{\SharpDfour}{42}

\newcommand{\DfourEdge}{On $D_4$ the end points of the sweep without weight decay at step $0.05$ that lie in the basin of an $11$-product algorithm are not at such an algorithm. In a sample of $12$ runs ($W=24$, $\sigma=4\cdot10^{-4}$), $3$ end at the tight rule ($\lambda_{\max}=12$), $1$ stall with eleven units at loss $0.047$, and $8$ end at exact fits with twelve active units whose amplitudes sum to $35.2$--$37.3$ (the $11$-product algorithm has $35.4$) and whose largest Hessian eigenvalue is between $39.98$ and $40.01$, that is $2/\eta$: gradient descent stays at the edge of stability next to the $11$-product algorithm, whose own $\lambda_{\max}$ is $42.0$, and keeps a twelfth unit. Minimizing $H_3$ from these points leads to $11$ products for $5$ of them and to $12$ for the others. With step $0.02$ the ambiguity nearly disappears (\DfourSmallBoth). With weight decay on and step $0.05$ it does not: \DfourKSmall\ runs that Table~\ref{tab:tasks} counts at $12$ products at $\sigma=5\cdot10^{-4}$ are such twelve-unit states, with amplitudes summing to \DfourKRange\ at the last iterate (the tight rule has $27.3$), and the certification, which minimizes $H_3$, moves them to the tight rule.}

\newcommand{\MechCorr}{Copies that arrive further from the exact plateau leave sooner: over all copies with $k\ge4$, the rank correlation between the largest deviation of an amplitude from one at arrival and the time to leave (infinite if the copy does not leave) is $-0.41$.}
\newcommand{\WaitSlope}{-0.94}
\newcommand{\MechAppendix}{Table~\ref{tab:mech} summarizes the $1{,}536$ runs ($128$ per cell). Plateaus with $k\ge4$ units were reached $2{,}913$ times; $764$ were left by their own units and $2{,}149$ ended with the arrival of the next unit. In all $764$ cases of the first kind the copy left at the same time. In none of the $2{,}149$ cases of the second kind had the copy left before the next unit arrived in the full network: it left in the same time unit in four, later in $1{,}545$, and not within the budget in $600$. So the departures recorded in the full network are departures of the plateau's own units, at the time these units would leave in isolation, and the other units of the network play no part in them.

Of the $974$ runs that ended at $7$ products, $752$ left a plateau through its own units. In $128$ no such event was recorded but the last plateau reached ended with the arrival of a unit while its copy left later; in $90$ no plateau with $k\ge4$ met our criteria, because the fourth and later units arrived while the earlier ones were still settling; and in $4$ the copy of the last plateau reached did not leave. The last three groups are concentrated at the larger scales, where plateaus are short: for $\sigma\le3\cdot10^{-4}$, $567$ of the $652$ runs that ended at $7$ products left a plateau through its own units. Of the $562$ runs that ended at $8$ products, $12$ contain such an event. The median wait for the next unit scales as $\sigma^{-0.94}$ for $W=10$ and $\sigma^{-0.94}$ for $W=24$ (least-squares fit over the six scales), and is shorter for the wider network, which has more idle units; the median time a copy needs to leave, with the copies that never leave counted as infinite (the last column of Table~\ref{tab:mech}), scales as $\sigma^{-0.47}$ and $\sigma^{-0.44}$. The wait therefore overtakes the time to leave as $\sigma$ decreases. The first exponent is close to the $-1$ of Proposition~\ref{prop:race}(a). We do not have a derivation of the second; it reflects how far from the exact plateau the units are when they arrive.}
\newcommand{\RigCumul}{$61$, $119$ and $23$ of $128$}
\newcommand{\RadThree}{3$ of $10}
\newcommand{\InfStarts}{200}
\newcommand{\RadAll}{40}
\newcommand{\RadTwo}{40}
\newcommand{\RadOne}{38}
\newcommand{\RadHalf}{35}

\newcommand{\RigFlipArmBase}{69\%}

\newcommand{\RigTwinSeven}{792$ of $800}
\newcommand{\RigFlipN}{736}
\newcommand{\RigFlipRight}{582}
\newcommand{\RigFlipPct}{79\%}

\newcommand{\RigFastTwin}{290$ of $297}
\newcommand{\RigWaitDev}{within $-4\%$ to $+9\%$ of $1/f$ times the untouched median for $f\le1.8$ in three of the four cells, and $20$ to $28\%$ above it at $\sigma=10^{-2}$; for $f\ge3$ the medians are between $1$ and $31$ time units (the longest against a predicted $33$), most of them at the resolution of the measurement, one time unit}
\newcommand{\RigOnceTen}{94\%$ and $98\%}
\newcommand{\RigOnceThree}{15\%$ to $89\%}
\newcommand{\RigOnceSmall}{14\%$ and $25\%}
\newcommand{\RigOnceOne}{4\%}

\newcommand{\RaceModelObs}{764}
\newcommand{\RaceModelPred}{765}
\newcommand{\RaceModelErr}{0.08}
\newcommand{\CurveSlow}{0.06}
\newcommand{\CurveSlowBig}{0.13}
\newcommand{\CurveWidth}{0.16}
\newcommand{\MechCoverageSmall}{87\%}
\newcommand{\MechCoverageLarge}{9$ of $43}
\newcommand{\FrzSame}{2{,}127$ of the $2{,}149}
\newcommand{\FrzEqual}{1{,}486}
\newcommand{\ClkN}{2{,}913}
\newcommand{\ClkRight}{2{,}902}
\newcommand{\ClkPct}{99.6\%}
\newcommand{\ClkMiss}{11}
\newcommand{\ClkMissGapWord}{four}
\newcommand{\ClkTable}{copy first: $754$ plateaus left by their own units and $1$ ended by the next unit; idle units first: $10$ and $2{,}148$}
\newcommand{\ClkClose}{70}
\newcommand{\ClkFar}{at every one of the other $2{,}843$}
\newcommand{\FrzOwnRatio}{3.2}
\newcommand{\FrzOwnRatioLo}{1.7}
\newcommand{\FrzOwnRatioHi}{8.2}
\newcommand{\ClkNS}{764}
\newcommand{\ClkNN}{2{,}149}
\newcommand{\FrzAfterN}{654}
\newcommand{\FrzAfterMissing}{110}
\newcommand{\FrzAfterRatio}{1.07}
\newcommand{\ClkSelfGap}{three}
\newcommand{\FrzDiffN}{22}
\newcommand{\FrzDiffLo}{5\%}
\newcommand{\FrzDiffHi}{57\%}
\newcommand{\KWnextWithinFull}{1{,}033}
\newcommand{\WaitDefTen}{$11$, $21$, $59$, $169$, $478$, $1{,}837$}
\newcommand{\WaitDefWide}{$5$, $10$, $27$, $90$, $253$, $856$}
\newcommand{\RaceModelFrz}{774}
\newcommand{\FrzMedianDev}{between $-3\%$ and $+13\%$}
\newcommand{\KWnone}{1$ of the $1{,}038}
\newcommand{\KWhigh}{185$ of the $247}
\newcommand{\KWhighPct}{75\%}
\newcommand{\KWn}{2{,}913}
\newcommand{\KWauc}{0.88}
\newcommand{\KWaucWait}{0.79}
\newcommand{\KWaucKappa}{0.68}
\newcommand{\KWaucRange}{from $0.75$ at $\sigma=3\cdot10^{-5}$ to $0.98$ at $\sigma=3\cdot10^{-3}$}
\newcommand{\KWescMed}{4.4}
\newcommand{\KWescLo}{2.3}
\newcommand{\KWescHi}{12.1}
\newcommand{\KWescCorr}{-0.71}
\newcommand{\KWescN}{2{,}313}

\newcommand{\KWnever}{600}
\newcommand{\KWneverPct}{21\%}
\newcommand{\KWneverBudget}{389}
\newcommand{\KWneverBudgetMin}{24}
\newcommand{\KWownBelow}{9$ of the $764}
\newcommand{\KWnextWithin}{1{,}037$ of the $2{,}149}

\newcommand{\ShiftPlatN}{1{,}470}
\newcommand{\ShiftPlatRight}{1{,}469}

\newcommand{\ShiftStayN}{1{,}292}

\newcommand{\ShiftUpN}{134}
\newcommand{\ShiftUpFlipped}{all}

\newcommand{\ShiftDnN}{44}
\newcommand{\ShiftDnFlipped}{43}

\newcommand{\ShiftWaitMed}{1.00}
\newcommand{\ShiftMs}{0.1, 0.25, 0.5, 2, 4, 10}
\newcommand{\ShiftFirstText}{from $75$ to $92$ of $128$ at $W=10$ ($18$ runs gain $7$ products and $1$ lose them against the twin; exact sign test $p=8\cdot10^{-5}$) and from $61$ to $66$ of $128$ at $W=24$ ($18$ runs gain $7$ products and $13$ lose them against the twin; exact sign test $p=0.47$), for $m=10$; shortening it changes the count by at most three runs}
\newcommand{\ShiftAdvN}{735}
\newcommand{\ShiftOverN}{36}
\newcommand{\ShiftOverTau}{9}
\newcommand{\ShiftOverMax}{0.0072}

\newcommand{\ShiftAllText}{With holds of fixed length (rows ``hold of fixed length'' of Table~\ref{tab:shift} for $m>1$; for $m<1$ the first rows), shifting the wait at every plateau with $k\ge4$ units that a run reaches moves the number of runs ending at $7$ products from $38$ ($m=0.1$) through $75$ ($m=1$) to $106$ ($m=10$) of $128$ at $W=10$ and from $34$ ($m=0.1$) through $61$ ($m=1$) to $93$ ($m=10$) of $128$ at $W=24$. For comparison, multiplying the idle units once by $f=10$ and by $f=0.1$ gives $12$ and $119$ at $W=10$ and $8$ and $106$ at $W=24$ (Table~\ref{tab:dose}).}

\newcommand{\ShiftMonotone}{at every step of $m$ but one ($107$ and $106$ at $W=10$ for the two largest $m$)}
\newcommand{\AbsShiftBase}{51\%}
\newcommand{\AbsShiftSlow}{77\%}
\newcommand{\AbsShiftFast}{26\%}

\newcommand{\ShiftRelText}{If the hold is ended as soon as the plateau has been left by its own units, the numbers for $m=2$, $4$, $10$ are $79$, $86$, $101$ at $W=24$ and $94$, $107$, $109$ at $W=10$ (first rows of Table~\ref{tab:shift}); at $m=10$, $45$ runs gain $7$ products and $5$ lose them at $W=24$ ($43$ and $11$ with the hold of fixed length), and $35$ and $1$ at $W=10$ ($33$ and $2$)}
\newcommand{\ShiftWdText}{With weight decay on, as in the primary protocol ($\gamma=10^{-4}$, $W=24$, $\sigma=10^{-3}$, the end point read from the last iterate, the idle units run against the frozen plateau with the same decay, holds ended at the departure), the number of runs ending at $7$ products is $33$, $41$, $49$, $65$, $80$, $86$, $99$ of $128$ for $m=0.1, 0.25, 0.5, 1, 2, 4, 10$ (at $m=10$, $40$ runs gain $7$ products against the untouched twin and $6$ lose them; at $m=0.1$, $0$ and $32$)}
\newcommand{\ShiftRectText}{On $\langle2,2,3\rangle$ ($W=24$, $\sigma=2\cdot10^{-3}$, without weight decay, plateaus with $k\ge4$ of the twelve-step ladder) the number of runs ending at the best known $11$ products is $55$, $58$, $63$, $67$, $81$, $92$, $105$ of $128$ for the same values of $m$ (at $m=10$, $39$ gain and $1$ lose; at $m=0.1$, $4$ and $16$)}
\newcommand{\ShiftAllPaired}{$43$ runs gain $7$ products and $11$ lose them at $W=24$, $m=10$; $0$ and $27$ at $W=24$, $m=0.1$; $33$ and $2$ at $W=10$, $m=10$; $1$ and $38$ at $W=10$, $m=0.1$}

\newcommand{\ShiftAllFloor}{$2$ of $334$ shifted plateaus at $W=10$ and $5$ of $353$ shifted plateaus at $W=24$}
\newcommand{\ShiftAllFloorSeven}{$38$ and $34$}
\newcommand{\SadN}{319}
\newcommand{\SadRuns}{156}

\newcommand{\SadDist}{0.25}
\newcommand{\SadDistLo}{0.15}
\newcommand{\SadDistHi}{0.38}
\newcommand{\SadGrad}{0.019}
\newcommand{\SadPSD}{129}
\newcommand{\SadStrict}{190}
\newcommand{\SadRatioMed}{0.07}
\newcommand{\SadRatioHalf}{26}
\newcommand{\SadLeavePSD}{89}
\newcommand{\SadCorrArr}{0.73}
\newcommand{\SadCorrCrit}{0.47}
\newcommand{\SadStrictLeave}{188}
\newcommand{\SadEigCorr}{0.21}
\newcommand{\AfterDeparture}{What happens after a departure can be read from the lowest loss recorded while exactly $m$ units have amplitude above $0.05$. In the $752$ runs that end at $7$ products after a plateau was left by its own units, the first such plateau has $k=4,5,6,7$ units in $241$, $230$, $171$, $110$ runs. After leaving a four-unit plateau the medians of that lowest loss are $1.79$, $1.03$, $0.48$ and $0.00$ for $m=4,5,6,7$; after a five-unit plateau, $1.03$, $0.48$, $0.00$ for $m=5,6,7$; after a six-unit plateau, $0.47$ and $0.00$. These are close to the levels of the best fits with $m$ units of Table~\ref{tab:inf} ($1.79$, $1$, $\tfrac12$, $0$); for $m=4,5$ that level is an infimum which is not attained, and the next unit, which is already growing, shifts the recorded value by a few hundredths. In the runs that end at $8$ products the corresponding medians are $1.97$, $1.47$, $0.97$, $0.47$: the levels $\tfrac12(8-m)$ of the ladder, shifted in the same way. So a departure moves the run from the ladder to the staircase of the best fits, one half lower from the fifth unit on, and that staircase reaches zero at seven units. How the units rearrange on it, in particular how the unit with factors of rank two forms, we have not analyzed.}
\newcommand{\NeverHi}{9\%}
\newcommand{\NeverLo}{30\%}
\newcommand{\EscHi}{80}
\newcommand{\EscLo}{633}

\newcommand{\HoldEight}{44$ of $59}
\newcommand{\HoldSeven}{113$ of $414}
\newcommand{\DevHi}{0.018}
\newcommand{\DevLo}{0.0075}
\newcommand{\HessMed}{-0.021}
\newcommand{\HessNeg}{100\%}
\newcommand{\HessCorr}{0.65}

\newcommand{\WSevenHi}{1{,}244$ of $1{,}280}
\newcommand{\WSevenLo}{73$ of $128}

\newcommand{\RigRect}{The same intervention on two rectangular formats (Table~\ref{tab:dose_rect}): on $\langle2,2,3\rangle$ the number of runs that end at the best known $11$ products is $116$, $67$ and $9$ of $128$ for $f=0.1$, $1$ and $10$ (mean number of products $11.09$, $11.47$, $11.93$); on $\langle2,2,4\rangle$ the number of runs that end at the best known $14$ products is $83$, $40$ and $2$ of $128$ for $f=0.1$, $1$ and $10$ (mean number of products $14.45$, $14.85$, $15.89$). A plateau with $k\ge4$ units, at which the factor is applied, is recorded in $117$ and $126$ of the $128$ untouched runs; the other runs are not rescaled.}

\newcommand{\ThreeApp}{We repeated the measurements on $3\times3$ at $W=28$, with $64$ runs at each of $6$ scales, the same criteria except that the other units count as negligible below a total amplitude of $0.002$ ($0.0015$ at arrival), and copies of every fourth plateau continued for $6{,}000$ time units (Table~\ref{tab:mech3x3}). At this width, one above the tight count, nearly every run ends below $27$ products at every scale from $3\cdot10^{-3}$ down: the last plateaus have only one or two idle units left, so their waits are long at any scale. What changes with the scale is the mean number of products, from $25.7$ at $\sigma=10^{-2}$ to $24.4$ at $3\cdot10^{-5}$, and how the ladder is left: plateaus that meet our criteria become frequent only below $\sigma=10^{-3}$, and the share of runs below $27$ products that contain a plateau left by its own units rises to $52$ of $60$ at $\sigma=3\cdot10^{-5}$; at larger scales the units arrive in quick succession and the ladder is left without a clean plateau. Plateaus are left by their own units from $k=4$ units on. The copies agree with the full network in all $23$ cases in which a plateau was left by its own units and in all $428$ cases in which the next unit arrived first. On $3\times3$ ($W=28$, $\sigma=3\cdot10^{-4}$) the same intervention moves the number of runs that end at the best known $23$ products from $31$ of $256$ to $53$ ($f=0.3$) and to $16$ ($f=3$), and the mean number of products from $24.32$ to $24.26$ and $24.46$ (Fisher's exact test on the counts at $23$: $p=0.01$, $0.03$ and $2\cdot10^{-6}$ for $f=0.3$ against $1$, $1$ against $3$ and $0.3$ against $3$). The first $64$ seeds of each arm gave $13$, $7$ and $3$ runs at $23$ ($p=0.22$ for $f=0.3$ against $1$); we then added $192$ seeds per arm, which by themselves give $40$, $24$ and $13$ of $192$ ($p=0.04$, $0.08$ and $9\cdot10^{-5}$ for the three comparisons). The untouched runs of Table~\ref{tab:mech3x3} are the first $64$ of this cell. At $\sigma=10^{-4}$, where the waits are already long, the counts at $23$ are $12$, $12$ and $10$ of $64$, that is, no effect (Table~\ref{tab:dose3}). At twice the tight width ($W=54$) and $\sigma=1.5\cdot10^{-3}$, where both outcomes occur, the number of runs that end at the tight $27$ products is $3$, $4$ and $15$ of $64$ for $f=0.3$, $1$ and $3$, and the mean number of products $25.27$, $25.41$ and $25.76$; at $\sigma=5\cdot10^{-3}$ no plateau with $k\ge4$ units meets our criteria, the rescaling is never applied, and $23$ of $64$ runs end below $27$.}

\newcommand{\PlatClasses}{13}
\newcommand{\PlatSubsets}{162}

\newcommand{\AuditTable}{\begin{tabular}{@{}lrrr@{\hspace{10pt}}rr@{\hspace{10pt}}rr@{\hspace{10pt}}rr@{}}
\toprule
 & & & & \multicolumn{2}{c}{\texttt{Adam}, $L=3$} & \multicolumn{2}{c}{\texttt{Adam}, $L=12$} & \multicolumn{2}{c}{gradient descent} \\
Target & $\norm{T}_*$ & $K$ & $R^*$ & at $R^*$ & tight & at $R^*$ & tight & $\sigma=0.05$ & $5\cdot10^{-4}$ \\
\midrule
$2\times2$ & 8.00 & 8 & 7 & 0 & 64 & 0 & 64 & 0 & 22 \\
$3\times3$ & 27.00 & 27 & 23 & 0 & 64 & 0 & 63 & 0 & 1 \\
$\langle2,2,3\rangle$ & 12.00 & 12 & 11 & 0 & 64 & 0 & 64 & 0 & 26 \\
$\langle2,2,4\rangle$ & 16.00 & 16 & 14 & 0 & 64 & 0 & 64 & 0 & 10 \\
$\langle2,3,3\rangle$ & 18.00 & 18 & 15 & 0 & 64 & 0 & 64 & 0 & 3 \\
$\langle2,3,4\rangle$ & 24.00 & 24 & 20 & 0 & 63 & 0 & 63 & 0 & 0 \\
group $D_4$ & 27.31 & 12 & 11 & 0 & 64 & 3 & 59 & 0 & 0 \\
octonions & 64.00 & 32 & 25 & 0 & 0 & 0 & 0 & 0 & 0 \\
CG $(1,1\to1)$ & 4.24 & 6 & 5 & 0 & 64 & 10 & 54 & 4 & 32 \\
CG $(1,2\to2)$ & 6.12 & 11 & 8 & 20 & 0 & 30 & 0 & 15 & 32 \\
CG $(1,2\to3)$ & 9.04 & 11 & 9 & 0 & 63 & 5 & 55 & 0 & 30 \\
CG $(2,2\to2)$ & 9.35 & 11 & 10 & 0 & 64 & 3 & 59 & 0 & 32 \\
CG $(2,2\to3)$ & 9.90 & 14 & 12 & 0 & 63 & 0 & 62 & 0 & 11 \\
CG $(2,2\to4)$ & 12.55 & 16 & 12 & 0 & 47 & 0 & 34 & 0 & 24 \\
\midrule
group $Q_8$ & 33.94 & 12 & 12 & 62 & 62 & 42 & 42 & 26 & 32 \\
quaternions & 16.00 & 8 & 8 & 64 & 64 & 64 & 64 & 20 & 32 \\
CG $(1,1\to2)$ & 6.12 & 6 & 6 & 64 & 64 & 62 & 62 & 32 & 32 \\
\bottomrule
\end{tabular}}
\newcommand{\AuditTargets}{17}
\newcommand{\AuditGap}{14}

\newcommand{\AuditGapReachThree}{20$ of $896}
\newcommand{\AuditGapReachTwelve}{51$ of $896}
\newcommand{\AuditNoGapReach}{190$ of $192}
\newcommand{\AuditMMReach}{0$ of $768}
\newcommand{\AuditMMTight}{765$ of $768}

\newcommand{\AuditMMEnergyDevTwelve}{0.02\%}
\newcommand{\AuditMMEnergyDevThree}{0.06\%}

\newcommand{\AuditGDSmallTargets}{11}
\newcommand{\AuditGDStdTargets}{2}

\newcommand{\AuditWidthMin}{12}
\newcommand{\AuditWidthMax}{64}
\newcommand{\AuditOctCounts}{$29$ or $30$}
\newcommand{\AuditOctExcess}{0.2\%$ to $1.3\%}
\newcommand{\AuditCGNineExcess}{1.1\%$ to $2.0\%}
\newcommand{\AuditCGNineRuns}{78}
\newcommand{\AuditQUnconv}{21}
\newcommand{\AuditQInexact}{1}
\newcommand{\AuditQTwelve}{42}
\newcommand{\AuditCGBigBelow}{17}
\newcommand{\AuditCGBigBelowMin}{14}

\newcommand{\AuditNotTightTwelve}{octonions, CG $(1,1\to1)$, CG $(1,2\to2)$, CG $(1,2\to3)$, CG $(2,2\to4)$, group $Q_8$}
\newcommand{\AuditGapTightThree}{748$ of $896}
\newcommand{\AuditGapTightTwelve}{705$ of $896}
\newcommand{\AuditNoGapReachTwelve}{168$ of $192}
\newcommand{\AuditGDSmallMajority}{7}
\newcommand{\AuditOneTarget}{CG $(1,2\to2)$}

\newcommand{\TightNineExcess}{1.1\%}
\newcommand{\TightTenExcess}{0.6\%}
\newcommand{\TightStarts}{24}
\newcommand{\SoGrowthMax}{1.66}

\newcommand{\TightCountTable}{\begin{tabular}{@{}lrrrrr@{}}
\toprule
Path & $R^*$ & with $R^*$ products & with $K-1$ products & with $K$ products & $K$ \\
\midrule
CG $(1,1\to1)$ & 5 & 1.1994 & 1.1994 & 1.0000 & 6 \\
CG $(1,1\to2)$ & 6 & 1.0000 & no exact fit & 1.0000 & 6 \\
CG $(1,2\to2)$ & 8 & 1.0454 & 1.0058 & 1.0000 & 11 \\
CG $(1,2\to3)$ & 9 & 1.2601 & 1.0338 & 1.0000 & 11 \\
CG $(2,2\to2)$ & 10 & 1.2292 & 1.2292 & 1.0000 & 11 \\
CG $(2,2\to3)$ & 12 & 1.3665 & 1.0936 & 1.0000 & 14 \\
CG $(2,2\to4)$ & 12 & 1.6577 & 1.0114 & 1.0000 & 16 \\
\bottomrule
\end{tabular}}
\newcommand{\EnRectTwelve}{0.970$ to $0.985}
\newcommand{\EnRectFormats}{four}
\newcommand{\EnTargets}{nine}
\newcommand{\EnTwelveRatio}{0.77$ to $0.97}
\newcommand{\EnThreeTight}{six}
\newcommand{\EnThreeFast}{three}
\newcommand{\EnThreeTightRatio}{1.03$ to $1.25}
\newcommand{\EnThreeFastRatio}{0.93$ to $0.99}

\newcommand{\EnTightSpread}{0.2\%}
\newcommand{\CatCells}{15}

\newcommand{\CatLtRuns}{150$ of $152}
\newcommand{\CatGtRuns}{0$ of $100}
\newcommand{\CatLtWorst}{18$ of $20}
\newcommand{\CatLtWorstName}{$2\times2$}

\newcommand{\CatLtSmall}{8 on $3\times3$ at $L=12$; 2 on CG $(2,2\to4)$ at $L=12$}

\newcommand{\CatThreeMoveNames}{CG $(1,2\to3)$ and CG $(2,2\to4)$}

\newcommand{\CatTightRuns}{240$ of $240}
\newcommand{\CatBestMM}{18$ of $20}
\newcommand{\CatBestD}{20$ of $20}
\newcommand{\CatBestCGFull}{four}
\newcommand{\CatBestCGFullRuns}{46$ of $46}
\newcommand{\CatBestCGPart}{6$ of $20}
\newcommand{\CatBestCGPartName}{CG $(2,2\to3)$}
\newcommand{\CatMMThreeRange}{23$ and $25}
\newcommand{\CatMMThreeN}{8}
\newcommand{\CatOddStart}{14}
\newcommand{\CatOddEnd}{14}
\newcommand{\CatOddRatio}{0.985}
\newcommand{\KnifeMargin}{0.10\%}
\newcommand{\KnifeMarginEight}{0.25\%}
\newcommand{\KnifeDepths}{7, 7.7, 7.8, 7.9, 8}
\newcommand{\KnifeCounts}{$0$, $0$, $0$, $18$, $17$}
\newcommand{\KnifeN}{20}

\newcommand{\CtlZeroTwelve}{0$ of $40}
\newcommand{\CtlZeroTwelveNames}{$2\times2$, group $D_4$, CG $(2,2\to2)$, CG $(2,2\to3)$}
\newcommand{\CtlZeroThree}{0$ of $19}
\newcommand{\CtlZeroThreeNames}{CG $(1,2\to3)$ and CG $(2,2\to4)$}
\newcommand{\CtlSomeTwelve}{9$ of $13}
\newcommand{\CtlSomeTwelveNames}{CG $(1,1\to1)$ ($3$ of $7$), CG $(1,2\to3)$ ($5$ of $5$), CG $(2,2\to4)$ ($1$ of $1$)}
\newcommand{\CtlSomeFinals}{$5$ or $6$ on CG $(1,1\to1)$; $10$ on CG $(1,2\to3)$; $14$ or $15$ on CG $(2,2\to4)$}
\newcommand{\CtlSomeLoop}{$5$, $9$ and $12$}
\newcommand{\CtlSomeLoopRuns}{60}

\newcommand{\CtlLoopThree}{38$ of $38}
\newcommand{\CtlTrainedBelow}{13$ of $60}
\newcommand{\CtlRefitBelow}{27$ of $60}
\newcommand{\CtlRefitBelowOdd}{10}
\newcommand{\CtlTrainedBelowOdd}{10}

\newcommand{\CatWidths}{$24$ for $2\times2$, $45$ for $3\times3$, $48$ for group $D_4$, $18$ for CG $(1,1\to1)$, $27$ for CG $(1,2\to2)$, $33$ for CG $(1,2\to3)$, $33$ for CG $(2,2\to2)$, $42$ for CG $(2,2\to3)$, $48$ for CG $(2,2\to4)$}
\newcommand{\CatWidthsTight}{$48$ for group $Q_8$, $24$ for quaternions, $18$ for CG $(1,1\to2)$, $12$ for complex, $12$ for Karatsuba, $12$ for $\mathrm{Conv}_3$}
\newcommand{\ControlRunsTable}{\begin{tabular}{@{}lr@{\hspace{14pt}}rr@{\hspace{14pt}}rr@{}}
\toprule
 & & \multicolumn{2}{c}{no unit deleted} & \multicolumn{2}{c}{deletion loop} \\
Target & $L$ & start & below & start & below \\
\midrule
$2\times2$ & 12 & 10 & 0 & 20 & 18 \\
group $D_4$ & 12 & 10 & 0 & 20 & 20 \\
CG $(1,1\to1)$ & 12 & 7 & 3 & 14 & 14 \\
CG $(1,2\to2)$ & 3 & 0 & 0 & 0 & 0 \\
CG $(1,2\to2)$ & 12 & 0 & 0 & 0 & 0 \\
CG $(1,2\to3)$ & 3 & 10 & 0 & 20 & 20 \\
CG $(1,2\to3)$ & 12 & 5 & 5 & 10 & 10 \\
CG $(2,2\to2)$ & 12 & 10 & 0 & 20 & 20 \\
CG $(2,2\to3)$ & 12 & 10 & 0 & 20 & 20 \\
CG $(2,2\to4)$ & 3 & 9 & 0 & 18 & 18 \\
CG $(2,2\to4)$ & 12 & 1 & 1 & 2 & 2 \\
\bottomrule
\end{tabular}}
\newcommand{\DeepDTwelve}{88}

\newcommand{\CatSweepTable}{\begin{tabular}{@{}lrr@{\hspace{12pt}}rrlrr@{\hspace{12pt}}rrlrr@{}}
\toprule
 & & & \multicolumn{5}{c}{$L=3$} & \multicolumn{5}{c}{$L=12$} \\
Target & $K$ & $R^*$ & start & below & final & ratio & with & start & below & final & ratio & with \\
\midrule
$2\times2$ & 8 & 7 & 20 & 0 & 8:20 & 1.250 & 7 & 20 & 18 & 7:18, 8:2 & 0.955 & 7 \\
$3\times3$ & 27 & 23 & -- & -- & -- & 1.074 & 26 & 8 & 8 & 23:1, 24:4, 25:3 & 0.951 & 23 \\
group $D_4$ & 12 & 11 & 20 & 0 & 12:20 & 1.153 & 11 & 20 & 20 & 11:20 & 0.970 & 11 \\
CG $(1,1\to1)$ & 6 & 5 & 20 & 0 & 6:20 & 1.058 & 5 & 14 & 14 & 5:20 & 0.883 & 5 \\
CG $(1,2\to2)$ & 11 & 8 & 0 & 0 & 8:20 & 0.928 & 8 & 0 & 0 & 8:20 & 0.773 & 8 \\
CG $(1,2\to3)$ & 11 & 9 & 20 & 20 & 10:20 & 0.991 & 10 & 10 & 10 & 9:20 & 0.878 & 9 \\
CG $(2,2\to2)$ & 11 & 10 & 20 & 0 & 11:20 & 1.103 & 10 & 20 & 20 & 10:20 & 0.951 & 10 \\
CG $(2,2\to3)$ & 14 & 12 & 20 & 0 & 14:20 & 1.033 & 13 & 20 & 20 & 12:6, 13:14 & 0.925 & 12 \\
CG $(2,2\to4)$ & 16 & 12 & 18 & 18 & 14:20 & 0.977 & 14 & 2 & 2 & 12:20 & 0.851 & 12 \\
\midrule
group $Q_8$ & 12 & 12 & 20 & 0 & 12:20 & -- & -- & 20 & 0 & 12:20 & -- & -- \\
quaternions & 8 & 8 & 20 & 0 & 8:20 & -- & -- & 20 & 0 & 8:20 & -- & -- \\
CG $(1,1\to2)$ & 6 & 6 & 20 & 0 & 6:20 & -- & -- & 20 & 0 & 6:20 & -- & -- \\
complex & 3 & 3 & 20 & 0 & 3:20 & -- & -- & 20 & 0 & 3:20 & -- & -- \\
Karatsuba & 3 & 3 & 20 & 0 & 3:20 & -- & -- & 20 & 0 & 3:20 & -- & -- \\
$\mathrm{Conv}_3$ & 4 & 4 & 20 & 0 & 4:20 & -- & -- & 20 & 0 & 4:20 & -- & -- \\
\bottomrule
\end{tabular}}

\newcommand{\SoGrowthOursOdd}{1.62}
\newcommand{\SoGrowthMinAmp}{1.37}
\newcommand{\LayerPaths}{eleven}
\newcommand{\LayerAllPairs}{81}
\newcommand{\LayerNnz}{83}
\newcommand{\LayerPairs}{71}
\newcommand{\LayerOurs}{45}
\newcommand{\LayerOursPerPath}{53}
\newcommand{\LayerPairsPerPath}{79}
\newcommand{\LayerSave}{37\%}
\newcommand{\LayerOutputs}{35}
\newcommand{\LayerLB}{38}
\newcommand{\LayerEliminated}{32}
\newcommand{\LayerFullPaths}{19}
\newcommand{\LayerFullAllPairs}{81}
\newcommand{\LayerFullOursPerPath}{124}
\newcommand{\LayerFullPairsPerPath}{204}
\newcommand{\SevenDistinct}{49}

\newcommand{\SoOursList}{5, 6, 8, 9, 10, 12, 12}

\newcommand{\NuBlkOurs}{8}
\newcommand{\NuBlkLB}{7}

\newcommand{\NuBlkMono}{14}
\newcommand{\NuBlkAllMono}{15}

\newcommand{\NuBlkSquares}{10}
\newcommand{\NuBlkLBSquares}{8}
\newcommand{\NuFullOurs}{28}
\newcommand{\NuFullLB}{24}
\newcommand{\NuFullNnz}{52}
\newcommand{\NuFullMono}{40}
\newcommand{\NuFullAllMono}{45}
\newcommand{\NuFullCuePaths}{83}
\newcommand{\NuFullForms}{24}
\newcommand{\NuFullBelow}{0$ of $132}
\newcommand{\NuFullBelowR}{27}

\newcommand{\JointBig}{10}
\newcommand{\JointBigLB}{8}

\newcommand{\JointTable}{\begin{tabular}{@{}lrrrrrr@{}}
\toprule
Outputs evaluated together & all pairs & non-zeros & pairs used & sum of the path counts & ours & one fewer: exact\,/\,starts \\
\midrule
$(1,1{\to}0{\oplus}2)$ & 9 & 14 & 9 & 9 & 6 & -- \\
$(2,2{\to}0{\oplus}2)$ & 25 & 30 & 23 & 15 & 10 & 0\,/\,460 \\
$(1,2{\to}1{\oplus}2)$ & 15 & 27 & 15 & 14 & 10 & 0\,/\,460 \\
$(2,2{\to}0{\oplus}1{\oplus}2)$ & 25 & 46 & 25 & 23 & 14 & 0\,/\,284 \\
$(2,2{\to}0{\oplus}2{\oplus}4)$ & 25 & 67 & 25 & 27 & 15 & -- \\
$(2,2{\to}1{\oplus}3)$ & 25 & 44 & 20 & 20 & 14 & 0\,/\,284 \\
\bottomrule
\end{tabular}}
\newcommand{\SearchTable}{\begin{tabular}{@{}llrrrr@{}}
\toprule
Target & model & products & exact\,/\,starts & one fewer: exact\,/\,starts & least residual there \\
\midrule
$(1,1{\to}1)$ & $(u\!\cdot\!x)(v\!\cdot\!y)$ & 5 & 1{,}000\,/\,1{,}000 & 0\,/\,1{,}030 & $5.0\cdot10^{-1}$ \\
$(1,1{\to}2)$ & $(u\!\cdot\!x)(v\!\cdot\!y)$ & 6 & 1{,}000\,/\,1{,}000 & 0\,/\,1{,}036 & $3.3\cdot10^{-1}$ \\
$(1,2{\to}2)$ & $(u\!\cdot\!x)(v\!\cdot\!y)$ & 8 & 2{,}000\,/\,2{,}000 & 0\,/\,2{,}048 & $3.1\cdot10^{-1}$ \\
$(1,2{\to}3)$ & $(u\!\cdot\!x)(v\!\cdot\!y)$ & 9 & 2{,}999\,/\,3{,}000 & 0\,/\,3{,}054 & $1.5\cdot10^{-4}$ \\
$(2,2{\to}2)$ & $(u\!\cdot\!x)(v\!\cdot\!y)$ & 10 & 2{,}937\,/\,3{,}000 & 0\,/\,3{,}060 & $1.3\cdot10^{-6}$ \\
$(2,2{\to}3)$ & $(u\!\cdot\!x)(v\!\cdot\!y)$ & 12 & 879\,/\,3{,}000 & 0\,/\,3{,}072 & $4.9\cdot10^{-9}$ \\
$(2,2{\to}4)$ & $(u\!\cdot\!x)(v\!\cdot\!y)$ & 12 & 2{,}733\,/\,3{,}000 & 0\,/\,3{,}072 & $4.6\cdot10^{-6}$ \\
$(1,1{\to}0{\oplus}2)$ & $(u\!\cdot\!x)(v\!\cdot\!y)$ & 6 & 400\,/\,400 & 0\,/\,436 & $1.0$ \\
$(1,2{\to}1{\oplus}2)$ & $(u\!\cdot\!x)(v\!\cdot\!y)$ & 10 & 427\,/\,466 & 0\,/\,460 & $4.2\cdot10^{-3}$ \\
$(2,2{\to}0{\oplus}1{\oplus}2)$ & $(u\!\cdot\!x)(v\!\cdot\!y)$ & 14 & 257\,/\,290 & 0\,/\,284 & $3.2\cdot10^{-6}$ \\
$(2,2{\to}0{\oplus}2{\oplus}4)$ & $(u\!\cdot\!x)(v\!\cdot\!y)$ & 15 & 300\,/\,300 & 0\,/\,227 & $1.0$ \\
$(2,2{\to}0{\oplus}2)$ & $(u\!\cdot\!x)(v\!\cdot\!y)$ & 10 & 424\,/\,466 & 0\,/\,460 & $1.4\cdot10^{-6}$ \\
$(2,2{\to}1{\oplus}3)$ & $(u\!\cdot\!x)(v\!\cdot\!y)$ & 14 & 142\,/\,290 & 0\,/\,284 & $1.9\cdot10^{-4}$ \\
$\nu{=}2$: $l\le2$ & $(u\!\cdot\!x)(v\!\cdot\!x)$ & 28 & 17\,/\,126 & 0\,/\,132 & $1.4\cdot10^{-7}$ \\
$\nu{=}2$: $2\to0\oplus2$ & $(u\!\cdot\!x)(v\!\cdot\!x)$ & 8 & 2{,}048\,/\,2{,}054 & 0\,/\,2{,}048 & $6.7\cdot10^{-6}$ \\
$\nu{=}2$: $2\to0\oplus2$ & $(u\!\cdot\!x)^2$ & 10 & 1{,}904\,/\,2{,}000 & 0\,/\,2{,}060 & $4.0\cdot10^{-7}$ \\
\bottomrule
\end{tabular}}
\newcommand{\KoszulLeast}{0.20}
\newcommand{\KoszulDiscarded}{1\cdot10^{-16}}
\newcommand{\BenchHosts}{two}
\newcommand{\BenchGPU}{GH200 120GB}
\newcommand{\BenchTorch}{2.15.0}
\newcommand{\BenchEthreeNN}{0.6.0}
\newcommand{\BenchCue}{0.14.1}
\newcommand{\BenchOeq}{0.8.3}
\newcommand{\BenchNodes}{4{,}096}
\newcommand{\BenchEdges}{131{,}072}
\newcommand{\BenchReps}{30}
\newcommand{\BenchConvTable}{\begin{tabular}{@{}llrrrrrrrr@{}}
\toprule
Channels & Product & \texttt{e3nn} & \texttt{e3nn}$^{c}$ & cuEq. & OpenEq. & pairs & ours & pairs$^{c}$ & ours$^{c}$ \\
\midrule
$64$ & $(1,1{\to}1)$ & 0.81 & 0.73 & 0.26 & 0.15 & 0.84 & 0.78 & 0.23 & 0.22 \\
 & $(1,1{\to}2)$ & 0.91 & 0.83 & 0.26 & 0.17 & 1.19 & 0.84 & 0.30 & 0.21 \\
 & $(1,2{\to}2)$ & 0.91 & 0.83 & 0.26 & 0.17 & 1.76 & 1.07 & 0.33 & 0.23 \\
 & $(1,2{\to}3)$ & 0.99 & 0.91 & 0.27 & 0.19 & 1.90 & 1.19 & 0.38 & 0.27 \\
 & $(2,2{\to}2)$ & 0.93 & 0.89 & 0.28 & 0.18 & 2.88 & 1.30 & 0.52 & 0.27 \\
 & $(2,2{\to}3)$ & 1.02 & 0.95 & 0.28 & 0.20 & 2.53 & 1.53 & 0.44 & 0.30 \\
 & $(2,2{\to}4)$ & 1.11 & 1.03 & 0.29 & 0.21 & 3.10 & 1.53 & 0.65 & 0.32 \\
 & layer, outputs $l\le2$ & 6.13 & 4.33 & 0.62 & 0.58 & 10.1 & 6.75 & 2.58 & 1.61 \\
 & layer, all outputs & 16.2 & 12.8 & 1.19 & 1.13 & 26.1 & 15.8 & 5.72 & 3.86 \\
\midrule
$128$ & $(1,1{\to}1)$ & 1.37 & 1.29 & 0.26 & 0.23 & 1.56 & 1.36 & 0.33 & 0.34 \\
 & $(1,1{\to}2)$ & 1.55 & 1.47 & 0.28 & 0.27 & 2.36 & 1.56 & 0.46 & 0.32 \\
 & $(1,2{\to}2)$ & 1.56 & 1.47 & 0.29 & 0.29 & 3.47 & 2.07 & 0.56 & 0.35 \\
 & $(1,2{\to}3)$ & 1.73 & 1.63 & 0.33 & 0.29 & 3.69 & 2.36 & 0.65 & 0.45 \\
 & $(2,2{\to}2)$ & 1.71 & 1.56 & 0.32 & 0.29 & 5.57 & 2.57 & 0.93 & 0.44 \\
 & $(2,2{\to}3)$ & 1.89 & 1.73 & 0.35 & 0.32 & 4.93 & 3.01 & 0.75 & 0.49 \\
 & $(2,2{\to}4)$ & 2.08 & 1.91 & 0.39 & 0.35 & 6.15 & 3.01 & 1.00 & 0.50 \\
 & layer, outputs $l\le2$ & 12.1 & 8.49 & 1.04 & 1.08 & 20.1 & 13.4 & 5.03 & 3.12 \\
 & layer, all outputs & 32.3 & 25.6 & 1.91 & 2.44 & 52.5 & 31.7 & 11.4 & 7.67 \\
\bottomrule
\end{tabular}}
\newcommand{\BenchConvBwdTable}{\begin{tabular}{@{}llrrrrrrrr@{}}
\toprule
Channels & Product & \texttt{e3nn} & \texttt{e3nn}$^{c}$ & cuEq. & OpenEq. & pairs & ours & pairs$^{c}$ & ours$^{c}$ \\
\midrule
$64$ & $(1,1{\to}1)$ & 2.52 & 2.23 & 0.79 & 0.34 & 7.24 & 6.47 & 0.79 & 0.69 \\
 & $(1,1{\to}2)$ & 2.61 & 2.33 & 0.79 & 0.34 & 10.2 & 7.24 & 1.18 & 0.75 \\
 & $(1,2{\to}2)$ & 2.61 & 2.33 & 0.83 & 0.35 & 14.9 & 8.35 & 1.84 & 0.82 \\
 & $(1,2{\to}3)$ & 2.71 & 2.43 & 0.83 & 0.37 & 15.6 & 10.2 & 2.13 & 1.17 \\
 & $(2,2{\to}2)$ & 2.85 & 2.51 & 0.85 & 0.38 & 23.5 & 11.1 & 3.78 & 1.22 \\
 & $(2,2{\to}3)$ & 2.98 & 2.61 & 0.85 & 0.40 & 20.1 & 12.2 & 2.93 & 1.50 \\
 & $(2,2{\to}4)$ & 3.22 & 2.85 & 0.90 & 0.43 & 25.7 & 12.2 & 4.84 & 1.50 \\
 & layer, outputs $l\le2$ & 23.7 & 12.7 & 1.25 & 1.30 & 88.4 & 63.7 & 12.8 & 6.20 \\
 & layer, all outputs & 60.1 & 30.5 & 2.30 & 3.49 & 219.2 & 138.5 & 34.8 & 16.6 \\
\midrule
$128$ & $(1,1{\to}1)$ & 4.28 & 3.86 & 0.83 & 0.45 & 14.1 & 12.5 & 1.11 & 1.01 \\
 & $(1,1{\to}2)$ & 4.53 & 4.09 & 0.81 & 0.50 & 20.3 & 14.1 & 2.05 & 1.09 \\
 & $(1,2{\to}2)$ & 4.53 & 4.09 & 0.89 & 0.54 & 29.5 & 16.4 & 3.52 & 1.56 \\
 & $(1,2{\to}3)$ & 4.76 & 4.31 & 0.91 & 0.55 & 30.9 & 20.3 & 4.14 & 2.06 \\
 & $(2,2{\to}2)$ & 5.16 & 4.45 & 0.91 & 0.58 & 46.5 & 22.0 & 7.53 & 2.25 \\
 & $(2,2{\to}3)$ & 5.40 & 4.67 & 0.92 & 0.64 & 39.8 & 24.2 & 5.73 & 2.76 \\
 & $(2,2{\to}4)$ & 6.02 & 5.24 & 1.00 & 0.69 & 51.2 & 24.2 & 8.32 & 2.76 \\
 & layer, outputs $l\le2$ & 43.1 & 21.8 & 2.06 & 3.07 & 176.3 & 126.8 & 22.9 & 11.6 \\
 & layer, all outputs & 116.5 & 58.5 & 3.93 & 9.72 & 438.1 & 278.5 & 62.4 & 29.5 \\
\bottomrule
\end{tabular}}
\newcommand{\BenchEdgeTable}{\begin{tabular}{@{}llrrrrrrrr@{}}
\toprule
Channels & Product & \texttt{e3nn} & \texttt{e3nn}$^{c}$ & cuEq. & OpenEq. & pairs & ours & pairs$^{c}$ & ours$^{c}$ \\
\midrule
$64$ & $(1,1{\to}1)$ & 0.69 & 0.62 & 0.20 & 0.10 & 1.24 & 1.24 & 1.10 & 1.09 \\
 & $(1,1{\to}2)$ & 0.75 & 0.67 & 0.21 & 0.13 & 1.57 & 1.37 & 1.32 & 1.12 \\
 & $(1,2{\to}2)$ & 0.76 & 0.68 & 0.25 & 0.13 & 1.75 & 1.43 & 1.45 & 1.18 \\
 & $(1,2{\to}3)$ & 0.81 & 0.71 & 0.25 & 0.16 & 1.91 & 1.70 & 1.52 & 1.36 \\
 & $(2,2{\to}2)$ & 0.78 & 0.72 & 0.26 & 0.15 & 2.17 & 1.62 & 1.79 & 1.35 \\
 & $(2,2{\to}3)$ & 0.83 & 0.83 & 0.26 & 0.17 & 2.18 & 1.81 & 1.74 & 1.45 \\
 & $(2,2{\to}4)$ & 0.89 & 0.80 & 0.30 & 0.20 & 2.59 & 1.93 & 2.04 & 1.49 \\
 & layer, outputs $l\le2$ & 5.40 & 3.58 & 0.73 & 0.60 & 11.1 & 6.96 & 7.52 & 5.20 \\
 & layer, all outputs & 14.6 & 11.1 & 1.52 & 1.30 & 29.3 & 19.7 & 24.4 & 16.0 \\
\midrule
$128$ & $(1,1{\to}1)$ & 1.21 & 1.12 & 0.25 & 0.18 & 2.41 & 2.38 & 2.08 & 2.07 \\
 & $(1,1{\to}2)$ & 1.32 & 1.22 & 0.29 & 0.22 & 3.06 & 2.63 & 2.53 & 2.17 \\
 & $(1,2{\to}2)$ & 1.32 & 1.22 & 0.30 & 0.22 & 3.42 & 2.77 & 2.80 & 2.26 \\
 & $(1,2{\to}3)$ & 1.42 & 1.30 & 0.37 & 0.26 & 3.72 & 3.30 & 2.95 & 2.62 \\
 & $(2,2{\to}2)$ & 1.44 & 1.29 & 0.34 & 0.26 & 4.25 & 3.14 & 3.47 & 2.59 \\
 & $(2,2{\to}3)$ & 1.54 & 1.39 & 0.38 & 0.30 & 4.26 & 3.52 & 3.37 & 2.79 \\
 & $(2,2{\to}4)$ & 1.65 & 1.49 & 0.42 & 0.38 & 5.12 & 3.77 & 4.03 & 2.89 \\
 & layer, outputs $l\le2$ & 10.4 & 6.88 & 1.43 & 1.23 & 22.2 & 13.9 & 14.8 & 10.2 \\
 & layer, all outputs & 29.0 & 22.0 & 2.48 & 2.54 & 58.9 & 40.0 & 47.9 & 31.9 \\
\bottomrule
\end{tabular}}
\newcommand{\BenchSlowerFused}{5$ to $17}

\newcommand{\BenchVsEthree}{0.9$ to $1.6}

\newcommand{\BenchOursBwdFactor}{7.8$ to $9.5}
\newcommand{\BenchSlowerFusedBwd}{19$ to $71}
\newcommand{\BenchMaxRelErr}{7\cdot10^{-7}}

\newcommand{\BenchCSlowerFused}{1.2$ to $4.0}
\newcommand{\BenchCSlowerFusedLayer}{2.8$ to $4.0}
\newcommand{\BenchCSlowerFusedBwd}{2.0$ to $7.5}
\newcommand{\BenchCSlowerFusedBwdLayer}{4.9$ to $7.5}
\newcommand{\BenchCFasterEthree}{2.7$ to $4.7}

\newcommand{\BenchCLikeForLike}{0.97$ to $2.11}
\newcommand{\BenchCLikeForLikeLayer}{1.48$ to $1.61}

\newcommand{\BenchLtwoPairsVsEthree}{1.7}

\newcommand{\BenchEdgeAllVsEthree}{1.4$ to $2.0}
\newcommand{\BenchEdgeAllVsFused}{8$ to $13}
\newcommand{\BenchEdgeLayerVsEthree}{1.4$ to $1.5}
\newcommand{\BenchEdgeLayerVsFused}{8$ to $13}
\newcommand{\BenchMemOurs}{1.1$ to $3.7}
\newcommand{\BenchMemFused}{0.8$ to $2.9}
\newcommand{\BenchMemEager}{10.4$ to $48.2}
\newcommand{\BenchMemEthree}{3.7$ to $16.7}
\newcommand{\BenchMemEthreeC}{3.6$ to $17.1}
\newcommand{\BenchCompiledText}{The superscript $c$ marks the same PyTorch code run through \texttt{torch.compile} (default mode; compilation time is excluded, and every problem starts from a fresh compiler state). It makes our code $3.5$ to $6.1$ times faster in the forward pass. For \texttt{e3nn} we also compiled its generated code (with its TorchScript step switched off, as \texttt{torch.compile} requires), which changes its forward time by factors of $0.7$ to $1.0$.}

\newcommand{\OpRows}{4{,}194{,}304}

\newcommand{\OpEinsumFaster}{7}
\newcommand{\OpBlockBatch}{2{,}048}

\newcommand{\OpBlockEffB}{79\%$ to $89\%}
\newcommand{\OpScalarTable}{\begin{tabular}{@{}lrrrrrr@{}}
\toprule
 & \multicolumn{2}{c}{products} & \multicolumn{4}{c}{time (ms), scalar entries} \\
Path & pairs & ours & einsum & all pairs & pairs & ours \\
\midrule
$(1,1{\to}1)$ & 6 & 5 & 0.51 & 0.85 & 0.74 & 0.72 \\
$(1,1{\to}2)$ & 9 & 6 & 0.51 & 0.85 & 0.85 & 0.74 \\
$(1,2{\to}2)$ & 14 & 8 & 0.60 & 0.97 & 0.95 & 0.77 \\
$(1,2{\to}3)$ & 15 & 9 & 0.61 & 0.98 & 0.98 & 0.87 \\
$(2,2{\to}2)$ & 23 & 10 & 0.83 & 1.27 & 1.18 & 0.88 \\
$(2,2{\to}3)$ & 20 & 12 & 0.83 & 1.27 & 1.11 & 0.92 \\
$(2,2{\to}4)$ & 25 & 12 & 0.84 & 1.27 & 1.27 & 0.93 \\
\bottomrule
\end{tabular}}
\newcommand{\OpBlockTable}{\begin{tabular}{@{}lrrrrrr@{}}
\toprule
 & \multicolumn{3}{c}{$64\times64$ blocks} & \multicolumn{3}{c}{$128\times128$ blocks} \\
Path & all pairs & pairs & ours & all pairs & pairs & ours \\
\midrule
$(1,1{\to}1)$ & 2.7 & 2.2 & 2.1 & 11.7 & 9.1 & 8.4 \\
$(1,1{\to}2)$ & 2.7 & 2.8 & 2.2 & 11.8 & 11.9 & 9.2 \\
$(1,2{\to}2)$ & 3.8 & 3.6 & 2.6 & 16.0 & 16.0 & 10.9 \\
$(1,2{\to}3)$ & 3.8 & 3.8 & 2.9 & 16.0 & 16.2 & 12.2 \\
$(2,2{\to}2)$ & 6.3 & 5.7 & 3.1 & 26.4 & 24.2 & 13.3 \\
$(2,2{\to}3)$ & 6.2 & 5.0 & 3.4 & 26.4 & 21.1 & 15.0 \\
$(2,2{\to}4)$ & 6.3 & 6.3 & 3.4 & 26.5 & 26.7 & 15.0 \\
\bottomrule
\end{tabular}}
\newcommand{\SymNodes}{$4{,}096$ and $32{,}768$}
\newcommand{\SymTable}{\begin{tabular}{@{}lrrrr@{}}
\toprule
 & \multicolumn{2}{c}{$4{,}096$ nodes} & \multicolumn{2}{c}{$32{,}768$ nodes} \\
Implementation & $64$ ch. & $128$ ch. & $64$ ch. & $128$ ch. \\
\midrule
cuEquivariance & 0.24 & 0.25 & 0.25 & 0.29 \\
OpenEquivariance & 1.81 & 2.09 & 3.86 & 6.88 \\
dense einsum & 0.55 & 0.86 & 2.83 & 5.61 \\
monomials ($40$ products) & 0.33 & 0.58 & 2.11 & 4.10 \\
ours ($28$ products) & 0.28 & 0.49 & 1.75 & 3.38 \\
ours$^{c}$ ($28$ products) & 0.20 & 0.32 & 1.05 & 2.01 \\
\bottomrule
\end{tabular}}

\newcommand{\SymCVsOeq}{3.4$ to $9}

\newcommand{\CompCoreHours}{29}
\newcommand{\CompGPUMinutes}{26}
\newcommand{\CompGPUJobs}{4}

\newcommand{\CatTightTargetsWord}{six}

\newcommand{\CatCellsLtWord}{ten}
\newcommand{\CatCellsGtWord}{five}
\newcommand{\CatLtIndependentWord}{ten}
\newcommand{\CatSweepGapWord}{nine}
\newcommand{\CatLtAllWord}{nine}

\theoremstyle{plain}
\newtheorem{ctheorem}{Theorem}

\preprinttitlerunning{When Does Gradient Descent Find the Fastest Algorithm?}

\begin{document}

\twocolumn[
  \preprinttitle{When Does Gradient Descent Find the Fastest Algorithm?\\Energy, Dynamics, and Catalysis}
  \begin{preprintauthorlist}
    \preprintauthor{Wenkai Han}{broad}
  \end{preprintauthorlist}
  \preprintaffiliation{broad}{Broad Institute of MIT and Harvard, Cambridge, MA, USA}
  \preprintcorrespondingauthor{Wenkai Han}{wenkaihann@gmail.com}
  \preprintkeywords{implicit bias, weight decay, tensor decomposition, fast matrix multiplication, equivariant networks, Clebsch-Gordan, vacancy catalysis}
  \vskip 0.3in
]
\printAffiliationsAndNotice{}
\hypersetup{
  pdftitle={When Does Gradient Descent Find the Fastest Algorithm? Energy, Dynamics, and Catalysis},
  pdfauthor={Wenkai Han},
  pdfsubject={Preprint}
}

\begin{abstract}
When several algorithms fit the data, does weight decay decide which one training learns? In bilinear networks each hidden unit computes one product, making any zero-error network an explicit algorithm such as $8$-product schoolbook or $7$-product Strassen matrix multiplication. Inspired by physical chemistry, we study matrix, algebra, group, and $SO(3)$ operators, showing how weight decay and dynamics jointly select an algorithm via \emph{thermodynamics}, \emph{kinetics}, and \emph{catalysis}. Thermodynamically, saving multiplications often requires larger cancelling weights, so standard $L_2$ decay favors schoolbook matrix multiplication, whereas deeper per-unit factorization favors fewer products beyond an exact crossover proved across all $7$-product $2\times2$ schemes. Kinetically, continuous training overrides this preference in both directions. We prove for all $n\times n$ matrices that schoolbook rules remain local minima at every width, trapping nearby gradient flow and empirically locking in \texttt{Adam} even when fast schemes cost less. Conversely, small-initialization gradient descent grows units sequentially and escapes via a saddle-plateau timing race even when $L_2$ decay prefers schoolbook, yet curvature walls and multi-step plateaus stall it on targets like $3\times3$ matrices. Drawing on crystal vacancies, deleting one unit, refitting on the unchanged loss, and keeping the step only if the objective drops crosses this barrier when fewer products cost less, recovering Strassen and $23$-product $3\times3$ schemes without presetting rank. Extended to $SO(3)$-equivariant layers up to $l\le4$, this matches proved lower bounds on five paths, cuts layer products by $37\%$ to $47\%$, and speeds up matched compiled PyTorch layers by $1.6\times$ to $3.2\times$ on GH200 GPUs.

\end{abstract}

\section{Introduction}
\label{sec:intro}

Overparameterized neural networks can implement a target map through distinct internal algorithms, and training selects one. In general nonlinear networks it is hard to tell whether regularization governs that choice or optimization dynamics override it, because candidate circuits cannot be listed \citep{nanda2023progress,varma2023explaining}. In networks computing bilinear maps, every candidate is explicit: each hidden unit multiplies two linear projections of the inputs and scales an output vector, so any zero-error network is a bilinear algorithm \citep{strassen1969gaussian}, such as the $8$-product schoolbook rule or Strassen's $7$-product scheme for $2\times2$ matrices. The same bilinear primitives form the core of $SO(3)$-equivariant networks in atomistic modeling \citep{thomas2018tensor,batzner2022e3,batatia2022mace}, whose layers contract geometric features via Clebsch--Gordan tensor products of largely unknown minimal real rank. With $2\times2$ matrix multiplication as a running anchor, we study matrix, algebra, group, and $SO(3)$-equivariant operators.

One might expect regularization to decide: once weight decay assigns lower cost to an algorithm, training should find it. Because a standard bilinear unit multiplies three weight vectors, ordinary $L_2$ weight decay penalizes large cancelling weights more than extra units and assigns lower cost to the $8$-product schoolbook rule than to Strassen's $7$-product scheme. Factoring each unit more deeply into $L$ weight blocks shifts the balanced weight-decay cost toward counting active units, reversing preference in favor of Strassen's $7$-product rule at larger $L$ (Section~\ref{sec:thermo}). Yet Table~\ref{tab:control} shows that continuous training on $2\times2$ matrix multiplication defies weight-decay preference in \emph{both} directions: \texttt{Adam} stalls at $8$ products whether regularization prefers $8$ or $7$, whereas plain gradient descent from small initialization reaches $7$ products under both settings, even against standard $L_2$ decay.

\begin{table}[t]
\centering
\caption{\textbf{Regularization preference versus training outcome on $2\times2$ matrix multiplication.} Standard $L_2$ decay ($L=3$ factors per unit) penalizes Strassen's larger cancelling weights and favors $8$ schoolbook products; deep factorized decay ($L=12$) favors Strassen's $7$ products. Continuous training ignores this switch in both directions, whereas discrete vacancy catalysis follows it (protocols in Section~\ref{sec:kin} and Appendices~\ref{app:c_audit},~\ref{app:depthunits}).}
\label{tab:control}
\vspace{2pt}
\footnotesize
\begin{tabular}{@{}l@{\hspace{5pt}}cc@{}}
\toprule
 & standard ($L{=}3$) & deep ($L{=}12$) \\
\midrule
lower weight-decay cost & $8$ products & $7$ products \\
\midrule
\multicolumn{3}{@{}l}{\emph{runs ending at $7$ products (Strassen)}} \\
\texttt{Adam} & $0$ of $64$ & $0$ of $64$ \\
gradient descent, standard init. & $0$ of $32$ & $1$ of $64$ \\
gradient descent, small init. & $22$ of $32$ & $47$ of $64$ \\
vacancy catalysis after \texttt{Adam} & $0$ of $20$ & $18$ of $20$ \\
\bottomrule
\end{tabular}
\end{table}

This decoupling mirrors \textbf{thermodynamic versus kinetic control} in physical chemistry (Figure~\ref{fig:energy}a). Thermodynamics determines which state has lower free energy, whereas kinetics determines which locally stable basin an optimization trajectory enters and cannot leave; when a barrier blocks the lower-energy phase, a \textbf{catalyst} opens a transition path without changing which state is favored. This physical lens connects our four parts into a single causal chain:

\textbf{Thermodynamics (Section~\ref{sec:thermo}).} At small factorization depth $L$, weight decay penalizes large cancelling amplitudes and favors algorithms that attain the minimum possible amplitude sum, the tensor nuclear norm; as $L$ grows, weight decay increasingly rewards fewer multiplications (Figure~\ref{fig:energy}b--c). For $2\times2$ matrices we derive the exact closed-form cost floor across all $7$-product schemes, proving that Strassen's orbit beats schoolbook multiplication if and only if $L>L^*=7.854$ (Theorem~\ref{thm:c_energy}). Comparing two groups with identical complex character tables shows how algebraic structure governs this tradeoff: $Q_8$ admits a minimal-product algorithm that also attains minimal nuclear norm and wins at every $L$, whereas $D_4$ requires norm-inflating cancellation and inherits the same threshold $L^*$ (Theorem~\ref{thm:c_q8d4}). Knowing when fast algorithms have lower cost raises the question of why standard training misses them.

\textbf{Kinetics (Section~\ref{sec:kin}).} We prove for all $n\times n$ matrices that the schoolbook rule remains a local minimum of the regularized loss at every depth $L\ge3$ and network width (Theorem~\ref{thm:c_trap}), whereas fast schemes form much sharper basins bounded by a step-size stability wall. Because adaptive optimizers such as \texttt{Adam} activate all units together, trajectories fall straight into the schoolbook basin across matrix, group, and equivariant targets even when faster rules cost less. Plain gradient descent from small initialization instead activates units one by one, escaping when intermediate saddle plateaus destabilize before the next dormant unit arrives, as confirmed by causal timing interventions. Even so, when adaptive training has stalled or sharp multi-step barriers block sequential escape, reaching a lower-cost algorithm without presetting rank requires a discrete move.

\textbf{Vacancy catalysis (Section~\ref{sec:cat}).} In solid-state physics, jammed crystals trapped in a metastable polymorph relax into a lower-energy phase via transient lattice vacancies without altering phase preference. Analogously, deleting one active unit, refitting on the unchanged regularized loss, and keeping the step only if the objective drops crosses the barrier when thermodynamics permits: provably for $2\times2$ matrices under global refitting iff $L>L^*$ (Theorem~\ref{thm:c_gate}), and reliably across favorable matrix, group, and equivariant targets while leaving unfavorable ones untouched.

\textbf{$SO(3)$ operators (Section~\ref{sec:so3}).} Turning to equivariant primitives of largely unknown minimal real rank, our approach yields machine-precision decompositions across all $17$ nontrivial Clebsch--Gordan couplings up to $l\le4$, matching proved lower bounds on five paths. Jointly decomposing full $l\le2,3,4$ layers cuts exact products by $37\%$--$47\%$ over active pairs ($73\%$ over non-zeros) for $1.6\times$--$3.2\times$ matched compiled GH200 speedups, while MACE degree-$2$ contractions drop $30\%$--$58\%$ ($1.2\times$--$1.7\times$ matched; $2.0\times$--$2.1\times$ over compiled \texttt{einsum}). Proofs appear in the appendices; code and exact factor matrices are available at \url{\RepoURL}.

\section{Thermodynamics: Which Algorithm Weight Decay Prefers}
\label{sec:thermo}

\begin{figure*}[t]
\centering
\includegraphics[width=\textwidth]{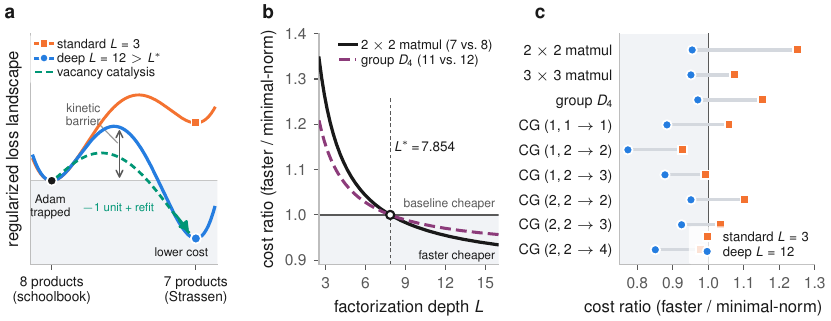}
\caption{\textbf{Thermodynamics, kinetics, and catalysis under weight-decay cost $E_L$.} Each $L$-factor unit costs $\lambda^{2/L}$; minimal-norm (\emph{tight}) schemes satisfy $\sum_r\lambda_r=\norm{T}_*$ (shaded: fewer products cost less). \textbf{(a)} Schematic loss on $2\times2$ multiplication: $L=3$ (orange) favors $8$ products, whereas $L=12>L^*$ (blue) lowers $7$-product Strassen below $8$ behind a barrier trapping \texttt{Adam} until \emph{vacancy catalysis} (green dashed) deletes a unit. \textbf{(b)} Exact cost ratio vs.\ $L$ for $2\times2$ (black) and $D_4$ (purple dashed; Theorems~\ref{thm:c_energy}--\ref{thm:c_q8d4}), crossing $1$ at $L^*=7.854$. \textbf{(c)} Cost ratio at $L=3$ (orange) and $L=12$ (blue) across nine targets (Table~\ref{tab:c_sweep}): all nine fall below $1$ at $L=12$, and three CG paths already at $L=3$.}
\label{fig:energy}
\end{figure*}

\paragraph{Networks as explicit algorithms.}
Let $T\in\R^{d_1\times d_2\times d_3}$ be the tensor of a bilinear map. A width-$W$ bilinear network
\begin{equation}
\label{eq:c_net}
f_\theta(x,y)=\!\sum_{r=1}^{W}(u_r^\top x)(v_r^\top y)\,w_r
\,\Leftrightarrow\,
\widehat T_\theta=\!\sum_{r=1}^{W}u_r\otimes v_r\otimes w_r
\end{equation}
is a canonical polyadic decomposition \citep{kolda2009tensor}: unit $r$ computes one scalar multiplication $(u_r^\top x)(v_r^\top y)$ with invariant norm product (amplitude) $\lambda_r=\norm{u_r}_2\norm{v_r}_2\norm{w_r}_2$, so when $\widehat T_\theta=T$ its $R\le W$ nonzero units form an exact bilinear algorithm using $R$ multiplications \citep{strassen1969gaussian}. Earlier neural approaches fix the unit count $W$ in advance \citep{elser2016network,tschannen2018strassennets,andreini2026strassennet}; here width is left free. The loss $\tfrac12\norm{\widehat T_\theta-T}_\F^2$ equals population squared error under Gaussian inputs up to a constant.

\paragraph{Weight-decay cost across factorization depth $L$.}
Parameterizing each unit as a product of $L\ge3$ weight factors ($L=3$ in \eqref{eq:c_net}; larger $L$ adds scalar or linear factors) under $L_2$ decay $\tfrac{\gamma}{L}\sum\norm{\theta}_2^2$, the arithmetic--geometric mean inequality minimizes the penalty when all $L$ factors have equal $L_2$ norm (Lemma~\ref{lem:quasinorm}), giving the reduced objective
\begin{equation}
\label{eq:c_F}
\tfrac12\Norm{\widehat T_\theta-T}_\F^2+\gamma\sum_{r=1}^{W}\lambda_r^{\,2/L}.
\end{equation}
An exact algorithm with $R$ active multiplications thus incurs minimum weight-decay cost $\gamma E_L$, where
\[
E_L=\sum_{r=1}^{R}\lambda_r^{2/L}.
\]
As $L\to\infty$, $E_L\to R$ counts multiplications; at small $L$, $E_L$ penalizes large cancelling amplitudes.

\paragraph{Tightness and critical depth.}
The minimum of $\sum_r\lambda_r$ over exact decompositions is the tensor nuclear norm $\norm{T}_*$ \citep{derksen2016nuclear,friedland2018nuclear}, which also governs floating-point rounding error \citep{dai2023numerical}. We call an exact algorithm \emph{tight} if $\sum_r\lambda_r=\norm{T}_*$, writing $K$ for the fewest multiplications among tight algorithms (using the lowest-rank tight scheme found numerically for octonions and Clebsch--Gordan (CG) couplings $(l_1,l_2\to l_3)$ of degree-$l$ rotation blocks; Section~\ref{sec:so3}) and $R^*$ for the fewest among all known exact algorithms. When $R^*=K$, minimal norm and minimal multiplication count coincide, so the fastest algorithm minimizes $E_L$ at every $L>2$ (e.g., complex multiplication at $R^*=K=3$; Appendix~\ref{app:proofs_energy}). When $R^*<K$, using fewer multiplications requires larger cancelling amplitudes, so $E_L$ prefers a tight baseline below a \emph{critical depth} $L^*$ and fewer multiplications above it. For $n\times n$ matrix multiplication, the $n^3$-product schoolbook rule is tight and no scheme below $n^3$ is (Proposition~\ref{prop:n3}).

\begin{ctheorem}[Critical depth of $2\times2$ multiplication]
\label{thm:c_energy}
Among all exact $7$-multiplication algorithms for $2\times2$ matrix multiplication, the minimum cost $E_L$ for $L>0$ is
\[
E^*_L(7)=2^{3/L}+6\,(4/3)^{3/L},
\]
attained by a basis-rescaled variant of Strassen's rule (on its orbit under invertible basis changes; \citealp{degroote1978varieties}) with one product of amplitude $2\sqrt2$ and six of amplitude $(4/3)^{3/2}$. It falls below the schoolbook cost $8$ iff $L>L^*=7.854\ldots$
\end{ctheorem}

Standard depth-$3$ decay therefore prefers schoolbook ($E^*_3(7)=10 > 8$), and $7$ multiplications pay off only for $L\ge8$ (Figure~\ref{fig:energy}b; Theorem~\ref{thm:strassen_Lstar}, Appendix~\ref{app:proofs_energy}). At $L=2$ this recovers the $50.8\%$ nuclear-norm excess conjectured by \citet{dumas2024strassen} and derived by \citet{xie2026fp8}; the non-convex minimum across all $L>2$, and hence $L^*$, is new (whether schoolbook or rank $7$ minimizes $E_L$ over arbitrary higher ranks remains open). Applying this $7$-multiplication scheme to one $2\times2$ block of $m\times n$ by $n\times p$ matrix multiplication, denoted $\langle m,n,p\rangle$ ($m,n,p\ge2$), gives $mnp-1$ multiplications of cost $mnp-8+E^*_L(7) < mnp$ iff $L>L^*$, beating schoolbook above $L^*$ on every nontrivial matrix format.

\begin{figure*}[t]
\centering
\includegraphics[width=\textwidth]{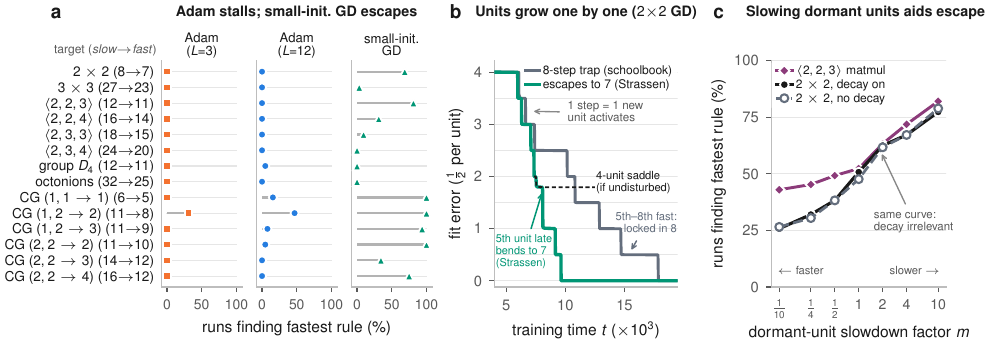}
\caption{\textbf{Kinetics: \texttt{Adam} stalls in minimal-norm traps, whereas small-initialization gradient descent escapes via a plateau race.} \textbf{(a)} Across \AuditGap\ targets (slow${\to}$fast $K{\to}R^*$), runs reaching $R^*$ under \texttt{Adam} at $L=3$ (orange) or $L=12$ (blue; $64$ runs on \eqref{eq:c_F}) vs.\ small-initialization gradient descent ($32$ runs, $\sigma=5\cdot10^{-4}$, green). \textbf{(b)} Two $2\times2$ runs ($W=10$, $\sigma=10^{-4}$): each schoolbook unit drops error by $\tfrac12$; fast arrivals lock in $8$ units (gray), whereas a late $5$th unit lets the $4$-unit saddle (black dashed) bend to $7$-product Strassen (green). \textbf{(c)} Slowing dormant steps by $1/m$ on $\ge4$-unit plateaus ($128$ runs) raises escape identically with (black) or without (gray dashed) decay, and on $\langle2,2,3\rangle$ (purple).}
\label{fig:kinetics}
\end{figure*}

\paragraph{Algebraic structure decides tightness: $Q_8$ vs.\ $D_4$.}
Associative division algebras ($\C$, quaternions $\HH$) admit tight minimal algorithms ($3$ and $8$ multiplications), avoiding any tradeoff. Group convolution on a finite group $G$ (multiplication in the real group algebra $\R[G]$; \citealp{shutman2025learning}) shows how algebraic structure splits two order-$8$ groups sharing the same complex character table: in the group-Fourier basis, convolution on the quaternion group $Q_8$ decomposes into four scalar products and one quaternion product ($\R[Q_8]\cong\R^4\oplus\HH$), whereas on the dihedral group $D_4$ the four-dimensional block is $2\times2$ real matrix multiplication ($\R[D_4]\cong\R^4\oplus M_2(\R)$).

\begin{ctheorem}[$Q_8$ versus $D_4$]
\label{thm:c_q8d4}
For $\R[Q_8]\cong\R^4\oplus\HH$, the minimum multiplication count is $12$ and is achieved by a tight algorithm. For $\R[D_4]\cong\R^4\oplus M_2(\R)$, the minimum count is $11$ while every tight algorithm needs $12$. Among $11$-multiplication algorithms acting within the Fourier blocks, the minimum amplitude sum exceeds $\norm{T}_*$ by $29.8\%$, with cost $E_L$ below the tight baseline iff $L>L^*=7.854$.
\end{ctheorem}

Because $\R[D_4]$ carries an $M_2(\R)$ block in place of $\HH$, it inherits $L^*$ from Theorem~\ref{thm:c_energy} (Theorem~\ref{thm:q8_d4}, Appendix~\ref{app:proofs_q8d4}; unrestricted $11$-unit searches match this floor).

\paragraph{Cost predictions across targets.}
Where closed-form minima are unavailable, we compare the lowest-cost exact scheme found below $K$ products against the tight baseline across nine representative targets: $2\times2$, $3\times3$, $D_4$, and six $l\le2$ CG paths (Figure~\ref{fig:energy}c; Appendix~\ref{app:c_sweep}). At $L=12$, fewer products cost less on all \EnTargets\ targets (ratios $\EnTwelveRatio$); at $L=3$, tight baselines win on \EnThreeTight\ ($\EnThreeTightRatio$) while \EnThreeFast\ CG paths already favor fewer products ($\EnThreeFastRatio$). Whether gradient training follows these predictions is a question of kinetics.

\section{Kinetics: Minimal-Norm Traps and Sequential Escape}
\label{sec:kin}

If weight-decay cost alone decided learning, training at $L=12$ would find fast algorithms and training at $L=3$ would stay at tight baselines. Neither holds reliably: as in kinetic control of a chemical reaction, optimization trajectories stall in the first locally stable basin they enter.

\begin{ctheorem}[Tight decompositions are traps]
\label{thm:c_trap}
For $n\times n$ matrix multiplication ($n\ge2$), any factorization depth $L\ge3$, width $W\ge n^3$, and weight decay $0<\gamma\le\tfrac18$, the balanced schoolbook decomposition (shrunk by $O(\gamma)$ with $W-n^3$ zero units) is a local minimum of the weight-decayed loss, and nearby gradient flow keeps all $n^3$ multiplications forever. For $n=2$ and small $\gamma$ (depending on $L$), a second local minimum with seven multiplications coexists near the optimal Strassen scheme of Theorem~\ref{thm:c_energy}.
\end{ctheorem}

Above $L^*$ two locally stable states coexist, and extra width cannot merge them: for $L\ge3$, $\lambda^{2/L}$ has infinite slope at zero, pinning zero units inside a basin whose radius depends only on $n$ (Theorems~\ref{thm:trap} and~\ref{thm:strassen_trap}, Appendix~\ref{app:traps}; Proposition~\ref{prop:general}). Their curvatures also differ sharply: the fitting-loss Hessian has top eigenvalue $3$ at every tight matrix rule (Proposition~\ref{prop:sharp}) versus \SharpStrassen\ at minimum-cost Strassen ($5.6\times$ sharper), so gradient descent with step $\eta > 2/16.65=\SharpStep$ cannot stabilize there.

\paragraph{Simultaneous unit growth under \texttt{Adam} stalls in the trap.}
Since $L$-factor decay reduces at norm balance to \eqref{eq:c_F}, we audit \texttt{Adam} on $3$-factor units under penalty $\gamma\sum_r\lambda_r^{2/L}$ across $\AuditTargets$ targets: six matrix, three algebra, two group, and six $l\le2$ CG operators ($L\in\{3,12\}$, $64$ runs/setting; Appendix~\ref{app:c_audit}), verifying on explicit $L$-factor units below. Across six matrix formats, $\AuditMMTight$ runs stall at tight schoolbook cost and $\AuditMMReach$ reach $R^*$, at $L=12$ as at $L=3$. Across all $\AuditGap$ non-tight targets ($R^*<K$), \texttt{Adam} reaches $R^*$ in $\AuditGapReachThree$ runs at $L=3$ (all on \AuditOneTarget) and $\AuditGapReachTwelve$ at $L=12$ (Figure~\ref{fig:kinetics}a), ending within $0.2\%$ of $\norm{T}_*$ in $\AuditGapTightThree$ and $\AuditGapTightTwelve$ runs. Conversely, when $R^*=K$ ($\C,\HH,Q_8$), it reaches $R^*$ in $\AuditNoGapReach$ ($L=3$) and $\AuditNoGapReachTwelve$ ($L=12$) runs. On explicit $3$-factor units under constant $L_2$ decay, \texttt{Adam} and \texttt{RMSprop} reach $7$ products on $2\times2$ in $0$ of $640$ runs across $\sigma\in[10^{-4},5\cdot10^{-2}]$ (Table~\ref{tab:adamprot}), while gradient descent on explicit $12$-factor units stalls at $12$ on $D_4$ ($\DeepDTwelve$ of $\DeepDTwelve$, Table~\ref{tab:depth_other}).

\paragraph{Small initialization escapes, bounded by sharpness.}
Plain gradient descent with $L_2$ decay from $\sigma=5\cdot10^{-4}$ ($\eta=0.05$) reaches $R^*$ in most runs on \AuditGDSmallMajority\ of \AuditGap\ non-tight targets and at least once on \AuditGDSmallTargets\ (vs.\ \AuditGDStdTargets\ at $\sigma=0.05$; Figure~\ref{fig:kinetics}a, Table~\ref{tab:audit}). On $2\times2$ at $L=3$, Strassen convergence rises from $0$ of $576$ ($\sigma\ge0.05$) to \PrimBest\ at $\sigma=5\cdot10^{-5}$ ($55$--$56$ of $64$ across widths $10$--$48$; Figure~\ref{fig:overview}): since $L=3<L^*$, Strassen forms as a kinetic product against decay preference. Sharpness sets a strict step wall: $109$--$110$ of $256$ runs reach Strassen for $\eta\in[0.05,0.118]$, vs.\ $0$ of $256$ at $0.122+$ (Table~\ref{tab:stepthr}). Likewise on $D_4$, $\lambda_{\max}=\SharpDfour > 2/0.05$ gives $0$ of $32$ at $\eta=0.05$ (Table~\ref{tab:audit}), while $\eta=0.02$ recovers $11$ products in $26$ of $32$ (Table~\ref{tab:tasks}).

\paragraph{Mechanism: a two-clock race on saddle plateaus.}
From small initialization, units activate one by one (Figure~\ref{fig:kinetics}b). Near zero, the first unit provably aligns with a single schoolbook product $A_{ij}B_{jk}$ (Theorem~\ref{thm:escape}); if later units grow rapidly, the run steps down an $8$-level loss staircase into the schoolbook trap. However, an inactive unit of norm $r$ needs time $\Omega(1/r)$ to grow (Proposition~\ref{prop:race}), whereas any $4$-to-$7$-unit partial schoolbook state on $2\times2$ is a higher-order saddle (flat through fifth order, unstable at sixth; Proposition~\ref{prop:plateau}): trajectories arrive slightly off-saddle with negative curvature (median $\HessMed$) and slide toward rank $7$ if undisturbed. Comparing escape time against next-unit arrival predicts \ClkRight\ of \ClkN\ ($99.6\%$) plateaus (Appendix~\ref{app:ladderstats}).

We test this race by causal intervention (Figure~\ref{fig:kinetics}c). Scaling inactive-unit gradient steps by $1/m$ on plateaus of $\ge4$ active units (scaling waits by $m$ without rescaling weights) shifts $2\times2$ Strassen discovery from \AbsShiftBase\ to \AbsShiftSlow\ ($m=10$) or \AbsShiftFast\ ($m=0.1$; Table~\ref{tab:shift}), and similarly on $\langle2,2,3\rangle$. \texttt{Adam} erases these waits by normalizing tiny gradients: \EmergeShort\ (Appendix~\ref{sec:dynamics}). Damping normalization via $\epsilon=10^{-2}$ restores sequential waits and recovers Strassen in $150$ of $384$ runs (Table~\ref{tab:adamprot}).

\paragraph{Scope of proofs and where continuous kinetics stall.}
Theorem~\ref{thm:c_trap}, the $\Omega(1/r)$ growth-time bound, and sixth-order plateau instability are proved; off-plateau arrival curvatures and escape rates are empirical. When networks have already stalled under \texttt{Adam}, when default steps exceed unknown sharpness limits, or on targets with many inequivalent low-rank algorithm families where even small-initialization gradient descent rarely reaches $R^*$ ($3\times3$: $1$ of $32$; $\langle2,3,4\rangle$: $0$ of $32$), crossing to lower-cost schemes without presetting rank requires a discrete catalytic move.

\section{Catalysis: Unjamming Traps via Lattice Vacancies}
\label{sec:cat}

\begin{figure}[t]
\centering
\includegraphics[width=\columnwidth]{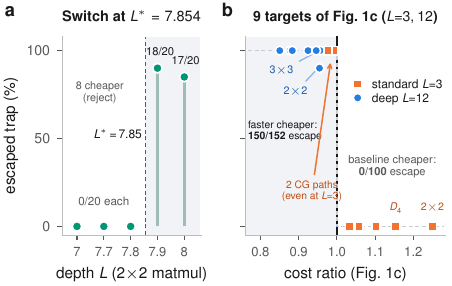}
\caption{\textbf{Vacancy catalysis crosses the barrier precisely when fewer multiplications cost less.} \textbf{(a)} $2\times2$ multiplication: trapped \texttt{Adam} runs (of $\KnifeN$) escaping $8\to7$ products around $L^*=7.854$ (green). \textbf{(b)} Nine non-tight targets of Figure~\ref{fig:energy}c at $L=3$ (orange) and $L=12$ (blue; $\CatCells$ of $18$ settings where \texttt{Adam} stalls at $\ge K$ units, Table~\ref{tab:c_sweep}): escape share vs.\ cost ratio (shaded: faster cheaper, $\CatLtRuns$ vs.\ $\CatGtRuns$).}
\label{fig:catalysis}
\end{figure}

\paragraph{Physical motivation: lattice-vacancy catalysis.}
Section~\ref{sec:kin} reveals a jamming obstruction: at a tight $K$-unit minimum every active unit is locked, zero units are pinned at the origin by the infinite-slope cusp of $\lambda^{2/L}$ at $\lambda=0$, and smooth updates cannot remove a unit without climbing a fit-error barrier. Close-packed crystals face the same steric blocking when every lattice site is occupied; phase transitions proceed instead via transient \emph{lattice vacancies}, where removing one atom lets neighboring sites relax over a lower barrier without changing which phase has lower free energy.

In a converged bilinear network, a vacancy corresponds to deleting one active unit: remove a unit, add small noise, refit remaining units on the \emph{unchanged} objective \eqref{eq:c_F}, and keep the deletion \emph{only if} \eqref{eq:c_F} falls, repeating until no deletion lowers \eqref{eq:c_F} (\emph{\method}, Algorithm~\ref{alg:vacancy}, Appendix~\ref{app:catalysis}). Related operationally to warm-started pruning \citep{lecun1989optimal,han2015learning}, its acceptance test is \eqref{eq:c_F} itself: it needs no target rank and gates moves strictly by cost.

\begin{ctheorem}[Thermodynamic gating of deletion]
\label{thm:c_gate}
For $2\times2$ matrix multiplication at depth $L\ge3$ ($L\ne L^*$) and small weight decay $\gamma>0$, deleting one unit from the schoolbook local minimum of Theorem~\ref{thm:c_trap} and globally refitting \eqref{eq:c_F} lowers the objective iff $L>L^*=7.854$. Deleting from $7$ to $6$ units never lowers \eqref{eq:c_F}.
\end{ctheorem}

Theorem~\ref{thm:c_energy} sets the $8\to7$ threshold, while no $6$-unit network can even approximate $2\times2$ multiplication (border rank $7$; \citealp{landsberg2006border}; Theorem~\ref{thm:gate}, Appendix~\ref{app:traps}). Under local refitting, rejection below $L^*$ remains guaranteed, and crossing above $L^*$ succeeds whenever refitting finds a balanced $7$-unit fit.

\paragraph{Knife-edge switching and multi-target sweep.}
From the trapped \texttt{Adam} networks of Section~\ref{sec:kin}, \method\ crosses $8\to7$ on $2\times2$ in \KnifeCounts\ of $\KnifeN$ runs across $L=\KnifeDepths$ (Figure~\ref{fig:catalysis}a; margins $<\KnifeMargin$ at $7.9$ and $\KnifeMarginEight$ at $8$) and never drops to $6$. We next test \CatSweepGapWord\ non-tight and \CatTightTargetsWord\ tight targets at $L\in\{3,12\}$ ($20$ runs/setting from ten checkpoints and two deletion orders, $\CatMMThreeN$ on $3\times3$ at $L=12$; Appendix~\ref{app:c_sweep}). Runs starting at $\ge K$ units drop below $K$ in $\CatLtRuns$ cases across the \CatCellsLtWord\ settings where fewer products cost less ($100\%$ in \CatLtAllWord\ settings, $\CatLtWorst$ on \CatLtWorstName, including \CatThreeMoveNames\ at $L=3$), versus $\CatGtRuns$ across the \CatCellsGtWord\ settings where tight baselines cost less (Figure~\ref{fig:catalysis}b). All \CatTightTargetsWord\ tight targets keep rank $K$ in $\CatTightRuns$ runs; at $L=12$, catalysis reaches $R^*$ in $\CatBestMM$ runs on $2\times2$, $\CatBestD$ on $D_4$, $\CatBestCGFullRuns$ across \CatBestCGFull\ CG paths ($\CatBestCGPart$ on \CatBestCGPartName), and $\CatMMThreeRange$ on $3\times3$.

\paragraph{Vacancy ablation.}
Applying identical noise and refits \emph{without} deleting a unit gives $\CtlZeroTwelve$ crossings at $L=12$ on \CtlZeroTwelveNames\ and $\CtlZeroThree$ at $L=3$ on \CtlZeroThreeNames\ (vs.\ $\CtlLoopThree$ with deletion). On three shallower CG traps at $L=12$, $\CtlRefitBelow$ checkpoints settle below $K$ after float64 refitting and noise alone slips below $K$ in $\CtlSomeTwelve$ remaining runs, yet ends at product counts of \CtlSomeFinals, whereas vacancy catalysis reaches \CtlSomeLoop\ in all $\CtlSomeLoopRuns$ runs. Having validated this mechanism on known benchmarks, we turn to $SO(3)$ operators of unknown minimal rank.

\section{$SO(3)$: Discovering Exact Low-Product Equivariant Operators}
\label{sec:so3}

\begin{table*}[!t]
\centering
\caption{\textbf{Exact scalar multiplications across $SO(3)$ Clebsch--Gordan (CG) couplings, joint blocks, full layers, and MACE degree-$2$ contractions up to $l\le4$.} Standard evaluation: all $(2l_1+1)(2l_2+1)$ pairs (\texttt{e3nn}, \texttt{dense}); non-zero entries (cuEquivariance/OpenEquivariance, \texttt{nnz}); distinct active input pairs (\texttt{pairs}). Exact schemes: minimal-nuclear-norm count (\texttt{tight}, left) or sum of separate single-path counts (\texttt{sep.}, right); fewest products found here (\texttt{ours}, bold matches proved lower bound \texttt{LB}: $^{a}$classical, $^{b}$Lemmas~\ref{lem:topcoupling}--\ref{lem:block} or slice elimination, $^{c}$Koszul/flattening matrix rank including Lemma~\ref{lem:spinorbit}, $^{d}$linearly independent outputs; Appendix~\ref{app:c_so3}); \texttt{reduction vs.\ pairs} gives $1-\text{\texttt{ours}}/\text{\texttt{pairs}}$ ($0$ exact $60$-digit fits at $R-1$ across $128$ continuation starts on every unclosed target; Tables~\ref{tab:c_search} and~\ref{tab:c_so3_l34}). Every scheme has float64 residual $\le5\cdot10^{-15}$ vs.\ \texttt{e3nn} ($<10^{-54}$ in $60$-digit arithmetic).}
\label{tab:so3}
\vspace{2pt}
{\footnotesize
\setlength{\tabcolsep}{2.4pt}
\renewcommand{\arraystretch}{0.95}
\begin{tabular}[t]{@{}lrrr@{\hspace{5.5pt}}rrl@{\hspace{5pt}}r@{}}
\toprule
 & \multicolumn{3}{c}{standard\hspace{5.5pt}} & \multicolumn{3}{c}{exact schemes\hspace{5pt}} & reduction \\
Single CG path & dense & nnz & pairs & tight & ours & LB & vs.\ pairs \\
\midrule
\multicolumn{8}{@{}l}{\emph{Degree $l_2\le2$ ($7$ paths)}} \\
$(1,1{\to}1)$ & 9 & 6 & 6 & 6 & \textbf{5} & 5$^{a}$ & 17\% \\
$(1,1{\to}2)$ & 9 & 11 & 9 & 6 & \textbf{6} & 6$^{b}$ & 33\% \\
$(1,2{\to}2)$ & 15 & 16 & 14 & 11 & \textbf{8} & 8$^{c}$ & 43\% \\
$(1,2{\to}3)$ & 15 & 21 & 15 & 11 & 9 & 8$^{b}$ & 40\% \\
$(2,2{\to}2)$ & 25 & 25 & 23 & 11 & 10 & 8$^{c}$ & 57\% \\
$(2,2{\to}3)$ & 25 & 28 & 20 & 14 & 12 & 9$^{c}$ & 40\% \\
$(2,2{\to}4)$ & 25 & 37 & 25 & 16 & 12 & 10$^{b}$ & 52\% \\
\emph{Subtotal ($l_2{\le}2$)} & 123 & 144 & 112 & 75 & 62 & 54 & 45\% \\
\midrule
\multicolumn{8}{@{}l}{\emph{Higher degree, $l_2\ge3,\ l_3\le4$ ($10$ paths)}} \\
$(1,3{\to}3)$ & 21 & 26 & 20 & 17 & \textbf{11} & 11$^{c}$ & 45\% \\
$(2,3{\to}3)$ & 35 & 41 & 31 & 19 & 13 & 12$^{c}$ & 58\% \\
$(3,3{\to}3)$ & 49 & 42 & 42 & 25 & 18 & 13$^{c}$ & 57\% \\
$(1,3{\to}4)$ & 21 & 31 & 21 & 16 & 12 & 10$^{b}$ & 43\% \\
$(1,4{\to}4)$ & 27 & 36 & 26 & 20 & \textbf{14} & 14$^{c}$ & 46\% \\
$(2,3{\to}4)$ & 35 & 50 & 34 & 28 & 17 & 12$^{c}$ & 50\% \\
$(2,4{\to}4)$ & 45 & 61 & 45 & 26 & 18 & 15$^{c}$ & 60\% \\
$(3,3{\to}4)$ & 49 & 67 & 47 & 20 & 17 & 13$^{c}$ & 64\% \\
$(3,4{\to}4)$ & 63 & 76 & 60 & 35 & 25 & 16$^{c}$ & 58\% \\
$(4,4{\to}4)$ & 81 & 97 & 77 & 26 & 20 & 15$^{c}$ & 74\% \\
\emph{Subtotal ($l_2{\ge}3$)} & 426 & 527 & 403 & 232 & 165 & 131 & 59\% \\
\midrule
\emph{Total ($17$ paths)} & 549 & 671 & 515 & 307 & 227 & 185 & 56\% \\
\bottomrule
\end{tabular}\hfill%
\begin{tabular}[t]{@{}lrrr@{\hspace{5.5pt}}rrl@{\hspace{5pt}}r@{}}
\toprule
 & \multicolumn{3}{c}{standard\hspace{5.5pt}} & \multicolumn{3}{c}{exact schemes\hspace{5pt}} & reduction \\
Target & dense & nnz & pairs & sep. & ours & LB & vs.\ pairs \\
\midrule
\multicolumn{8}{@{}l}{\emph{Joint CG blocks (``sep.'': single-path sum)}} \\
$(1,1{\to}0{\oplus}2)$ & 9 & 14 & 9 & 9 & \textbf{6} & 6$^{b}$ & 33\% \\
$(2,2{\to}0{\oplus}2)$ & 25 & 30 & 23 & 15 & 10 & 8$^{b}$ & 57\% \\
$(1,2{\to}1{\oplus}3)$ & 15 & 32 & 15 & 15 & \textbf{10} & 10$^{d}$ & 33\% \\
$(2,2{\to}0{\oplus}2{\oplus}4)$ & 25 & 67 & 25 & 27 & \textbf{15} & 15$^{d}$ & 40\% \\
$(2,3{\to}1{\oplus}3)$ & 35 & 62 & 31 & 22 & 16 & 12$^{c}$ & 48\% \\
$(3,3{\to}0{\oplus}2)$ & 49 & 48 & 41 & 20 & 14 & 11$^{c}$ & 66\% \\
$(1,3{\to}2{\oplus}4)$ & 21 & 52 & 21 & 21 & \textbf{14} & 14$^{d}$ & 33\% \\
$(2,4{\to}2{\oplus}4)$ & 45 & 98 & 45 & 30 & 22 & 16$^{c}$ & 51\% \\
$(3,3{\to}0{\oplus}2{\oplus}4)$ & 49 & 115 & 47 & 37 & 21 & 16$^{c}$ & 55\% \\
$(3,4{\to}1{\oplus}3)$ & 63 & 98 & 57 & 29 & 23 & 14$^{c}$ & 60\% \\
$(4,4{\to}0{\oplus}2{\oplus}4)$ & 81 & 167 & 77 & 47 & 30 & 18$^{c}$ & 61\% \\
\midrule
\multicolumn{8}{@{}l}{\emph{Natural-parity layers, $N$ paths (``sep.'': per-path)}} \\
layer $l{\le}2$ ($11$) & 81 & 83 & 71 & 53 & 45 & 38$^{b}$ & 37\% \\
layer $l{\le}3$ ($23$) & 256 & 353 & 234 & 167 & 131 & 104$^{b,c}$ & 44\% \\
layer $l{\le}4$ ($42$) & 625 & 1{,}158 & 595 & 427 & 315 & 234$^{b,c}$ & 47\% \\
\midrule
\multicolumn{8}{@{}l}{\emph{MACE $\nu{=}2$ (dense/active monomials, nnz)}} \\
$l{\le}2$ ($0e{\oplus}1o{\oplus}2e$) & 45 & 52 & 40 & -- & 28 & 24$^{d}$ & 30\% \\
$l{=}2{\to}0{\oplus}2$ & 15 & 21 & 14 & -- & 8 & 7$^{b}$ & 43\% \\
$l{=}3{\to}0{\oplus}2$ & 28 & 31 & 24 & -- & 10 & 6$^{d}$ & 58\% \\
$l{=}3{\to}0{\oplus}2{\oplus}4$ & 28 & 70 & 27 & -- & 17 & 15$^{d}$ & 37\% \\
$l{=}4{\to}0{\oplus}2{\oplus}4$ & 45 & 100 & 43 & -- & 22 & 15$^{d}$ & 49\% \\
\bottomrule
\end{tabular}}
\end{table*}

In $SO(3)$-equivariant networks for atomistic modeling and 3D perception, features decompose into rotation blocks of degree $l\in\{0,1,2,\dots\}$ and dimension $2l+1$ ($l=0$ scalars, $l=1$ vectors, $l=2$ traceless symmetric tensors) with mirror parity $e/o$ \citep{thomas2018tensor,kondor2018clebsch,batzner2022e3,batatia2022mace,musaelian2023learning}. Blocks $l_1$ and $l_2$ interact via a fixed bilinear Clebsch--Gordan (CG) map $(l_1,l_2\to l_3)$, such as the 3D cross product $(1,1\to1)$, whose minimal real multiplication counts remain largely unknown. Libraries evaluate CG couplings densely across all $(2l_1+1)(2l_2+1)$ pairs (\texttt{e3nn}, \citealp{geiger2022e3nn}) or sparsely per non-zero CG entry (cuEquivariance, \citealp{cuequivariance}; OpenEquivariance, \citealp{bharadwaj2025openequivariance}), using at least all active input pairs.

\paragraph{Individual Clebsch--Gordan couplings ($l\le4$).}
Table~\ref{tab:so3} (left) catalogs all $17$ nontrivial single CG couplings with $1\le l_1\le l_2\le l_3\le4$ (others differ by slot permutation or scaling), each certified to $\le5\cdot10^{-15}$ in float64 against \texttt{e3nn} and $<10^{-54}$ in $60$-digit arithmetic (factor matrices at \url{\RepoURL}). Adaptive training stalls at minimal-nuclear-norm decompositions ($75$ products across $l_2\le2$; $232$ across $l_2\ge3$), whereas small-initialization gradient descent, \method, and continuation search reduce multiplications to \SoOursList\ ($62$ total vs.\ $112$ active pairs) on $l_2\le2$ and $165$ total vs.\ $403$ pairs ($-59\%$) on $l_2\ge3$, cutting the $17$-path total from $515$ pairs ($671$ non-zeros, $307$ tight) to $227$ products and beating tight counts on $16$ of $17$ paths.

Five paths match proved lower bounds, fixing exact real rank: $5$ on $(1,1\to1)$ \citep{derksen2016nuclear,ilten2016product}; $6$ on $(1,1\to2)$ via Lemma~\ref{lem:topcoupling} ($\rk\ge 2(l_1+l_2)+2$ when $l_3=l_1+l_2$; Appendix~\ref{app:c_so3}); and $8,11,14$ on parity-odd $(1,2\to2)$, $(1,3\to3)$, and $(1,4\to4)$ via spin--orbit Koszul flattening ($\rk(1,l\to l)=3l+2$, Lemma~\ref{lem:spinorbit}). Meanwhile $(4,4\to4)$ drops nearly fourfold from $77$ pairs ($97$ non-zeros) to $20$ products (lower bound $15$; $0$ of $128$ continuation starts fit $R-1$ across all remaining paths).

\paragraph{Joint blocks and full equivariant layers ($l\le4$).}
Within a layer, outputs $l_3$ sharing $(l_1,l_2)$ must remain separate; keeping all $l_3\in\{|l_1-l_2|,\dots,l_1+l_2\}$ gives an invertible orthogonal map where $(2l_1+1)(2l_2+1)$ products are optimal, whereas practical layers truncate $l_3$ and filter natural parity ($0e\oplus1o\oplus2e\oplus3o\oplus4e$). Decomposing shared-input outputs jointly (Table~\ref{tab:so3}, right) closes exact ranks $\mathbf{6}$, $\mathbf{10}$, $\mathbf{15}$, and $\mathbf{14}$ on $(1,1\to0\oplus2)$, $(1,2\to1\oplus3)$, $(2,2\to0\oplus2\oplus4)$, and $(1,3\to2\oplus4)$; adds $l_3=0$ to $(2,2\to0\oplus2)$ at $\JointBig$ products for \emph{zero extra products} beyond $(2,2\to2)$ (and one beyond $(3,3\to2)$ for $(3,3\to0\oplus2)$ at $14$); and cuts $(3,3\to0\oplus2\oplus4)$ and $(4,4\to0\oplus2\oplus4)$ from $47$ and $77$ pairs ($115$ and $167$ non-zeros) to $21$ and $30$ products.

Across full natural-parity layers, exact multiplications drop from $\LayerPairs$ active pairs ($\LayerNnz$ non-zeros) to $\LayerOurs$ at $l\le2$ (\LayerPaths\ paths, $-\LayerSave$; lower bound $\LayerLB$), from $234$ pairs ($353$ non-zeros) to $131$ at $l\le3$ ($23$ paths, $-44\%$; lower bound $104$), and from $595$ pairs ($1{,}158$ non-zeros) to $315$ at $l\le4$ ($42$ paths, $-47\%$ vs.\ pairs, $-73\%$ vs.\ non-zeros; lower bound $234$), with per-path counts falling $79\to53$, $311\to167$, and $974\to427$ (Appendix~\ref{app:c_so3}).

\paragraph{Degree-$2$ symmetric contraction (MACE, $l\le4$).}
Many-body potentials such as MACE \citep{batatia2022mace} form two-body features ($\nu=2$) by multiplying a node's feature vector $x$ with itself. On $0e\oplus1o\oplus2e$ (\NuFullForms\ independent quadratic outputs over $\NuFullMono$ active monomials $x_i x_j$, $\NuFullNnz$ non-zeros of $\NuFullAllMono$; lower bound $\NuFullLB$), unit-deletion refitting finds an exact $\NuFullOurs$-product scheme $(u_r^\top x)(v_r^\top x)$, compressing $l=2\to 0\oplus2$ from $\NuBlkMono$ monomials to $\NuBlkOurs$ products or $\NuBlkSquares$ squares (bounds $\NuBlkLB$ and $\NuBlkLBSquares$, Lemma~\ref{lem:block}) and $l\in\{3,4\}$ sub-blocks from $24\to10$, $27\to17$, and $43\to22$ products (Table~\ref{tab:so3}, right). Because MACE evaluates $\nu\ge3$ features recursively from $\nu=2$ and bilinear CG contractions \citep{batatia2022mace,kaliuzhnyi2022optimal}, these exact reductions carry directly into higher-body layers.

\paragraph{Relation to fast equivariant primitives.}
Prior accelerations restrict or approximate the operator, or optimize kernels: eSCN \citep{passaro2023reducing} aligns edges to an axis, Gaunt products \citep{luo2024enabling} alter Fourier couplings, vector spherical harmonics target $O(L^4\log^2 L)$ scaling at large $L$ \citep{xie2026asymptotically,heyraud2026integral}, Tensor Decomposition Networks \citep{lin2025tdn} use \emph{approximate} low-rank factors, recursive evaluators reduce higher-order products \citep{kaliuzhnyi2022optimal}, and sparse CUDA kernels fuse entrywise evaluations \citep{lee2025flashtp,bharadwaj2025openequivariance,xie2025price,cuequivariance}. We establish exact counts and lower bounds across $l\le4$.

\begin{figure*}[!t]
\centering
\includegraphics[width=\textwidth]{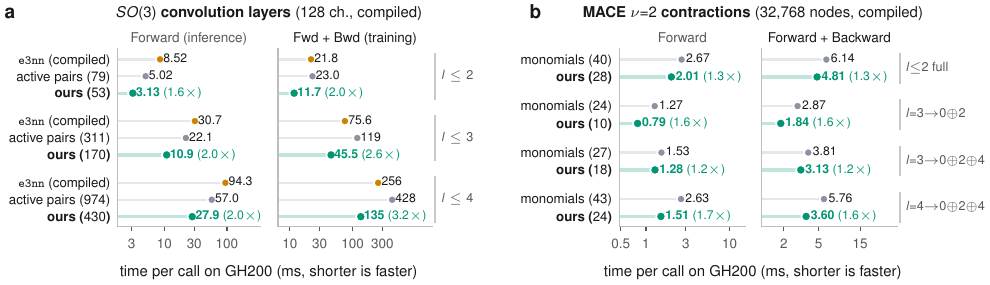}
\caption{\textbf{Matched GH200 GPU benchmarks across $l\le4$ in compiled PyTorch (median of $\BenchReps$ calls; shorter is faster; single-path, \texttt{einsum}, and CUDA timings in Appendix~\ref{app:c_bench}).} \textbf{(a)} Channel-wise $SO(3)$ convolution layers into $l\le2,3,4$ ($\BenchNodes$ nodes, $\BenchEdges$ edges, $128$ channels) for forward and forward+backward passes: our schemes ($53,170,430$ products) vs.\ active pairs ($79,311,974$) in identical \texttt{torch.compile} code, plus compiled \texttt{e3nn}. \textbf{(b)} MACE $\nu=2$ contractions ($32{,}768$ nodes, $128$ channels): our schemes vs.\ active monomials in identical \texttt{torch.compile} code.}
\label{fig:so3}
\end{figure*}

\paragraph{Runtime impact on GH200 GPUs.}
We test how fewer products translate into wall time across $l\le4$ on NVIDIA GH200 GPUs (Appendix~\ref{app:c_bench}). In an \emph{operation-count benchmark} running identical projections and elementwise products across all $17$ single paths (Tables~\ref{tab:c_opcount}, \ref{tab:c_opblock}, and~\ref{tab:c_l4op}), replacing active pairs with our schemes gives $1.02\times$--$4.56\times$ speedups on scalars (single-call \texttt{einsum} stays faster on $11$ small paths) and $1.06\times$--$4.30\times$ / $1.07\times$--$4.42\times$ on $64\times64$ / $128\times128$ blocks, reaching $4.4\times$ on $(4,4\to4)$. On \emph{channel-wise convolution layers} ($\BenchNodes$ nodes, $\BenchEdges$ edges, $64$/$128$ channels) under \texttt{torch.compile} (Figure~\ref{fig:so3}a; timed on the initial $53,170,430$-product per-path set), matched forward speedups grow from $1.6\times$ at $l\le2$ ($5.02\to3.13$\,ms at $128$ channels) to $2.0\times$--$2.1\times$ at $l\le3$ ($22.1\to10.9$\,ms) and $l\le4$ ($57.0\to27.9$\,ms), and forward+backward speedups reach $2.0\times$, $2.6\times$--$2.8\times$, and $3.1\times$--$3.2\times$ ($428\to135$\,ms), running $2.7\times$--$3.4\times$ faster than compiled \texttt{e3nn} forward ($1.7\times$--$2.0\times$ with backward). On MACE $\nu=2$ ($32{,}768$ nodes, $128$ channels; Figure~\ref{fig:so3}b, timed at $28,10,18,24$ products), matched compiled code speeds up $1.3\times$ on full $l\le2$ ($2.67\to2.01$\,ms forward, $6.14\to4.81$\,ms with backward; $2.0\times$--$2.1\times$ over compiled \texttt{einsum}) and $1.2\times$--$1.7\times$ on $l\in\{3,4\}$ sub-blocks.

Against hand-fused CUDA kernels keeping intermediate products in registers (Tables~\ref{tab:c_conv}--\ref{tab:c_l4conv}), cuEquivariance and OpenEquivariance remain $2.7\times$--$4.9\times$ faster than unfused \texttt{torch.compile} forward across $l\le4$ ($4.9\times$--$10.2\times$ with backward), whereas on full $l\le2$ MACE $\nu=2$ our compiled $28$-product PyTorch layer runs $\SymCVsOeq\times$ faster than OpenEquivariance and reaches $0.20$ vs.\ $0.25$\,ms for cuEquivariance at $4{,}096$ nodes ($64$ channels; Table~\ref{tab:c_l4sym}). Low-product schemes and CUDA fusion are thus complementary, motivating custom fused kernels across $l\le4$.

\section{Related Work}
\label{sec:related}

\paragraph{Bilinear complexity and nuclear norms.}
Bilinear complexity equals tensor rank \citep{strassen1969gaussian,winograd1971multiplication,degroote1978varieties,blaser2003complexity,landsberg2006border,tomar2026optimal}, while nuclear norms govern convex relaxation and numerical stability \citep{derksen2016nuclear,friedland2018nuclear,kong2018new,dai2023numerical,dumas2024strassen,xie2026fp8}. Fast schemes have been sought via fixed-rank least squares \citep{smirnov2013bilinear,tichavsky2016numerical}, SAT solvers and flip graphs \citep{heule2021new,kauers2023flip}, reinforcement learning and evolutionary search \citep{fawzi2022discovering,novikov2025alphaevolve}, or fixed-width networks \citep{elser2016network,tschannen2018strassennets,shutman2025learning,andreini2026strassennet}; leaving width free, we study which rule training selects.

\paragraph{Incremental dynamics and quasi-norm regularizers.}
Vanishing initialization induces incremental saddle-to-saddle learning \citep{saxe2014exact,gunasekar2017implicit,arora2019implicit,li2021towards,razin2021implicit,jacot2021saddle,ge2021understanding,pesme2023saddle,wang2024implicit,yarotsky2026vanishing}, but whereas plateaus typically end via newly growing modes \citep{kunin2025alternating}, here active units destabilize and escape first. Quasi-norm regularizers create multiple local minima \citep{chen2010lower,bazerque2013rank,haeffele2015global,lacroix2018canonical,dai2021representation}, filtered by step-size sharpness \citep{wu2018sgd,cohen2021gradient}.

\section{Conclusion and Discussion}
\label{sec:discussion}

In bilinear networks, three questions usually entangled in deep learning separate along physical-chemical lines: \emph{thermodynamics} sets weight-decay preference across a critical depth $L^*$; \emph{kinetics} traps adaptive training (\texttt{Adam}) in minimal-nuclear-norm local minima while letting small-initialization gradient descent escape within step-size sharpness limits via a plateau timing race; and \emph{vacancy catalysis} unjams trapped networks via single-unit deletions when thermodynamics permits. Applied to $SO(3)$-equivariant layers ($l\le4$), this cuts exact Clebsch--Gordan products by $37\%$ to $47\%$ ($71\to45$, $234\to131$, $595\to315$; lower bounds $38$, $104$, $234$) for $1.6\times$ to $3.2\times$ matched compiled speedups, and compresses MACE $\nu=2$ contractions by $30\%$ to $58\%$ ($40\to28$ at $l\le2$; $1.2\times$ to $1.7\times$ matched). More broadly, regularization preference does not imply reachability \citep[cf.][]{varma2023explaining}: dynamics and initialization can lock networks into kinetic products without discrete moves.

\paragraph{Limitations and future work.}
Our targets are known tensors up to $9\times9\times15$ fitted on exact operator equations (fixed-sample checks in Table~\ref{tab:variants}), and depth $L$ acts per unit ($2/L$) rather than across composed layers. Trapping is proved for $n\times n$ matrix multiplication and $L^*$ for $2\times2$ and within Fourier blocks for $D_4$; elsewhere cost ratios use best-found exact schemes, and off-plateau curvatures and escape rates are empirical. For $SO(3)$ we cover $l\le4$ and $\nu=2$ in double precision, closing five of $17$ single-path ranks and bracketing the rest. Finally, our GH200 timings run in \texttt{torch.compile} PyTorch without custom CUDA kernels: lowering our $l\le4$ layer ($45$, $131$, $315$ products) and MACE schemes into register-fused kernels, and studying direct $\nu\ge3$ contractions, remain open.

\par\vskip 0pt plus 8\baselineskip\penalty-300\vskip 0pt plus -8\baselineskip
\section*{Acknowledgments}
The author gratefully acknowledges support from the \href{https://www.anthropic.com/news/ai-for-science-program}{Anthropic AI for Science Program} and \href{https://antigravity.google/use-cases/science/}{Google Antigravity for Science}. This work used Delta and DeltaAI at the National Center for Supercomputing Applications (NCSA) through allocation CIS261475 from the Advanced Cyberinfrastructure Coordination Ecosystem: Services \& Support (ACCESS) program \citep{boerner2023access}, which is supported by U.S.\ National Science Foundation grants \#2138259, \#2138286, \#2138307, \#2137603, and \#2138296.

\section*{AI Disclosure Statement}
The author conceived the research question, the physical-chemistry framework (thermodynamics, kinetics, and vacancy catalysis), the experimental design, and the $SO(3)$ equivariant operator scope, and directed all theoretical and empirical analyses. Under the author's direction, large language model assistants were used to assist with mathematical derivation and proof formalization, implementation of training, search, and GPU benchmarking scripts, literature cross-checking, and manuscript and figure refinement. All proofs, symbolic and numerical certificates, empirical results, and text were critically verified and finalized by the author, who takes full responsibility for all content.

\newpage
\appendix
\setcounter{table}{0}
\setcounter{figure}{0}
\makeatletter
\@addtoreset{table}{section}
\@addtoreset{figure}{section}
\makeatother
\renewcommand{\thetable}{\ifnum\value{section}=0 S\arabic{table}\else\Alph{section}.\arabic{table}\fi}
\renewcommand{\thefigure}{\ifnum\value{section}=0 S\arabic{figure}\else\Alph{section}.\arabic{figure}\fi}
\renewcommand{\theHtable}{\ifnum\value{section}=0 S\arabic{table}\else\Alph{section}.\arabic{table}\fi}
\renewcommand{\theHfigure}{\ifnum\value{section}=0 S\arabic{figure}\else\Alph{section}.\arabic{figure}\fi}
\onecolumn
\section*{\Large Appendix}

This appendix provides complete mathematical proofs for the theoretical results in Sections~\ref{sec:thermo}--\ref{sec:so3}, full experimental protocols and causal plateau-intervention analyses, and per-operator $SO(3)$ multiplication counts and GH200 GPU benchmarks.

\paragraph{Contents.}
\begin{itemize}[leftmargin=1.8em,itemsep=2pt,topsep=4pt]
\item \hyperref[app:proofs_energy]{\textbf{Appendix~\ref{app:proofs_energy}: Weight-Decay Cost Landscape and Exact Rank-$7$ Minima}} --- Bilinear parameterization, amplitude quasi-norm equivalence (Lemma~\ref{lem:quasinorm}), complex multiplication optimality (Proposition~\ref{prop:complex_opt}), orthogonal direct-sum additivity (Lemma~\ref{lem:splitting}), and the closed-form rank-$7$ cost floor and critical depth $L^*$ on $2\times2$ matrix multiplication (Theorem~\ref{thm:strassen_Lstar}).
\item \hyperref[app:proofs_q8d4]{\textbf{Appendix~\ref{app:proofs_q8d4}: Certified Nuclear Norms and Group Algebras $Q_8$ versus $D_4$}} --- Certified nuclear norms for quaternions $\HH$ and $SO(3)$ Clebsch--Gordan tensors (Proposition~\ref{prop:tight_catalog}), and the real representation-theoretic separation between $Q_8$ and $D_4$ (Theorem~\ref{thm:q8_d4}).
\item \hyperref[app:traps]{\textbf{Appendix~\ref{app:traps}: Local Stability of Tight and Minimum-Cost Decompositions, Sharpness, and Deletion}} --- Characterization of tight matrix decompositions as product bases (Proposition~\ref{prop:n3}), local stability of schoolbook and minimum-cost decompositions at arbitrary width (Theorems~\ref{thm:trap} and~\ref{thm:strassen_trap}, Proposition~\ref{prop:general}), Hessian sharpness (Proposition~\ref{prop:sharp}), and exact-refit unit deletion (Theorem~\ref{thm:gate}).
\item \hyperref[app:emergence]{\textbf{Appendix~\ref{app:emergence}: Small-Initialization Dynamics, Saddle Plateaus, and Two-Clock Separation}} --- Alignment of the first emerging unit (Theorem~\ref{thm:escape}), symmetric initializations (Proposition~\ref{prop:sym}), sixth-order instability of partial schoolbook plateaus (Proposition~\ref{prop:plateau}), and separation of active-unit and idle-unit clocks (Proposition~\ref{prop:race}).
\item \hyperref[app:controls]{\textbf{Appendix~\ref{app:controls}: Training Protocols, Plateau Mechanism Measurements, and Multi-Target Sweeps}} --- Training protocols, $2\times2$ scale-width sweeps (Figure~\ref{fig:overview}), arrival-curvature and causal timing-race interventions (Figures~\ref{fig:robust} and~\ref{fig:kw}), explicit $L$-factor units, multi-target gradient-descent sweeps (Table~\ref{tab:tasks}, Figure~\ref{fig:targets}), and Algorithm~\ref{alg:vacancy}.
\item \hyperref[app:c_audit]{\textbf{Appendix~\ref{app:c_audit}: Audit of Training with \texttt{Adam}}} --- Multi-target protocol and outcome breakdown behind Figure~\ref{fig:kinetics}a (Table~\ref{tab:audit}).
\item \hyperref[app:c_sweep]{\textbf{Appendix~\ref{app:c_sweep}: Vacancy-Catalysis Deletion Sweep, No-Deletion Control, and Cost Ratios}} --- Deletion loop outcomes, cost ratios $E_L(<K)/E_L(K)$, and matched perturbation-and-refit controls without deletion (Tables~\ref{tab:c_sweep} and~\ref{tab:c_control}).
\item \hyperref[app:c_so3]{\textbf{Appendix~\ref{app:c_so3}: $SO(3)$ Tensor-Product Counts, Joint Layers, Symmetric Contractions, and Rank Lower Bounds}} --- Exact decompositions up to $l\le4$, $60$-digit algebraic verification, Schur--Haar tight counts, and analytic rank lower bounds (Lemmas~\ref{lem:topcoupling}--\ref{lem:spinorbit}, Tables~\ref{tab:c_tight}--\ref{tab:c_tight_l34}).
\item \hyperref[app:c_bench]{\textbf{Appendix~\ref{app:c_bench}: GH200 GPU Benchmarks}} --- Operation-count, channel-wise graph convolution, and MACE degree-$2$ symmetric-contraction timings across $l\le2$, $l\le3$, and $l\le4$ (Tables~\ref{tab:c_opcount}--\ref{tab:c_l4sym}).
\end{itemize}

\section{Weight-Decay Cost Landscape and Exact Rank-\texorpdfstring{$7$}{7} Minima}
\label{app:proofs_energy}
\label{sec:energy}

\subsection{Bilinear Parameterization and Amplitude Quasi-Norm Equivalence}
Let $T\in\R^{d_1\times d_2\times d_3}$ be the coordinate tensor of a bilinear map. A width-$W$ bilinear network
\begin{equation}
\label{eq:cp_net}
f_\theta(x,y)=\sum_{r=1}^{W}(u_r^\top x)(v_r^\top y)\,w_r
\;\Longleftrightarrow\;
\widehat T_\theta=\sum_{r=1}^{W}u_r\otimes v_r\otimes w_r
\end{equation}
computes a canonical polyadic decomposition \citep{hitchcock1927expression,kolda2009tensor}: unit $r$ evaluates one scalar multiplication $(u_r^\top x)(v_r^\top y)$, so any zero-error network ($\widehat T_\theta=T$) with $R$ non-zero units defines an $R$-product bilinear algorithm for $T$ \citep{strassen1969gaussian}. We write $X_r=u_r\otimes v_r\otimes w_r$ for the rank-one tensor of unit $r$, $\lambda_r=\norm{X_r}_\F=\norm{u_r}_2\norm{v_r}_2\norm{w_r}_2$ for its \emph{amplitude}, and $x_r=X_r/\lambda_r$ for its unit direction when $\lambda_r>0$. Under standard Gaussian inputs, the population squared error equals $\tfrac12\norm{\widehat T_\theta-T}_\F^2$ up to a constant factor.

An \emph{$L$-factor unit} ($L\ge3$, also referred to as a depth-$L$ unit) parameterizes $X_r$ as a multilinear function of $L$ parameter blocks $\theta_{r,1},\dots,\theta_{r,L}$ satisfying $\norm{X_r}_\F\le\prod_{\ell=1}^{L}\norm{\theta_{r,\ell}}_2$; $L=3$ corresponds to \eqref{eq:cp_net}, and $L>3$ appends $L-3$ scalar gain factors per unit. Standard $L_2$ weight decay with strength $\gamma>0$ minimizes
\begin{equation}
\label{eq:HL}
H_L(\theta)=\tfrac12\norm{\widehat T_\theta-T}_\F^2+\frac{\gamma}{L}\sum_{r=1}^{W}\sum_{\ell=1}^{L}\norm{\theta_{r,\ell}}_2^2 .
\end{equation}

\begin{lemma}[Weight decay induces an amplitude quasi-norm]
\label{lem:quasinorm}
For every parameter vector $\theta$, setting $p=2/L$,
\begin{equation}
\label{eq:Fp}
H_L(\theta)\;\ge\;F_p(X)\coloneqq\tfrac12\Norm{\sum_{r=1}^{W}X_r-T}_\F^2+\gamma\sum_{r=1}^{W}\lambda_r^{\,p},
\end{equation}
with equality if and only if every unit is norm-balanced, $\norm{\theta_{r,1}}_2=\dots=\norm{\theta_{r,L}}_2$, and norm-multiplicative, $\lambda_r=\prod_{\ell=1}^{L}\norm{\theta_{r,\ell}}_2$.
\end{lemma}

\begin{proof}
For any unit with $\prod_{\ell=1}^{L}\norm{\theta_{r,\ell}}_2>0$, applying the $L$-term arithmetic--geometric mean (AM--GM) inequality to $\norm{\theta_{r,\ell}}_2^2$ gives
\[
\frac1L\sum_{\ell=1}^{L}\norm{\theta_{r,\ell}}_2^2\;\ge\;\Bigl(\prod_{\ell=1}^{L}\norm{\theta_{r,\ell}}_2\Bigr)^{2/L}\;\ge\;\norm{X_r}_\F^{2/L}=\lambda_r^{2/L},
\]
with equality in the first step if and only if all $\norm{\theta_{r,\ell}}_2$ are equal and in the second if and only if $\lambda_r=\prod_{\ell=1}^{L}\norm{\theta_{r,\ell}}_2$; a unit with a vanishing block has $X_r=0$ and the inequality is immediate. Summing over $r=1,\dots,W$ yields \eqref{eq:Fp}. Rescaling the blocks of a unit by positive scalars of product one leaves $X_r$ and $\widehat T_\theta$ unchanged, so minimizing $H_L$ over this rescaling gauge recovers $F_p$ \citep{bazerque2013rank,du2018algorithmic,dai2021representation}.
\end{proof}

At balance, an exact decomposition with non-zero amplitudes $\lambda_1,\dots,\lambda_R$ incurs regularization penalty $\gamma E_L$, where $E_L\coloneqq\sum_{r=1}^{R}\lambda_r^{2/L}$ is its \emph{weight-decay cost} (also termed \emph{energy}). Let $\norm{T}_{\mathrm{sp}}=\max\{\ip{T}{x}:\norm{x}_\F=1,\;\rk(x)=1\}$ denote the tensor spectral norm and $\norm{T}_*=\min\{\sum_r\lambda_r:\sum_r\lambda_r x_r=T\}$ the tensor nuclear norm \citep{derksen2016nuclear,friedland2018nuclear}, which also governs floating-point forward stability \citep{dai2023numerical}. An exact decomposition is \emph{tight} (minimal-nuclear-norm) if $\sum_r\lambda_r=\norm{T}_*$; the \emph{nuclear rank} $\rk_*(T)$ is the smallest number of terms among tight decompositions; and $\Delta_*(T;R)$ denotes the relative excess of the minimal $R$-term amplitude sum above $\norm{T}_*$.

\subsection{Complex Multiplication: A Tight Fast Algorithm}
For real complex multiplication $T_\C\in\R^{2\times2\times2}$, Gauss's integer $3$-product rule has amplitudes $\lambda=(2,\sqrt2,\sqrt2)$ and $E_3\approx4.107>4$, costing more at $L=3$ than the $4$-product schoolbook rule. By contrast, the $120^\circ$ cube-roots-of-unity decomposition $\zeta_k=(\cos\frac{2\pi k}3,\sin\frac{2\pi k}3)^\top$ ($k\in\{0,1,2\}$) of \citet[Lemma~6.1]{friedland2018nuclear} and \citet[Eq.~5.3]{dai2023numerical} is tight with three products ($\lambda_r=\tfrac43$, $\sum_{r=1}^3\lambda_r=4=\norm{T_\C}_*$) and achieves $E_3\approx3.634<4$ (Table~\ref{tab:complex_3schemes}). Because $\lambda\mapsto\lambda^{2/L}$ is strictly concave for $L>2$, minimizing $\sum_r\lambda_r$ alone does not rule out lower $E_L$ from unequal amplitudes; bounding the amplitude product $\lambda_1\lambda_2\lambda_3$ establishes global rank-$3$ optimality for all $L>0$.

\begin{table}[H]
\centering
\caption{\textbf{Three exact decompositions of complex multiplication $T_\C$ ($\norm{T_\C}_* = 4$).}}
\label{tab:complex_3schemes}
\vspace{3pt}
\small
\begin{tabular}{@{}lcccc@{}}
\toprule
Algorithm & Products $R$ & Amplitudes $\lambda_r$ & $\sum_r \lambda_r$ & Cost $E_3$ \\
\midrule
Schoolbook rule & 4 & $(1,\, 1,\, 1,\, 1)$ & $4.000$ & $4.000$ \\
Gauss integer rule & 3 & $(2,\, \sqrt{2},\, \sqrt{2})$ & $4.828$ & $4.107$ \\
$120^\circ$ roots of unity & 3 & $(4/3,\, 4/3,\, 4/3)$ & $4.000$ & $\mathbf{3.634}$ \\
\bottomrule
\end{tabular}
\end{table}

\begin{proposition}[Rank-$3$ optimality on $\C$ for every $L$]
\label{prop:complex_opt}
Every exact rank-$3$ decomposition $T_\C = \sum_{r=1}^{3} \lambda_r \hat{u}_r \otimes \hat{v}_r \otimes \hat{w}_r$ satisfies $\lambda_1\lambda_2\lambda_3 \ge (4/3)^3$ and therefore, for every $L > 0$,
\begin{equation}
E_L\bigl(\{\lambda_r\}_{r=1}^3\bigr) \ge 3(4/3)^{2/L} \quad (= 3.634 < 4 \text{ at } L=3),
\end{equation}
attained by $T_\C = \sum_{k=0}^{2} \frac{4}{3}\,\zeta_k \otimes \zeta_k \otimes \zeta_{2k}$, with equality if and only if $\{\pm\hat{u}_r\}$ and $\{\pm\hat{v}_r\}$ both form $120^\circ$ equilateral stars in $\R^2$.
\end{proposition}

\begin{proof}
That $\frac{4}{3}\sum_{k=0}^{2}\zeta_k\otimes\zeta_k\otimes\zeta_{2k} = T_\C$ with $\lambda_1=\lambda_2=\lambda_3=\tfrac43$ is established in \citet[Lemma~6.1]{friedland2018nuclear}. Let $T_\C = \sum_{r=1}^{3} \lambda_r \hat{u}_r\otimes\hat{v}_r\otimes\hat{w}_r$ be any exact rank-$3$ decomposition with unit vectors $\hat{u}_r = (\cos\theta_r,\sin\theta_r)^\top$ and $\hat{v}_r = (\cos\phi_r,\sin\phi_r)^\top$. Setting $\hat{u}_2^\perp = (-\sin\theta_2,\cos\theta_2)^\top$ and $\hat{v}_3^\perp = (-\sin\phi_3,\cos\phi_3)^\top$, contracting $T_\C$ on its first two modes against $\hat{u}_2^\perp \otimes \hat{v}_3^\perp$ annihilates the $r=2$ and $r=3$ terms, leaving
\[
T_\C\bigl(\hat{u}_2^\perp, \hat{v}_3^\perp, \cdot\bigr) = \lambda_1 \bigl(\hat{u}_1^\top \hat{u}_2^\perp\bigr)\bigl(\hat{v}_1^\top \hat{v}_3^\perp\bigr)\hat{w}_1 = \lambda_1 \sin(\theta_1-\theta_2)\sin(\phi_1-\phi_3)\,\hat{w}_1.
\]
Because $\C$ is a composition algebra ($\abs{xy}=\abs{x}\abs{y}$), $\norm{T_\C(\hat{u}_2^\perp,\hat{v}_3^\perp,\cdot)}_2 = \norm{\hat{u}_2^\perp}_2\norm{\hat{v}_3^\perp}_2 = 1$. Taking Euclidean norms across all three cyclic index permutations $(1,2,3)$, $(2,3,1)$, $(3,1,2)$ yields
\[
\lambda_1\,\abs{\sin(\theta_1-\theta_2)\sin(\phi_1-\phi_3)} = 1,\quad
\lambda_2\,\abs{\sin(\theta_2-\theta_3)\sin(\phi_2-\phi_1)} = 1,\quad
\lambda_3\,\abs{\sin(\theta_3-\theta_1)\sin(\phi_3-\phi_2)} = 1.
\]
Since $(\theta_1-\theta_2) + (\theta_2-\theta_3) + (\theta_3-\theta_1) = 0$, any three real angles summing to $0$ satisfy $\abs{\sin\alpha\sin\beta\sin(\alpha+\beta)} \le (\sin\frac{\pi}{3})^3 = \frac{3\sqrt{3}}{8}$, with equality if and only if all three angles equal $\pm\frac{\pi}{3} \pmod\pi$. Multiplying the three norm identities yields
\[
\lambda_1\lambda_2\lambda_3 \ge \left(\frac{8}{3\sqrt{3}}\right)^2 = \frac{64}{27} = \left(\frac{4}{3}\right)^3.
\]
For any $L > 0$, $3$-term AM--GM gives $\sum_{r=1}^3 \lambda_r^{2/L} \ge 3(\lambda_1\lambda_2\lambda_3)^{2/(3L)} \ge 3(4/3)^{2/L}$, with equality if and only if $\lambda_1=\lambda_2=\lambda_3 = 4/3$ and both $\{\pm\hat{u}_r\}$ and $\{\pm\hat{v}_r\}$ form $120^\circ$ equilateral stars.
\end{proof}

\subsection{Tightness Is Additive over Orthogonal Direct Sums}
\begin{lemma}[Orthogonal direct-sum splitting]
\label{lem:splitting}
Let $T = T_1 \oplus T_2$ be an orthogonal direct sum across all three modes ($V^{(m)} = V_1^{(m)} \oplus_\perp V_2^{(m)}$ for $m=1,2,3$). Then $\norm{T}_* = \norm{T_1}_* + \norm{T_2}_*$, and in every tight decomposition $T = \sum_{r=1}^{R}\lambda_r \hat{u}_r\otimes\hat{v}_r\otimes\hat{w}_r$, each term $(\hat{u}_r,\hat{v}_r,\hat{w}_r)$ is supported entirely inside block~$1$ or entirely inside block~$2$. Consequently,
\begin{equation}
\rk_*(T_1 \oplus T_2) = \rk_*(T_1) + \rk_*(T_2).
\end{equation}
\end{lemma}

\begin{proof}
Concatenating decompositions of $T_1$ and $T_2$ gives $\norm{T}_* \le \norm{T_1}_* + \norm{T_2}_*$. Conversely, let $T = \sum_{r=1}^{R}\lambda_r \hat{u}_r\otimes\hat{v}_r\otimes\hat{w}_r$ be any exact decomposition ($\lambda_r > 0$). Orthogonal projection $P_s^{(m)} : V^{(m)} \to V_s^{(m)}$ ($s\in\{1,2\}$) yields $T_s = \sum_{r=1}^{R}\lambda_r (P_s^{(1)}\hat{u}_r)\otimes(P_s^{(2)}\hat{v}_r)\otimes(P_s^{(3)}\hat{w}_r)$. Writing $a_{r,m} = \norm{P_1^{(m)}\hat{u}_r^{(m)}}_2$ and $b_{r,m} = \norm{P_2^{(m)}\hat{u}_r^{(m)}}_2$ on each mode $m\in\{1,2,3\}$, orthogonality gives $a_{r,m}^2 + b_{r,m}^2 = 1$, and
\[
\norm{T_1}_* + \norm{T_2}_* \le \sum_{r=1}^{R}\lambda_r\bigl(a_{r,1}a_{r,2}a_{r,3} + b_{r,1}b_{r,2}b_{r,3}\bigr).
\]
Since $a_{r,3}, b_{r,3} \in [0,1]$, Cauchy--Schwarz gives
\[
a_{r,1}a_{r,2}a_{r,3} + b_{r,1}b_{r,2}b_{r,3} \le a_{r,1}a_{r,2} + b_{r,1}b_{r,2} \le \sqrt{a_{r,1}^2+b_{r,1}^2}\sqrt{a_{r,2}^2+b_{r,2}^2} = 1.
\]
Hence $\norm{T_1}_* + \norm{T_2}_* \le \sum_{r=1}^{R}\lambda_r$, proving $\norm{T}_* = \norm{T_1}_* + \norm{T_2}_*$. Equality $\sum_{r=1}^{R}\lambda_r = \norm{T}_*$ forces $a_{r,1}a_{r,2}a_{r,3} + b_{r,1}b_{r,2}b_{r,3} = 1$ for every $r$. If both $a_{r,1}a_{r,2} > 0$ and $b_{r,1}b_{r,2} > 0$, equality in the first bound requires $a_{r,3}=b_{r,3}=1$, contradicting $a_{r,3}^2+b_{r,3}^2=1$. Thus either $a_{r,1}=a_{r,2}=a_{r,3}=1$ or $b_{r,1}=b_{r,2}=b_{r,3}=1$, partitioning the $R$ tight terms into tight decompositions of $T_1$ and $T_2$ of ranks $R_1 + R_2 = R$, so $\rk_*(T_1\oplus T_2) = \rk_*(T_1) + \rk_*(T_2)$.
\end{proof}

\subsection{Rank-\texorpdfstring{$7$}{7} Cost Floor and Critical Depth \texorpdfstring{$L^*$}{L*} on \texorpdfstring{$2\times 2$}{2x2} Matrix Multiplication}
Let $\Tmm{n}$ denote the $n\times n$ matrix-multiplication tensor defined by $\ip{\Tmm{n}}{A\otimes B\otimes C}=\tr(ABC)$. By Proposition~\ref{prop:n3} (proved in Appendix~\ref{app:traps}), $\norm{\Tmm{n}}_*=\rk_*(\Tmm{n})=n^3$, so every tight $2\times 2$ decomposition uses $8$ unit-amplitude products ($E_L=8$). By \citet{degroote1978varieties}, all exact $7$-term real decompositions of $\Tmm{2}$ lie on a single orbit of $GL_2(\R)^3\rtimes S_3$.

\begin{theorem}[Rank-$7$ cost floor and critical depth $L^*$]
\label{thm:strassen_Lstar}
Over all exact $7$-term real decompositions of $\Tmm{2}$ and every $L>0$,
\begin{equation}
\label{eq:strassen_floor}
E_L^*(7)\coloneqq\min\sum_{r=1}^{7}\lambda_r^{2/L}=2^{3/L}+6\bigl(\tfrac43\bigr)^{3/L},
\end{equation}
attained simultaneously for all $L>0$ by a single decomposition on Strassen's orbit with $\lambda_1=2\sqrt2$ and $\lambda_2=\dots=\lambda_7=(4/3)^{3/2}$ (\emph{minimal Strassen}). Consequently $\Delta_*(\Tmm{2};7)=\tfrac{\sqrt2}4+\tfrac{2\sqrt3}3-1\approx50.8\%$, and against the schoolbook cost $E_L=8$, minimal Strassen has strictly lower cost if and only if $L>L^*=7.854198\ldots$
\end{theorem}

\begin{proof}
By \citet{degroote1978varieties}, every exact rank-$7$ real decomposition of $\Tmm{2}$ lies in the orbit of Strassen's decomposition under $GL_2(\R)^3 \rtimes S_3$. (Prior work by \citealp[Proposition~15 and Corollary~20]{dumas2024strassen} minimized $L=2$ on the $2$-parameter diagonal sub-orbit $X=Y=Z$, recovering \citealp[Eq.~22]{grochow2016matrix}'s $2\sqrt{2}+16/\sqrt{3}\approx 12.066$, while obtaining a global lower bound of $\frac{28}{9}2^{11/14}3^{5/7} \approx 11.755$ via $7$-term reverse H\"older across all terms jointly; separating the single rank-$2$ term $r=1$ from the six rank-$1$ terms $r=2,\dots,7$ below closes this gap and solves all $L > 0$ simultaneously, matching the $L=2$ minimum also derived by \citealp{xie2026fp8}.) Because $S_3$ acts by cyclic leg permutations $(A,B,C)\mapsto (B,C,A)$ and matrix transposition $(A,B,C)\mapsto (B^\top,A^\top,C^\top)$, which preserve factor Frobenius norms up to reordering the seven terms, it suffices to minimize $\sum_{r=1}^{7}\lambda_r^{2/L}$ over $(X,Y,Z)\in GL_2(\R)^3$.

In the convention $C_{ik} = \sum_{j=0}^{1} A_{ij}B_{jk}$, the gauge action preserving $\Tmm{2}$ maps factor matrices $(U_r,V_r,W_r)\in (M_2(\R))^3$ to
\begin{equation}
\label{eq:gl2_gauge}
U_r' = X^\top U_r Y^{-\top}, \qquad V_r' = Y^\top V_r Z^{-\top}, \qquad W_r' = X^{-1} W_r Z.
\end{equation}
Scaling $(X,Y,Z)\mapsto (\alpha X, \beta Y, \gamma Z)$ leaves each triple product $\lambda_r' = \norm{U_r'}_\F\norm{V_r'}_\F\norm{W_r'}_\F$ invariant, so we restrict without loss of generality to $\abs{\det X} = \abs{\det Y} = \abs{\det Z} = 1$.

In Strassen's standard basis $e_0 = (1,0)^\top, e_1 = (0,1)^\top$:
\begin{itemize}[leftmargin=1.6em,itemsep=2pt]
\item \textbf{Term $r=1$ (rank-$2$ factor triple):} $U_1 = V_1 = W_1 = I_2$. The transformed matrices $P_1 = X^\top Y^{-\top}$, $P_2 = Y^\top Z^{-\top}$, and $P_3 = X^{-1}Z$ satisfy $\abs{\det P_m} = 1$. Any $2\times 2$ matrix $P$ with singular values $\sigma_1\sigma_2 = 1$ satisfies $\norm{P}_\F^2 = \sigma_1^2 + \sigma_2^2 \ge 2$ by AM--GM, with equality if and only if $P \in O(2)$. Multiplying across the three legs yields
\begin{equation}
\label{eq:lam1_bound}
\lambda_1' = \norm{X^\top Y^{-\top}}_\F\,\norm{Y^\top Z^{-\top}}_\F\,\norm{X^{-1}Z}_\F \ge (\sqrt{2})^3 = 2\sqrt{2},
\end{equation}
with equality if and only if $XX^\top = YY^\top = ZZ^\top$.
\item \textbf{Terms $r=2,\dots,7$ (six rank-$1$ factor triples):} Each matrix $U_r = a_r b_r^\top$, $V_r = c_r d_r^\top$, $W_r = f_r g_r^\top$ has matrix rank~$1$ (Table~\ref{tab:strassen_6terms}). Since $\norm{(X^\top a_r)(Y^{-1}b_r)^\top}_\F = \norm{X^\top a_r}_2 \norm{Y^{-1}b_r}_2$, every rank-$1$ Frobenius norm factors into Euclidean vector norms in $\R^2$:
\[
\prod_{r=2}^{7}\lambda_r' = \prod_{r=2}^{7}\norm{X^\top a_r}_2\,\norm{X^{-1}f_r}_2\,\norm{Y^{-1}b_r}_2\,\norm{Y^\top c_r}_2\,\norm{Z^{-1}d_r}_2\,\norm{Z^\top g_r}_2.
\]
\end{itemize}

\begin{table}[H]
\centering
\caption{\textbf{Rank-$1$ vector factorization $U_r = a_r b_r^\top$, $V_r = c_r d_r^\top$, $W_r = f_r g_r^\top$ of Strassen's terms $r=2,\dots,7$.} Up to sign $\pm 1$, each column contains either $\{e_0, e_1, e_0+e_1\}$ or $\{e_0, e_1, e_1-e_0\}$ with exact multiplicity~$2$.}
\label{tab:strassen_6terms}
\vspace{3pt}
\resizebox{\textwidth}{!}{%
\begin{tabular}{@{}ccccccc@{}}
\toprule
Term $r$ & $a_r$ (in $X^\top$) & $b_r$ (in $Y^{-1}$) & $c_r$ (in $Y^\top$) & $d_r$ (in $Z^{-1}$) & $f_r$ (in $X^{-1}$) & $g_r$ (in $Z^\top$) \\
\midrule
$M_2$ & $e_1$ & $e_0+e_1$ & $e_0$ & $e_0$ & $e_1$ & $e_0-e_1$ \\
$M_3$ & $e_0$ & $e_0$ & $e_0-e_1$ & $e_1$ & $e_0+e_1$ & $e_1$ \\
$M_4$ & $e_1$ & $e_1$ & $e_1-e_0$ & $e_0$ & $e_0+e_1$ & $e_0$ \\
$M_5$ & $e_0$ & $e_0+e_1$ & $e_1$ & $e_1$ & $e_0$ & $e_1-e_0$ \\
$M_6$ & $e_1-e_0$ & $e_0$ & $e_0$ & $e_0+e_1$ & $e_1$ & $e_1$ \\
$M_7$ & $e_0-e_1$ & $e_1$ & $e_1$ & $e_0+e_1$ & $e_0$ & $e_0$ \\
\midrule
Multiplicity & $2{\times}\{e_0,e_1,e_1{-}e_0\}$ & $2{\times}\{e_0,e_1,e_0{+}e_1\}$ & $2{\times}\{e_0,e_1,e_1{-}e_0\}$ & $2{\times}\{e_0,e_1,e_0{+}e_1\}$ & $2{\times}\{e_0,e_1,e_0{+}e_1\}$ & $2{\times}\{e_0,e_1,e_1{-}e_0\}$ \\
\bottomrule
\end{tabular}%
}
\end{table}

Inspecting the bottom row of Table~\ref{tab:strassen_6terms}, for any $M\in GL_2(\R)$ with $\abs{\det M} = 1$, both triples $(M e_0, M e_1, M(e_1-e_0))$ and $(M e_0, -M e_1, M(e_0+e_1))$ form the directed edges of a planar triangle with side lengths $(\ell_1,\ell_2,\ell_3)$ enclosing area $\mathcal{A} = \frac{1}{2}\abs{\det(M e_0, M e_1)} = \frac{1}{2}$. For any planar triangle of area $\mathcal{A}$, side lengths $\ell_1,\ell_2,\ell_3$, and interior angles $\theta_1+\theta_2+\theta_3=\pi$, multiplying $\mathcal{A} = \frac{1}{2}\ell_1\ell_2\sin\theta_3 = \frac{1}{2}\ell_2\ell_3\sin\theta_1 = \frac{1}{2}\ell_3\ell_1\sin\theta_2$ gives
\[
(2\mathcal{A})^3 = (\ell_1\ell_2\ell_3)^2 \sin\theta_1\sin\theta_2\sin\theta_3 \le (\ell_1\ell_2\ell_3)^2 \left(\frac{\sqrt{3}}{2}\right)^3 \;\Longrightarrow\; \ell_1\ell_2\ell_3 \ge \left(\frac{4\mathcal{A}}{\sqrt{3}}\right)^{3/2} = \left(\frac{2}{\sqrt{3}}\right)^{3/2}
\]
at $\mathcal{A} = \frac{1}{2}$, with equality if and only if the triangle is equilateral ($\ell_1=\ell_2=\ell_3 = (2/\sqrt{3})^{1/2}$). Because Table~\ref{tab:strassen_6terms} contains twelve such unit-determinant triangles (two each for $X^\top, X^{-1}, Y^{-1}, Y^\top, Z^{-1}, Z^\top$), we obtain
\begin{equation}
\label{eq:prod6_bound}
\prod_{r=2}^{7}\lambda_r' \ge \left[\left(\frac{2}{\sqrt{3}}\right)^{3/2}\right]^{12} = \left(\frac{4}{3}\right)^9 = \left[\left(\frac{4}{3}\right)^{3/2}\right]^6.
\end{equation}
Applying $6$-term AM--GM to $\sum_{r=2}^{7}(\lambda_r')^{2/L}$ for any $L > 0$ yields $\sum_{r=2}^{7}(\lambda_r')^{2/L} \ge 6(4/3)^{3/L}$. Combining with \eqref{eq:lam1_bound} establishes $\sum_{r=1}^{7}(\lambda_r')^{2/L} \ge 2^{3/L} + 6(4/3)^{3/L}$. Setting $X = Y = Z = S \coloneqq (2/\sqrt{3})^{1/2}\bigl(\begin{smallmatrix}1 & 0\\ 1/2 & \sqrt{3}/2\end{smallmatrix}\bigr)$ ($\det S = 1$) satisfies $X=Y=Z$ (attaining $\lambda_1' = 2\sqrt{2}$) and simultaneously maps $(e_0,e_1,e_1-e_0)$ under $S^\top$ and $(e_0,e_1,e_0+e_1)$ under $S^{-1} = (2/\sqrt{3})^{1/2}\bigl(\begin{smallmatrix}\sqrt{3}/2 & 0\\ -1/2 & 1\end{smallmatrix}\bigr)$ to equilateral triangles of side length $(2/\sqrt{3})^{1/2}$ (attaining $\lambda_2'=\dots=\lambda_7'=(4/3)^{3/2}$). Solving $2^{3/L^*} + 6(4/3)^{3/L^*} = 8$ gives $L^* = 7.8541976529\dots$
\end{proof}

\noindent\emph{Remarks.} (i) At $L=3$, $E_3^*(7)=10$ is equivalent to the Frobenius-product bound $\norm{U}_\F\norm{V}_\F\norm{W}_\F\ge10^{3/2}$ of \citet[Proposition~17]{dumas2024strassen}, and direct numerical minimization over $GL_2(\R)^3$ at $L\in\{2,3,L^*,12\}$ matches \eqref{eq:strassen_floor} ($12.066031$, $10.000000$, $8.000000$, $7.636627$). (ii) Theorem~\ref{thm:strassen_Lstar} compares $7$-product decompositions against the $8$-product tight family; whether any non-tight decomposition with $R\ge8$ terms attains lower $E_L$ than both remains open, though unrestricted numerical minimization of $E_3$ up to $R=9$ consistently returns $8$.

\section{Certified Nuclear Norms and Group Algebras \texorpdfstring{$Q_8$}{Q8} versus \texorpdfstring{$D_4$}{D4}}
\label{app:proofs_q8d4}

\subsection{Certified Nuclear Norms for Division Algebras and \texorpdfstring{$SO(3)$}{SO(3)} Couplings}
\begin{proposition}[Certified nuclear norms]
\label{prop:tight_catalog}
\leavevmode
\begin{enumerate}[leftmargin=1.8em,itemsep=2pt]
\item \textbf{Quaternions $\HH$:} $\norm{T_\HH}_* = 16$ and $\rk(T_\HH) = \rk_*(T_\HH) = 8$ \citep{degroote1975quaternion,lysikov2012quaternion}, realized by an explicit half-integer tight rank-$8$ decomposition ($\lambda_r \equiv 2$, $\Delta_* = 0$) built from four basis triples and four Hurwitz $24$-cell units in $\{0, \pm\frac{1}{2}, \pm 1\}$ (Table~\ref{tab:quat_halfint}).
\item \textbf{$SO(3)$ Clebsch--Gordan tensors $C^{(l_1,l_2\to l_3)}$:} By Schur's Lemma and $SO(3)$ Haar averaging of dual witnesses, every multiplicity-free real Clebsch--Gordan tensor normalized to $\norm{C}_\F^2 = 2l_3+1$ satisfies $\norm{C}_* = (2l_3+1)/\norm{C}_{\mathrm{sp}}$ (Table~\ref{tab:cg_certificates}).
\end{enumerate}
\end{proposition}

\begin{proof}
For real quaternion multiplication $T_\HH \in \R^{4\times 4\times 4}$ in basis $(1, i, j, k)$, left multiplication by any unit quaternion $u \in \mathbb{S}^3$ is an orthogonal $4\times 4$ matrix, so $\norm{T_\HH}_{\mathrm{sp}} = 1$ and $\norm{T_\HH}_* \ge \norm{T_\HH}_\F^2 / \norm{T_\HH}_{\mathrm{sp}} = 16$. Exact rational arithmetic verifies $T_\HH = \sum_{r=1}^{8} 2\,u_r\otimes v_r\otimes w_r$ for the unit vectors in Table~\ref{tab:quat_halfint}, establishing $\norm{T_\HH}_*=16$ and $\rk_*(T_\HH) = \rk(T_\HH) = 8$. (The same composition-algebra bound gives $\norm{T_\OO}_*=64$ for the octonions $T_\OO\in\R^{8\times8\times8}$, where $18\le\rk(T_\OO)\le25$ \citep{jain2026octonion} and tight optimization reaches zero residual at $R=32$ and not below, suggesting $\rk_*(T_\OO)=32$. Likewise, on Karatsuba linear-polynomial multiplication $T_{\mathrm{Kar}}\in\R^{2\times2\times3}$, the dual witness with slices $\mathrm{diag}(\cos\frac{\pi}{8},-\sin\frac{\pi}{8})$, $\bigl(\begin{smallmatrix}0&\cos\frac{\pi}{8}\\ \cos\frac{\pi}{8}&0\end{smallmatrix}\bigr)$, $\mathrm{diag}(-\sin\frac{\pi}{8},\cos\frac{\pi}{8})$ has unit spectral norm and certifies $\norm{T_{\mathrm{Kar}}}_*=2\sqrt{2+\sqrt2}\approx3.696$, matched tightly at rank $3$.)

For a real $SO(3)$ Clebsch--Gordan tensor $C = C^{(l_1,l_2\to l_3)}$ with $\norm{C}_\F^2 = 2l_3+1$, let $G^*$ be an optimal dual witness achieving $\norm{C}_* = \ip{C}{G^*}$ with $\norm{G^*}_{\mathrm{sp}} \le 1$. Averaging $G^*$ over the normalized Haar measure $dg$ of $SO(3)$ gives $\bar{G} = \int_{SO(3)} (D^{(l_1)}(g)\otimes D^{(l_2)}(g)\otimes D^{(l_3)}(g))G^*\,dg$, which satisfies $\norm{\bar{G}}_{\mathrm{sp}} \le 1$ by convexity and $\ip{C}{\bar{G}} = \ip{C}{G^*} = \norm{C}_*$ by $SO(3)$-invariance of $C$. Because $SO(3)$ tensor products are multiplicity-free, Schur's Lemma implies $\dim(V_{l_1}\otimes V_{l_2}\otimes V_{l_3})^{SO(3)} = 1$, spanned by $C$. Thus $\bar{G} = \alpha C$ with $\abs{\alpha}\norm{C}_{\mathrm{sp}} \le 1$, proving $\norm{C}_* = (2l_3+1)/\norm{C}_{\mathrm{sp}}$. For $l_1=1$, $SO(3)$ acts transitively on $\mathbb{S}^2$, reducing $\norm{C}_{\mathrm{sp}}$ to a single matrix singular value $\sigma_{\max}(C_{m_1=0,:,:})$; for $l_1=l_2=2$, orthogonal diagonalization of $3\times 3$ real traceless symmetric matrices rotates every $u\in\mathbb{S}^4$ into the $2$-dimensional diagonal subspace $\mathrm{span}(Y_{2,0},Y_{2,+2})$, reducing $\norm{C}_{\mathrm{sp}}$ to a $1$-dimensional maximum on $[0,\pi]$ certified with a Lipschitz grid margin in Table~\ref{tab:cg_certificates}.
\end{proof}

\begin{table}[H]
\centering
\caption{\textbf{Explicit tight rank-$8$ decomposition $T_\HH = \sum_{r=1}^{8} 2\,u_r\otimes v_r\otimes w_r$} ($\norm{u_r}_2=\norm{v_r}_2=\norm{w_r}_2=1$, $\sum_{r=1}^8\lambda_r = 16$).}
\label{tab:quat_halfint}
\vspace{3pt}
\small
\begin{tabular}{@{}cccccccc@{}}
\toprule
$r$ & $2\,u_r$ & $2\,v_r$ & $2\,w_r = 2(u_r v_r)$ & $r$ & $2\,u_r$ & $2\,v_r$ & $2\,w_r = 2(u_r v_r)$ \\
\midrule
1 & $(2,0,0,0)$ & $(2,0,0,0)$ & $(2,0,0,0)$ & 5 & $(-1,1,1,1)$ & $(1,-1,-1,-1)$ & $(1,1,1,1)$ \\
2 & $(0,2,0,0)$ & $(0,0,2,0)$ & $(0,0,0,2)$ & 6 & $(1,-1,1,1)$ & $(1,-1,1,1)$ & $(-1,-1,1,1)$ \\
3 & $(0,0,2,0)$ & $(0,0,0,2)$ & $(0,2,0,0)$ & 7 & $(1,1,1,-1)$ & $(-1,-1,-1,1)$ & $(1,-1,-1,1)$ \\
4 & $(0,0,0,2)$ & $(0,2,0,0)$ & $(0,0,2,0)$ & 8 & $(1,1,-1,1)$ & $(1,1,-1,1)$ & $(-1,1,-1,1)$ \\
\bottomrule
\end{tabular}
\end{table}

\begin{table}[H]
\centering
\caption{\textbf{Deterministic dual certificates for the seven nontrivial $l \le 2$ $SO(3)$ Clebsch--Gordan nuclear norms.}}
\label{tab:cg_certificates}
\vspace{3pt}
\small
\begin{tabular}{@{}lccccc@{}}
\toprule
CG path & $\norm{C}_\F^2$ & Exact $\norm{C}_{\mathrm{sp}}$ & Certified $\norm{C}_{\mathrm{sp}}$ UB & Certified $\norm{C}_*$ LB & Closed-form $\norm{C}_*$ \\
\midrule
$(1,1\to 1)$ & 3 & $1/\sqrt{2} = 0.7071068$ & $0.7071068$ & $4.242641$ & $3\sqrt{2} \approx 4.242641$ \\
$(1,1\to 2)$ & 5 & $\sqrt{2/3} = 0.8164966$ & $0.8164966$ & $6.123724$ & $\frac{5\sqrt{6}}{2} \approx 6.123724$ \\
$(1,2\to 2)$ & 5 & $\sqrt{2/3} = 0.8164966$ & $0.8164966$ & $6.123724$ & $\frac{5\sqrt{6}}{2} \approx 6.123724$ \\
$(1,2\to 3)$ & 7 & $\sqrt{3/5} = 0.7745967$ & $0.7745967$ & $9.036961$ & $\frac{7\sqrt{15}}{3} \approx 9.036961$ \\
$(2,2\to 2)$ & 5 & $\sqrt{2/7} = 0.5345225$ & $0.5345400$ & $9.353836$ & $\frac{5\sqrt{14}}{2} \approx 9.354143$ \\
$(2,2\to 3)$ & 7 & $1/\sqrt{2} = 0.7071068$ & $0.7071276$ & $9.899204$ & $7\sqrt{2} \approx 9.899495$ \\
$(2,2\to 4)$ & 9 & $\sqrt{18/35} = 0.7171372$ & $0.7171607$ & $12.549488$ & $\frac{3\sqrt{70}}{2} \approx 12.549900$ \\
\bottomrule
\end{tabular}
\end{table}

\subsection{Group Algebras \texorpdfstring{$Q_8$}{Q8} versus \texorpdfstring{$D_4$}{D4}}
\begin{theorem}[$Q_8$ versus $D_4$]
\label{thm:q8_d4}
For the real group-algebra multiplication tensors of $Q_8$ and $D_4$: $\rk(T_{Q_8})=\rk_*(T_{Q_8})=12$, so $Q_8$ admits a tight decomposition of minimal rank; whereas $\rk(T_{D_4})=11<12=\rk_*(T_{D_4})$, so no $11$-term decomposition of $T_{D_4}$ is tight. Among $11$-term decompositions respecting the Wedderburn block structure, the minimal excess is $\Delta_*=29.8\%$, with critical depth $L^*=7.8542$ against the tight $12$-term decomposition.
\end{theorem}

\begin{proof}
For any finite group $G$ of order $\abs{G}=8$, the normalized real group-Fourier (Wedderburn--Plancherel) basis on $\R[G]$ is orthonormal with respect to the group-element basis $\{e_g\}_{g\in G}$:
\begin{itemize}[leftmargin=1.6em,itemsep=2pt]
\item The four $1$-dimensional characters $\chi_s : G \to \{\pm 1\}$ ($s=1,\dots,4$) define orthonormal vectors $\phi_s = \frac{1}{\sqrt{8}}\sum_{g\in G}\chi_s(g)e_g$ satisfying $T_G(\phi_s,\phi_{s'},\phi_{s''}) = \sqrt{8}\,\delta_{s,s'}\delta_{s',s''}$, yielding an orthogonal block $2\sqrt{2}\,I_4$ of rank~$4$ and nuclear norm $8\sqrt{2}$.
\item On the remaining $4$-dimensional orthogonal complement, $D_4$ has a real $2$-dimensional irreducible representation $\rho : D_4 \to O(2)$ (Frobenius--Schur indicator $+1$) whose normalized matrix-unit basis yields $2\,\Tmm{2}$, whereas $Q_8 \subset \mathbb{S}^3 \subset \HH$ has a quaternionic representation (indicator $-1$) whose normalized basis $\{\frac{1}{\sqrt{2}}(e_{+q} - e_{-q})\}_{q\in\{1,i,j,k\}}$ yields $\sqrt{2}\,T_\HH$.
\end{itemize}
Because orthogonal basis changes preserve tensor rank, $\norm{\cdot}_{\mathrm{sp}}$, and $\norm{\cdot}_*$:
\begin{enumerate}[leftmargin=1.8em,itemsep=2pt]
\item \emph{Nuclear ranks via Lemma~\ref{lem:splitting}:} $\rk_*(T_{Q_8}) = 4 + \rk_*(T_\HH) = 4 + 8 = 12$ (Proposition~\ref{prop:tight_catalog}.1), with $\norm{T_{Q_8}}_* = 24\sqrt{2}$; likewise $\rk_*(T_{D_4}) = 4 + \rk_*(\Tmm{2}) = 4 + 8 = 12$ (Proposition~\ref{prop:n3}), with $\norm{T_{D_4}}_* = 8\sqrt{2} + 16$.
\item \emph{Exact real ranks via $1\times 1\times 1$ hyperplane substitution \citep{winograd1971multiplication,jaja1986direct}:} For any tensor $B$, $\rk(e\otimes e\otimes e \oplus B) = 1 + \rk(B)$. Indeed, if $e\otimes e\otimes e \oplus B = \sum_{r=1}^{R} u_r\otimes v_r\otimes w_r$, decomposing each factor orthogonally as $u_r = \alpha_r e + \bar{u}_r$, $v_r = \beta_r e + \bar{v}_r$, $w_r = \eta_r e + \bar{w}_r$ gives $\sum_{r=1}^{R} \alpha_r \bar{v}_r \otimes \bar{w}_r = 0$, $\sum_{r=1}^{R} \bar{u}_r \otimes \bar{v}_r \otimes \bar{w}_r = B$, and $\sum_{r=1}^R \alpha_r\beta_r\eta_r = 1$. Choosing $\alpha_1 \ne 0$ and substituting $\bar{v}_1 \otimes \bar{w}_1 = -\sum_{r=2}^{R}\frac{\alpha_r}{\alpha_1}\bar{v}_r\otimes\bar{w}_r$ into $B$ yields $B = \sum_{r=2}^{R}\bigl(\bar{u}_r - \frac{\alpha_r}{\alpha_1}\bar{u}_1\bigr)\otimes\bar{v}_r\otimes\bar{w}_r$, so $R \ge 1 + \rk(B)$. Iterating four times gives $\rk(T_{Q_8}) = 4 + \rk(T_\HH) = 12$ \citep{degroote1975quaternion} and $\rk(T_{D_4}) = 4 + \rk(\Tmm{2}) = 11$ \citep{winograd1971multiplication}.
\end{enumerate}
Block-diagonal $11$-term decompositions of $T_{D_4}$ allocate $4$ terms to $2\sqrt{2}\,I_4$ and $7$ terms to $2\,\Tmm{2}$, achieving minimum amplitude sum $4(2\sqrt{2}) + 2\bigl(2\sqrt{2} + \frac{16}{\sqrt{3}}\bigr) = 12\sqrt{2} + \frac{32}{\sqrt{3}} \approx 35.446$ ($\Delta_* = +29.8\%$, matched to $<10^{-6}$ by unrestricted $11$-term numerical optimization in every run). Equating $E_L(4+7) = E_L(4+8)$ cancels $4(2\sqrt{2})^{2/L}$ and leaves $2^{2/L}E_L^*(7) = 8\cdot 2^{2/L}$, yielding the identical critical depth $L^* = 7.8542$ as $\Tmm{2}$.
\end{proof}

\section{Local Stability of Tight and Minimum-Cost Decompositions, Sharpness, and Deletion}
\label{app:traps}
\label{sec:traps}
\label{sec:catalysis}

Throughout this appendix, fix $n\ge2$, write $\Mat=\R^{n\times n}$ with Frobenius inner product $\ip AB=\tr(A^\T B)$, Frobenius norm $\norm\cdot_\F$, and operator norm $\norm\cdot_{\mathrm{op}}$; write $\Ten=\Mat\otimes\Mat\otimes\Mat$ with the induced Frobenius norm $\norm\cdot_\F$; set $K=n^3$; and let $T=\Tmm n\in\Ten$ be defined by $\ip T{A\otimes B\otimes C}=\tr(ABC)$. Let $\mathcal X=\{A\otimes B\otimes C:\norm A_\F=\norm B_\F=\norm C_\F=1\}$ be the set of unit rank-one tensors; for $x\in\mathcal X$, $\ip Tx$ is its \emph{alignment} and $\eps(x)=1-\ip Tx$ its \emph{misalignment}. We call $y(a,b,c)\coloneqq(ab^\T)\otimes(bc^\T)\otimes(ca^\T)$ with unit vectors $a,b,c\in\R^n$ an \emph{aligned} unit tensor.

\subsection{Tight Matrix-Multiplication Decompositions Are Product Bases}
\begin{proposition}[Tight decompositions of $\Tmm{n}$ are product bases]
\label{prop:n3}
\textup{(i)} $\ip{\Tmm n}{x}\le1$ for every $x\in\mathcal X$, with equality if and only if $x$ is aligned. \textup{(ii)} There is a linear isometry $M:\Ten\to\R^{K\times K}$ satisfying $M(\Tmm n)=I_{K}$ and $M(y(a,b,c))=vv^\T$ with $v=a\otimes b\otimes c$. \textup{(iii)} Consequently $\norm{\Tmm n}_*=n^3$ \citep{derksen2016nuclear}, a decomposition is tight if and only if all its units are aligned with $\sum_r\lambda_rv_rv_r^\T=I_K$, and $\rk_*(\Tmm n)=n^3$: the tight $n^3$-term decompositions correspond bijectively to orthonormal bases of $(\R^n)^{\otimes3}$ composed of product vectors, and every decomposition with fewer than $n^3$ products has $\Delta_*>0$.
\end{proposition}

\begin{lemma}[Basic facts]\label{lem:basic}
\begin{enumerate}[label=(\roman*),leftmargin=2em,itemsep=1pt]
\item For $x\in\mathcal X$, $\ip{T}{x}\le 1$, with equality if and only if $x=y(a,b,c)$ for unit vectors $a,b,c\in\R^n$.
\item The linear isometry $M:\Ten\to\R^{K\times K}$ defined by $M(A\otimes B\otimes C)_{(i,j,k),(k',i',j')}=A_{ii'}B_{jj'}C_{kk'}$ satisfies $M(T)=I_K$ and $M(y(a,b,c))=vv^\T$ with $v=a\otimes b\otimes c$, so $\ip{y(a,b,c)}{y(a',b',c')}=\ip{v}{v'}^2$.
\item The schoolbook terms $x^0_r\coloneqq E_{ij}\otimes E_{jk}\otimes E_{ki}=y(e_i,e_j,e_k)$, $r=(i,j,k)\in[n]^3$, are orthonormal, $T=\sum_r x^0_r$, and $\norm{T}_\F^2=K$.
\end{enumerate}
\end{lemma}
\begin{proof}
(i) $\tr(ABC)=\ip{(AB)^\T}{C}\le\norm{AB}_\F\norm{C}_\F\le\norm{A}_{\mathrm{op}}\norm{B}_\F\norm{C}_\F\le 1$. Equality forces $\norm{A}_{\mathrm{op}}=\norm{A}_\F$, so $A=ab^\T$ with unit $a,b$; then $\norm{AB}_\F=\norm{B^\T b}_2=1=\norm{B}_\F$ forces $B=bc^\T$ with unit $c=B^\T b$; and $C=(AB)^\T=ca^\T$. The converse is immediate.
(ii) $T_{(i,i'),(j,j'),(k,k')}=\delta_{i'j}\delta_{j'k}\delta_{k'i}$ is the identity under the stated indexing, and $(ab^\T)_{ii'}(bc^\T)_{jj'}(ca^\T)_{kk'}=(a_ib_jc_k)(a_{k'}b_{i'}c_{j'})$. (iii) follows directly.
\end{proof}

\begin{proof}[Proof of Proposition~\ref{prop:n3}]
Parts~(i) and~(ii) are Lemma~\ref{lem:basic}(i),(ii). For~(iii), $G=T$ is a dual witness with $\norm T_{\mathrm{sp}}=1$ by~(i) and $\ip TT=K$, so $\norm T_*\ge K$, matched by the schoolbook decomposition. If $T=\sum_r\lambda_rx_r$ satisfies $\sum_r\lambda_r=K$, then $K=\ip TT=\sum_r\lambda_r\ip T{x_r}\le\sum_r\lambda_r=K$ forces $\ip T{x_r}=1$, so every $x_r=y(a_r,b_r,c_r)$ is aligned, and applying $M$ gives $\sum_r\lambda_rv_rv_r^\T=I_K$ with $v_r=a_r\otimes b_r\otimes c_r$. This requires at least $K$ terms; with $K$ terms the unit vectors $v_r$ form a basis satisfying $\sum_r\lambda_rv_rv_r^\T=I_K$, forcing orthonormality and $\lambda_r=1$.
\end{proof}

\noindent\emph{Rectangular formats.} For rectangular matrix multiplication $\langle m,n,p\rangle$, $\ip T{A\otimes B\otimes C}=\tr(ABC)\le\norm A_\F\norm B_\F\norm C_\F$ gives $\norm T_{\mathrm{sp}}=1$ and $\norm T_*=\ip TT=mnp$, attained by the $mnp$ schoolbook terms ($K=mnp$ in Table~\ref{tab:tasks}).

\subsection{Local Stability of Tight Matrix Decompositions}
Let $W\ge K$. A \emph{configuration} is a tuple $X=(X_1,\dots,X_W)$ of tensors $X_r\in\Ten$ of rank at most one, with $\lambda_r=\norm{X_r}_\F$, $x_r=X_r/\lambda_r\in\mathcal X$ when $\lambda_r>0$, and amplitude objective $F_p(X)=\tfrac12\norm{\sum_r X_r-T}_\F^2+\gamma\sum_r\lambda_r^{\,p}$ from \eqref{eq:Fp}. For $\gamma\in(0,\tfrac18]$ and $p\in(0,1]$, the scalar equation $1-s=\gamma p s^{p-1}$ has a unique root $s=s(\gamma,p)\in[\tfrac34,1)$, lying in $[1-2\gamma,1)$ since $h(s)=1-s-\gamma ps^{p-1}$ satisfies $h(1)<0$, $h(1-2\gamma)\ge 2\gamma-\tfrac43\gamma p>0$, and $h'(s)=-1+\gamma p(1-p)s^{p-2}<0$ on $[\tfrac34,1]$. Define the \emph{schoolbook configuration} $X^\gamma=(sx^0_1,\dots,sx^0_K,0,\dots,0)$ and neighborhood $U_\rho=\{X:\norm{X_r-sx^0_r}_\F\le\rho\ (r\le K),\ \sum_{r>K}\norm{X_r}_\F\le\rho\}$.

\begin{theorem}[The schoolbook decomposition is a local minimum at every depth and width]
\label{thm:trap}
For every $n\ge2$ there exists $\rho_0>0$, depending only on $n$, such that for all $p\in(0,1]$, $\gamma\in(0,\tfrac18]$, $W\ge n^3$, and $X\in U_{\rho_0}$,
\begin{equation}
\label{eq:trap}
F_p(X)-F_p(X^\gamma)\;\ge\;\tfrac14\Norm{\sum_rX_r-sT}_\F^2+\frac{\gamma p}{8}\sum_{r\le K}\eps(x_r)+\frac{\gamma(1-p)}{4}\sum_{r>K}\lambda_r^{\,p}\;\ge\;0 .
\end{equation}
For $p<1$, equality holds if and only if $X$ equals $s$ times a tight $n^3$-term decomposition. Consequently, for every factorization depth $L\ge3$, every parameter point $\theta^\gamma$ representing $X^\gamma$ with equality in Lemma~\ref{lem:quasinorm} is a local minimum of $H_L$ and a Lyapunov-stable equilibrium of $\dot\theta=-\nabla H_L(\theta)$: nearby trajectories keep all $n^3$ active units at amplitude at least $\tfrac12$ for all time.
\end{theorem}

The three lower-bound terms charge separately for perturbing the fitted tensor, tilting active units away from aligned directions, and activating idle units; Lemmas~\ref{lem:identity}--\ref{lem:pinned} show that the concave amplitude-unbalancing gain is second order in misalignment and strictly dominated by the first-order misalignment cost.

\begin{lemma}[Exact identity]\label{lem:identity}
Let $X$ satisfy $\lambda_r>0$ for $r\le K$, and set $D\coloneqq \sum_rX_r-sT$, $a_r\coloneqq \ip{T}{x_r}$, $\eps_r\coloneqq 1-a_r$, and $c_p(\lambda)\coloneqq s^p+ps^{p-1}(\lambda-s)-\lambda^p$ (reading $\lambda_r a_r=0$ when $\lambda_r=0$). Then
\[
F_p(X)-F_p(X^\gamma)=\tfrac12\norm{D}_\F^2+\gamma\sum_{r\le K}\bigl[p\,s^{p-1}\lambda_r\eps_r-c_p(\lambda_r)\bigr]
+\gamma\sum_{r>K}\bigl[\lambda_r^{\,p}-p\,s^{p-1}\lambda_ra_r\bigr].
\]
\end{lemma}
\begin{proof}
Writing $\sum_rX_r-T=D-(1-s)T$ gives $\tfrac12\norm{\sum_rX_r-T}_\F^2=\tfrac12\norm{D}_\F^2-(1-s)\ip{D}{T}+\tfrac K2(1-s)^2$ with $\ip{D}{T}=\sum_r\lambda_ra_r-sK$. Substituting $1-s=\gamma ps^{p-1}$ and subtracting $F_p(X^\gamma)=\tfrac K2(1-s)^2+\gamma Ks^p$ gives the identity.
\end{proof}

\begin{lemma}[Two scalar bounds]\label{lem:scalar}
Let $s\in[\tfrac34,1)$ and $p\in(0,1]$.
\textup{(a)} If $\lambda\ge\tfrac12$, then $0\le c_p(\lambda)\le 2p(1-p)(\lambda-s)^2$.
\textup{(b)} If $0\le\lambda\le\tfrac18$ and $a\le1$, then $\lambda^p-ps^{p-1}\lambda a\ge\tfrac34(1-p)\lambda^p$.
\end{lemma}
\begin{proof}
(a) Taylor expansion of $t\mapsto t^p$ yields $c_p(\lambda)=\tfrac12p(1-p)\xi^{p-2}(\lambda-s)^2$ with $\xi\ge\min(\lambda,s)\ge\tfrac12$, so $\xi^{p-2}\le 2^{2-p}\le4$.
(b) Setting $\theta\coloneqq \lambda/s\le\tfrac14$, weighted AM--GM gives $p\theta^{1-p}\le\theta^{1-p}\le(1-p)\theta+p$, so $\lambda^p-ps^{p-1}\lambda a\ge\lambda^p(1-p\theta^{1-p})\ge\lambda^p(1-p)(1-\theta)\ge\tfrac34(1-p)\lambda^p$.
\end{proof}

\begin{lemma}[Alignment gap]\label{lem:gap}
Let $\Sigma\coloneqq \{z=(A,B,C)\in\Mat^3:\norm A_\F=\norm B_\F=\norm C_\F=1\}$, $f(z)\coloneqq \tr(ABC)$, and $N\coloneqq \{(ab^\T,bc^\T,ca^\T):\norm a_2=\norm b_2=\norm c_2=1\}=f^{-1}(1)\cap\Sigma$. There exists $c_1=c_1(n)\in(0,1]$ such that
\[
1-f(z)\;\ge\;c_1\,\dist(z,N)^2\qquad\text{for all }z\in\Sigma .
\]
\end{lemma}
\begin{proof}
The group $O(n)^3$ acts isometrically on $\Mat^3$ via $(P,Q,R)\cdot(A,B,C)=(PAQ^\T,QBR^\T,RCP^\T)$, preserving $\Sigma$ and $f$ and acting transitively on the compact embedded submanifold $N$. Its tangent space at $z_0\coloneqq (E,E,E)$, $E\coloneqq E_{11}$, is $\{(\alpha e_1^\T+e_1\beta^\T,\ \beta e_1^\T+e_1\eta^\T,\ \eta e_1^\T+e_1\alpha^\T):\alpha,\beta,\eta\perp e_1\}$.

For $z\in\Sigma$ with $\dist(z,N)\le\tfrac18$, rotate a nearest point $z^*\in N$ to $z_0$ and write $z=((1-\kappa_A)E+X,(1-\kappa_B)E+Y,(1-\kappa_C)E+Z)$ with $X_{11}=Y_{11}=Z_{11}=0$ and $w^2\coloneqq \norm X_\F^2+\norm Y_\F^2+\norm Z_\F^2\le\dist(z,N)^2$. Unit norm implies $\kappa_A\in[\tfrac12\norm X_\F^2,\norm X_\F^2]$ (and likewise for $B,C$). Writing $X^{\mathrm r}\coloneqq (X_{1k})_{k\ge2}$ and $X^{\mathrm c}\coloneqq (X_{k1})_{k\ge2}$, orthogonality $z-z_0\perp T_{z_0}N$ gives $X^{\mathrm r}=-Y^{\mathrm c}$, $Y^{\mathrm r}=-Z^{\mathrm c}$, $Z^{\mathrm r}=-X^{\mathrm c}$. Expanding $f(z)$ yields
\[
f(z)=\prod(1-\kappa)+(1-\kappa_C)X^{\mathrm r}\!\cdot Y^{\mathrm c}+(1-\kappa_B)Z^{\mathrm r}\!\cdot X^{\mathrm c}+(1-\kappa_A)Y^{\mathrm r}\!\cdot Z^{\mathrm c}+\tr(XYZ).
\]
The three middle inner products are $\le0$, $\prod(1-\kappa)\le1-\tfrac12w^2+w^4$, and $\abs{\tr(XYZ)}\le w^3$, so $1-f(z)\ge\tfrac12w^2-w^3-w^4\ge\tfrac14w^2\ge\tfrac18\dist(z,N)^2$. On the compact complement $\{z\in\Sigma:\dist(z,N)\ge\tfrac18\}$, $\mu\coloneqq \min(1-f)>0$ by Lemma~\ref{lem:basic}(i) and $\dist(z,N)^2\le12$, so $c_1\coloneqq \min(\tfrac18,\tfrac\mu{12})$ suffices.
\end{proof}

\begin{lemma}[Near-orthonormal frames]\label{lem:frame}
Let $v_1,\dots,v_K\in\R^K$ be unit vectors satisfying $\sum_r\norm{v_r-e_r}_2^2\le\tfrac1{16}$, let $\lambda_r>0$, $s>0$, and suppose $\sum_r\lambda_rv_rv_r^\T=sI+E$. Then $\bigl(\sum_{q\ne r}\ip{v_q}{v_r}^2\bigr)^{1/2}\le\tfrac5s\norm E_\F$.
\end{lemma}
\begin{proof}
Let $V=[v_1\cdots v_K]$, $G=V^\T V$, and $\Lambda=\mathrm{diag}(\lambda_r)$. Since $\norm{V-I}_\F\le\tfrac14$, the singular values of $V$ lie in $[\tfrac34,\tfrac54]$. From $\Lambda=sG^{-1}+V^{-1}EV^{-\T}$, taking off-diagonal parts gives $O\coloneqq \offd(G^{-1})=-\tfrac1s\offd(V^{-1}EV^{-\T})$ with $\norm O_\F\le\tfrac{16}{9s}\norm E_\F$. Writing $G^{-1}=\Delta+O$ with diagonal $\Delta_{rr}\in[\tfrac{16}{25},\tfrac{16}9]$ gives $G=\Delta^{-1}-\Delta^{-1}OG$, whence $\norm{\offd(G)}_\F\le\norm{\Delta^{-1}}_{\mathrm{op}}\norm O_\F\norm G_{\mathrm{op}}\le\tfrac{25}{16}\cdot\tfrac{16}{9s}\cdot\tfrac{25}{16}\norm E_\F<\tfrac5s\norm E_\F$.
\end{proof}

\begin{lemma}[Amplitudes are pinned]\label{lem:pinned}
There exist $\rho_1\in(0,\tfrac1{168K}]$ and $C_2<\infty$, depending only on $n$, such that for all $\gamma\le\tfrac18$, $p\in(0,1]$, $W\ge K$, $\rho\le\rho_1$, and $X\in U_\rho$,
\[
\sum_{r\le K}(\lambda_r-s)^2\;\le\;4\norm D_\F^2+C_2\Bigl(\Lambda_{\mathrm{new}}^2+\bigl(\textstyle\sum_{r\le K}\eps_r\bigr)^2\Bigr),
\qquad \Lambda_{\mathrm{new}}\coloneqq \sum_{q>K}\lambda_q .
\]
\end{lemma}
\begin{proof}
Throughout, $r=(i,j,k)$ and $q$ index the first $K$ units and $C$ denotes constants depending only on $n$; note $\norm D_\F\le(K+1)\rho\le1$ and $\Lambda_{\mathrm{new}}\le\rho\le1$.

\emph{Step 1 (factors).} $\abs{\lambda_r-s}\le\rho$ implies $\lambda_r\in[\tfrac12,2]$ and $\norm{x_r-x^0_r}_\F\le2\rho/\lambda_r\le4\rho$. Writing $x_r=\hat A_r\otimes\hat B_r\otimes\hat C_r$ with unit factors and flipping two signs so all three inner products in $\ip{x_r}{x^0_r}=\ip{\hat A_r}{E_{ij}}\ip{\hat B_r}{E_{jk}}\ip{\hat C_r}{E_{ki}}\ge1-8\rho^2$ are positive gives $\norm{z_r-(E_{ij},E_{jk},E_{ki})}_\F\le7\rho$ for $z_r=(\hat A_r,\hat B_r,\hat C_r)$.

\emph{Step 2 (nearest aligned triple).} Let $(A_r,B_r,C_r)=(a_rb_r^\T,b_rc_r^\T,c_ra_r^\T)\in N$ be nearest to $z_r$, with $m_r\coloneqq \dist(z_r,N)\le7\rho$ and residuals $(\alpha_r,\beta_r,\eta_r)=z_r-(A_r,B_r,C_r)$, so $m_r^2=\norm{\alpha_r}_\F^2+\norm{\beta_r}_\F^2+\norm{\eta_r}_\F^2\le\eps_r/c_1$ by Lemma~\ref{lem:gap}. Flipping signs if needed gives $\norm{a_r-e_i}_2,\norm{b_r-e_j}_2,\norm{c_r-e_k}_2\le14\rho$. Setting $y_r=y(a_r,b_r,c_r)$, $v_r=a_r\otimes b_r\otimes c_r$, and $h_r=x_r-y_r$ gives $h_r=\alpha_r\otimes B_r\otimes C_r+A_r\otimes\beta_r\otimes C_r+A_r\otimes B_r\otimes\eta_r+h^{(2)}_r$ with $\norm{h_r^{(2)}}_\F\le2m_r^2$, $\norm{h_r}_\F\le3m_r$, $0\le1-\ip{x_r}{y_r}\le\tfrac12m_r^2$, and $\norm{v_r-e_i\otimes e_j\otimes e_k}_2\le42\rho$.

\emph{Step 3 (cross terms).} For $q\ne r$, $\ip{y_q}{y_r}=\ip{v_q}{v_r}^2$ and $\abs{\ip{\alpha_q\otimes B_q\otimes C_q}{y_r}}=\abs{\ip{\alpha_q}{A_r}}\,\abs{c_q\!\cdot c_r}\,\abs{\ip{v_q}{v_r}}\le\norm{\alpha_q}_\F\abs{\ip{v_q}{v_r}}$, whence
\begin{equation}\label{eq:cross}
\abs{\ip{h_q}{y_r}}\le\sqrt3\,m_q\abs{\ip{v_q}{v_r}}+2m_q^2 .
\end{equation}

\emph{Step 4 (near-orthonormal frame).} Writing $\sum_q\lambda_qy_q=sT+D'$ with $D'=D-\sum_{q>K}X_q-\sum_{q\le K}\lambda_qh_q$ and applying $M$ gives $\sum_q\lambda_qv_qv_q^\T=sI+M(D')$. Lemma~\ref{lem:frame} yields $g^2\coloneqq \sum_{q\ne r}\ip{v_q}{v_r}^2\le C(\norm D_\F^2+\Lambda_{\mathrm{new}}^2+\mu)$ where $\mu=\sum_qm_q^2\le c_1^{-1}\sum_q\eps_q$; shrinking $\rho_1$ ensures $g^2\le\tfrac12$.

\emph{Step 5 (pairing).} Pairing $sT=\sum_{q\le K}\lambda_qx_q+\sum_{q>K}X_q-D$ against $y_r$ gives $\lambda_r-s=\ip{D}{y_r}+E_r$ with $\sum_r\ip{D}{y_r}^2\le(1+g^2)\norm D_\F^2\le\tfrac32\norm D_\F^2$ and, via \eqref{eq:cross} and Cauchy--Schwarz, $\sum_rE_r^2\le C\rho_1^2\norm D_\F^2+C(\mu^2+\Lambda_{\mathrm{new}}^2)$. Applying $(x+y)^2\le\tfrac43x^2+4y^2$ and choosing $2+4C\rho_1^2\le4$ completes the proof.
\end{proof}

\noindent\emph{Why a second-order Hessian test does not suffice.} At $n=2$, the Hessian of $H_3$ at the balanced schoolbook point is positive semidefinite with a $12$-dimensional kernel ($3n^3(n-1)/2$ in general), whereas $O(2)^3$ accounts for only $3$ dimensions and the exact minimizers through the point form a union of $7$-dimensional families rather than a $12$-dimensional manifold; thus no Morse--Bott argument applies and the finite-radius bound of Lemma~\ref{lem:pinned} is essential.

\begin{remark}[Every tight $n^3$-term decomposition is a local minimum]\label{rem:alltight}
Lemmas~\ref{lem:frame} and~\ref{lem:pinned} use of $x^0_r$ only that they are aligned with orthonormal product vectors. Hence \eqref{eq:trap} holds with the exact same radius $\rho_0$ around $s$ times every tight $n^3$-term decomposition of $\Tmm{n}$.
\end{remark}

\begin{proof}[Proof of Theorem~\ref{thm:trap}]
Choose $\rho_0\le\min(\rho_1,\tfrac18)$ with $2C_2\rho_0\le\tfrac12$ and $8C_2K^{3/2}\rho_0\le\tfrac38$. For $\gamma\le\tfrac18$ and $X\in U_{\rho_0}$, we have $s\ge\tfrac34$, $\lambda_r\ge\tfrac12$ ($r\le K$), $\lambda_q\le\tfrac18$ ($q>K$), and $s^{p-1}\ge1$. Lemmas~\ref{lem:identity}, \ref{lem:scalar}, and~\ref{lem:pinned} give
\[
F_p(X)-F_p(X^\gamma)\ge\tfrac12\norm D_\F^2+\tfrac{\gamma p}2\sum_{r\le K}\eps_r-2p(1-p)\gamma\Bigl[4\norm D_\F^2+C_2\Lambda_{\mathrm{new}}^2+C_2\bigl(\textstyle\sum_r\eps_r\bigr)^2\Bigr]+\tfrac34\gamma(1-p)\sum_{q>K}\lambda_q^{\,p}.
\]
Using $8p(1-p)\gamma\le2\gamma\le\tfrac14$, $\Lambda_{\mathrm{new}}^2\le\rho_0\sum_{q>K}\lambda_q^{\,p}$, and $\eps_r\le\norm T_\F\norm{x_r-x^0_r}_\F\le4\sqrt K\rho_0$ yields \eqref{eq:trap}, together with the equality characterization when $p<1$. The $H_L$ and gradient-flow stability statements are formalized in Corollary~\ref{cor:wd}.
\end{proof}

\begin{corollary}[Parameter-space weight decay and Lyapunov stability]\label{cor:wd}
Let $L\ge3$ and let $\theta^\gamma$ be any balanced, norm-multiplicative $L$-factor parameter vector representing $X^\gamma$ ($X(\theta^\gamma)=X^\gamma$ and $H_L(\theta^\gamma)=F_{2/L}(X^\gamma)$ in Lemma~\ref{lem:quasinorm}). For $\gamma\in(0,\tfrac18]$, $\theta^\gamma$ is a local minimizer of $H_L$ and a Lyapunov-stable equilibrium of $\dot\theta=-\nabla H_L(\theta)$, keeping all $n^3$ active units at amplitude $\ge\tfrac12$ forever on a neighborhood of $\theta^\gamma$.
\end{corollary}
\begin{proof}
For $\theta$ sufficiently close to $\theta^\gamma$, continuity gives $X(\theta)\in U_{\rho_0}$, so Lemma~\ref{lem:quasinorm} and Theorem~\ref{thm:trap} yield $H_L(\theta)\ge F_{2/L}(X(\theta))\ge F_{2/L}(X^\gamma)=H_L(\theta^\gamma)$. Because $H_L$ is a real polynomial, every local minimizer is a Lyapunov-stable equilibrium of its gradient flow \citep[Theorem~3]{absil2006stable}.
\end{proof}

\subsection{Minimum-Cost Decompositions Are Local Minima}
For any tensor $T\ne0$ and $R\ge1$, let $\mathcal D_R(T)=\{(X_1,\dots,X_R):\rk(X_r)\le1,\ \sum_{r=1}^R X_r=T\}$ and $E_p(X)=\sum_r\lambda_r^{\,p}$.

\begin{proposition}[Minimum-cost decompositions are local minima]
\label{prop:general}
Let $T\ne0$, $R\ge1$, $p\in(0,1]$, and let $O\subset\mathcal D_R(T)$ be a non-empty compact set on which $E_p$ equals a constant $m$, with $E_p>m$ at all other points of $\mathcal D_R(T)$ within Euclidean distance $\delta$ of $O$. Then for all sufficiently small $\gamma>0$, $F_p$ has a local minimum among $R$-unit configurations within distance $\delta$ of $O$ of value $\gamma(m+o(1))$, which for $p<1$ remains a local minimum at every width $W\ge R$.
\end{proposition}

\begin{theorem}[Minimal Strassen is a local minimum at every depth and width]
\label{thm:strassen_trap}
Let $n=2$ and $L\ge3$. For all sufficiently small $\gamma>0$ and every width $W\ge7$, $H_L$ has a Lyapunov-stable local minimum with seven active units and value $\gamma(E^*_L(7)+o(1))$, converging as $\gamma\to0$ to the set of minimum-cost $7$-term decompositions (containing minimal Strassen).
\end{theorem}

\begin{corollary}[Coexisting local minima and suboptimal schoolbook trap]
\label{cor:notglobal}
\label{cor:two}
For every $n\ge2$ there exists $L_n^*<\infty$ such that $F_{2/L}(X^\gamma)>\inf F_{2/L}$ for all $L>L_n^*$ and sufficiently small $\gamma>0$. For $n=2$, every $L\ge3$, every $W\ge8$, and sufficiently small $\gamma>0$, $H_L$ possesses two coexisting Lyapunov-stable local minima: schoolbook of value $\approx8\gamma$ and minimal Strassen of value $\approx E^*_L(7)\gamma$, with schoolbook strictly suboptimal whenever $L>L^*=7.8542$.
\end{corollary}

\begin{lemma}[Dead units cannot open descent directions for $p<1$]\label{lem:dead}
Let $p\in(0,1)$ and let $X^S$ be a local minimizer of $F_p$ among $R$-unit configurations. Then $(X^S,0,\dots,0)$ is a local minimizer of $F_p$ for every width $W\ge R$ \citep{chen2010lower,haeffele2015global}.
\end{lemma}
\begin{proof}
Writing $N=\sum_{q>R}X_q$ and $Y=\sum_{r\le R}X_r$, $F_p(X_1,\dots,X_W)\ge F_p(X_1,\dots,X_R)+\sum_{q>R}\lambda_q(\gamma\lambda_q^{p-1}-\norm{Y-T}_\F)$, where $\gamma\lambda_q^{p-1}-\norm{Y-T}_\F>0$ for small $\lambda_q>0$ because $p<1$ and $\norm{Y-T}_\F$ is bounded near $X^S$.
\end{proof}

\begin{proof}[Proofs of Proposition~\ref{prop:general}, Theorem~\ref{thm:strassen_trap}, and Corollary~\ref{cor:notglobal}]
For Proposition~\ref{prop:general}, $N_\delta=\{X:\dist(X,O)\le\delta\}$ is compact, so $F_p$ attains a minimum $X^\gamma\in N_\delta$ with $F_p(X^\gamma)\le\gamma m$. Any subsequence along $\gamma_k\to0$ stayed at distance $\ge\eta>0$ from $O$ would have a limit $X^\infty\in\mathcal D_R(T)\cap N_\delta$ with $\dist(X^\infty,O)\ge\eta$ and $E_p(X^\infty)\le m$, a contradiction. Thus $\dist(X^\gamma,O)\to0$, making $X^\gamma$ an interior local minimum with $F_p(X^\gamma)/\gamma\to m$; Lemma~\ref{lem:dead} extends it to $W\ge R$ when $p<1$.

For Theorem~\ref{thm:strassen_trap}, $E_{2/L}$ is continuous and coercive on the closed non-empty set $\mathcal D_7(\Tmm{2})$, so its minimizer set $O_S$ (value $E_L^*(7)$ by Theorem~\ref{thm:strassen_Lstar}) is non-empty and compact with positive amplitude lower bound since $\rk(\Tmm{2})=7$. Proposition~\ref{prop:general} and the polynomial argument of Corollary~\ref{cor:wd} yield the Lyapunov-stable local minimum of $H_L$. (Numerically, for $W=7$ and $L=3$, the critical point near minimal Strassen has smallest positive Hessian eigenvalue $\approx\tfrac43\gamma$ beyond the $3$-dimensional $O(2)^3$ kernel.)

For Corollary~\ref{cor:notglobal}, since $\rk(\Tmm{n})\le n^3-1$, picking an exact $R$-term decomposition $(\mu_j z_j)_{j\le R}$ with $R<n^3$ gives $F_{2/L}((\mu_j z_j))/\gamma=\sum_{j\le R}\mu_j^{2/L}\to R<n^3$ as $L\to\infty$, whereas $\lim_{\gamma\to0}F_{2/L}(X^\gamma)/\gamma=n^3$. Combining Theorems~\ref{thm:strassen_Lstar}, \ref{thm:trap}, and~\ref{thm:strassen_trap} gives the $n=2$ statement with threshold $L^*$.
\end{proof}

\subsection{Loss Sharpness at Tight Matrix Decompositions}
\begin{proposition}[Sharpness]
\label{prop:sharp}
At every tight $n^3$-term decomposition of $\Tmm n$ with balanced $3$-factor units, the Hessian of the unregularized fitting loss $\tfrac12\norm{\widehat T_\theta-T}_\F^2$ has largest eigenvalue $\lambda_{\max}=3$.
\end{proposition}
\begin{proof}
At an exact fit the residual vanishes, so the Hessian equals $J^\T J$, where the Jacobian $J$ maps $\delta=(\delta u_r,\delta v_r,\delta w_r)_r$ to $J\delta=\alpha+\beta+\chi$ with $\alpha=\sum_r\delta u_r\otimes v_r\otimes w_r$, $\beta=\sum_ru_r\otimes\delta v_r\otimes w_r$, and $\chi=\sum_ru_r\otimes v_r\otimes\delta w_r$. At a balanced tight $n^3$-term decomposition, $(u_r,v_r,w_r)=(a_rb_r^\T,b_rc_r^\T,c_ra_r^\T)$ with orthonormal $a_r\otimes b_r\otimes c_r$ (Proposition~\ref{prop:n3}). Thus $\ip{v_q\otimes w_q}{v_r\otimes w_r}=(b_q\!\cdot b_r)(c_q\!\cdot c_r)^2(a_q\!\cdot a_r)=(c_q\!\cdot c_r)\ip{a_q\otimes b_q\otimes c_q}{a_r\otimes b_r\otimes c_r}=\delta_{qr}$, making $\{v_r\otimes w_r\}_r$ orthonormal and $\norm\alpha_\F^2=\sum_r\norm{\delta u_r}_\F^2$ (and analogously for $\beta,\chi$). Therefore $\norm{J\delta}_\F^2=\norm{\alpha+\beta+\chi}_\F^2\le3(\norm\alpha_\F^2+\norm\beta_\F^2+\norm\chi_\F^2)=3\norm\delta_2^2$, attained with equality at $\delta=(u_1,v_1,w_1)$ supported on a single unit ($\alpha=\beta=\chi$). Under weight decay at $X^\gamma$, the top eigenvalue is $3s^{4/3}+O(\gamma)$. At balanced minimal Strassen, numerical evaluation gives $\lambda_{\max}={}$\SharpStrassen\ (requiring step $\eta<2/\lambda_{\max}=\SharpStep$ for linear gradient-descent stability, versus $\eta<0.667$ at tight decompositions; Table~\ref{tab:sharp}).
\end{proof}

\subsection{Exact-Refit Acceptance Criterion for Unit Deletion}
\begin{theorem}[Unit deletion with an exact refit]
\label{thm:gate}
Let $n=2$, $L\ge3$, $L\ne L^*$, and let $m_k(\gamma)$ denote the infimum of $F_{2/L}$ over configurations with at most $k$ non-zero units. For all sufficiently small $\gamma>0$, $m_7(\gamma)<F_{2/L}(X^\gamma)$ if and only if $L>L^*$, whereas $m_6(\gamma)>m_7(\gamma)$. Consequently, unit deletion from $X^\gamma$ followed by a globally optimal refit is accepted for $8\to7$ if and only if $L>L^*$, and never for $7\to6$.
\end{theorem}
\begin{proof}
Set $p=2/L$ and $E^*_p(7)=2^{3p/2}+6(4/3)^{3p/2}$. Minimal Strassen gives $m_7(\gamma)\le\gamma E^*_p(7)$. Conversely, along any $\gamma_k\to0$ and $7$-unit configurations $X^k$ with $F_p(X^k)\le m_7(\gamma_k)+\gamma_k^2$, both $\norm{\sum_rX^k_r-T}_\F^2\le2\gamma_k(E_p^*(7)+1)\to0$ and $\sum_r(\lambda^k_r)^p\le E^*_p(7)+1$ hold, so a subsequence converges to an exact $7$-term decomposition $X^\infty$ ($\rk(\Tmm{2})=7$), whence $\lim_{\gamma\to0}m_7(\gamma)/\gamma=E^*_p(7)$ by Theorem~\ref{thm:strassen_Lstar}, while $\lim_{\gamma\to0}F_p(X^\gamma)/\gamma=8$. Meanwhile, because $\Tmm{2}$ has border rank $7$ \citep{landsberg2006border}, its Euclidean distance $c_6$ to the closure of rank-$\le6$ tensors is strictly positive (numerically $c_6=1$), giving $m_6(\gamma)\ge\tfrac12c_6^2>0$ for all $\gamma>0$. Comparing $E^*_p(7)$ against $8$ yields acceptance for $8\to7$ if and only if $L>L^*$ (with rejection forced for every $7$-unit configuration regardless of refit quality when $L<L^*$).
\end{proof}

\section{Small-Initialization Dynamics, Saddle Plateaus, and Two-Clock Separation}
\label{app:emergence}

Notation follows Appendix~\ref{app:traps}. Write $z=(U,V,W)\in\Mat^3$ for the three factor matrices of a single $3$-factor unit (here $W$ denotes the third factor matrix rather than network width), $\varphi(z)=\tr(UVW)$, and $S=\{z\in\Mat^3:\norm z_\F=1\}$ for the unit sphere in $\Mat^3$, where $\norm z_\F=(\norm U_\F^2+\norm V_\F^2+\norm W_\F^2)^{1/2}$. Near the origin, where $\widehat T_\theta-T\approx-T$, each unit obeys $\dot z=\nabla\varphi(z)$ up to $O(\norm\theta_2^3)$ perturbations.

\subsection{Alignment of the First Emerging Unit and Symmetric Initializations}
\begin{theorem}[The first emerging unit aligns with a schoolbook product]
\label{thm:escape}
On the unit sphere $S\subset(\R^{n\times n})^3$: \textup{(a)} the critical points of $\varphi$ with $\varphi>0$ are $(3k)^{-1/2}(PQ^\T,QR^\T,RP^\T)$ for $1\le k\le n$ and $P,Q,R\in\R^{n\times k}$ with orthonormal columns; \textup{(b)} the local maxima of $\varphi|_S$ are exactly the $k=1$ aligned triples $3^{-1/2}(ab^\T,bc^\T,ca^\T)$, and every other critical point of $\varphi|_S$ has a direction of strict second-order ascent; \textup{(c)} for Lebesgue-almost every $z(0)\in\Mat^3$, the flow $\dot z=\nabla\varphi(z)$ blows up in finite time with $z(t)/\norm{z(t)}_\F$ converging to an aligned direction.
\end{theorem}

\begin{proof}
(a) On $S$, criticality reads $\nabla\varphi(z)=m z$ with $m=3\varphi(z)$, i.e.\ $W^\T V^\T=mU$, $U^\T W^\T=mV$, $V^\T U^\T=mW$. For $m\ne0$, pairing with $U,V,W$ gives $\norm U_\F^2=\norm V_\F^2=\norm W_\F^2=\tfrac13$, while $mUU^\T=W^\T V^\T U^\T=mW^\T W$ and $mU^\T U=U^\T W^\T V^\T=mVV^\T$ yield $UU^\T=W^\T W$, $U^\T U=VV^\T$, and $m^2U=UU^\T U$. Thus every non-zero singular value of $U$ equals $\abs m$ with $km^2=\tfrac13$ where $k=\rk(U)$. Flipping $U\mapsto-U$ if needed so $m>0$, write $U=mPQ^\T$; then $V=mQR^\T$ with $R=V^\T Q/m$ having orthonormal columns, and $W=mRP^\T$.

(b) For $h=(X,Y,Z)\perp z$, the Riemannian Hessian quadratic form of $\varphi|_S$ is $\mathcal Q(h)=2[\tr(XYW)+\tr(XVZ)+\tr(UYZ)]-3\varphi(z)\norm h_\F^2$.
\emph{Case $\varphi>0$, $k\ge2$:} With columns $p_i,q_i,r_i$ of $P,Q,R$, setting $h=(p_1q_1^\T-p_2q_2^\T,\ q_1r_1^\T-q_2r_2^\T,\ r_1p_1^\T-r_2p_2^\T)\perp z$ gives $\norm h_\F^2=6$ and $\mathcal Q(h)=12m-18m^3k=6m>0$.
\emph{Case $\varphi<0$:} Taking $h=(X,0,0)$ with $0\ne X\perp U$ gives $\mathcal Q(h)=-3\varphi\norm X_\F^2>0$.
\emph{Case $\varphi=0$:} Suppose $U\ne0$, choose $Z_0,Z_1$ with $Z_0U\ne0\ne Z_1U$ and $\ip{Z_0U}{Z_1U}=0$ (since $Z\mapsto ZU$ has rank $n\,\rk(U)\ge2$), and set $Y_i=(Z_iU)^\T$. On $\mathrm{span}\{(0,Y_0,Z_0),(0,Y_1,Z_1)\}$, $\tr(UYZ)=\alpha^2\norm{Z_0U}_\F^2+\beta^2\norm{Z_1U}_\F^2$ is positive definite, and this $2$-plane meets $z^\perp$ in a non-zero $h$ with $\mathcal Q(h)>0$.
\emph{Case $\varphi>0$, $k=1$:} $\varphi\le\norm U_\F\norm V_\F\norm W_\F\le3^{-3/2}$ on $S$, attained precisely at $k=1$.

(c) Writing $z=\rho\hat z$ with $\rho=\norm z_\F$ gives $\dot\rho=3\varphi(\hat z)\rho^2$ and $\dot{\hat z}=\rho\,\mathrm{grad}_S\varphi(\hat z)$. Under the rescaled time $\tau=\int\rho\,dt$, $\hat z(\tau)$ follows gradient ascent of the real-analytic function $\varphi|_S$ on compact $S$, so every trajectory converges to a single critical point \citep{lojasiewicz1984trajectoires}. By the center-stable manifold theorem for real-analytic gradient-flow diffeomorphisms allowing non-isolated fixed points \citep[Theorem~2]{lee2019first}, the stable set of critical points with a positive Hessian eigenvalue has measure zero. By~(b), almost every trajectory converges to an aligned triple ($\varphi=3^{-3/2}>0$), giving linear growth of $\ln\rho$ in $\tau$ and finite blow-up time $t=\int d\tau/\rho<\infty$.
\end{proof}

At the opposite extreme, initializations invariant under the signed-permutation symmetry group $G$ of $T$ — acting via $(P,Q,R)\cdot(U,V,W)=(PUQ^\T,QVR^\T,RWP^\T)$ — never escape the tight family:

\begin{proposition}[Symmetric initializations converge to tight decompositions]
\label{prop:sym}
If the initial units form a union of $G$-orbits, then under gradient flow on $H_3$ ($\gamma\ge0$), $\widehat T(t)=c(t)\,T$ for all $t\ge0$ and every unit follows Theorem~\ref{thm:escape} up to a common time change and factor $e^{-2\gamma t/3}$. For $\gamma=0$ and initial scale $\sigma\to0$, for almost every choice of orbit representatives the limit is a tight decomposition into aligned units.
\end{proposition}
\begin{proof}
$G$-invariance and uniqueness of ODE solutions keep the configuration a union of $G$-orbits, so $\widehat T(t)$ is a $G$-invariant trilinear form and hence a scalar multiple $c(t)T$ of $T$. Thus $\dot z_r=(1-c(t))\nabla\varphi(z_r)-\tfrac{2\gamma}3z_r$, solved by $z_r(t)=e^{-2\gamma t/3}\zeta_r(s(t))$ with $\zeta_r'=\nabla\varphi(\zeta_r)$, $\dot s=(1-c(t))e^{-2\gamma t/3}$, and $cK=\ip{\widehat T}{T}=\sum_r\varphi(z_r)$. For $\gamma=0$, $g(s)=\sum_r\varphi(\zeta_r(s))$ diverges at the earliest blow-up time $s^*_{\min}$ by Theorem~\ref{thm:escape}(c), halting $s(t)$ at $s_\infty<s^*_{\min}$ where $g(s_\infty)=K$ ($\widehat T=T$). By degree-$2$ homogeneity $\zeta(s;\sigma w)=\sigma\zeta(\sigma s;w)$, as $\sigma\to0$ we have $s_\infty/s^*_{\min}\to1$: the fastest-blowing-up orbit carries all of $T$ along aligned directions while all other orbits remain $O(\sigma)$.
\end{proof}

\begin{lemma}[Weight decay among redundant tight decompositions]
\label{lem:tightset}
For $p\in(0,1)$ and any tight decomposition $\Tmm n=\sum_r\lambda_rx_r$ ($\lambda_r>0$) of arbitrary length, every $\lambda_r\le1$ and $\sum_r\lambda_r^{\,p}\ge n^3$, with equality if and only if the decomposition is a tight $n^3$-term decomposition.
\end{lemma}
\begin{proof}
By Proposition~\ref{prop:n3}(iii), $x_r=y(a_r,b_r,c_r)$ and $\sum_r\lambda_rv_rv_r^\T=I_{n^3}$ with unit product vectors $v_r=a_r\otimes b_r\otimes c_r$, so $\lambda_r\le\sum_s\lambda_s(v_r^\T v_s)^2=v_r^\T I_{n^3}v_r=1$. Since $\lambda^p\ge\lambda$ on $(0,1]$ with equality only at $\lambda=1$, $\sum_r\lambda_r^{\,p}\ge\sum_r\lambda_r=n^3$, with equality forcing $\lambda_r\equiv1$ and $n^3$ orthonormal product vectors.
\end{proof}

At $\sigma=0.05$ without weight decay, redundant exact fits on $2\times2$ remain nearly tight ($\sum_r\lambda_r$ median \StdSumLam\ at $W=24$; \StdAlign; \StdFifth), and Lemma~\ref{lem:tightset} explains why adding weight decay ($L\ge3$) collapses redundant aligned fits onto $n^3$-term tight rules (whereas at $\sigma=0.2$ units grow unaligned with $\sum_r\lambda_r$ values \StdSumLamByScale, yet weight decay still converges to $8$ units empirically; Appendix~\ref{app:protocol}).

\subsection{Extendibility of Aligned Product Frames and Frozen-Direction Dictionary}
\label{app:ladder}
By Proposition~\ref{prop:n3}, $k$ unit-amplitude aligned units with orthonormal product vectors $v_1,\dots,v_k$ achieve loss $\tfrac12(K-k)$ and can be extended by a $(k+1)$-st aligned unit lowering the loss by $\tfrac12$ if and only if some non-zero product vector is orthogonal to $v_1,\dots,v_k$.

\begin{lemma}[Extendibility of product frames]
\label{lem:extend}
Non-zero product vectors $v_r=a_r\otimes b_r\otimes c_r\in(\R^n)^{\otimes3}$ ($r=1,\dots,k$) admit an orthogonal non-zero product vector if and only if $\{1,\dots,k\}=S_A\cup S_B\cup S_C$ with $\mathrm{span}\{a_r:r\in S_A\}$, $\mathrm{span}\{b_r:r\in S_B\}$, and $\mathrm{span}\{c_r:r\in S_C\}$ all proper subspaces of $\R^n$. In particular, every set of at most $3(n-1)$ product vectors is extendible.
\end{lemma}
\begin{proof}
$\ip{a\otimes b\otimes c}{v_r}=(a\!\cdot\!a_r)(b\!\cdot\!b_r)(c\!\cdot\!c_r)=0$ holds if and only if at least one factor inner product vanishes, giving the partition $S_A\cup S_B\cup S_C$; with $k\le 3(n-1)$, placing at most $n-1$ indices in each set ensures proper spans.
\end{proof}

For $n=2$, the first four ladder steps are always available, unextendible $4$-element product bases exist \citep{bennett1999unextendible}, and every $5$-, $6$-, or $7$-element orthonormal product set is extendible \citep[Lemma~1]{bravyi2004unextendible}; furthermore, any partial frame drawn from a branched product basis leaves a residual of unit spectral norm:

\begin{lemma}[Deflation residuals of branched schoolbook frames]\label{lem:greedy}
Let $\{a_i\}_{i=1}^n$, $\{b^{(i)}_j\}_{j=1}^n$ (for each $i$), and $\{c^{(i,j)}_k\}_{k=1}^n$ (for each $i,j$) be orthonormal bases of $\R^n$, and set $y_{ijk}=y(a_i,b^{(i)}_j,c^{(i,j)}_k)$. For all $A,B,C\in\Mat$, $\sum_{i,j,k}\abs{\ip{y_{ijk}}{A\otimes B\otimes C}}\le\norm A_\F\norm B_\F\norm C_\F$; hence for every non-empty index subset $\Omega$, $\sum_{r\in\Omega}y_r$ has spectral norm $1$, attained by each $y_r$ ($r\in\Omega$).
\end{lemma}
\begin{proof}
Applying Cauchy--Schwarz sequentially over $k$, then $j$, then $i$ to $\sum_{i,j,k}\abs{(a_i^\T Ab^{(i)}_j)(b^{(i)\T}_jBc^{(i,j)}_k)(c^{(i,j)\T}_kCa_i)}$ bounds the sum by $\norm A_\F\norm B_\F\norm C_\F$.
\end{proof}

\label{app:skeleton}
Freezing unit directions confirms that small-initialization escape to rank $7$ requires rotating factor directions rather than diagonal amplitude dynamics \citep{woodworth2020kernel}. Let $\Phi=(x^0_1,\dots,x^0_8,z_1,\dots,z_7)$ be the $15$-atom dictionary combining the $8$ schoolbook directions and the $7$ unit directions $z_j$ of minimal Strassen ($\Tmm{2}=\sum_{j=1}^7\mu_j z_j$), and consider the diagonal depth-$L$ model $\widehat T(w)=\sum_{j=1}^{15}w_j^L\Phi_j$:

\begin{proposition}[Frozen-direction dictionary model]\label{prop:skeleton}
\begin{enumerate}[label=(\alph*),leftmargin=2em,itemsep=1pt]
\item The $15$ atoms span a $14$-dimensional subspace, so exact representations of $\Tmm{2}$ form the affine line $\beta(t)=((1-t)\mathbf 1_8,\ t\mu)$, $t\in\R$.
\item Along this line, $\sum_j\abs{\beta_j(t)}^p=8\abs{1-t}^p+E^*_p(7)\abs t^p$ has for $p<1$ two strict local minimizers, $t=0$ (schoolbook, cost $8$) and $t=1$ (minimal Strassen, cost $E_p^*(7)$, lower iff $L=2/p>L^*$), whereas the $\ell_1$ sum ($p=1$) is uniquely minimized at $t=0$.
\item Gradient flow on $\tfrac12\norm{\widehat T(w)-\Tmm{2}}_\F^2$ from $w_j(0)=\alpha$ converges as $\alpha\to0$ to schoolbook ($t=0$) at every depth $L\ge2$ (Table~\ref{tab:skel}), whereas deleting any one schoolbook atom leaves $14$ linearly independent atoms whose unique exact fit is minimal Strassen ($t=1$).
\end{enumerate}
\end{proposition}
\begin{proof}[Proof of (b) and deletion uniqueness]
Strict concavity of $8(1-t)^p+E_p^*(7)t^p$ on $(0,1)$ and monotonicity outside $[0,1]$ rule out other local minima, while $8\abs{1-t}^p+E_p^*(7)\abs t^p-8\ge E_p^*(7)\abs t^p-16p\abs t>0$ near $t=0$ (and analogously near $t=1$). Deletion uniqueness follows because the unique linear dependence $\sum_{r=1}^8 x^0_r-\sum_{j=1}^7\mu_j z_j=0$ has all $15$ coefficients non-zero.
\end{proof}

\begin{table}[H]
\centering
\caption{\textbf{Frozen-direction dictionary model under unregularized gradient flow.}}\label{tab:skel}
\vspace{3pt}
\small
\begin{tabular}{@{}cccc@{}}
\toprule
Depth $L$ & Initial amplitude $\alpha^L$ & Strassen fraction $t$ at convergence & After deleting one schoolbook atom \\
\midrule
3 & $2.7\times10^{-2}$ & $9.6\times10^{-2}$ & -- \\
3 & $1.0\times10^{-3}$ & $8.7\times10^{-3}$ & converges to $t=1$ \\
12 & $2.8\times10^{-1}$ & $2.8\times10^{-1}$ & -- \\
12 & $6.9\times10^{-2}$ & $1.1\times10^{-1}$ & converges to $t=1$ \\
\bottomrule
\end{tabular}
\end{table}

\subsection{Sixth-Order Instability of Partial Schoolbook Plateaus}
Let $\mathcal L_k(\theta)=\tfrac12\norm{\sum_{r=1}^k X_r-\Tmm{2}}_\F^2$ denote the unregularized $k$-unit fitting loss on $2\times2$ matrix multiplication.

\begin{proposition}[Partial schoolbook plateaus are sixth-order saddles]
\label{prop:plateau}
Let $n=2$ and $4\le k\le7$. Any $k$ of the eight schoolbook terms form a critical point $\theta_0$ of $\mathcal L_k$ with loss $(8-k)/2$ and positive semidefinite Hessian, and there exists an explicit polynomial curve $\theta(t)$ with $\theta(0)=\theta_0$ satisfying $\mathcal L_k(\theta(t))=(8-k)/2-c_6 t^6+O(t^8)$ with $c_6>0$.
\end{proposition}

\begin{proof}
Write each unit as $(A,B,C)\in(\R^{2\times2})^3$ and index schoolbook terms $(E_{ab},E_{bc},E_{ca})$ by $\omega=(a,b,c)\in\{0,1\}^3$. At any $k$-element subset $\Omega\subset\{0,1\}^3$, $\nabla\mathcal L_k(\theta_0)=0$ because the schoolbook product vectors are orthonormal. Index flips on $a,b,c$, cyclic shifts $(A,B,C)\mapsto(B,C,A)$, and transposition $(A,B,C)\mapsto(C^\T,B^\T,A^\T)$ act orthogonally on parameters while preserving $\mathcal L_k$, generating the $48$ symmetries of the cube $\{0,1\}^3$. Under this group, the \PlatSubsets\ subsets with $4\le k\le7$ partition into \PlatClasses\ equivalence classes ($6,3,3,1$ for $k=4,5,6,7$), so it suffices to check one representative $\Omega$ per class (Table~\ref{tab:plateaus}); orthogonal basis rotations $(PAQ^\T,QBR^\T,RCP^\T)$ extend the result to any $k$ terms of an unbranched product-basis decomposition $y(a_i,b_j,c_l)$.

Exact integer Gaussian elimination on the $12k\times 12k$ Hessian $H=\nabla^2\mathcal L_k(\theta_0)$ verifies $H\succeq 0$ of rank $7k$. Its $5k$-dimensional kernel is spanned by the $2k$ unit-rescaling directions together with one vector per $(\omega,x)\in\Omega\times\{a,b,c\}$: letting $\omega'$ denote $\omega$ with index $x$ flipped and $(F,G)$ the two factor slots carrying $x$ (namely $(A,C)$, $(A,B)$, $(B,C)$ for $x=a,b,c$), the kernel vector is the \emph{tilt} $\tau^x_\omega$ ($\delta F_\omega=F_{\omega'}$, $\delta G_\omega=G_{\omega'}$) if $\omega'\notin\Omega$, and the \emph{shear} $\varsigma^x_\omega$ ($\delta F_\omega=F_{\omega'}$, $\delta G_{\omega'}=-G_\omega$) if $\omega'\in\Omega$.

For each integer kernel vector $\kappa$ listed in Table~\ref{tab:plateaus}, let $b_2$ be the $t^2$-coefficient of $\nabla\mathcal L_k(\theta_0+t\kappa)$, solve $Hd_2=-b_2$, let $b_3$ be the $t^3$-coefficient of $\nabla\mathcal L_k(\theta_0+t\kappa+t^2d_2)$, solve $Hd_3=-b_3$, and set $\theta(t)=\theta_0+t\kappa+t^2d_2+t^3d_3$ (setting free kernel variables in elimination order to zero). Exact rational arithmetic (\texttt{checks/plateau\_curves.py}) confirms that both linear systems are consistent and $\mathcal L_k(\theta(t))=\tfrac12(8-k)-c_6t^6+O(t^8)$ with $c_6>0$ as tabulated in Table~\ref{tab:plateaus}.
\end{proof}

\begin{table}[H]
\centering
\caption{\textbf{Symmetry classes of partial schoolbook plateaus with $4\le k\le7$ terms (Proposition~\ref{prop:plateau}).} One representative subset $\Omega\subset\{0,1\}^3$ per cube-symmetry class, class size, starting kernel vector $\kappa$ (in tilts $\tau^x_\omega$ and shears $\varsigma^x_\omega$), exact sixth-order descent coefficient $c_6$, numerically maximized sextic ratio $c_\Omega=-\min_{\norm\kappa_2=1}F_6(\kappa)$, and ball-minimization ratio $D(\rho)/\rho^6$ at $\rho=0.025$.}
\label{tab:plateaus}
\vspace{3pt}
\small
\begin{tabular}{@{}cl r l c cc@{}}
\toprule
$k$ & terms $abc$ & subsets & $\kappa$ & $c_6$ & $c_\Omega$ & $D(\rho)/\rho^6$ \\
\midrule
4 & 000 001 010 011 & 6 & $\tau^{a}_{000}-\varsigma^{c}_{000}+\varsigma^{b}_{001}+\varsigma^{c}_{010}-\tau^{a}_{011}$ & $1$ & 0.00926 & 0.00926 \\
4 & 000 001 010 100 & 8 & $\varsigma^{a}_{000}+\varsigma^{b}_{000}-\varsigma^{c}_{001}+\tau^{a}_{010}-\tau^{b}_{100}$ & $\tfrac{1}{2}$ & 0.00425 & 0.00425 \\
4 & 000 001 010 101 & 24 & $\varsigma^{b}_{000}+\varsigma^{a}_{001}-\varsigma^{c}_{001}-\tau^{a}_{010}$ & $\tfrac{1}{2}$ & 0.00521 & 0.00520 \\
4 & 000 001 010 111 & 24 & $\varsigma^{b}_{000}-\tau^{a}_{001}-\varsigma^{c}_{001}+\tau^{a}_{010}+\tau^{c}_{111}$ & $\tfrac{3}{2}$ & 0.00461 & 0.00461 \\
4 & 000 001 110 111 & 6 & $\tau^{a}_{000}-\tau^{a}_{001}-\varsigma^{c}_{001}+\tau^{b}_{110}-\varsigma^{c}_{111}$ & $1$ & 0.00926 & 0.00926 \\
4 & 000 011 101 110 & 2 & \eqref{eq:tetra} with $(x,y,z)=(1,1,-2)$ & $224$ & 0.00309 & 0.00309 \\
\addlinespace[2pt]
5 & 000 001 010 011 100 & 24 & $\varsigma^{b}_{010}-\tau^{a}_{011}+\varsigma^{c}_{011}-\varsigma^{a}_{100}$ & $\tfrac{1}{2}$ & 0.00741 & 0.00741 \\
5 & 000 001 010 100 111 & 8 & $\varsigma^{a}_{000}-\varsigma^{c}_{000}-\tau^{b}_{001}+\tau^{b}_{100}-\tau^{c}_{111}$ & $\tfrac{3}{2}$ & 0.00547 & 0.00547 \\
5 & 000 001 010 101 110 & 24 & $\varsigma^{b}_{000}+\varsigma^{a}_{001}+\varsigma^{c}_{001}+\varsigma^{a}_{110}$ & $1$ & 0.00990 & 0.00990 \\
\addlinespace[2pt]
6 & 000 001 010 011 100 101 & 12 & $\varsigma^{c}_{010}-\varsigma^{b}_{011}+\varsigma^{a}_{101}+\varsigma^{c}_{101}$ & $1$ & 0.01033 & 0.01033 \\
6 & 000 001 010 011 100 111 & 12 & $\varsigma^{b}_{010}+\varsigma^{a}_{011}+\varsigma^{c}_{011}+\varsigma^{a}_{100}$ & $1$ & 0.00646 & 0.00646 \\
6 & 000 001 010 101 110 111 & 4 & $\varsigma^{b}_{000}+\varsigma^{a}_{001}-\varsigma^{c}_{001}+\varsigma^{b}_{111}$ & $1$ & 0.00430 & 0.00430 \\
\addlinespace[2pt]
7 & all but 111 & 8 & $\varsigma^{a}_{010}-\varsigma^{c}_{010}-\varsigma^{b}_{011}+\varsigma^{a}_{101}$ & $1$ & 0.00647 & 0.00647 \\
\bottomrule
\end{tabular}

\end{table}

\paragraph{Explicit $k=7$ curve, sextic order, and extension to $n\times n$.}
For the $7$-unit plateau omitting $111$, the proof produces the explicit rational curve
\begin{align*}
000&:\ \bigl(E_{00},\ E_{00}+t^2E_{11},\ E_{00}\bigr), & 100&:\ \bigl(E_{10},\ E_{00},\ E_{01}\bigr),\\
001&:\ \bigl(E_{00}-t^2E_{11},\ E_{01}+tE_{11},\ E_{10}-tE_{11}\bigr), & 101&:\ \bigl(E_{10}+tE_{00}-t^3E_{11},\ E_{01},\ E_{11}\bigr),\\
010&:\ \bigl(E_{01}+tE_{11},\ E_{10}-tE_{11},\ E_{00}-t^2E_{11}\bigr), & 110&:\ \bigl(E_{11},\ E_{10}-t^3E_{11},\ E_{01}-tE_{00}\bigr),\\
011&:\ \bigl(E_{01}-tE_{00}+2t^3E_{11},\ E_{11},\ E_{10}+tE_{00}\bigr),
\end{align*}
along which $\mathcal L_7(\theta(t))=\tfrac12-t^6+\tfrac{13}2t^8$ identically (minimum $\tfrac12-3.8\cdot10^{-4}$ at $t^2=\tfrac3{26}$; under $L_2$ weight decay $\gamma$, parameter norms grow by $8t^2+3t^4+6t^6$, creating a small $O(\gamma^{3/2})$ barrier crossed past $t\approx(8\gamma/3)^{1/4}$). More generally, reducing $\mathcal L_k(\theta_0+\kappa+\nu)-\mathcal L_k(\theta_0)$ over range perturbations $\nu\in\mathrm{im}(H)$ eliminates all terms of degree $2,\dots,5$ on random integer kernel vectors across all $16$ classes with $3\le k\le7$, leaving a leading sextic form $F_6(\kappa)$ whose sphere minimum matches $D(\rho)/\rho^6$ in Table~\ref{tab:plateaus}. On the $k=4$ tetrahedral class $\{000,011,101,110\}$,
\begin{equation}
\label{eq:tetra}
\kappa=x\sum_{\omega\in\Omega}\tau^a_\omega+y\bigl(\tau^b_{000}+\tau^b_{011}+\tau^c_{101}+\tau^c_{110}\bigr)+z\bigl(\tau^b_{101}+\tau^b_{110}+\tau^c_{000}+\tau^c_{011}\bigr),\qquad F_6(\kappa)=32\,x^2(y+z)^2(y^2+6yz+z^2),
\end{equation}
which satisfies $-F_6(\kappa)\le\norm\kappa_2^6/324$ by AM--GM on $x^2$, $\tfrac32(y+z)^2$, and $-\tfrac12(y^2+6yz+z^2)$ when $3-2\sqrt2<\abs{y/z}<3+2\sqrt2$ and $yz<0$, achieving $c_\Omega=\tfrac1{324}$ analytically. (Two of the three $k=3$ classes also descend at sixth order, whereas $\{000,001,110\}$ has $F_6\ge0$ and is numerically a local minimum; any $n\times n$ schoolbook subset containing $4$ to $7$ terms inside a $2\times2\times2$ index sub-cube inherits the same $c_6 t^6$ descent by perturbing only that sub-cube.)

\paragraph{Strict second-order saddles at the same plateau loss.}
Sixth-order descent alone is too flat to drive fast escapes, but the critical set of $\mathcal L_k$ at level $\tfrac12(8-k)$ is strictly larger than exact schoolbook subsets and contains strict second-order saddles connected continuously to exact plateaus. Specifically, for $S=\sum_{b,c\in\{0,1\}}E_{0b}\otimes E_{bc}\otimes E_{c0}$, \emph{every} $4$-unit rank-one decomposition of $S$ is a critical point of $\mathcal L_4$ at loss $2$, parameterized by $(A_i,B_i,C_i)=(e_0\beta_i^\T,\ V_i,\ w_ie_0^\T)$ where $\{\beta_i w_i^\T\}_{i=1}^4$ is a rank-one basis of $\R^{2\times2}$ with dual Frobenius basis $\{V_i\}_{i=1}^4$ (the residual $R=\Tmm{2}-S$ has zero first row in $A$ and zero first column in $C$, pairing to zero with every first-order variation). Along the smooth family passing through the exact plateau at $s=0$ via $u=e_0+se_1$,
\begin{gather*}
(\beta_i,w_i)_{i=1}^4=(u,u),\ (e_0,e_1),\ (e_1,e_0),\ (e_1,e_1),\\
V_1=E_{00},\qquad V_2=E_{01}-sE_{00},\qquad V_3=E_{10}-sE_{00},\qquad V_4=E_{11}-s^2E_{00},
\end{gather*}
perturbing $A_i\mapsto A_i+t\,e_1\alpha_i^\T$ and $C_i\mapsto C_i+t\,\zeta_ie_1^\T$ yields second derivative
\[
\mathcal Q_4=\Norm{\sum_{i=1}^4\alpha_i\otimes V_i\otimes w_i}_\F^2+\Norm{\sum_{i=1}^4\beta_i\otimes V_i\otimes\zeta_i}_\F^2-2\sum_{i=1}^4\alpha_i^\T V_i\zeta_i .
\]
Evaluating at $\alpha_1=(-2s^2(s^2-2)(s^2+1)^2,-2s(s^4+2s^2+2))^\T$, $\alpha_2=(2(s^2+1)^2(s^4+2),-4s^3)^\T$, $\alpha_3=(4s(s^2+1)^2,-2(s^4+4s^2+2))^\T$, $\alpha_4=(-4s^3(s^2+1)^2,-2s^4)^\T$ with $(\zeta_1,\zeta_2,\zeta_3,\zeta_4)=-(\alpha_1,\alpha_3,\alpha_2,\alpha_4)$ gives the exact polynomial identity (\texttt{checks/plateau\_not\_minimum.py})
\[
\mathcal Q_4=-8s^6(s^2+2)(s^8+2s^6+4s^4+8s^2+4)<0\qquad\text{for all }s\ne0.
\]
Hence every point $s\ne0$ on this level-$2$ critical curve is a strict saddle (least Hessian eigenvalue reaching $-0.17$ at $s=1$ and $-0.66$ at $s=2$, and persisting on larger plateaus of $5$ to $7$ units whenever a $4$-term face omits its opposite corner).

\subsection{Separation of Active-Unit and Idle-Unit Clocks}
\begin{proposition}[Two-clock separation on plateaus]
\label{prop:race}
Consider unregularized gradient flow on a width-$W$ network from a state of loss $\ell_0$ having $k$ active units in state $\theta_0$ and $W-k$ idle units each of combined factor Frobenius norm at most $r\le1$. \textup{(a)} No idle unit reaches norm $a>r$ before time $\sqrt{3/(2\ell_0)}\,(1/r-1/a)$. \textup{(b)} For every $t_1>0$ there exists $c_1=c_1(t_1,W,\theta_0)$ such that for all $t\le\min\{t_1,\sqrt{3/(8\ell_0)}/r\}$, the active units remain within Euclidean distance $c_1r^3$ of the isolated $k$-unit gradient flow of $\mathcal L_k$ started from $\theta_0$.
\end{proposition}

\begin{proof}
Write the fitted tensor as $P+Z$ (active sum $P$, idle sum $Z$) and residual $R=T-P-Z$, so $\norm{R(t)}_\F\le\sqrt{2\ell_0}$ for all $t\ge0$.

(a) For an idle unit $z=(A,B,C)$, $\tfrac12\tfrac{d}{dt}\norm z_\F^2=3\ip R{A\otimes B\otimes C}\le3\norm R_\F\norm A_\F\norm B_\F\norm C_\F\le\norm R_\F\norm z_\F^3/\sqrt3$ by AM--GM, whence $\tfrac{d}{dt}(1/\norm z_\F)\ge-\sqrt{2\ell_0/3}$. Integrating gives $\norm{z(t)}_\F\le r/(1-rt\sqrt{2\ell_0/3})$, so $\norm{z(t)}_\F<a$ for $t<\sqrt{3/(2\ell_0)}(1/r-1/a)$, and $\norm{z(t)}_\F\le2r$ for $t\le t_r\coloneqq\sqrt{3/(8\ell_0)}/r$. (Adding weight decay appends $-\tfrac{2\gamma}3\norm z_\F^2\le0$, preserving the bound; the constant is sharp up to $1-x^3$ on the $k=7$ plateau.)

(b) Comparing active units $u(t)$ in the full network against isolated $k$-unit flow $\tilde u(t)$ of $\mathcal L_k$ from $\theta_0$, $\dot u=-\nabla\mathcal L_k(u)+E$ where the cross-coupling $E$ satisfies $\norm E_2\le\norm Z_\F\norm u_2^2/\sqrt3$ and $\norm{Z(t)}_\F\le(W-k)(2r/\sqrt3)^3$ for $t\le t_r$. Both $u(t)$ and $\tilde u(t)$ remain inside the ball of radius $M=\norm{\theta_0}_2+\sqrt{t_1\max\{\ell_0,\mathcal L_k(\theta_0)\}}$ for $t\le t_1$; letting $\Lambda$ bound $\norm{\nabla^2\mathcal L_k}_{\mathrm{op}}$ on this ball, Gr\"onwall's inequality gives $\norm{u(t)-\tilde u(t)}_2\le c_1 r^3$ with $c_1=\frac{8(W-k)M^2(e^{\Lambda t_1}-1)}{9\Lambda}$.
\end{proof}

Two companion bounds show that $1/r$ is also the upper order of the idle-unit wait against a fixed residual when initially positively aligned, and quantify initial escape from an off-saddle arrival point of negative curvature $-\mu<0$:

\begin{lemma}[Two-sided clock of one unit against a fixed residual]
\label{lem:idleclock}
For a fixed residual $R$ and unit $z=(A,B,C)$ obeying $\dot z=\nabla\ip R{A\otimes B\otimes C}$, the normalized alignment $c(z)=\ip R{A\otimes B\otimes C}/\norm z_\F^3$ is non-decreasing. If $c(z(0))=c_0>0$ and $0<\norm{z(0)}_\F=r<a$, the hitting time $t_a$ of $\norm z_\F=a$ satisfies
\[
\frac{\sqrt3}{\norm R_{\mathrm{sp}}}\Bigl(\frac1r-\frac1a\Bigr)\;\le\;t_a\;\le\;\frac1{3c_0}\Bigl(\frac1r-\frac1a\Bigr).
\]
\end{lemma}
\begin{proof}
Degree-$3$ homogeneity of $\varphi(z)=\ip R{A\otimes B\otimes C}$ gives $\ip z{\nabla\varphi(z)}=3\varphi(z)$, $\tfrac{d}{dt}\norm z_\F=3c\norm z_\F^2$, and $\dot\varphi=\norm{\nabla\varphi}_\F^2\ge9\varphi^2/\norm z_\F^2$ by Cauchy--Schwarz, so $\dot c\ge0$. Thus $-3c\le-3c_0$ gives the upper bound via $\tfrac{d}{dt}(1/\norm z_\F)=-3c$, while $c\le\norm R_{\mathrm{sp}}/(3\sqrt3)$ gives the lower bound.
\end{proof}

\begin{lemma}[Local escape time under negative arrival curvature]
\label{lem:firstdescent}
Let $\Phi$ be smooth, $g=\nabla\Phi(\theta_0)$, and $v$ a unit eigenvector of $\nabla^2\Phi(\theta_0)$ with eigenvalue $-\mu<0$ and $g_v=\ip gv\ne0$. If $\norm{\nabla\Phi(\theta_0+x)-g-\nabla^2\Phi(\theta_0)x}_2\le\tfrac{m_3}2\norm x_2^2$ on $\norm x_2\le\rho$ where $\rho^2\le\abs{g_v}/m_3$, then gradient flow $\dot\theta=-\nabla\Phi(\theta)$ exits the $\rho$-ball around $\theta_0$ by time $t_\rho\le\mu^{-1}\log(1+2\mu\rho/\abs{g_v})$, decreasing $\Phi$ by at least $\rho^2/t_\rho$.
\end{lemma}
\begin{proof}
Choosing the sign of $v$ so $g_v<0$, $y(t)=\ip{v}{\theta(t)-\theta_0}$ satisfies $\dot y\ge\abs{g_v}+\mu y-\tfrac{m_3}2\rho^2\ge\tfrac12\abs{g_v}+\mu y$ while $\norm{\theta-\theta_0}_2\le\rho$, whence $\norm{\theta(t)-\theta_0}_2\ge y(t)\ge\tfrac{\abs{g_v}}{2\mu}(e^{\mu t}-1)$, yielding the bound on $t_\rho$ and $\Phi(\theta_0)-\Phi(\theta(t_\rho))=\int_0^{t_\rho}\norm{\dot\theta}_2^2\,dt\ge\rho^2/t_\rho$.
\end{proof}

\section{Training Protocols, Plateau Mechanism Measurements, and Multi-Target Sweeps}
\label{app:controls}
\label{sec:dynamics}

\subsection{Protocols and \texorpdfstring{$2\times2$}{2x2} Matrix-Multiplication Sweeps}
\label{app:protocol}
\paragraph{Model and training.}
We train the $3$-factor bilinear network \eqref{eq:cp_net} of width $W$ with entries of $u_r,v_r,w_r$ drawn i.i.d.\ from $\mathcal N(0,\sigma^2)$; we refer to $\sigma$ as the initialization \emph{scale}, calling $\sigma\le10^{-3}$ \emph{small} and $\sigma\ge0.05$ \emph{standard}. The objective is the population loss $\tfrac12\norm{\widehat T_\theta-T}_\F^2$ plus, where stated, $L_2$ weight decay $\tfrac\gamma3\norm\theta_2^2$. Unless noted otherwise, optimization uses full-batch gradient descent with step $\eta=0.05$ in double precision until the gradient norm falls below $10^{-8}$ (or $10^{-9}$) or a budget of $(2/\sigma+t_{\mathrm{post}}+c/\gamma)/0.05$ steps is reached ($t_{\mathrm{post}}\in[6{,}000,30{,}000]$, $c\in[3,60]$). Explicit $L$-factor units ($L\in\{6,12\}$) multiply each of the three vector factors of unit $r$ by one or three scalar gains under $L_2$ decay $\tfrac\gamma L\norm\theta_2^2$ on all parameters. Runs whose loss becomes non-finite are recorded as diverged.

\begin{figure}[H]
\centering
\includegraphics[width=0.72\textwidth]{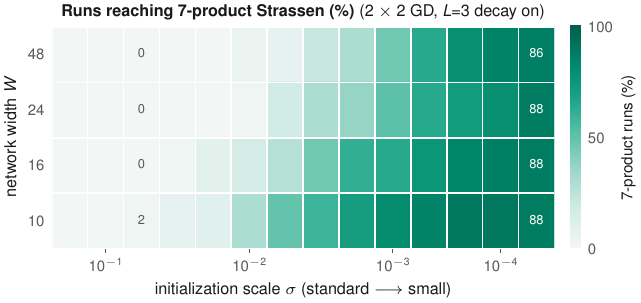}
\caption{\textbf{Small-initialization escape on $2\times2$ matrix multiplication across network width $W$ and initialization scale $\sigma$.} Share of plain gradient-descent runs under the primary protocol ($L=3$ weight decay active throughout, $\eta=0.05$, $64$ runs per cell; Table~\ref{tab:prim}) whose final iterate has seven active units (minimal Strassen, up to symmetry); nearly all remaining runs end at eight active units (a tight product-basis decomposition). Across all four widths, Strassen discovery rises from $0\%$--$2\%$ at standard scale ($\sigma\ge0.05$) to $86\%$--$88\%$ at $\sigma=5\cdot10^{-5}$ (\PrimPooled\ overall).}
\label{fig:overview}
\end{figure}

\paragraph{Primary protocol (weight decay on throughout, last iterate).}
Used for Figures~\ref{fig:overview} and~\ref{fig:robust}c and Tables~\ref{tab:prim}, \ref{tab:stepthr}, \ref{tab:adamprot}, \ref{tab:tasks}, and~\ref{tab:tasks_full}. Weight decay is active from step~$0$, with $\gamma=10^{-3}$ for $\sigma\ge2\cdot10^{-3}$, $\gamma=10^{-4}$ for $5\cdot10^{-4}\le\sigma<2\cdot10^{-3}$, and $\gamma=10^{-5}$ for $\sigma<5\cdot10^{-4}$ (larger $\gamma$ at tiny $\sigma$ collapses trajectories into the local minimum at the origin; \citealp{haeffele2015global}). \GammaCheck\ A run \emph{ends at $k$ products} if (o) its final fitting loss is below $10^{-4}$, (i) exactly $k$ units have amplitude above $10^{-2}$ at the final iterate, (ii) minimizing $H_3$ ($\gamma=10^{-3}$) from the final iterate via \texttt{L-BFGS} \citep{liu1989limited} leaves the same $k$ units active, and (iii) trust-region least-squares refinement of those $k$ units reduces the maximum entrywise residual below $10^{-9}$ (typically $10^{-15}$). Runs failing any check count as reaching no exact algorithm. Step~(ii) certifies basin membership while preserving $k$: \PrimEightOffApp\ (on $D_4$ at $\eta=0.05$, step~(ii) moves $12$-unit edge-of-stability states adjacent to the $11$-product scheme into the tight $12$-product scheme; Section~\ref{app:targets}).

\paragraph{Unregularized sweeps (basin reading).}
Used for Figure~\ref{fig:robust}a,b, Tables~\ref{tab:phase}, \ref{tab:variants}, \ref{tab:step}, \ref{tab:smallstep}, and~\ref{tab:fixed}, the per-target tables in Section~\ref{app:targets}, and Section~\ref{app:ladderstats} unless weight decay is stated (Figure~\ref{fig:targets} and the ``Best'' columns of Tables~\ref{tab:tasks} and~\ref{tab:tasks_full} read the raw final iterate directly). Without weight decay, exact fits at larger $\sigma$ retain redundant units, so each converged run (loss $<10^{-4}$) is assigned to the local minimum of $H_3$ reached by \texttt{L-BFGS} in step~(ii), certified to residual $<10^{-9}$ by step~(iii). Requiring condition~(o) before refinement prevents unconverged runs (such as $W=7$ runs stalled at loss $\tfrac12$) from being turned into exact decompositions by post-hoc polishing. On $2\times2$ at small $\sigma$, raw-iterate and basin readings coincide: among runs counted at $7$ products in Table~\ref{tab:phase}, \ProtoRawSeven\ already have seven active units above $10^{-2}$ at the raw final iterate, and after refinement all runs with $W\ge8$ match the minimal-Strassen amplitude sum $12.066$ within \ProtoBalDev. At standard scale ($\sigma\ge0.05$) without weight decay, raw end points use $22$--$24$ redundant units at $W=24$ ($\sum_r\lambda_r$ median \StdSumLam\ at $\sigma=0.05$, \StdSumLamAll) and relax under $H_3$ into $8$-product tight decompositions (Lemma~\ref{lem:tightset}).

\paragraph{Compute.}
All CPU training and plateau experiments totaled approximately \ComputeHours\ core-hours. Code, run logs, figure-generation scripts, and stored factor matrices are available at \url{\RepoURL}.

\begin{table}[H]
\centering
\caption{\textbf{Primary protocol on $2\times2$ matrix multiplication} (data of Figure~\ref{fig:overview}, \PrimRuns\ runs total). Runs ending at $7$ products\,/\,at $8$ products\,/\,other, out of $64$ (``$0/64$'' denotes $0$ at $7$ and $64$ at $8$); the second header row lists weight decay $\gamma$ at each scale $\sigma$. At standard scale: \PrimStd; at $\sigma=5\cdot10^{-5}$: \PrimSmall.}
\label{tab:prim}
\vspace{3pt}
\resizebox{\textwidth}{!}{%
\begin{tabular}{@{}rcccccccccccccc@{}}
\toprule
$W\backslash\sigma$ & $2\cdot10^{-1}$ & $10^{-1}$ & $5\cdot10^{-2}$ & $3\cdot10^{-2}$ & $2\cdot10^{-2}$ & $10^{-2}$ & $5\cdot10^{-3}$ & $3\cdot10^{-3}$ & $2\cdot10^{-3}$ & $10^{-3}$ & $5\cdot10^{-4}$ & $2\cdot10^{-4}$ & $10^{-4}$ & $5\cdot10^{-5}$ \\
$\gamma$ & $10^{-3}$ & $10^{-3}$ & $10^{-3}$ & $10^{-3}$ & $10^{-3}$ & $10^{-3}$ & $10^{-3}$ & $10^{-3}$ & $10^{-3}$ & $10^{-4}$ & $10^{-4}$ & $10^{-5}$ & $10^{-5}$ & $10^{-5}$ \\
\midrule
10 & 0/64 & 0/64 & 1/63 & 4/60 & 6/58 & 19/45 & 31/33 & 37/27 & 45/19 & 51/13 & 54/10 & 57/7 & 57/7 & 56/8 \\
16 & 0/64 & 0/64 & 0/64 & 1/63 & 5/59 & 10/54 & 17/47 & 29/35 & 39/25 & 41/23 & 48/16 & 53/11 & 55/9 & 56/8 \\
24 & 0/64 & 0/64 & 0/64 & 0/64 & 0/64 & 1/63 & 11/53 & 19/45 & 23/41 & 32/32 & 41/23 & 46/18 & 50/14 & 56/8 \\
48 & 0/64 & 0/64 & 0/64 & 0/64 & 0/64 & 2/62 & 4/60 & 13/51 & 19/45 & 29/34/1 & 41/23 & 50/14 & 54/10 & 55/9 \\
\bottomrule
\end{tabular}

}
\end{table}

\begin{table}[H]
\centering
\caption{\textbf{Unregularized sweep on $2\times2$ matrix multiplication} (\PDruns\ runs): runs whose end point lies in the basin of a $7$-product decomposition\,/\,total runs (saturating near \PDsat\ below $\sigma=3\cdot10^{-5}$). For $W=7$, gradient descent reaches rank $7$ in \WsevenBig\ runs at $\sigma\ge10^{-3}$ versus \WsevenSmall\ at $\sigma\le3\cdot10^{-5}$, where trajectories often stall on $7$-unit schoolbook plateaus at loss $\tfrac12$.}
\label{tab:phase}
\vspace{3pt}
\resizebox{\textwidth}{!}{%
\begin{tabular}{@{}rccccccccccccccc@{}}
\toprule
$W\backslash\sigma$ & $2\cdot10^{-1}$ & $10^{-1}$ & $5\cdot10^{-2}$ & $3\cdot10^{-2}$ & $2\cdot10^{-2}$ & $10^{-2}$ & $5\cdot10^{-3}$ & $3\cdot10^{-3}$ & $2\cdot10^{-3}$ & $10^{-3}$ & $5\cdot10^{-4}$ & $2\cdot10^{-4}$ & $10^{-4}$ & $3\cdot10^{-5}$ & $10^{-5}$ \\
\midrule
7 & 126/128 & 126/128 & 125/128 & 127/128 & 127/128 & 125/128 & 124/128 & 121/128 & 120/128 & 123/128 & 115/128 & 105/128 & 91/128 & 37/64 & 36/64 \\
8 & 1/128 & 11/128 & 26/128 & 43/128 & 59/128 & 79/128 & 90/128 & 98/128 & 104/128 & 111/128 & 115/128 & 116/128 & 114/128 & 52/64 & 52/64 \\
9 & 0/128 & 0/128 & 12/128 & 21/128 & 30/128 & 55/128 & 81/128 & 88/128 & 92/128 & 97/128 & 104/128 & 109/128 & 108/128 & 51/64 & 56/64 \\
10 & 0/128 & 0/128 & 1/128 & 10/128 & 16/128 & 40/128 & 60/128 & 75/128 & 84/128 & 101/128 & 108/128 & 115/128 & 117/128 & 59/64 & 58/64 \\
12 & 0/128 & 0/128 & 0/128 & 4/128 & 9/128 & 29/128 & 47/128 & 64/128 & 67/128 & 84/128 & 104/128 & 109/128 & 112/128 & 61/64 & 59/64 \\
16 & 0/128 & 0/128 & 0/128 & 2/128 & 8/128 & 21/128 & 38/128 & 59/128 & 69/128 & 80/128 & 92/128 & 106/128 & 111/128 & 59/64 & 61/64 \\
24 & 0/128 & 0/128 & 0/128 & 0/128 & 1/128 & 3/128 & 27/128 & 42/128 & 49/128 & 61/128 & 80/128 & 95/128 & 102/128 & 57/64 & 57/64 \\
32 & 0/128 & 0/128 & 0/128 & 0/128 & 0/128 & 2/128 & 12/128 & 27/128 & 46/128 & 67/128 & 84/128 & 98/128 & 104/128 & 59/64 & 59/64 \\
48 & 0/128 & 0/128 & 0/128 & 0/128 & 0/128 & 2/128 & 7/128 & 25/128 & 35/128 & 53/128 & 77/128 & 93/128 & 102/128 & 57/64 & -- \\
64 & 0/128 & 0/128 & 0/128 & 0/128 & 0/128 & 0/128 & 5/128 & 15/128 & 27/128 & 43/128 & 68/128 & 94/128 & 100/128 & 51/64 & -- \\
96 & 0/128 & 0/128 & 0/128 & 0/128 & 0/128 & 0/128 & 1/128 & 8/128 & 27/128 & 45/128 & 63/128 & 86/128 & 103/128 & -- & -- \\
128 & 0/128 & 0/128 & 0/128 & 0/128 & 0/128 & 0/128 & 3/128 & 11/128 & 14/128 & 40/128 & 57/128 & 76/128 & 95/128 & -- & -- \\
\bottomrule
\end{tabular}

}
\end{table}

Table~\ref{tab:variants} compares step size $\eta=0.0125$, continuous gradient flow (integrated via LSODA at relative tolerance $10^{-9}$ from identical initial weights, agreeing with $\eta=0.05$ in \GFagree\ runs as against \LRagree\ for $\eta=0.0125$), minibatch SGD, and finite sample sets. \GFdiffer\ \FiniteStats

Tables~\ref{tab:step}--\ref{tab:sharp} verify the sharpness stability threshold $\eta<2/\lambda_{\max}$. \StepThr\ \StepStats

Tables~\ref{tab:adam}--\ref{tab:library} compare normalized optimizers and library-default fan-in initializations. \AdamProtApp\ Under \texttt{Adam}, all units grow simultaneously without sequential plateaus: \EmergeStats. Table~\ref{tab:adam} reports earlier annealed-penalty sweeps. \AdamOld\ \AdamCtlApp

\begin{table}[H]
\centering
\caption{\textbf{Protocol variants on $2\times2$ matrix multiplication:} runs ending in the $7$-product basin\,/\,runs across smaller step $\eta=0.0125$, continuous gradient flow, constant weight decay, minibatch SGD ($\eta=0.01$, fresh Gaussian inputs per step), and fixed finite training sets.}
\label{tab:variants}
\vspace{3pt}
\resizebox{\textwidth}{!}{%
\begin{tabular}{@{}llccccccc@{}}
\toprule
$W$ & variant & $\sigma=5\cdot10^{-2}$ & $\sigma=2\cdot10^{-2}$ & $\sigma=10^{-2}$ & $\sigma=5\cdot10^{-3}$ & $\sigma=2\cdot10^{-3}$ & $\sigma=10^{-3}$ & $\sigma=2\cdot10^{-4}$ \\
\midrule
10 & GD, step $0.05$ & 1/128 & 16/128 & 40/128 & 60/128 & 84/128 & 101/128 & 115/128 \\
10 & GD, step $0.0125$ & 1/64 & 6/64 & 18/64 & 28/64 & 40/64 & 51/64 & 52/64 \\
10 & gradient flow (LSODA) & 1/32 & 4/32 & 12/32 & 18/32 & 24/32 & 27/32 & 24/32 \\
10 & GD + weight decay $10^{-4}$ & 1/64 & 6/64 & 19/64 & 28/64 & 41/64 & 51/64 & -- \\
10 & GD + weight decay $10^{-3}$ & 1/64 & 6/64 & 19/64 & 31/64 & 45/64 & -- & -- \\
10 & SGD, batch 4 & 3/64 & 5/64 & 21/64 & 30/64 & 47/64 & 58/64 & 64/64 \\
10 & SGD, batch 32 & 1/64 & 8/64 & 19/64 & 33/64 & 47/64 & 50/64 & 63/64 \\
10 & GD on $64$ training pairs & 3/64 & -- & -- & 50/64 & -- & 57/64 & 47/64 \\
10 & GD on $256$ training pairs & 2/64 & -- & -- & 48/64 & -- & 61/64 & -- \\
\midrule
24 & GD, step $0.05$ & 0/128 & 1/128 & 3/128 & 27/128 & 49/128 & 61/128 & 95/128 \\
24 & GD, step $0.0125$ & 0/64 & 0/64 & 1/64 & 10/64 & 21/64 & 28/64 & 45/64 \\
24 & gradient flow (LSODA) & 0/32 & 0/32 & 1/32 & 5/32 & 12/32 & 15/32 & 23/32 \\
24 & GD + weight decay $10^{-4}$ & 0/64 & 0/64 & 1/64 & 10/64 & 21/64 & 32/64 & -- \\
24 & GD + weight decay $10^{-3}$ & 0/64 & 0/64 & 1/64 & 11/64 & 23/64 & -- & -- \\
24 & SGD, batch 4 & 0/64 & 0/64 & 1/64 & 6/64 & 28/64 & 42/64 & 61/64 \\
24 & SGD, batch 32 & 0/64 & 1/64 & 1/64 & 13/64 & 22/64 & 32/64 & 56/64 \\
24 & GD on $64$ training pairs & 0/64 & -- & -- & 34/64 & -- & 60/64 & 62/64 \\
24 & GD on $256$ training pairs & 0/64 & -- & -- & 28/64 & -- & 58/64 & -- \\
\bottomrule
\end{tabular}

}
\end{table}

\begin{table}[H]
\centering
\caption{\textbf{Step-size sweep on $2\times2$ without weight decay.} Runs ending in the $7$-product basin\,/\,tight $8$-product basin\,/\,diverged\,/\,other ($64$ runs per cell; $128$ at $\eta=0.05$).}
\label{tab:step}
\vspace{3pt}
\small
\begin{tabular}{@{}rrccc@{}}
\toprule
$W$ & step & $\sigma=5\cdot10^{-2}$ & $\sigma=5\cdot10^{-3}$ & $\sigma=5\cdot10^{-4}$ \\
\midrule
10 & 0.0125 & 1\,/\,63\,/\,0\,/\,0 & 28\,/\,36\,/\,0\,/\,0 & -- \\
10 & 0.05 & 1\,/\,127\,/\,0\,/\,0 & 60\,/\,68\,/\,0\,/\,0 & 108\,/\,20\,/\,0\,/\,0 \\
10 & 0.1 & 1\,/\,63\,/\,0\,/\,0 & 29\,/\,35\,/\,0\,/\,0 & 54\,/\,10\,/\,0\,/\,0 \\
10 & 0.2 & 0\,/\,64\,/\,0\,/\,0 & 0\,/\,56\,/\,8\,/\,0 & 0\,/\,22\,/\,42\,/\,0 \\
10 & 0.4 & 0\,/\,63\,/\,1\,/\,0 & 0\,/\,35\,/\,29\,/\,0 & 0\,/\,11\,/\,53\,/\,0 \\
\midrule
24 & 0.0125 & 0\,/\,64\,/\,0\,/\,0 & 10\,/\,54\,/\,0\,/\,0 & -- \\
24 & 0.05 & 0\,/\,128\,/\,0\,/\,0 & 27\,/\,101\,/\,0\,/\,0 & 80\,/\,48\,/\,0\,/\,0 \\
24 & 0.1 & 0\,/\,64\,/\,0\,/\,0 & 10\,/\,54\,/\,0\,/\,0 & 40\,/\,24\,/\,0\,/\,0 \\
24 & 0.2 & 0\,/\,64\,/\,0\,/\,0 & 0\,/\,64\,/\,0\,/\,0 & 0\,/\,45\,/\,19\,/\,0 \\
24 & 0.4 & 0\,/\,64\,/\,0\,/\,0 & 0\,/\,52\,/\,12\,/\,0 & 0\,/\,25\,/\,39\,/\,0 \\
\bottomrule
\end{tabular}

\end{table}

\begin{table}[H]
\centering
\caption{\textbf{Step sizes straddling the minimal-Strassen stability threshold $2/\lambda_{\max}=0.120$, weight decay on} ($\gamma=10^{-3}$; $W\in\{10,24\}$, $\sigma\in\{5\cdot10^{-3},2\cdot10^{-3}\}$, $64$ runs per cell, pooled).}
\label{tab:stepthr}
\vspace{3pt}
\small
\begin{tabular}{@{}rrrrrrrrrrr@{}}
\toprule
step & $0.05$ & $0.1$ & $0.11$ & $0.115$ & $0.118$ & $0.122$ & $0.125$ & $0.13$ & $0.15$ & $0.2$ \\
\midrule
runs & 256 & 256 & 256 & 256 & 256 & 256 & 256 & 256 & 256 & 256 \\
end at $7$ products & 110 & 110 & 109 & 109 & 109 & 0 & 0 & 0 & 0 & 0 \\
end at $8$ products & 146 & 146 & 147 & 147 & 147 & 147 & 148 & 181 & 224 & 211 \\
diverge & 0 & 0 & 0 & 0 & 0 & 0 & 0 & 0 & 0 & 34 \\
$7$ units, not converged & 0 & 0 & 0 & 0 & 0 & 109 & 93 & 73 & 32 & 10 \\
other & 0 & 0 & 0 & 0 & 0 & 0 & 15 & 2 & 0 & 1 \\
\bottomrule
\end{tabular}

\end{table}

\begin{table}[H]
\centering
\caption{\textbf{Largest fitting-loss Hessian eigenvalue $\lambda_{\max}$ at exact balanced decompositions.} Includes all targets of Table~\ref{tab:tasks} plus complex multiplication $\C$, Karatsuba $2\times2\times3$ polynomial multiplication, and length-$3$ cyclic convolution $\mathrm{Conv}_3$.}
\label{tab:sharp}
\vspace{3pt}
\small
\begin{tabular}{@{}lrrr@{}}
\toprule
Algorithm & products & $\lambda_{\max}$ & stable for step below \\
\midrule
tight $n^3$-term algorithm of $\Tmm n$ (Proposition~\ref{prop:sharp}) & $n^3$ & $3$ & $0.667$ \\
minimal Strassen & 7 & 16.65 & 0.120 \\
\midrule
$3\times3$ & 23 & 26.25 & 0.076 \\
$\langle2,2,3\rangle$ & 11 & 16.65 & 0.120 \\
$\langle2,2,4\rangle$ & 14 & 16.65 & 0.120 \\
$\langle2,2,5\rangle$ & 18 & 16.65 & 0.120 \\
$\langle2,3,3\rangle$ & 15 & 21.89 & 0.091 \\
$\langle2,3,4\rangle$ & 20 & 27.48 & 0.073 \\
$\langle2,4,4\rangle$ & 26 & 45.23 & 0.044 \\
$\langle3,3,4\rangle$ & 30 & 22.70 & 0.088 \\
group $D_4$ & 11 & 41.97 & 0.048 \\
octonions & 25 & 45.09 & 0.044 \\
CG $(1,1\to1)$ & 5 & 6.05 & 0.330 \\
CG $(1,2\to2)$ & 8 & 2.73 & 0.733 \\
CG $(1,2\to3)$ & 9 & 7.52 & 0.266 \\
CG $(2,2\to2)$ & 10 & 10.57 & 0.189 \\
CG $(2,2\to3)$ & 12 & 9.95 & 0.201 \\
CG $(2,2\to4)$ & 12 & 18.54 & 0.108 \\
group $Q_8$ & 12 & 18.00 & 0.111 \\
quaternions & 8 & 11.34 & 0.176 \\
CG $(1,1\to2)$ & 6 & 3.67 & 0.546 \\
complex & 3 & 5.50 & 0.363 \\
Karatsuba & 3 & 4.91 & 0.407 \\
$\mathrm{Conv}_3$ & 4 & 7.21 & 0.277 \\
\bottomrule
\end{tabular}

\end{table}

\begin{table}[H]
\centering
\caption{\textbf{Normalized optimizers under annealed amplitude penalty.} Final product counts (products:runs; x: unconverged) under \texttt{Adam} ($\eta=3\cdot10^{-3}$, $\beta=(0.9,0.999)$, $15{,}000$ steps, smoothed penalty $\gamma\sum_r(\lambda_r^2+10^{-12})^{1/L}$ annealed geometrically from $5\cdot10^{-3}$ to $10^{-5}$) and unregularized $2\times2$ controls ($40{,}000$ steps; sign descent at $\eta=10^{-3}$). Target headers list $(K,R^*)$.}
\label{tab:adam}
\vspace{3pt}
\resizebox{\textwidth}{!}{%
\begin{tabular}{@{}lllccc@{}}
\toprule
Target & $W$ & method & $\sigma=0.05$ & $\sigma=10^{-3}$ & $\sigma=10^{-4}$ \\
\midrule
$2\times2$ & 24 & sign descent, no penalty & 8:18 x:46 & 8:14 x:50 & 8:21 x:43 \\
$2\times2$ & 24 & RMSprop, no penalty &  x:64 &  x:64 &  x:64 \\
$2\times2$ & 24 & \texttt{Adam}, $\epsilon=10^{-8}$, no penalty & 8:64 & 8:64 & 8:64 \\
$2\times2$ & 24 & \texttt{Adam}, $\epsilon=10^{-2}$, no penalty & 8:64 & 7:5 8:59 & 7:34 8:26 x:4 \\
\midrule
$3\times3$ (27, 23) & 54 & \texttt{Adam}, penalty exponent $2/3$ & 27:32 & 27:32 & -- \\
$3\times3$ (27, 23) & 54 & \texttt{Adam}, penalty exponent $2/12$ & 27:32 & 26:1 27:31 & -- \\
$\langle2,2,3\rangle$ (12, 11) & 24 & \texttt{Adam}, penalty exponent $2/3$ & 12:32 & 12:32 & -- \\
$\langle2,2,3\rangle$ (12, 11) & 24 & \texttt{Adam}, penalty exponent $2/12$ & 12:32 & 12:32 & -- \\
$\langle2,2,4\rangle$ (16, 14) & 32 & \texttt{Adam}, penalty exponent $2/3$ & 16:32 & 16:32 & -- \\
$\langle2,2,4\rangle$ (16, 14) & 32 & \texttt{Adam}, penalty exponent $2/12$ & 16:32 & 16:32 & -- \\
$\langle2,3,3\rangle$ (18, 15) & 36 & \texttt{Adam}, penalty exponent $2/3$ & 18:32 & 18:32 & -- \\
$\langle2,3,3\rangle$ (18, 15) & 36 & \texttt{Adam}, penalty exponent $2/12$ & 18:32 & 18:32 & -- \\
$\langle2,3,4\rangle$ (24, 20) & 48 & \texttt{Adam}, penalty exponent $2/3$ & 24:32 & 24:31 x:1 & -- \\
$\langle2,3,4\rangle$ (24, 20) & 48 & \texttt{Adam}, penalty exponent $2/12$ & 24:32 & 24:31 x:1 & -- \\
group $D_4$ (12, 11) & 24 & \texttt{Adam}, penalty exponent $2/3$ & 12:32 & 12:32 & -- \\
group $D_4$ (12, 11) & 24 & \texttt{Adam}, penalty exponent $2/12$ & 12:32 & 11:3 12:27 x:2 & -- \\
octonions (32, 25) & 64 & \texttt{Adam}, penalty exponent $2/3$ & 29:13 30:19 & 29:15 30:17 & -- \\
octonions (32, 25) & 64 & \texttt{Adam}, penalty exponent $2/12$ & 29:15 30:17 & 29:12 30:19 x:1 & -- \\
CG $(1,1\to1)$ (6, 5) & 12 & \texttt{Adam}, penalty exponent $2/3$ & 6:32 & 6:32 & -- \\
CG $(1,1\to1)$ (6, 5) & 12 & \texttt{Adam}, penalty exponent $2/12$ & 5:10 6:22 & 6:32 & -- \\
CG $(1,2\to2)$ (9, 8) & 18 & \texttt{Adam}, penalty exponent $2/3$ & 8:13 9:19 & 8:7 9:25 & -- \\
CG $(1,2\to2)$ (9, 8) & 18 & \texttt{Adam}, penalty exponent $2/12$ & 8:25 9:7 & 8:5 9:27 & -- \\
CG $(1,2\to3)$ (11, 9) & 22 & \texttt{Adam}, penalty exponent $2/3$ & 10:1 11:31 & 11:32 & -- \\
CG $(1,2\to3)$ (11, 9) & 22 & \texttt{Adam}, penalty exponent $2/12$ & 9:1 10:1 11:30 & 9:4 10:3 11:25 & -- \\
CG $(2,2\to2)$ (11, 10) & 22 & \texttt{Adam}, penalty exponent $2/3$ & 11:32 & 11:32 & -- \\
CG $(2,2\to2)$ (11, 10) & 22 & \texttt{Adam}, penalty exponent $2/12$ & 10:3 11:28 x:1 & 11:31 x:1 & -- \\
CG $(2,2\to3)$ (14, 12) & 28 & \texttt{Adam}, penalty exponent $2/3$ & 14:32 & 14:32 & -- \\
CG $(2,2\to3)$ (14, 12) & 28 & \texttt{Adam}, penalty exponent $2/12$ & 14:32 & 14:32 & -- \\
CG $(2,2\to4)$ (16, 12) & 32 & \texttt{Adam}, penalty exponent $2/3$ & 14:1 15:3 16:28 & 15:13 16:19 & -- \\
CG $(2,2\to4)$ (16, 12) & 32 & \texttt{Adam}, penalty exponent $2/12$ & 14:7 15:11 16:14 & 14:1 15:9 16:20 x:2 & -- \\
group $Q_8$ (12, 12) & 24 & \texttt{Adam}, penalty exponent $2/3$ & 12:32 & 12:30 x:2 & -- \\
group $Q_8$ (12, 12) & 24 & \texttt{Adam}, penalty exponent $2/12$ & 12:30 x:2 & 12:12 x:20 & -- \\
quaternions (8, 8) & 16 & \texttt{Adam}, penalty exponent $2/3$ & 8:32 & 8:32 & -- \\
quaternions (8, 8) & 16 & \texttt{Adam}, penalty exponent $2/12$ & 8:32 & 8:32 & -- \\
CG $(1,1\to2)$ (6, 6) & 12 & \texttt{Adam}, penalty exponent $2/3$ & 6:32 & 6:32 & -- \\
CG $(1,1\to2)$ (6, 6) & 12 & \texttt{Adam}, penalty exponent $2/12$ & 6:30 x:2 & 6:32 & -- \\
\bottomrule
\end{tabular}

}
\end{table}

\begin{table}[H]
\centering
\caption{\textbf{Normalized optimizers under the primary constant-decay protocol on $2\times2$ matrix multiplication.} Constant step for the first half of training followed by linear decay to zero (\texttt{Adam} and \texttt{RMSprop}: $\eta=3\cdot10^{-3}$; sign descent: $\eta=10^{-3}$; $10^5$, $1.5\cdot10^5$, and $6\cdot10^5$ steps for $\gamma=10^{-3},10^{-4},10^{-5}$). Cells report runs at $7$ products\,/\,at $8$\,/\,other, out of $64$.}
\label{tab:adamprot}
\vspace{3pt}
\small
\begin{tabular}{@{}lrccccc@{}}
\toprule
method & $W$ & $\sigma=5\cdot10^{-2}$ & $\sigma=5\cdot10^{-3}$ & $\sigma=10^{-3}$ & $\sigma=5\cdot10^{-4}$ & $\sigma=10^{-4}$ \\
\multicolumn{2}{@{}r}{decay $\gamma$:} & $10^{-3}$ & $10^{-3}$ & $10^{-4}$ & $10^{-4}$ & $10^{-5}$ \\
\midrule
\texttt{Adam} & 10 & 0\,/\,64\,/\,0 & 0\,/\,64\,/\,0 & 0\,/\,64\,/\,0 & 0\,/\,64\,/\,0 & 0\,/\,64\,/\,0 \\
\texttt{Adam} & 24 & 0\,/\,64\,/\,0 & 0\,/\,64\,/\,0 & 0\,/\,64\,/\,0 & 0\,/\,64\,/\,0 & 0\,/\,64\,/\,0 \\
\midrule
\texttt{Adam}, $\epsilon=10^{-2}$ & 10 & 0\,/\,64\,/\,0 & 2\,/\,62\,/\,0 & 20\,/\,44\,/\,0 & 29\,/\,35\,/\,0 & 45\,/\,15\,/\,4 \\
\texttt{Adam}, $\epsilon=10^{-2}$ & 24 & 0\,/\,64\,/\,0 & 0\,/\,64\,/\,0 & 5\,/\,54\,/\,5 & 14\,/\,50\,/\,0 & 37\,/\,25\,/\,2 \\
\midrule
RMSprop & 10 & 0\,/\,64\,/\,0 & 0\,/\,64\,/\,0 & 0\,/\,63\,/\,1 & 0\,/\,63\,/\,1 & 0\,/\,64\,/\,0 \\
RMSprop & 24 & 0\,/\,64\,/\,0 & 0\,/\,64\,/\,0 & 0\,/\,60\,/\,4 & 0\,/\,63\,/\,1 & 0\,/\,64\,/\,0 \\
\midrule
sign descent & 10 & 0\,/\,3\,/\,61 & 0\,/\,1\,/\,63 & 0\,/\,0\,/\,64 & 0\,/\,0\,/\,64 & 0\,/\,0\,/\,64 \\
sign descent & 24 & 0\,/\,0\,/\,64 & 0\,/\,0\,/\,64 & 0\,/\,0\,/\,64 & 0\,/\,0\,/\,64 & 0\,/\,0\,/\,64 \\
\bottomrule
\end{tabular}

\end{table}

\begin{table}[H]
\centering
\caption{\textbf{Library-default fan-in initialization} (entries uniform in $\pm1/\sqrt{\text{fan-in}}$, plain gradient descent, $\eta=0.05$): basin product counts as products:runs.}
\label{tab:library}
\vspace{3pt}
\small
\LibraryTable
\end{table}

\subsection{Explicit \texorpdfstring{$L$}{L}-Factor Units and Local-Minimum Basins}
\label{app:depthunits}
Tables~\ref{tab:depth} and~\ref{tab:depth_other} evaluate plain gradient descent on explicit $L$-factor units ($L\in\{6,12\}$, appending scalar gains per unit under uniform $L_2$ weight decay). When all $L$ factors start at a common scale $\tau$, \DepthShort\ ($W=24$). \DepthOther. \DepthNote

\begin{table}[H]
\centering
\caption{\textbf{Explicit $L$-factor units on $2\times2$ matrix multiplication:} runs ending at $7$ products\,/\,runs (gradient descent, $\eta=0.02$, weight decay $\gamma=10^{-5}$ top or $10^{-4}$ bottom). $^\ddagger$More than $10\%$ of runs remained unconverged at the step budget.}
\label{tab:depth}
\vspace{3pt}
\small
\begin{tabular}{@{}llrcccccc@{}}
\toprule
\multicolumn{9}{@{}l}{$L=6$, all $L$ factors of a unit start at scale $\tau$} \\
 & & $W$ & $\tau=0.5$ & $\tau=0.3$ & $\tau=0.2$ & $\tau=0.14$ & $\tau=0.1$ &  \\
 & & 10 & 12/64 & 48/64 & 59/64 & 64/64 & 63/64 &  \\
 & & 24 & 0/64 & 19/64 & 42/64 & 61/64 & 64/64 &  \\
\midrule
\multicolumn{9}{@{}l}{$L=12$, all $L$ factors of a unit start at scale $\tau$} \\
 & & $W$ & $\tau=0.7$ & $\tau=0.55$ & $\tau=0.45$ & $\tau=0.38$ & $\tau=0.32$ &  \\
 & & 10 & 33/64 & 62/64 & 64/64 & 56/64$^\ddagger$ & 6/64$^\ddagger$ &  \\
 & & 24 & 0/64 & 45/64 & 61/64 & 64/64 & 44/64$^\ddagger$ &  \\
\midrule
\multicolumn{9}{@{}l}{$L=6$, extra factors start at $1$, vectors at scale $\sigma$} \\
 & & $W$ & $\sigma=0.05$ & $\sigma=0.02$ & $\sigma=0.01$ & $\sigma=0.005$ & $\sigma=0.002$ & $\sigma=0.001$ \\
 & & 10 & 6/64 & 25/64 & 31/64 & 41/64 & 52/64 & 54/64 \\
 & & 24 & 0/64 & 2/64 & 8/64 & 19/64 & 31/64 & 41/64 \\
\midrule
\multicolumn{9}{@{}l}{$L=12$, extra factors start at $1$, vectors at scale $\sigma$} \\
 & & $W$ & $\sigma=0.05$ & $\sigma=0.02$ & $\sigma=0.01$ & $\sigma=0.005$ & $\sigma=0.002$ & $\sigma=0.001$ \\
 & & 10 & 19/64 & 28/64 & 43/64 & 43/64 & 55/64 & 58/64 \\
 & & 24 & 1/64 & 6/64 & 12/64 & 22/64 & 41/64 & 47/64 \\
\bottomrule
\end{tabular}

\end{table}

\begin{table}[H]
\centering
\caption{\textbf{Explicit $L$-factor units with uniform factor scale $\tau$ across widths on $2\times2$ and on additional targets} (gradient descent, $\eta=0.02$, $\gamma=10^{-5}$).}
\label{tab:depth_other}
\vspace{3pt}
\small
\DepthOtherTable
\end{table}

\paragraph{Empirical basin radii of the two $2\times2$ local minima.}
\BasinAppendix

\noindent Thus at $L=3$, \BasinSentence.

\subsection{Plateau Escape Measurements and Causal Timing Interventions}
\label{app:ladderstats}

This subsection presents the empirical measurements and causal interventions supporting the two-clock saddle-escape mechanism proved in Appendix~\ref{app:emergence} (Propositions~\ref{prop:plateau} and~\ref{prop:race}). Unless noted otherwise, experiments use $3$-factor networks on $2\times2$ matrix multiplication under unregularized full-batch gradient descent ($\eta=0.05$, time measured as $\eta$ times step count and sampled once per time unit); all core plateau and two-clock measurements were independently verified by a separate clean-room re-implementation from the definitions.

\begin{figure}[H]
\centering
\includegraphics[width=\textwidth]{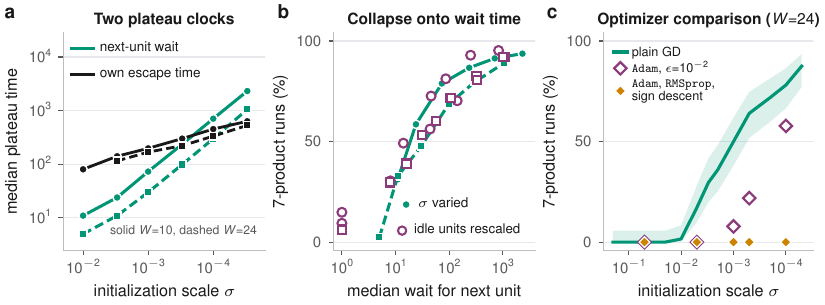}
\caption{\textbf{Two-clock timing race and optimizer normalization on $2\times2$ matrix multiplication.} \textbf{a}, Median wait $\tau_{\mathrm{next}}$ from arriving on a $k\ge4$ plateau until the next idle unit activates (teal) versus median isolated escape time $\tau_{\mathrm{own}}$ of active units that escape on their own (ink; solid $W=10$, dashed $W=24$, unregularized GD). Lowering $\sigma$ stretches $\tau_{\mathrm{next}}$ as $\sigma^{\WaitSlope}$, crossing above $\tau_{\mathrm{own}}$. \textbf{b}, Share of runs reaching $7$-product Strassen collapses onto a single curve against median wait whether wait time is varied via initialization scale $\sigma$ (filled teal) or by causally rescaling only idle units by factor $f$ at fixed $\sigma$ (open plum; circles $W=10$, squares $W=24$). \textbf{c}, Primary constant-decay protocol at $W=24$: plain gradient descent ($95\%$ Wilson band) versus \texttt{Adam}, \texttt{RMSprop}, and sign descent ($0\%$ across $\sigma$), and damped \texttt{Adam} ($\epsilon=10^{-2}$, open plum diamonds), which restores sequential waits and recovers Strassen.}
\label{fig:robust}
\end{figure}

\paragraph{Best $k$-unit fits and local $D(\rho)\propto\rho^6$ plateau geometry.}
Table~\ref{tab:inf} reports the infimum of the $k$-unit unregularized fitting loss $\mathcal L_k$ found across \InfStarts\ restarts of \texttt{L-BFGS} (restarted six times per seed), alongside the maximum loss reduction $D(\rho)$ inside a ball of radius $\rho$ around the exact $k$-term schoolbook plateau. For $k\le2$, $\inf\mathcal L_k$ equals the schoolbook staircase value $\tfrac12(8-k)$; for $k=3$ it lies $0.003$ below; and for $4\le k\le7$ it lies $0.21$ to $0.50$ below (approached with diverging amplitudes at $k=4,5$ where best low-rank approximations fail to exist, matching $(5-\sqrt2)/2$ to seven digits at $k=4$; \citealp{desilva2008tensor,krijnen2008nonexistence}). Around exact schoolbook subsets, $D(\rho)$ scales as $\rho^6$ with fitted log-slopes $5.98$--$6.00$ for $\rho\le0.2$, matching Proposition~\ref{prop:plateau} and Table~\ref{tab:plateaus}. Across ten random branched product-basis plateaus per $k\ge4$, a strictly lower loss exists within $\rho=0.2$ in \RadTwo\ of \RadAll\ cases (within $\rho=0.1$ in \RadOne, within $\rho=0.05$ in \RadHalf; at $k=3$, within $\rho=0.4$ in $\RadThree$; unextendible ``Shifts'' plateaus descend at cubic order $D(\rho)\approx0.084\rho^3$).

\begin{table}[H]
\centering
\caption{\textbf{Best $k$-unit loss and local descent $D(\rho)$ near exact $k$-unit plateaus on $2\times2$ matrix multiplication.} Lowest $k$-unit loss versus schoolbook ladder level $\tfrac12(8-k)$, maximum unit amplitude at the best point found, local drop $D(\rho)$ within Euclidean radius $\rho$ of the first $k$ schoolbook terms, and count (out of $10$) of random branched product-basis plateaus admitting strictly lower loss within radius $\rho$.}
\label{tab:inf}
\vspace{3pt}
\small
\begin{tabular}{@{}rrrr@{\hspace{10pt}}rr@{\hspace{10pt}}ccc@{}}
\toprule
 & & & & \multicolumn{2}{c}{schoolbook subset} & \multicolumn{3}{c}{ten random bases: lower value within} \\
$k$ & ladder & lowest found & largest amplitude & $D(0.2)$ & $D(0.05)$ & $\rho=0.2$ & $\rho=0.1$ & $\rho=0.05$ \\
\midrule
1 & 3.5 & 3.5 & 1.00 & -- & -- & -- & -- & -- \\
2 & 3 & 3 & 1.00 & -- & -- & -- & -- & -- \\
3 & 2.5 & 2.4971 & 1.26 & $1.3\cdot10^{-7}$ & $3.3\cdot10^{-11}$ & 3 & 2 & 1 \\
4 & 2 & 1.7929 & $>10^{3}$ & $5.9\cdot10^{-7}$ & $1.4\cdot10^{-10}$ & 10 & 8 & 7 \\
5 & 1.5 & 1 & $>10^{3}$ & $4.7\cdot10^{-7}$ & $1.2\cdot10^{-10}$ & 10 & 10 & 9 \\
6 & 1 & 0.5 & 5.23 & $6.5\cdot10^{-7}$ & $1.6\cdot10^{-10}$ & 10 & 10 & 9 \\
7 & 0.5 & 0 & 3.31 & $4.1\cdot10^{-7}$ & $1.0\cdot10^{-10}$ & 10 & 10 & 10 \\
\bottomrule
\end{tabular}

\end{table}

\paragraph{Operational plateau definition and arrival curvature.}
In a training trajectory, a \emph{$k$-unit plateau} is reached at the first time $k$ units have amplitudes in $[0.94,1.06]$, all remaining units have amplitudes summing below $0.004$, and the loss lies within $10^{-3}$ of $\tfrac12(8-k)$. The plateau ends via one of two mutually exclusive events: it is \emph{left by its own units} if the loss drops below $\tfrac12(8-k)-0.02$ while remaining-unit amplitudes still sum below $0.005$ (at least half of this $\ge0.02$ drop must come from the $k$ active units since $\norm R_\F\le\sqrt{8-k}\le2$ for $k\ge4$), or \emph{the next unit arrives} when remaining-unit amplitudes reach $0.005$ (defining the observed \emph{wait}; varying the $0.02/0.005$ thresholds preserves copy-agreement rates whenever the loss-drop threshold is at least twice the idle-amplitude threshold). Simultaneously at arrival, we branch two isolated probes from the exact arrival state: (1) an \emph{isolated $k$-unit copy} trained alone for $\max(2\cdot10^4,2.5/\sigma)$ time units, recording its escape time $\tau_{\mathrm{own}}$ ($\infty$ if it never drops by $0.02$), and (2) the \emph{idle units against the frozen $k$-unit plateau}, recording the hitting time $\tau_{\mathrm{next}}$ to total amplitude $0.005$.

Trajectories arrive slightly off exact schoolbook subsets, inside the broader family of level-$\tfrac12(8-k)$ critical points and strict saddles characterized in Appendix~\ref{app:emergence}: at arrival, $\nabla^2\mathcal L_k$ on the $k$ active units has a negative eigenvalue $-\mu<0$ in \HessNeg\ of cases (median $\HessMed$), correlating strongly with $\tau_{\mathrm{own}}$ (rank correlation \HessCorr\ across all copies, $\KWescCorr$ among escaping copies). Solving $\nabla\mathcal L_k=0$ via Levenberg--Marquardt from \SadN\ $k\ge4$ arrival states (\SadRuns\ runs, median arrival gradient \SadGrad) always converges to a level-$\tfrac12(8-k)$ critical point at median distance \SadDist\ (quartiles \SadDistLo, \SadDistHi): \SadStrict\ land on strict saddles (from which \SadStrictLeave\ copies escape) and \SadPSD\ on positive semidefinite critical points (from which \SadLeavePSD\ copies still escape; saddle and arrival eigenvalues have rank correlation \SadEigCorr, median ratio \SadRatioMed, exceeding half in \SadRatioHalf\ of cases, and escape-time correlations \SadCorrArr\ vs.\ \SadCorrCrit).

\paragraph{Two-clock race accuracy and curvature-wait product.}
\MechAppendix\ \MechCorr\ Resampling $\tau_{\mathrm{own}}$ and observed waits independently per $(W,\sigma,k)$ cell predicts \RaceModelPred\ autonomous escapes against \RaceModelObs\ observed, agreeing within \RaceModelErr\ in every cell (Table~\ref{tab:racemodel}; \RaceModelFrz\ using $\tau_{\mathrm{next}}$ across all pairs). Comparing the two deterministic arrival clocks plateau-by-plateau is virtually exact: at the \ClkNN\ plateaus ended by the next unit, $\tau_{\mathrm{next}}$ matches the full-run wait within $5\%$ or $5$ time units in $\FrzSame$ cases (exact equality in \FrzEqual; cell medians differ by \FrzMedianDev; over next-unit plateaus alone, cell medians span \WaitDefTen\ at $W=10$ and \WaitDefWide\ at $W=24$; post-escape arrivals occur on \FrzAfterN\ of \ClkNS\ escaping plateaus at median \FrzAfterRatio\ times $\tau_{\mathrm{next}}$, while \FrzAfterMissing\ $7$-unit escapes grow no eighth unit). Predicting autonomous escape iff $\tau_{\mathrm{own}}<\tau_{\mathrm{next}}$ succeeds on \ClkRight\ of all \ClkN\ plateaus with $k\ge4$ (\ClkPct; \ClkTable). Across all \ClkMiss\ misses, $\abs{\tau_{\mathrm{own}}-\tau_{\mathrm{next}}}\le\ClkMissGapWord$ time units; excluding the \ClkClose\ near-ties within $5\%$ or $5$ time units gives \ClkFar\ accuracy (escaping copies match full-network escape times within \ClkSelfGap\ time units across all \ClkNS\ autonomous escapes, and within $5\%$ or $5$ time units on $\FrzSame$ next-unit plateaus, with the remaining \FrzDiffN\ differing by \FrzDiffLo--\FrzDiffHi; on escaping plateaus, $\tau_{\mathrm{next}}/\tau_{\mathrm{own}}$ has median \FrzOwnRatio, quartiles \FrzOwnRatioLo--\FrzOwnRatioHi; across $2{,}095$ plateaus audited for maximum idle norm $r$, Proposition~\ref{prop:race}(a) holds universally with median ratio $2.6\times$ and minimum $1.05\times$).

\begin{figure}[H]
\centering
\includegraphics[width=0.64\textwidth]{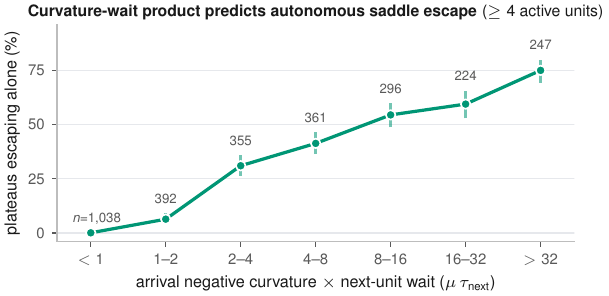}
\caption{\textbf{Curvature-wait product $\mu\tau_{\mathrm{next}}$ predicts autonomous plateau escape} (data of Table~\ref{tab:kw}, $k\ge4$ active units). Points and vertical bars show empirical escape share and $95\%$ Wilson intervals; integers above points indicate plateaus per bin.}
\label{fig:kw}
\end{figure}

Sorting all \KWn\ plateaus by the dimensionless product $\mu\tau_{\mathrm{next}}$ (Table~\ref{tab:kw}, Figure~\ref{fig:kw}) requires no copy simulation: escaping copies take median time $\KWescMed/\mu$ (quartiles $\KWescLo/\mu$, $\KWescHi/\mu$, $n=\KWescN$, while \KWnever, or \KWneverPct, never escape within budgets of median $\KWneverBudget/\mu$ and minimum $\KWneverBudgetMin/\mu$; only $\KWownBelow$ escape within $1/\mu$, whereas $\tau_{\mathrm{next}}<1/\mu$ on $\KWnextWithin$ frozen and $\KWnextWithinFull$ full-run next-unit plateaus). Autonomous escape rises from $\KWnone$ when $\mu\tau_{\mathrm{next}}<1$ to $\KWhigh$ (\KWhighPct) when $\mu\tau_{\mathrm{next}}>32$, achieving ROC-AUC \KWauc\ (versus \KWaucWait\ for $\tau_{\mathrm{next}}$ alone and \KWaucKappa\ for $\mu$ alone; within single $\sigma$ slices, \KWaucRange).

\begin{table}[H]
\centering
\caption{\textbf{Plateau outcomes and isolated-copy escape times for $k\ge4$ active units on $2\times2$ matrix multiplication.} Counts of plateaus ended by active-unit escape versus next-unit arrival, median wait, share of isolated $k$-unit copies escaping within budget, and median escape time (counting non-escaping copies as $\infty$).}
\label{tab:mech}
\vspace{3pt}
\small
\begin{tabular}{@{}rrrrrrrrrr@{}}
\toprule
$W$ & $\sigma$ & runs & end at $7$ & plateaus & own units & next unit & median wait & copies leaving & median escape \\
\midrule
10 & $10^{-2}$ & 128 & 40 & 151 & 10 & 141 & 11 & 138/151 & 96 \\
10 & $3\cdot10^{-3}$ & 128 & 75 & 299 & 42 & 257 & 24 & 264/299 & 188 \\
10 & $10^{-3}$ & 128 & 101 & 317 & 83 & 234 & 73 & 265/317 & 279 \\
10 & $3\cdot10^{-4}$ & 128 & 111 & 281 & 94 & 187 & 236 & 218/281 & 595 \\
10 & $10^{-4}$ & 128 & 117 & 235 & 100 & 135 & 707 & 173/235 & 908 \\
10 & $3\cdot10^{-5}$ & 128 & 120 & 209 & 102 & 107 & 2{,}319 & 146/209 & 1{,}491 \\
\midrule
24 & $10^{-2}$ & 128 & 3 & 12 & 1 & 11 & 5 & 12/12 & 108 \\
24 & $3\cdot10^{-3}$ & 128 & 42 & 205 & 17 & 188 & 11 & 172/205 & 189 \\
24 & $10^{-3}$ & 128 & 61 & 320 & 42 & 278 & 30 & 274/320 & 220 \\
24 & $3\cdot10^{-4}$ & 128 & 88 & 340 & 81 & 259 & 99 & 266/340 & 412 \\
24 & $10^{-4}$ & 128 & 102 & 291 & 88 & 203 & 300 & 214/291 & 651 \\
24 & $3\cdot10^{-5}$ & 128 & 114 & 253 & 104 & 149 & 1{,}055 & 171/253 & 1{,}574 \\
\bottomrule
\end{tabular}

\end{table}

\begin{table}[H]
\centering
\caption{\textbf{Independent two-clock race model.} Observed $k\ge4$ autonomous plateau escapes versus expectation under independent draws of copy escape times and waits within each $(W,\sigma,k)$ cell, alongside non-escaping copy counts and median finite escape times.}
\label{tab:racemodel}
\vspace{3pt}
\resizebox{\textwidth}{!}{%
\begin{tabular}{@{}rrrrrrr@{}}
\toprule
$W$ & $\sigma$ & plateaus & left by own units & predicted by the race model & copies that never leave & median time to leave (copies that leave) \\
\midrule
10 & $10^{-2}$ & 151 & 10 & 11 & 13 & 80 \\
10 & $3\cdot10^{-3}$ & 299 & 42 & 40 & 35 & 141 \\
10 & $10^{-3}$ & 317 & 83 & 78 & 52 & 198 \\
10 & $3\cdot10^{-4}$ & 281 & 94 & 94 & 63 & 301 \\
10 & $10^{-4}$ & 235 & 100 & 100 & 62 & 453 \\
10 & $3\cdot10^{-5}$ & 209 & 102 & 103 & 63 & 633 \\
\midrule
24 & $10^{-2}$ & 12 & 1 & 0 & 0 & 108 \\
24 & $3\cdot10^{-3}$ & 205 & 17 & 13 & 33 & 116 \\
24 & $10^{-3}$ & 320 & 42 & 46 & 46 & 168 \\
24 & $3\cdot10^{-4}$ & 340 & 81 & 83 & 74 & 222 \\
24 & $10^{-4}$ & 291 & 88 & 95 & 77 & 334 \\
24 & $3\cdot10^{-5}$ & 253 & 104 & 102 & 82 & 530 \\
\bottomrule
\end{tabular}

}
\end{table}

\begin{table}[H]
\centering
\caption{\textbf{Autonomous plateau escape binned by curvature-wait product $\mu\tau_{\mathrm{next}}$} across all \KWn\ plateaus with $k\ge4$ active units from Table~\ref{tab:mech}.}
\label{tab:kw}
\vspace{3pt}
\small
\begin{tabular}{@{}lrrrrrrr@{}}
\toprule
$\mu\,\tau_{\rm next}$ & $<1$ & $1$--$2$ & $2$--$4$ & $4$--$8$ & $8$--$16$ & $16$--$32$ & $>32$ \\
\midrule
plateaus & $1{,}038$ & $392$ & $355$ & $361$ & $296$ & $224$ & $247$ \\
left by their own units & 1 & 25 & 110 & 149 & 161 & 133 & 185 \\
share & 0.00 & 0.06 & 0.31 & 0.41 & 0.54 & 0.59 & 0.75 \\
\bottomrule
\end{tabular}

\end{table}

\paragraph{Causal intervention I: rescaling idle units.}
Multiplying all idle units by a scalar factor $f$ once at arrival on the first $k\ge4$ plateau scales their subsequent growth times by $\approx 1/f$ via degree-$2$ homogeneity $z(t;fz_0)=fz(ft;z_0)$ (empirical median waits follow $1/f$ to within \RigWaitDev; for $f>1$, idle amplitudes jump by $f^3$, ending the plateau within $1$ time unit in $\RigOnceSmall$ at $f=1.8$, $\RigOnceThree$ at $f=3$, and $\RigOnceTen$ at $f=10$, versus $\le\RigOnceOne$ untouched). Across every $(W,\sigma)$ cell in Table~\ref{tab:dose}, $7$-product Strassen discovery increases monotonically with $1/f$ and collapses onto the natural $\sigma$-variation curve in Figure~\ref{fig:robust}b (agreeing within \CurveSlow\ in three of four cells and \CurveSlowBig\ in the fourth, with $W=24$ up to \CurveWidth\ below $W=10$ at matched wait; seed-by-seed, $\RigTwinSeven$ of $f<1$ runs with $7$-product twins keep $7$, and $\RigFastTwin$ of $f>1$ runs reaching $7$ had $7$-product twins; predicting upward flips when $\tau_{\mathrm{own}}<\tau_{\mathrm{next}}/f$ is right on \RigFlipRight\ of \RigFlipN\ non-$7$ twins, or \RigFlipPct, vs.\ \RigFlipArmBase\ per-arm baseline; cumulative rescaling at every plateau gives \RigCumul\ for $f=1,0.3,3$ at $W=24,\sigma=10^{-3}$). Repeating the single-plateau rescaling with constant weight decay active ($\gamma=10^{-4}$, $W=24$, $\sigma=10^{-3}$, last-iterate reading) gives the identical monotone dose--response: $108, 91, 77, 65, 50, 36, 7$ of $128$ runs reach $7$ products across $f\in\{0.1, 0.3, 0.55, 1, 1.8, 3, 10\}$ ($44$ of $316$ plateaus with $k\ge4$ escape autonomously, with $100\%$ isolated-copy agreement on both $44/44$ escaping and $272/272$ next-unit plateaus).

\begin{table}[H]
\centering
\caption{\textbf{Causal idle-unit rescaling on $2\times2$ matrix multiplication.} Runs ending at $7$ products out of $128$ (median $k\ge4$ wait in parentheses) when idle units are multiplied by $f$ once at arrival on the first $k\ge4$ plateau ($f=1$: untouched baseline).}
\label{tab:dose}
\vspace{3pt}
\resizebox{\textwidth}{!}{%
\begin{tabular}{@{}rrcccccccc@{}}
\toprule
 & & \multicolumn{8}{c}{idle units multiplied by $f$ at the first plateau with $k\ge4$ units} \\
$W$ & $\sigma$ & $f=0.03$ & $f=0.1$ & $f=0.3$ & $f=0.55$ & $f=1$ & $f=1.8$ & $f=3$ & $f=10$ \\
\midrule
10 & $10^{-2}$ & -- & 90/128 (141) & 72/128 (44) & -- & 40/128 (11) & -- & 19/128 (1) & -- \\
10 & $3\cdot10^{-3}$ & 122/128 (832) & 119/128 (251) & 104/128 (86) & 93/128 (46) & 75/128 (24) & 63/128 (14) & 39/128 (8) & 12/128 (1) \\
24 & $10^{-3}$ & 118/128 (1090) & 106/128 (323) & 92/128 (106) & 77/128 (57) & 61/128 (30) & 50/128 (16) & 38/128 (8) & 8/128 (1) \\
24 & $3\cdot10^{-4}$ & -- & 118/128 (1023) & 103/128 (332) & -- & 88/128 (99) & -- & 68/128 (31) & -- \\
\bottomrule
\end{tabular}

}
\end{table}

\paragraph{Causal intervention II: shifting wait times without rescaling weights.}
To vary wait time without altering weight norms, upon reaching a $k\ge4$ plateau we measure $\tau_{\mathrm{next}}$ and either freeze idle units for $(m-1)\tau_{\mathrm{next}}$ time units ($m>1$) or pre-advance them against the frozen plateau for $(1-m)\tau_{\mathrm{next}}$ time units ($m<1$; idle amplitudes stay below $0.005$ in all but \ShiftOverN\ of \ShiftAdvN\ advances, where $\tau_{\mathrm{next}}\le\ShiftOverTau$ and amplitudes reach at most \ShiftOverMax), yielding effective wait $m\tau_{\mathrm{next}}$ (observed median \ShiftWaitMed\ times $m\tau_{\mathrm{next}}$). Applied at the first $k\ge4$ plateau alone ($m\in\ShiftMs$, $128$ seeds/arm), the inequality $\tau_{\mathrm{own}}<m\tau_{\mathrm{next}}$ from the untouched twin predicts \ShiftPlatRight\ of \ShiftPlatN\ plateau outcomes (\ShiftUpFlipped\ of \ShiftUpN\ predicted upward flips, \ShiftDnFlipped\ of \ShiftDnN\ downward flips, and all \ShiftStayN\ non-flips), though later plateaus partially buffer the final run outcome (\ShiftFirstText; Table~\ref{tab:shift}). Applied at \emph{every} $k\ge4$ plateau, Strassen convergence shifts monotonically across the full range. \ShiftAllText\ The count rises \ShiftMonotone, and paired sign tests against untouched twins give \ShiftAllPaired\ ($p<10^{-4}$). \ShiftRelText. At $m=0.1$, \ShiftAllFloor\ plateaus escape autonomously while \ShiftAllFloorSeven\ runs reach rank $7$ between plateaus. The same monotone shift holds under constant weight decay and on rectangular formats (Figure~\ref{fig:kinetics}c, Table~\ref{tab:shift}): \ShiftWdText. \ShiftRectText.

\begin{table}[H]
\centering
\caption{\textbf{Causal wait-time shifting without weight rescaling.} Runs out of $128$ reaching $7$ products ($\langle2,2,3\rangle$: reaching $R^*=11$) when next-unit arrival is scaled by factor $m$ relative to $\tau_{\mathrm{next}}$. Top rows release holds as soon as the plateau escapes; ``hold of fixed length'' holds for the full $(m-1)\tau_{\mathrm{next}}$ duration.}
\label{tab:shift}
\vspace{3pt}
\small
\begin{tabular}{@{}lllrrrrrrr@{}}
\toprule
target & runs & wait multiplied by $m$ & $0.1$ & $0.25$ & $0.5$ & $1$ & $2$ & $4$ & $10$ \\
\midrule
$2\times2$ & $W=24$, $\sigma=10^{-3}$ & at every plateau & 34 & 39 & 49 & 61 & 79 & 86 & 101 \\
 & & \quad hold of fixed length & -- & -- & -- & -- & 80 & 85 & 93 \\
 & & at the first plateau only & 63 & 64 & 63 & 61 & 66 & 63 & 66 \\
$2\times2$ & $W=10$, $\sigma=3\cdot10^{-3}$ & at every plateau & 38 & 47 & 64 & 75 & 94 & 107 & 109 \\
 & & \quad hold of fixed length & -- & -- & -- & -- & 94 & 107 & 106 \\
 & & at the first plateau only & 74 & 76 & 76 & 75 & 80 & 87 & 92 \\
\midrule
$2\times2$ & $W=24$, $\sigma=10^{-3}$, weight decay on & at every plateau & 33 & 41 & 49 & 65 & 80 & 86 & 99 \\
$\langle2,2,3\rangle$ & $W=24$, $\sigma=2\cdot10^{-3}$ & at every plateau & 55 & 58 & 63 & 67 & 81 & 92 & 105 \\
\bottomrule
\end{tabular}

\end{table}

\paragraph{Opposing tiny-scale alignment saturation, post-escape descent, and larger formats.}
While smaller $\sigma$ stretches $\tau_{\mathrm{next}}$, trajectories also arrive closer to exact plateaus (median maximum amplitude deviation drops from \DevHi\ at $\sigma=10^{-2}$ to \DevLo\ at $3\cdot10^{-5}$), slowing $\tau_{\mathrm{own}}$ among escaping copies from \EscHi\ to \EscLo\ ($W=10$) and raising non-escaping copies from \NeverHi\ to \NeverLo\ (for $\sigma\le10^{-4}$, first-plateau copies never escape in $\HoldEight$ runs ending at $8$ products vs.\ $\HoldSeven$ ending at $7$; similarly at $W=7$, rank-$7$ convergence drops from $\WSevenHi$ at $\sigma\ge10^{-3}$ to $\WSevenLo$ at $\sigma\le3\cdot10^{-5}$). This caps $2\times2$ unregularized escape near $90\%$ (and accounts for \MechCoverageSmall\ of $7$-product runs via recorded $k\ge4$ escapes at $\sigma\le3\cdot10^{-4}$ vs.\ $\MechCoverageLarge$ at $\sigma=10^{-2}$). \AfterDeparture\ During $4$- and $5$-unit post-escape slides where $\inf\mathcal L_k$ is unattained, growing amplitudes raise $\lambda_{\max}$ to $2/\eta=40$ (amplitudes $\approx4.5$), where finite-step GD rides the edge of stability \citep{cohen2021gradient} until the next unit arrives while still matching continuous gradient-flow product counts in \GFagree\ runs.

Tables~\ref{tab:mech3x3}--\ref{tab:dose_rect} confirm the same plateau escape and idle-rescaling dose--response on $3\times3$ and rectangular formats. \ThreeApp\ \RigRect\ Finally, Table~\ref{tab:ladder} rules out static unextendible-product-basis trapping on $2\times2$: \LadderAppendix

\begin{table}[H]
\centering
\caption{\textbf{The $27$-step schoolbook ladder on $3\times3$ matrix multiplication ($W=28$).} Runs ending below $27$ products and at $R^*=23$, total plateaus and autonomous escapes, and share of $<27$-product runs containing a recorded autonomous plateau escape.}
\label{tab:mech3x3}
\vspace{3pt}
\resizebox{\textwidth}{!}{%
\begin{tabular}{@{}rrrrrrrrr@{}}
\toprule
$\sigma$ & runs & below $27$ & at $23$ & mean products & plateaus & left by own units & runs below $27$ with such an event & median wait \\
\midrule
$10^{-2}$ & 64 & 52 & 0 & 25.7 & 0 & 0 & 0/52 & -- \\
$3\cdot10^{-3}$ & 64 & 64 & 2 & 24.8 & 39 & 1 & 1/64 & 5 \\
$10^{-3}$ & 64 & 61 & 6 & 24.4 & 275 & 4 & 4/61 & 7 \\
$3\cdot10^{-4}$ & 64 & 60 & 7 & 24.5 & 589 & 23 & 22/60 & 30 \\
$10^{-4}$ & 64 & 61 & 12 & 24.4 & 621 & 41 & 38/61 & 98 \\
$3\cdot10^{-5}$ & 64 & 60 & 10 & 24.4 & 621 & 55 & 52/60 & 336 \\
\bottomrule
\end{tabular}

}
\end{table}

\begin{table}[H]
\centering
\caption{\textbf{Causal idle-unit rescaling on $3\times3$ matrix multiplication ($W=28$)} at the first $k\ge4$ plateau ($f=1$: untouched baseline).}
\label{tab:dose3}
\vspace{3pt}
\small
\begin{tabular}{@{}rrrrrrrrrr@{}}
\toprule
$\sigma$ & $f$ & runs & $23$ & $24$ & $25$ & $26$ & $27$ & no exact fit & mean products \\
\midrule
$3\cdot10^{-4}$ & $0.3$ & 256 & 53 & 86 & 89 & 13 & 0 & 15 & 24.26 \\
$3\cdot10^{-4}$ & $1$ & 256 & 31 & 122 & 74 & 16 & 1 & 12 & 24.32 \\
$3\cdot10^{-4}$ & $3$ & 256 & 16 & 122 & 97 & 17 & 0 & 4 & 24.46 \\
\midrule
$10^{-4}$ & $0.3$ & 64 & 12 & 24 & 24 & 3 & 0 & 1 & 24.29 \\
$10^{-4}$ & $1$ & 64 & 12 & 19 & 26 & 4 & 0 & 3 & 24.36 \\
$10^{-4}$ & $3$ & 64 & 10 & 24 & 19 & 7 & 1 & 3 & 24.43 \\
\bottomrule
\end{tabular}

\end{table}

\begin{table}[H]
\centering
\caption{\textbf{Causal idle-unit rescaling on rectangular $\langle2,2,3\rangle$ ($K=12, R^*=11$) and $\langle2,2,4\rangle$ ($K=16, R^*=14$) matrix multiplication} ($128$ runs per arm).}
\label{tab:dose_rect}
\vspace{3pt}
\small
\IfFileExists{appendix/tab_dose_rect.tex}{\begin{tabular}{@{}lrrrccccc@{}}
\toprule
target & $W$ & $\sigma$ & products & $f=0.1$ & $f=0.3$ & $f=1$ & $f=3$ & $f=10$ \\
\midrule
$\langle2,2,3\rangle$ & 24 & $2\cdot10^{-3}$ & 11 & 116 & 107 & 67 & 30 & 9 \\
 & & & 12 & 12 & 21 & 60 & 98 & 119 \\
 & & & no exact fit & 0 & 0 & 1 & 0 & 0 \\
 & & & mean & 11.09 & 11.16 & 11.47 & 11.77 & 11.93 \\
\midrule
$\langle2,2,4\rangle$ & 32 & $10^{-3}$ & 14 & 83 & 64 & 40 & 9 & 2 \\
 & & & 15 & 33 & 48 & 67 & 63 & 10 \\
 & & & 16 & 12 & 15 & 21 & 56 & 115 \\
 & & & no exact fit & 0 & 1 & 0 & 0 & 1 \\
 & & & mean & 14.45 & 14.61 & 14.85 & 15.37 & 15.89 \\
\bottomrule
\end{tabular}
}{(table not generated)}
\end{table}

\subsection{Multi-Target Gradient-Descent Sweeps and Vacancy-Catalysis Loop}
\label{app:targets}
\begin{figure}[H]
\centering
\includegraphics[width=\textwidth]{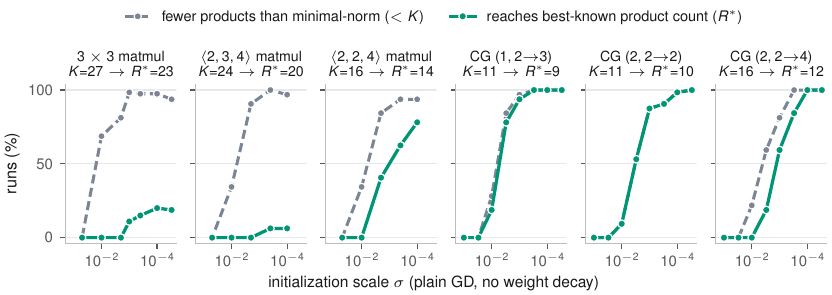}
\caption{\textbf{Unregularized gradient-descent scale sweeps across six matrix and $SO(3)$ targets ($\eta=0.05$).} Share of runs whose raw final iterate is an exact algorithm with fewer than $K$ products (dashed slate) and at the best known product count $R^*$ (solid teal) versus initialization scale $\sigma$ (widths $W=28,26,18,22,22,32$ from left to right). At standard scale ($\sigma\ge0.05$), unregularized fits retain redundant units.}
\label{fig:targets}
\end{figure}

Tables~\ref{tab:tasks} and~\ref{tab:tasks_full} apply the primary constant-decay gradient-descent protocol across all benchmark targets at one width $W$ per target. \OtherStatsShort\ Under $\eta=0.05$, \BigNone. On targets whose balanced $R^*$-product algorithm exceeds the $\eta=0.05$ stability limit $\lambda_{\max}>40$ (such as $D_4$ with $\lambda_{\max}=\SharpDfour$; Table~\ref{tab:sharp}), lowering the step to $\eta=0.02$ restores convergence to $R^*$. \SmallStepStats\ \DfourEdge\ \OtherStats\ In unregularized sweeps at $\eta=0.05$, \SharpNotLimit\ reach $R^*$ via unbalanced factorizations. Table~\ref{tab:smallstep} reports additional small-step unregularized runs, and Table~\ref{tab:fixed} tests classical rank-constrained optimization with width fixed at $W=R^*$, where gradient descent \FixedStats. Figure~\ref{fig:targets} plots unregularized scale curves across six larger matrix and $SO(3)$ targets, and the per-target tables below list full product-count distributions across all unregularized sweeps.

\begin{table}[H]
\centering
\caption{\textbf{Multi-target summary under the primary gradient-descent protocol} (constant $L_2$ decay, $\eta=0.05$, one width $W$ per target, $32$ runs per cell; full scale breakdown in Table~\ref{tab:tasks_full}). $K$: tight product count ($mnp$ for matrix formats; fewest products of a tight scheme found otherwise, except on CG $(1,2{\to}2)$ where Tables~\ref{tab:tasks}, \ref{tab:tasks_full}, \ref{tab:adam}, and~\ref{tab:catalysis_ours} list the $9$-product training attractor at \TightNineExcess\ above $\norm{C}_*$, whereas strict tightness requires $K=11$ as used in Table~\ref{tab:audit} and Appendix~\ref{app:c_so3}); $R^*$: best known product count (\citealp{fawzi2022discovering} for matrix formats; \citealp{jain2026octonion} for octonions $\OO$; Section~\ref{sec:so3} for CG paths). Cells report runs at $\le R^*$\,/\,strictly between $R^*$ and $K$\,/\,at $K$ (when $K>R^*$)\,/\,unconverged. Rows ``step $0.02$'' lower $\eta$ where balanced $R^*$ satisfies $\lambda_{\max}>2/0.05$ (Table~\ref{tab:sharp}). Best: minimum products reached across all sweeps. $^\dagger$Conjectured. $^\ddagger$\DfourKSmall\ are non-tight $12$-unit edge-of-stability states at the final iterate.}
\label{tab:tasks}
\vspace{3pt}
\footnotesize
\TasksTable
\end{table}

\begin{table}[H]
\centering
\caption{\textbf{Multi-target primary protocol across three initialization scales} (full version of Table~\ref{tab:tasks}; ``Best'' also counts runs reaching that product count across all regularized and unregularized sweeps).}
\label{tab:tasks_full}
\vspace{3pt}
\small
\begin{tabular}{@{}lrrr@{\hspace{10pt}}ccc@{\hspace{10pt}}rr@{}}
\toprule
Target & $K$ & $R^*$ & $W$ & $\sigma=5\cdot10^{-2}$ & $\sigma=5\cdot10^{-3}$ & $\sigma=5\cdot10^{-4}$ & best & runs at best\,/\,all \\
\midrule
$2\times2$ & 8 & 7 & 16 & 0\,/\,0\,/\,32\,/\,0 & 6\,/\,0\,/\,26\,/\,0 & 22\,/\,0\,/\,10\,/\,0 & 7 & 10{,}563\,/\,28{,}448 \\
$3\times3$ & 27 & 23 & 54 & 0\,/\,0\,/\,27\,/\,5 & 0\,/\,11\,/\,21\,/\,0 & 1\,/\,29\,/\,1\,/\,1 & 23 & 123\,/\,1{,}232 \\
$\langle2,2,3\rangle$ & 12 & 11 & 24 & 0\,/\,0\,/\,32\,/\,0 & 10\,/\,0\,/\,22\,/\,0 & 26\,/\,0\,/\,6\,/\,0 & 11 & 314\,/\,576 \\
$\langle2,2,4\rangle$ & 16 & 14 & 32 & 0\,/\,0\,/\,30\,/\,2 & 1\,/\,9\,/\,22\,/\,0 & 10\,/\,17\,/\,5\,/\,0 & 14 & 171\,/\,576 \\
$\langle2,2,5\rangle$ & 20 & 18 & 40 & 0\,/\,0\,/\,29\,/\,3 & 1\,/\,12\,/\,19\,/\,0 & 20\,/\,10\,/\,2\,/\,0 & 18 & 97\,/\,192 \\
$\langle2,3,3\rangle$ & 18 & 15 & 36 & 0\,/\,0\,/\,30\,/\,2 & 0\,/\,16\,/\,16\,/\,0 & 3\,/\,26\,/\,3\,/\,0 & 15 & 29\,/\,576 \\
$\langle2,3,4\rangle$ & 24 & 20 & 48 & 0\,/\,0\,/\,29\,/\,3 & 0\,/\,13\,/\,19\,/\,0 & 0\,/\,28\,/\,4\,/\,0 & 20 & 8\,/\,608 \\
$\langle2,4,4\rangle$ & 32 & 26 & 40 & 0\,/\,0\,/\,31\,/\,1 & 0\,/\,24\,/\,8\,/\,0 & 0\,/\,29\,/\,3\,/\,0 & 26 & 1\,/\,288 \\
\quad step $0.02$ & & & & 0\,/\,0\,/\,31\,/\,1 & -- & 0\,/\,29\,/\,3\,/\,0 & & \\
$\langle3,3,4\rangle$ & 36 & 29 & 45 & 0\,/\,0\,/\,27\,/\,5 & 0\,/\,27\,/\,4\,/\,1 & 0\,/\,32\,/\,0\,/\,0 & 30 & 6\,/\,224 \\
\midrule
group $D_4$ & 12 & 11 & 24 & 0\,/\,0\,/\,32\,/\,0 & 0\,/\,0\,/\,30\,/\,2 & 0\,/\,0\,/\,26\,/\,6 & 11 & 194\,/\,1{,}424 \\
\quad step $0.02$ & & & & 0\,/\,0\,/\,32\,/\,0 & -- & 26\,/\,0\,/\,6\,/\,0 & & \\
octonions & 32$^\dagger$ & 25 & 64 & 0\,/\,0\,/\,0\,/\,32 & 0\,/\,23\,/\,0\,/\,9 & 0\,/\,32\,/\,0\,/\,0 & 25 & 52\,/\,848 \\
\quad step $0.02$ & & & & 0\,/\,0\,/\,0\,/\,32 & -- & 1\,/\,29\,/\,0\,/\,2 & & \\
\midrule
CG $(1,1\to1)$ & 6 & 5 & 12 & 4\,/\,0\,/\,28\,/\,0 & 31\,/\,0\,/\,1\,/\,0 & 32\,/\,0\,/\,0\,/\,0 & 5 & 832\,/\,1{,}120 \\
CG $(1,2\to2)$ & 9 & 8 & 18 & 15\,/\,0\,/\,14\,/\,3 & 32\,/\,0\,/\,0\,/\,0 & 32\,/\,0\,/\,0\,/\,0 & 8 & 803\,/\,1{,}152 \\
CG $(1,2\to3)$ & 11 & 9 & 22 & 0\,/\,5\,/\,25\,/\,2 & 27\,/\,5\,/\,0\,/\,0 & 30\,/\,2\,/\,0\,/\,0 & 9 & 768\,/\,1{,}152 \\
CG $(2,2\to2)$ & 11 & 10 & 22 & 0\,/\,0\,/\,10\,/\,22 & 19\,/\,0\,/\,13\,/\,0 & 32\,/\,0\,/\,0\,/\,0 & 10 & 682\,/\,1{,}152 \\
CG $(2,2\to3)$ & 14 & 12 & 28 & 0\,/\,0\,/\,29\,/\,3 & 0\,/\,11\,/\,20\,/\,1 & 11\,/\,16\,/\,1\,/\,4 & 12 & 47\,/\,1{,}312 \\
CG $(2,2\to4)$ & 16 & 12 & 32 & 0\,/\,11\,/\,9\,/\,12 & 0\,/\,31\,/\,0\,/\,1 & 24\,/\,8\,/\,0\,/\,0 & 12 & 645\,/\,1{,}216 \\
\midrule
group $Q_8$ & 12 & 12 & 24 & 26\,/\,0\,/\,0\,/\,6 & 31\,/\,0\,/\,0\,/\,1 & 32\,/\,0\,/\,0\,/\,0 & 12 & 275\,/\,416 \\
quaternions & 8 & 8 & 16 & 20\,/\,0\,/\,0\,/\,12 & 32\,/\,0\,/\,0\,/\,0 & 32\,/\,0\,/\,0\,/\,0 & 8 & 635\,/\,992 \\
CG $(1,1\to2)$ & 6 & 6 & 12 & 32\,/\,0\,/\,0\,/\,0 & 32\,/\,0\,/\,0\,/\,0 & 32\,/\,0\,/\,0\,/\,0 & 6 & 707\,/\,896 \\
\bottomrule
\end{tabular}

\end{table}

\begin{table}[H]
\centering
\caption{\textbf{Unregularized sweeps at smaller step sizes} (basin product counts as products:runs; x: unconverged or diverged).}
\label{tab:smallstep}
\vspace{3pt}
\small
\begin{tabular}{@{}lrrrl@{}}
\toprule
Target & $W$ & $\sigma$ & step & products:runs \\
\midrule
$3\times3$ & 28 & $4\cdot10^{-4}$ & 0.02 & 23:2 24:9 25:18 26:3 \\
$3\times3$ & 36 & $4\cdot10^{-4}$ & 0.02 & 23:1 24:15 25:15 26:1 \\
$\langle2,3,4\rangle$ & 26 & $4\cdot10^{-4}$ & 0.02 & 21:16 22:15 23:1 \\
$\langle2,4,4\rangle$ & 32 & $4\cdot10^{-4}$ & 0.02 & 27:3 28:6 29:9 30:5 31:5 32:4 \\
$\langle2,4,4\rangle$ & 40 & $4\cdot10^{-4}$ & 0.02 & 27:1 28:7 29:11 30:7 31:2 32:3 x:1 \\
$\langle3,3,4\rangle$ & 40 & $4\cdot10^{-4}$ & 0.02 & 30:1 31:2 32:11 33:13 34:4 x:1 \\
group $D_4$ & 16 & $10^{-4}$ & 0.02 & 11:31 12:1 \\
group $D_4$ & 16 & $10^{-4}$ & 0.01 & 11:31 12:1 \\
group $D_4$ & 24 & $4\cdot10^{-4}$ & 0.02 & 11:27 12:5 \\
group $D_4$ & 24 & $4\cdot10^{-4}$ & 0.01 & 11:27 12:5 \\
group $D_4$ & 24 & $10^{-4}$ & 0.02 & 11:28 12:4 \\
group $D_4$ & 24 & $10^{-4}$ & 0.01 & 11:27 12:5 \\
octonions & 33 & $4\cdot10^{-4}$ & 0.02 & 25:11 26:14 27:1 x:6 \\
octonions & 33 & $4\cdot10^{-4}$ & 0.01 & 25:4 26:23 27:3 x:2 \\
octonions & 33 & $10^{-4}$ & 0.02 & 25:17 26:6 x:9 \\
octonions & 33 & $10^{-4}$ & 0.01 & 25:14 26:8 x:10 \\
\bottomrule
\end{tabular}

\end{table}

\begin{table}[H]
\centering
\caption{\textbf{Classical fixed-rank training with width $W=R^*$:} runs reaching an exact $R^*$-product algorithm\,/\,runs (plain gradient descent, no weight decay).}
\label{tab:fixed}
\vspace{3pt}
\small
\begin{tabular}{@{}lrccc@{}}
\toprule
Target & $W=R^*$ & $\sigma=5\cdot10^{-2}$ & $\sigma=10^{-3}$ & $\sigma=10^{-4}$ \\
\midrule
$3\times3$ & 23 & 8/32 & 6/32 & 5/32 \\
$\langle2,2,3\rangle$ & 11 & 32/32 & 31/32 & 28/32 \\
$\langle2,2,4\rangle$ & 14 & 26/32 & 28/32 & 24/32 \\
$\langle2,3,3\rangle$ & 15 & 21/32 & 8/32 & 7/32 \\
$\langle2,3,4\rangle$ & 20 & 8/32 & 8/32 & 5/32 \\
group $D_4$ & 11 & 0/32 & 0/32 & 0/32 \\
octonions & 25 & 0/32 & 0/32 & 1/32 \\
CG $(1,1\to1)$ & 5 & 32/32 & 32/32 & 30/32 \\
CG $(1,2\to2)$ & 8 & 32/32 & 32/32 & 23/32 \\
CG $(1,2\to3)$ & 9 & 32/32 & 32/32 & 32/32 \\
CG $(2,2\to2)$ & 10 & 32/32 & 32/32 & 16/32 \\
CG $(2,2\to3)$ & 12 & 13/32 & 0/32 & 1/32 \\
CG $(2,2\to4)$ & 12 & 30/32 & 32/32 & 29/32 \\
\bottomrule
\end{tabular}

\end{table}

\noindent The per-target tables below report ``products:runs'' across all unregularized $(W,\sigma)$ cells (``x'': unconverged, inexact, or diverged; total runs per cell range from $16$ to $112$).

\TargetTables

\paragraph{Vacancy-catalysis deletion loop.}
\label{app:catalysis}
Algorithm~\ref{alg:vacancy} states the iterative unit-deletion and refit procedure analyzed in Theorem~\ref{thm:gate} and evaluated in Section~\ref{sec:cat} and Appendix~\ref{app:c_sweep}.

\begin{algorithm}[H]
\caption{\Method: iterative unit deletion and regularized refit}
\label{alg:vacancy}
\small
\begin{algorithmic}[1]
\STATE \textbf{Input:} target tensor $T$, factorization depth $L$, decay $\gamma$, tolerance $\epsilon$, active units $\Theta$ of a trained network.
\STATE $\Theta,H\leftarrow\textsc{Refit}(\Theta)$ \hfill\textit{// minimize smoothed amplitude objective $F_{2/L}$ from $\Theta$ via \texttt{L-BFGS}}
\LOOP
  \STATE order active units (smallest amplitude first, or uniformly at random); accepted $\leftarrow$ \textbf{false}
  \FOR{each unit $r$ and perturbation scale $\nu\in\{0.02,0.08\}$}
    \STATE $\Theta',H'\leftarrow\textsc{Refit}(\Theta\setminus\{r\}+\nu\,\xi)$,\quad $\xi\sim\mathcal N(0,I)$
    \IF{$H'<H-\epsilon$}
      \STATE $\Theta\leftarrow\Theta'$; $H\leftarrow H'$; accepted $\leftarrow$ \textbf{true}; \textbf{break}
    \ENDIF
  \ENDFOR
  \IF{\textbf{not} accepted} \STATE \textbf{return} $\Theta$ \ENDIF
\ENDLOOP
\end{algorithmic}
\end{algorithm}

\CatalysisAppendix

\section{Audit of Training with Adam}
\label{app:c_audit}

\paragraph{Protocol.}
Each target is fitted by a network \eqref{eq:c_net} of width $W$ above the tight number $K$ (between $\AuditWidthMin$ and $\AuditWidthMax$, depending on the target), with \texttt{Adam} \citep{kingma2015adam}, step $3\cdot10^{-3}$, for $15{,}000$ steps on the population loss. The penalty is the weight-decay cost $\gamma\sum_r\lambda_r^{2/L}$ (also termed energy) with $L=3$ or $L=12$ on $3$-factor units, with $\gamma$ annealed from $5\cdot10^{-3}$ to $10^{-5}$; ``depth'' in this audit therefore enters through the exponent $2/L$. The initial entries are i.i.d.\ Gaussian with standard deviation $\sigma=0.05$ or $\sigma=10^{-3}$, $32$ seeds each, so every target has $64$ runs per depth. This is also the protocol of the networks from which the deletion loop starts (Appendix~\ref{app:catalysis}), up to their widths.

\paragraph{Reading a run.}
Because the penalty is annealed to a small value, the last iterate can keep a few small units. We therefore read the number of products after minimizing the objective from the last iterate and certifying an exact algorithm next to it (least-squares refinement to a residual below $10^{-9}$); a run that does not fit, or next to which no exact algorithm is certified, counts as reaching none. A run is \emph{tight} if the amplitudes of that exact algorithm sum to the nuclear norm within $0.2\%$. On the six matrix formats the tight end points have the energy of the schoolbook algorithm, $E_L=mnp$, to within $\AuditMMEnergyDevThree$ at depth $3$ and $\AuditMMEnergyDevTwelve$ at depth $12$. (The schoolbook algorithm of a rectangular format $\langle m,n,p\rangle$ is tight for the reason given in Proposition~\ref{prop:n3}: $\ip{T}{x}\le1$ for every unit rank-one $x$, because $\abs{\tr(ABC)}\le\norm{A}_\F\norm{B}_\F\norm{C}_\F$, so $\norm{T}_*\ge\norm{T}_\F^2=mnp$, which its $mnp$ products of amplitude one attain.) The two columns of plain gradient descent in Table~\ref{tab:audit} use the protocol of Appendix~\ref{app:protocol} (weight decay on throughout, $32$ runs) and read the number of products from the last iterate, which is the stricter reading.

\begin{table}[H]
\centering
\caption{\textbf{The audit behind Figure~\ref{fig:kinetics}a.} $\norm{T}_*$: nuclear norm; $K$: products of the tight algorithm; $R^*$: best known number. \texttt{Adam} columns: of $64$ runs, those ending at $R^*$ products and those ending tight. Gradient descent columns: of $32$ runs, those ending at $R^*$ or fewer. Top: targets with $R^*<K$; bottom: targets whose fastest algorithm is tight.}
\label{tab:audit}
\vspace{3pt}
\small
\AuditTable
\end{table}

\paragraph{Remarks.}
On the octonions no run ends tight: the end points have \AuditOctCounts\ products, fewer than the conjectured tight number $32$, with amplitude sums $\AuditOctExcess$ above the nuclear norm. On CG $(1,2\to2)$ no run ends tight either: the end points that are not at $R^*=8$ have nine products and amplitude sums $\AuditCGNineExcess$ above the nuclear norm ($\AuditCGNineRuns$ runs), and the fewest products of a tight algorithm that we found on this path is $11$ (Appendix~\ref{app:c_so3}). It is the one target on which \texttt{Adam} reaches $R^*$ at depth $3$, and one of the three on which the energy at depth $3$ already prefers fewer products (Figure~\ref{fig:energy}c). CG $(2,2\to4)$ is another of the three: there $\AuditCGBigBelow$ of $64$ runs at depth $3$ end below the tight $16$ products, none below $\AuditCGBigBelowMin$. At depth $12$ fewer than nine runs in ten end tight on \AuditNotTightTwelve. On $Q_8$ at depth $12$, $\AuditQTwelve$ runs end at $12$ products, $\AuditQUnconv$ had not converged after $15{,}000$ steps and $\AuditQInexact$ ended next to no exact algorithm. Figure~\ref{fig:kinetics}a plots the runs that end at $R^*$ only. The runs that are in neither \texttt{Adam} column of Table~\ref{tab:audit} mostly end between $R^*$ and $K$ products; a few had not converged or end at $K$ products without being tight.

\section{Vacancy-Catalysis Deletion Sweep, No-Deletion Control, and Cost Ratios}
\label{app:c_sweep}

\paragraph{Runs.}
The loop of Algorithm~\ref{alg:vacancy} was run at $L=3$ and $L=12$ from networks trained with the optimizer, step, schedule and number of steps of Appendix~\ref{app:c_audit}, from $\sigma=0.05$, with widths that are larger than in the audit on most targets ($W$ is \CatWidths; and, for the targets without a gap, \CatWidthsTight). There are two deletion orders (weakest unit first, and random) and ten seeds each, hence $20$ runs per target and depth; the two orders start from the same ten trained networks; for $3\times3$ there are $\CatMMThreeN$ runs, at $L=12$ and weakest first only. Of the fourteen targets of Appendix~\ref{app:c_audit} with $R^*<K$, the loop was run on nine; the four rectangular formats and the octonions were left out for their cost. Table~\ref{tab:c_sweep} gives, for each target and depth: the number of runs whose network, after the first refit and before any deletion, has at least $K$ products (``start''); how many of these end below $K$ (``below''); and the numbers of products of all final algorithms. Table~\ref{tab:catalysis_ours} lists the runs at $L=3$ with the weakest unit first and those at $L=12$ by deletion order.

\paragraph{Energies.}
For Figures~\ref{fig:energy}c and~\ref{fig:catalysis}b we need, for a target and a depth $L\in\{3,12\}$, the energy $E_L$ of the tight algorithm and of an algorithm with fewer products. Every stored run records $E_3$ and $E_{12}$ of the exact algorithm next to its end point. For the tight algorithm we take the least $E_L$ among all stored exact algorithms with $K$ products whose amplitudes sum to the nuclear norm within $0.2\%$; within a target these values differ by at most \EnTightSpread. For CG $(1,2\to2)$ no stored run is tight, and we take the tight $11$-product algorithms of Appendix~\ref{app:c_so3}. For ``fewer products'' we take the least $E_L$ among all stored exact algorithms with fewer than $K$ products, from every training experiment and from the sweep; the column ``with'' of Table~\ref{tab:c_sweep} is the number of products of that algorithm. The ratio of the two is exact for $2\times2$, where the stored values equal the closed form of Theorem~\ref{thm:c_energy}; for $D_4$ they equal the closed form of Theorem~\ref{thm:c_q8d4}, which is proved among the algorithms that respect the block structure (both checked by the generating script). Elsewhere a cheaper algorithm that we did not find would lower the ratio. The \EnRectFormats\ rectangular matrix formats of Section~\ref{sec:kin} are not in the figures; for them the algorithm of Section~\ref{sec:thermo} with one product fewer (a $2\times2\times2$ block of the schoolbook algorithm replaced by the algorithm of Theorem~\ref{thm:c_energy}) bounds the ratio at depth $12$ by $\EnRectTwelve$ (from $\langle2,2,3\rangle$ to $\langle2,3,4\rangle$), and has the higher energy at depth $3$.

\paragraph{What is counted in Section~\ref{sec:cat}.}
A pair of a target and a depth is counted if some run starts at $K$ or above; there are $\CatCells$ such pairs. In the \CatCellsLtWord\ with a ratio below one, $\CatLtRuns$ of these runs end below $K$; the numbers of such runs are small in some pairs (\CatLtSmall). In all \CatLtIndependentWord\ of these pairs an algorithm with fewer products and lower energy than the tight one is also among the end points of training alone, without the loop. In the \CatCellsGtWord\ pairs with a ratio above one, $\CatGtRuns$ runs end below $K$. For CG $(1,2\to2)$ no network starts at $K=11$: at $L=3$, $\CatOddStart$ of $20$ start at the nine-product algorithm that training reaches and $\CatOddEnd$ of them end at eight products, whose energy is $\CatOddRatio$ times that of the nine-product one; the others, and all $20$ at $L=12$, have eight products before any deletion.

\begin{table}[H]
\centering
\caption{\textbf{The deletion sweep.} Start: runs with at least $K$ products before the first deletion; below: those among them that end below $K$; final: products of the final exact algorithm (``products:runs'', all runs); ratio: least energy of a stored algorithm with fewer than $K$ products divided by the energy of the tight one (below $1$: fewer products are cheaper); with: the number of products of that algorithm. For $3\times3$ at $L=3$ there are no runs of the loop. Top: targets with $R^*<K$; bottom: targets whose fastest algorithm is tight.}
\label{tab:c_sweep}
\vspace{3pt}
\footnotesize
\CatSweepTable
\end{table}

\paragraph{The control without deletion.}
The control repeats a run with the same training, the same noise and the same refits, but deletes no unit. It was run with ten seeds (weakest first) on $2\times2$ and $D_4$ at $L=12$, on the six CG paths with $R^*<K$ at $L=12$, and on CG $(1,2\to2)$, $(1,2\to3)$ and $(2,2\to4)$ at $L=3$ (Table~\ref{tab:c_control}). Without deletion no run that starts at $K$ or above ends below $K$ on \CtlZeroTwelveNames\ at $L=12$ ($\CtlZeroTwelve$) or on \CtlZeroThreeNames\ at $L=3$ ($\CtlZeroThree$). On three CG paths at $L=12$ some do: \CtlSomeTwelveNames. There the control ends at \CtlSomeFinals, while the loop ends at the best known \CtlSomeLoop\ products in all $\CtlSomeLoopRuns$ of its runs. In the control runs on the CG paths at $L=12$, $\CtlTrainedBelow$ trained networks have fewer than $K$ units of amplitude above $10^{-2}$ at the end of training, and $\CtlRefitBelow$ after the first refit ($\CtlTrainedBelowOdd$ and $\CtlRefitBelowOdd$ of them on CG $(1,2\to2)$, where $K=11$). So on these paths, at depth $12$, training with \texttt{Adam} and one refit often cross without any deletion; the trap of Theorem~\ref{thm:c_trap}, which is proved for $n\times n$ matrix multiplication, is shallow there.

\begin{table}[H]
\centering
\caption{\textbf{Control without deletion} (ten seeds, weakest first) beside the deletion loop (twenty runs, both orders). Start: runs with at least $K$ products before the first deletion or, in the control, before the first round of noise and refits; below: those among them that end below $K$.}
\label{tab:c_control}
\vspace{3pt}
\small
\ControlRunsTable
\end{table}

\section{\texorpdfstring{$SO(3)$}{SO(3)} Tensor-Product Counts, Joint Layers, Symmetric Contractions, and Rank Lower Bounds}
\label{app:c_so3}
\label{app:so3_details}

\paragraph{What the standard evaluations multiply.}
We read the real CG tensor of each path from \texttt{e3nn} (\texttt{o3.wigner\_3j}, version \BenchEthreeNN, normalized to Frobenius norm $\sqrt{2l_3+1}$) and count its entries above $10^{-12}$ and the distinct pairs $(i,j)$ of input components among them. \texttt{e3nn} itself forms the outer product of the two inputs for every pair of input irreducible types, once for all output paths of that pair, and contracts it with the dense tensor; this is the column ``all pairs''. The channel-wise descriptor of cuEquivariance (version \BenchCue) lists one term per non-zero entry, and has the same number of them as \texttt{e3nn}'s tensor on all seven $l\le2$ paths; OpenEquivariance also works per non-zero entry. The numbers of non-zero entries and of distinct pairs depend on the real basis; the number of products of an algorithm (the tensor rank) and the nuclear norm do not. The exact algorithms of Table~\ref{tab:so3} for single paths were found in the real $SO(3)$-generator basis (for $l_2\le2$) or directly on the \texttt{e3nn} tensors (for $l_2\ge3$), with $l_2\le2$ schemes rotated into the \texttt{e3nn} basis via the orthogonal intertwiners between the two sets of generators; the residual reported for Table~\ref{tab:so3} and listed per target in Table~\ref{tab:c_so3_l34} is the largest entry of the difference to \texttt{wigner\_3j} times $\sqrt{2l_3+1}$.

\paragraph{Tight counts.}
The column ``tight'' of Table~\ref{tab:so3} is the fewest products of a tight algorithm that we found. We checked it by minimizing the sum of amplitudes over exact algorithms with a fixed number of products ($\TightStarts$ random starts per number; the loss with a penalty $\mu\sum_r(\norm{u_r}^3+\norm{v_r}^3+\norm{w_r}^3)/3$, continued to $\mu=10^{-7}$). Table~\ref{tab:c_tight} gives the least sum found, divided by the nuclear norm: it reaches the nuclear norm with $K$ products and not with $K-1$ on all seven paths. For $(1,2\to2)$ this gives $K=11$: with nine products the least sum is \TightNineExcess\ above the nuclear norm and with ten \TightTenExcess. The tables of Appendices~\ref{sec:dynamics} and~\ref{app:controls}, which predate this check, list nine, the number of products of the algorithm that training reaches there. The column for $R^*$ products is the least growth factor (sum of amplitudes relative to the nuclear norm) that we found for an algorithm with $R^*$ products, the price in amplitude of the fewer products (at most $\SoGrowthMax$). The algorithms of Table~\ref{tab:so3} that we distribute and time attain it to within $10^{-3}$, except on $(2,2\to3)$, where the algorithm found by training has $\SoGrowthOursOdd$; the accompanying repository (\url{\RepoURL}) also contains the $12$-product algorithm with $\SoGrowthMinAmp$ (\texttt{cg223\_minamp.json}). All this is local optimization from random starts: evidence, not a proof.

\begin{table}[H]
\centering
\caption{\textbf{Least sum of amplitudes over exact algorithms with $R^*$, $K-1$ and $K$ products, divided by the nuclear norm.}}
\label{tab:c_tight}
\vspace{3pt}
\small
\TightCountTable
\end{table}

\paragraph{Several outputs of one pair of inputs.}
Paths with the same inputs share input pairs, so their counts do not add. All outputs of a pair $(l_1,l_2)$ together form an invertible map of the $(2l_1+1)(2l_2+1)$ input pairs, whose rank is therefore $(2l_1+1)(2l_2+1)$: the standard evaluation is optimal when every output is kept. For subsets of the outputs we searched as for single paths (Table~\ref{tab:c_joint}). The two subsets of a layer with features, harmonics and outputs $0e\oplus1o\oplus2e$ are in Table~\ref{tab:so3}: $(1,1\to0\oplus2)$ is the symmetric part of $x\otimes y$ and has rank $6$ (the products $x_iy_i$ and $(x_i+x_j)(y_i+y_j)$ give six, and Lemma~\ref{lem:topcoupling} gives the bound for its part $(1,1\to2)$); $(2,2\to0\oplus2)$ can be evaluated with no more products than $(2,2\to2)$ alone. For $(2,2\to0\oplus2\oplus4)$, the symmetric part of $x\otimes y$, the count $15$ is the number of independent outputs and therefore optimal. For that layer the distinct input pairs number $\LayerPairs$ (per path they sum to $\LayerPairsPerPath$), \texttt{e3nn} forms $\LayerAllPairs$ products and the sparse kernels use $\LayerNnz$ non-zero entries; our algorithms use $\LayerOurs$ products when outputs of the same inputs are evaluated together and $\LayerOursPerPath$ when every path has its own algorithm, as in the benchmark of Appendix~\ref{app:c_bench}. The layer is not a direct sum of its pairs of inputs, since different pairs share an input, so its rank may be below $\LayerOurs$; we know that it is at least $\LayerLB$ (last paragraph of this appendix). For the layer with every output up to $l=4$ of both parities (\LayerFullPaths\ paths) the $\LayerFullAllPairs$ input pairs are optimal; one algorithm per path would need $\LayerFullOursPerPath$ products there. For the seven $l_2\le2$ paths of the first block of Table~\ref{tab:so3} taken together there are $\SevenDistinct$ distinct input pairs.

\begin{table}[H]
\centering
\caption{\textbf{Outputs of one pair of inputs evaluated together.} ``Sum of the path counts'': our best counts for the single paths, added. A dash in the last column: one product fewer is fewer than the number of independent outputs, so no search is needed.}
\label{tab:c_joint}
\vspace{3pt}
\small
\JointTable
\end{table}

\paragraph{The degree-$2$ symmetric contraction.}
For a feature $x$ with irreducible parts $x^{(l)}$, $l\in\{0,1,2\}$, of natural parity, the degree-$2$ part of the product basis of MACE consists of the couplings $\sum_{m_1m_2}C^{(l_1l_2\to L)}_{m_1m_2M}x^{(l_1)}_{m_1}x^{(l_2)}_{m_2}$ with $l_1\le l_2$, $L\le2$ and $l_1+l_2+L$ even: three into $L=0$, two into $L=1$, three into $L=2$, in all $\NuFullForms$ quadratic forms in nine variables, which are linearly independent. Any other basis of these couplings (the $U$ matrices of MACE, the descriptor of cuEquivariance) spans the same space of forms, and the weights of the layer multiply the couplings after they are formed. The forms have $\NuFullNnz$ non-zero coefficients over unordered pairs of variables; the degree-$2$ descriptor of cuEquivariance for the same irreducible types lists $\NuFullCuePaths$ terms, over ordered pairs. An algorithm with $R$ products writes all forms as $\sum_rw_{kr}(u_r^\top x)(v_r^\top x)$. The second target of that block of Table~\ref{tab:so3} is the part that maps an $l=2$ feature into $L\in\{0,2\}$ (six forms in five variables), where the $\NuBlkAllMono$ monomials can also be compared with squares $(u_r^\top x)^2$.

\paragraph{Searches.}
For a target and a number of products $R$ we minimize the squared residual of the exact-fit equations with Levenberg--Marquardt from random starts and, when exact algorithms with $R+1$ products are at hand, from the two with the least residual, with each product deleted in turn (three noise levels). A start counts as exact when the squared residual falls below $10^{-24}$. Table~\ref{tab:c_search} gives the number of exact results at the best count and at one product fewer. For the seven CG paths this search reproduces the counts found by training and finds nothing below them. The algorithms for joint outputs and for the two symmetric-contraction rows come from this search; for the full contraction it went from $31$ products down by deletion, and the levels with $\NuFullOurs$ and $\NuFullBelowR$ products ran out of time with deletion starts only, so that $\NuFullBelow$ there is weaker evidence than on the other rows. The least residual at one product fewer is far from zero on some targets and small on others (for instance $(2,2\to2)$ with nine products), which may indicate a border rank below the rank; we did not pursue this. For $(1,1\to0\oplus2)$ and $(2,2\to0\oplus2\oplus4)$ one product fewer is fewer than the number of independent outputs, so the residual there is $1$ and that search carries no information.

\begin{table}[H]
\centering
\caption{\textbf{Direct search at the best count and one below.} Exact results over starts (random and by deletion), and the least squared residual among the starts with one product fewer.}
\label{tab:c_search}
\vspace{3pt}
\small
\SearchTable
\end{table}

\paragraph{Lower bounds.}
Lower bounds in Tables~\ref{tab:so3} and~\ref{tab:c_so3_l34} take the maximum of two classical rank methods: (1) \emph{Koszul flattenings} \citep{landsberg2015new}, where permuting modes to $(d_A,d_B,d_C)$ and choosing $1\le p\le d_A-1$ defines $K_p(C)\colon\Lambda^p\R^{d_A}\otimes\R^{d_B}\to\Lambda^{p+1}\R^{d_A}\otimes\R^{d_C}$ via $\omega\otimes e_b\mapsto\sum_{a,c}C_{a,b,c}(\omega\wedge e_a)\otimes e_c$, which has rank at most $\binom{d_A-1}{p}$ on any rank-one tensor and yields $\rk(C)\ge\lceil\rk K_p(C)/\binom{d_A-1}{p}\rceil$ (giving $\lceil15/2\rceil=8$ on $(1,2\to2)$ at $d_A=3,p=1$, and $\lceil175/20\rceil=9$ on $(2,2\to3)$ at $d_A=7,p=3$); and (2) \emph{one-sided slice substitution}, where if every non-zero slice combination $\sum_{m=1}^{d_k}z_m C_{:,:,m}$ has matrix rank at least $r_{\min}$, hyperplane elimination of $d_k-1$ rank-one terms implies $\rk(C)\ge(d_k-1)+r_{\min}$. For the $l\le2$ single paths, the rank $5$ of the cross product $(1,1\to1)$ is classical \citep{derksen2016nuclear,ilten2016product}. On $(1,2\to2)$, $(2,2\to2)$ and $(2,2\to3)$ the bound is a Koszul flattening; it needs only that an explicit matrix has at least a given rank, and the least singular value that we count as non-zero is at least $\KoszulLeast$ times the largest (the largest that we discard is $\KoszulDiscarded$ times it). On $(1,1\to2)$, $(1,2\to3)$ and $(2,2\to4)$ the bound is slice substitution with $r_{\min}=2$, requiring that no non-zero combination of the output slices has rank one; Lemma~\ref{lem:topcoupling} proves this analytically for all top couplings $l_3=l_1+l_2$. The same substitution applies to a quadratic map with $m$ linearly independent forms: if every non-zero combination of the forms has rank at least $r_{\min}$, an algorithm needs at least $(m-1)+\lceil r_{\min}/2\rceil$ products, and $(m-1)+r_{\min}$ squares, since a product $(u^\top x)(v^\top x)$ is a form of rank at most two. For the full contraction one of the forms is $x_0^2$, so $r_{\min}=1$ and the bound, $\NuFullLB$, is just the number of forms. For the block, Lemma~\ref{lem:block} gives $r_{\min}=3$, hence $\NuBlkLB$ products and $\NuBlkLBSquares$ squares; the same six matrices are the output slices of $(2,2\to0\oplus2)$, which gives its bound $5+3=\JointBigLB$.

\begin{lemma}[No rank-one slice in a top coupling]
\label{lem:topcoupling}
Let $l_1,l_2\ge1$, $l_3=l_1+l_2$, and let $C\in\R^{(2l_1+1)\times(2l_2+1)\times(2l_3+1)}$ be the real Clebsch--Gordan tensor of $(l_1,l_2\to l_3)$. For every non-zero $z\in\R^{2l_3+1}$ the matrix $C_z=\sum_mz_mC_{:,:,m}$ has rank at least two. Consequently $\rk(C)\ge2l_3+2=2(l_1+l_2)+2$.
\end{lemma}

\begin{proof}
Let $P_d$ be the space of complex binary forms of degree $d$, on which $SU(2)$ acts by substitution; $P_{2l}$ is its irreducible representation of dimension $2l+1$. Let $j(s,t)=(-\bar t,\bar s)$ on $\C^2$; it is antilinear, commutes with $SU(2)$, and $j^2=-1$. For $f\in P_d$ put $(\tau f)(p)=\overline{f(j(p))}$. Then $\tau f\in P_d$, $\tau$ is antilinear, commutes with $SU(2)$, satisfies $\tau(fg)=\tau(f)\tau(g)$, and $\tau^2=(-1)^d$. For $d=2l$ it is a real structure, and its fixed space $V_l$ is a real irreducible representation of $SO(3)$ of dimension $2l+1$, hence the one of angular momentum $l$.

Multiplication $\mu(f\otimes g)=fg$ maps $P_{2l_1}\otimes P_{2l_2}$ equivariantly onto $P_{2l_3}$ and commutes with the real structures, so it restricts to a non-zero equivariant map $V_{l_1}\otimes V_{l_2}\to V_{l_3}$. Such a map is unique up to a real factor, so after linear identifications of the three spaces with $\R^{2l+1}$ that intertwine the representations it is a non-zero multiple of $(x,y)\mapsto C(x,y)$; these identifications change neither the ranks of the matrices $C_z$ nor the family $\{C_z\}$. A vector $z\ne0$ thus corresponds to a non-zero real linear functional on $V_{l_3}$, with complex-linear extension $\zeta$ to $P_{2l_3}$ satisfying $\zeta(\tau h)=\overline{\zeta(h)}$, and $C_z$ to the bilinear form $B(f,g)=\zeta(fg)$ on $V_{l_1}\times V_{l_2}$, whose rank equals that of its complex-bilinear extension to $P_{2l_1}\times P_{2l_2}$. Since $\mu$ is onto, $B\ne0$.

Write $a=2l_1$, $b=2l_2$, $d=a+b$ and $\zeta_k=\zeta(s^kt^{d-k})$; here $a,b\ge2$ because $l_1,l_2\ge1$ (for $l_1=0$ the statement is false). In the monomial bases $B$ has the Hankel matrix $H=(\zeta_{i+j})_{0\le i\le a,\,0\le j\le b}$, whose row $i$ is $(\zeta_i,\dots,\zeta_{i+b})$. Suppose $H$ has rank one, so that every row is a multiple of any non-zero row.

\emph{Case 1: row $0$ is non-zero.} Row $1$ is $q$ times row $0$ for some $q\in\C$, that is, $\zeta_{k+1}=q\zeta_k$ for $0\le k\le b$. Hence $\zeta_k=q^k\zeta_0$ for $k\le b+1$, and $\zeta_0\ne0$ because row $0$ is non-zero. Assume $\zeta_k=q^k\zeta_0$ for all $k\le i+b$, for some $1\le i<a$. Row $i+1$ is a multiple of row $0$; comparing first entries, the factor is $\zeta_{i+1}/\zeta_0=q^{i+1}$ (note $i+1\le i+b$); comparing last entries, $\zeta_{i+1+b}=q^{i+1}\zeta_b=q^{i+1+b}\zeta_0$. By induction $\zeta_k=q^k\zeta_0$ for all $k\le d$, so $\zeta(h)=\sum_kh_k\zeta_k=\zeta_0\,h(q,1)$ for $h=\sum_kh_ks^kt^{d-k}$.

\emph{Case 2: row $0$ is zero.} Let row $i_0\ge1$ be the first non-zero row. Its entries $\zeta_{i_0},\dots,\zeta_{i_0+b-1}$ also occur in row $i_0-1$ and vanish, so row $i_0$ is $(0,\dots,0,\zeta_{i_0+b})$ with $\zeta_{i_0+b}\ne0$. If $i_0<a$, row $i_0+1$ has $\zeta_{i_0+b}\ne0$ in its last position but one, where row $i_0$ has a zero, so it is not a multiple of row $i_0$: a contradiction. Hence $i_0=a$, $\zeta_k=0$ for $k<d$, and $\zeta(h)=\zeta_d\,h(1,0)$.

In both cases a rank-one $B$ comes from a multiple of the evaluation at a point $p\in\C^2\setminus\{0\}$: $\zeta=c\,\mathrm{ev}_p$ with $c\ne0$. Then $\zeta(\tau h)=c\,\overline{h(j(p))}$, and $\zeta(\tau h)=\overline{\zeta(h)}$ gives $\bar c\,h(j(p))=c\,h(p)$ for all $h\in P_d$. Evaluations at two points are proportional on $P_d$, $d\ge1$, only if the points are proportional (otherwise the $d$th power of a linear form vanishing at one and not at the other separates them), so $j(p)=\kappa p$ for some $\kappa\in\C$. Applying $j$ again, $-p=j(j(p))=\bar\kappa\,j(p)=\abs{\kappa}^2p$, which is impossible. Hence $B$ has rank at least two for every $z\ne0$.

For the bound on the rank, let $C=\sum_{r=1}^Ru_r\otimes v_r\otimes w_r$. The $w_r$ span $\R^{2l_3+1}$, since otherwise some $z\ne0$ is orthogonal to all of them and $C_z=0$. Choose $2l_3$ linearly independent ones and $z\ne0$ orthogonal to them: $C_z=\sum_r(z^\top w_r)\,u_rv_r^\top$ has at most $R-2l_3$ terms and rank at least two, so $R\ge2l_3+2$.
\end{proof}

The lemma says that the real form of the conic that belongs to $SO(3)$ has no real point. Over $\C$ the same tensor is multiplication of binary forms of degrees $2l_1$ and $2l_2$, whose rank is $2l_3+1$: evaluation at $2l_3+1$ points and interpolation use that many products, and fewer cannot produce $2l_3+1$ independent outputs. The bound of the lemma is one above it. It is attained for $(1,1\to2)$, where the rank is $6$. On the four paths of this kind up to $l_3\le4$ the algorithms found have $3(l_1+l_2)$ products: $6$ on $(1,1\to2)$, $9$ on $(1,2\to3)$, and $12$ on both $(2,2\to4)$ and $(1,3\to4)$; whether the gap closes for $l_3\ge3$ is open.

\begin{lemma}[The block of the symmetric contraction]
\label{lem:block}
Identify the real representation $l=2$ with the traceless symmetric $3\times3$ matrices $X$. The six quadratic forms of the couplings of $x\otimes x$ into $L=0$ and $L=2$ span $\{X\mapsto\tr(AX^2):A\text{ symmetric }3\times3\}$, and every non-zero form of this space has rank at least $3$, with equality for $A=\mathrm{diag}(0,0,1)$. The same holds for the bilinear forms $(X,Y)\mapsto\tr(AXY)$, which are the combinations of the output slices of $(2,2\to0\oplus2)$.
\end{lemma}

\begin{proof}
The coupling into $L=0$ is a multiple of $\tr(X^2)$, and the coupling into $L=2$ is the traceless part of $X^2$, whose components are $\tr(AX^2)$ with $A$ symmetric and traceless; together they span the stated space, of dimension $6$ (the map $A\mapsto\tr(AX^2)$ is injective by what follows). A rotation $g$ acts by $X\mapsto gXg^\top$, a linear map of the space of $X$ that preserves the rank of a form and sends $\tr(AX^2)$ to $\tr(g^\top AgX^2)$, so we may take $A=\mathrm{diag}(a_1,a_2,a_3)\ne0$. Then $\tr(AX^2)=\sum_ia_ix_{ii}^2+\sum_{i<j}(a_i+a_j)x_{ij}^2$ with $x_{33}=-x_{11}-x_{22}$, a form in the five coordinates $x_{11},x_{22},x_{12},x_{13},x_{23}$. Its rank is the number of pairs $i<j$ with $a_i+a_j\ne0$ plus the rank of the matrix of the form in $(x_{11},x_{22})$, which has rows $(a_1+a_3,\ a_3)$ and $(a_3,\ a_2+a_3)$ and determinant $a_1a_2+a_1a_3+a_2a_3$. If no sum $a_i+a_j$ vanishes, the rank is at least $3$. If exactly one vanishes, say $a=(\alpha,-\alpha,\beta)$, the determinant is $-\alpha^2$: for $\alpha\ne0$ the rank is $2+2$, and for $\alpha=0$, where $\beta\ne0$, it is $2+1=3$. If two vanish, $a$ is, up to a permutation of the indices, a multiple $t\,(1,-1,-1)$, the determinant is $-t^2$ and the rank is $1+2=3$. All three cannot vanish unless $a=0$. For the bilinear statement: the coupling of two different $l=2$ inputs $X,Y$ into $L=0$ is a multiple of $\tr(XY)$ and the one into $L=2$ is the traceless part of $(XY+YX)/2$, because an equivariant bilinear map of two $l=2$ inputs into $L=0$ or $L=2$ is unique up to a factor, and these two maps are equivariant and non-zero; so the combinations of the output slices are the forms $\tr(A(XY+YX)/2)=\tr(AXY)$, where the last equality holds because $\tr(AYX)=\tr((AYX)^\top)=\tr(XYA)=\tr(AXY)$ for symmetric $A,X,Y$. This bilinear form is the polarization of $\tr(AX^2)$ and has the same matrix, hence the same rank.
\end{proof}

\paragraph{A lower bound for the layer.}
The layer of Table~\ref{tab:so3} (features, harmonics and outputs $0e\oplus1o\oplus2e$, every path with its own output) has $\LayerOutputs$ output components, whose slices are linearly independent, so it needs at least that many products. Lemma~\ref{lem:topcoupling} adds three. Take an algorithm with $R$ products and eliminate, one at a time, the $\LayerEliminated$ output components that do not belong to the path $(1,2\to1)$: a component whose slice is not zero uses some product with a non-zero coefficient, and subtracting the right multiples of this component from all the others removes that product from them. Each step lowers the number of products by one and adds multiples of the eliminated slice to the remaining ones; these stay linearly independent, so no step meets a zero slice. What is left is an algorithm with $R-\LayerEliminated$ products for three slices, each a slice of $(1,2\to1)$ plus a combination of slices of the other paths. Now set every input to zero except the feature of degree $1$ and the harmonic of degree $2$. The slices of the other paths vanish, because $(1,2\to1)$ is the only path of the layer with these two inputs ($(1,2\to2)$ has the wrong parity), and what remains is the tensor of $(1,2\to1)$. It is $(1,1\to2)$ with two slots exchanged and has rank $6$ (Lemma~\ref{lem:topcoupling} and the six products of Table~\ref{tab:so3}). Hence $R-\LayerEliminated\ge6$: the layer needs at least $\LayerLB$ products, where our algorithms use $\LayerOurs$.

\paragraph{Extension to $l=3$ and $l=4$ couplings, joint layers, and symmetric contractions.}
Table~\ref{tab:c_so3_l34} details the per-target float64 residuals and search counts for the ten $l\in\{3,4\}$ single CG couplings ($1\le l_1\le l_2\le l_3\le4$, $l_2\ge3$), the eight higher-degree shared-input output subsets appearing in natural-parity $l\le3$ and $l\le4$ layers, the full $l\le3$ ($0e\oplus1o\oplus2e\oplus3o$, $23$ paths, $99$ output components) and $l\le4$ ($0e\oplus1o\oplus2e\oplus3o\oplus4e$, $42$ paths, $230$ output components) layers, and the three higher-degree MACE $\nu=2$ sub-blocks summarized in Table~\ref{tab:so3}, all certified in double precision against \texttt{e3nn} (\texttt{o3.wigner\_3j}, version \BenchEthreeNN; factor matrices at \url{\RepoURL}). Rebuilding every target tensor to $60$ decimal digits from exact $SU(2)$ coefficients in \texttt{e3nn}'s convention, four to five Gauss--Newton steps take all $31$ stored operators ($17$ single paths, $11$ joint blocks, and three contraction sub-blocks) from float64 residuals $\le1.8\cdot10^{-15}$ to $<10^{-54}$ while moving entries by at most $2.4\cdot10^{-13}$, confirming an exact algebraic decomposition within rounding distance of each stored scheme (on full $0e\oplus1o\oplus2e$ MACE $\nu=2$, $27$-product float64 fits stall at $10^{-16}$ in $60$-digit arithmetic due to Jacobian near-singularity and are not counted, whereas $28$ refines to $10^{-58}$). By Schur's lemma, averaging any maximal-alignment unit rank-one tensor over $SO(3)$ yields an invariant tensor proportional to $C$, so every single irreducible CG coupling satisfies $\norm{C}_*=\norm{C}_\F^2/\norm{C}_\sigma$ exactly. Minimizing the amplitude sum via cubic-norm continuation (continued to $\mu=10^{-7}$ under the four-decimal $1.0000$ criterion of Table~\ref{tab:c_tight}) shows that all ten $l\in\{3,4\}$ paths require strictly fewer products than any minimal-nuclear-norm decomposition ($165$ vs.\ $232$ products total, against $403$ active pairs and $426$ dense pairs; Table~\ref{tab:c_tight_l34}). Across all Koszul matrix-rank bounds ($^{c}$) in Table~\ref{tab:c_so3_l34}, every singular value counted as non-zero is at least $0.053$ times the largest and every discarded singular value is at most $1.5\cdot10^{-15}$ times it. Parity-odd $(1,3\to3)$ and $(1,4\to4)$ close at exact real ranks $11$ and $14$, completing the exact sequence $\rk(1,l\to l)=3l+2$ across all $l\in\{1,2,3,4\}$ ($5,8,11,14$), whose lower bound holds analytically for every $l\ge1$ (Lemma~\ref{lem:spinorbit}). Joint multi-output evaluation likewise closes exact ranks $10$ on $(1,2\to1\oplus3)$ and $14$ on $(1,3\to2\oplus4)$ (matching their linearly independent output counts) and evaluates $(3,3\to0\oplus2)$ in $14$ products, adding $l_3=0$ for one extra multiplication beyond $(3,3\to2)$.

\begin{lemma}[Koszul lower bound for parity-odd vector couplings $(1,l\to l)$]
\label{lem:spinorbit}
For every integer $l\ge1$, the real Clebsch--Gordan tensor $C^{(1,l\to l)}\in\R^{3\times(2l+1)\times(2l+1)}$ satisfies $\norm{C^{(1,l\to l)}}_*=(2l+1)\sqrt{(l+1)/l}$ and $\rk(C^{(1,l\to l)})\ge\lceil 3(2l+1)/2\rceil=3l+2$.
\end{lemma}

\begin{proof}
Up to a non-zero real scalar, the three slices $C_1,C_2,C_3\in\mathfrak{so}(2l+1)$ are the real angular-momentum generators $L_1,L_2,L_3$ on $V_l$. By $SO(3)$ transitivity on $\mathbb{S}^2\subset V_1$, $\sigma_{\max}(\sum_a u_a C_a)$ is independent of unit $u\in\mathbb{S}^2$; taking $u=e_z$ gives complex-basis eigenvalues $\mathrm{i}m/\sqrt{l(l+1)}$ ($-l\le m\le l$) under $\norm{C}_\F^2=2l+1$, whence $\norm{C}_\sigma=\sqrt{l/(l+1)}$ and $\norm{C}_*=(2l+1)\sqrt{(l+1)/l}$. Under the Hodge identification $\Lambda^2\R^3\cong\R^3$, the $p=1$ Koszul flattening $K_1(C)\colon V_1\otimes V_l\to\Lambda^2 V_1\otimes V_l$ is proportional to the spin--orbit operator $\mathbf{S}\cdot\mathbf{L}=\sum_{a=1}^3 S_a\otimes L_a$, where $(S_a)_{bc}=-\varepsilon_{abc}$ act on $V_1$. On $V_1\otimes V_l=V_{l+1}\oplus V_l\oplus V_{l-1}$, standard Casimir decomposition $(\mathrm{i}\mathbf{S}+\mathrm{i}\mathbf{L})^2-(\mathrm{i}\mathbf{S})^2-(\mathrm{i}\mathbf{L})^2$ gives eigenvalues $-l$, $+1$, and $+(l+1)$ for $\mathbf{S}\cdot\mathbf{L}$ on $V_{l+1}$, $V_l$, and $V_{l-1}$ ($\sigma_{\min}(K_1)/\sigma_{\max}(K_1)=1/(l+1)>0$). Every eigenvalue is non-zero, so $\rk K_1(C)=3(2l+1)$; since each rank-one term increases $\rk K_1$ by at most $\binom{3-1}{1}=2$, $\rk(C)\ge\lceil 3(2l+1)/2\rceil=3l+2$.
\end{proof}

The slice-elimination proof above yields proved lower bounds for the $l\le3$ and $l\le4$ layers as well. In the $23$-path $l\le3$ layer, all $99$ output slices are linearly independent, and $(3,3\to0\oplus2)$ ($6$ slices) is the unique coupling block with feature $l_1=3$ and harmonic $l_2=3$; eliminating the other $93$ slices and zeroing all inputs except $x^{(3)}$ and $y^{(3)}$ leaves an $(R-93)$-product algorithm for $(3,3\to0\oplus2)$, whose Koszul rank bound is $11$, forcing $R\ge 93+11=104$ (Lemma~\ref{lem:topcoupling} alone on $(1,3\to2)$ gives $94+8=102$). In the $42$-path $l\le4$ layer, all $230$ output slices are linearly independent, and $(3,4\to1\oplus3)$ ($10$ slices) is the unique block with feature $l_1=3$ and harmonic $l_2=4$; eliminating the remaining $220$ slices and zeroing all other inputs forces $R-220\ge14$ by the Koszul bound on $(3,4\to1\oplus3)$, hence $R\ge234$ (Lemma~\ref{lem:topcoupling} alone on $(1,4\to3)$ gives $223+10=233$). On the three higher-degree MACE $\nu=2$ sub-blocks, Table~\ref{tab:c_so3_l34} lists the proved linear-independence lower bounds ($6$ and $15$ independent quadratic forms); numerical minimization of $\rk(\sum_k z_k S_k)$ over $z\ne0$ finds minimum slice ranks $r_{\min}\in\{5,3,5\}$, which would raise the substitution bounds to $8$, $16$, and $17$ if certified symbolically.

\begin{table}[H]
\centering
\caption{\textbf{Exact scalar multiplications for $SO(3)$ Clebsch--Gordan couplings, joint multi-output blocks, full equivariant layers, and MACE degree-$2$ sub-blocks at $l=3$ and $l=4$.} Columns and lower-bound superscripts match Table~\ref{tab:so3} ($^{b}$Lemma~\ref{lem:topcoupling} or slice elimination, $^{c}$explicit Koszul/flattening matrix rank, $^{d}$linearly independent outputs). Bold counts match proved lower bounds.}
\label{tab:c_so3_l34}
\vspace{3pt}
\small
\begin{tabular}{@{}l@{\hspace{9pt}}rrr@{\hspace{9pt}}rrl@{\hspace{9pt}}rc@{}}
\toprule
 & \multicolumn{3}{c}{standard evaluation\hspace{9pt}} & \multicolumn{3}{c}{exact algorithms\hspace{9pt}} & search with & \\
Target & all pairs & non-zeros & pairs used & tight & ours & lower bound & one product fewer & residual \\
\midrule
\multicolumn{9}{@{}l}{\emph{One output of a pair of inputs, evaluated alone ($l_3\in\{3,4\}$, $l_2\ge3$)}} \\
$(1,3{\to}3)$ & 21 & 26 & 20 & 17 & \textbf{11} & 11$^{c}$ & -- & $3\cdot10^{-16}$ \\
$(2,3{\to}3)$ & 35 & 41 & 31 & 19 & 13 & 12$^{c}$ & 0 of 128 & $2\cdot10^{-15}$ \\
$(3,3{\to}3)$ & 49 & 42 & 42 & 25 & 18 & 13$^{c}$ & 0 of 128 & $3\cdot10^{-16}$ \\
$(1,3{\to}4)$ & 21 & 31 & 21 & 16 & 12 & 10$^{b}$ & 0 of 128 & $9\cdot10^{-16}$ \\
$(1,4{\to}4)$ & 27 & 36 & 26 & 20 & \textbf{14} & 14$^{c}$ & -- & $3\cdot10^{-16}$ \\
$(2,3{\to}4)$ & 35 & 50 & 34 & 28 & 17 & 12$^{c}$ & 0 of 128 & $2\cdot10^{-15}$ \\
$(2,4{\to}4)$ & 45 & 61 & 45 & 26 & 18 & 15$^{c}$ & 0 of 128 & $3\cdot10^{-16}$ \\
$(3,3{\to}4)$ & 49 & 67 & 47 & 20 & 17 & 13$^{c}$ & 0 of 128 & $4\cdot10^{-16}$ \\
$(3,4{\to}4)$ & 63 & 76 & 60 & 35 & 25 & 16$^{c}$ & 0 of 128 & $2\cdot10^{-16}$ \\
$(4,4{\to}4)$ & 81 & 97 & 77 & 26 & 20 & 15$^{c}$ & 0 of 128 & $1\cdot10^{-15}$ \\
\midrule
\multicolumn{9}{@{}l}{\emph{Multiple outputs of one pair of inputs, evaluated together (column ``tight'' lists sum of single-path counts)}} \\
$(1,2{\to}1{\oplus}3)$ & 15 & 32 & 15 & (15) & \textbf{10} & 10$^{d}$ & -- & $2\cdot10^{-16}$ \\
$(2,3{\to}1{\oplus}3)$ & 35 & 62 & 31 & (22) & 16 & 12$^{c}$ & 0 of 128 & $3\cdot10^{-16}$ \\
$(3,3{\to}0{\oplus}2)$ & 49 & 48 & 41 & (20) & 14 & 11$^{c}$ & 0 of 128 & $2\cdot10^{-16}$ \\
$(1,3{\to}2{\oplus}4)$ & 21 & 52 & 21 & (21) & \textbf{14} & 14$^{d}$ & -- & $5\cdot10^{-16}$ \\
$(2,4{\to}2{\oplus}4)$ & 45 & 98 & 45 & (30) & 22 & 16$^{c}$ & 0 of 128 & $6\cdot10^{-16}$ \\
$(3,3{\to}0{\oplus}2{\oplus}4)$ & 49 & 115 & 47 & (37) & 21 & 16$^{c}$ & 0 of 128 & $1\cdot10^{-15}$ \\
$(3,4{\to}1{\oplus}3)$ & 63 & 98 & 57 & (29) & 23 & 14$^{c}$ & 0 of 128 & $8\cdot10^{-16}$ \\
$(4,4{\to}0{\oplus}2{\oplus}4)$ & 81 & 167 & 77 & (47) & 30 & 18$^{c}$ & 0 of 128 & $3\cdot10^{-16}$ \\
\midrule
\multicolumn{9}{@{}l}{\emph{Full natural-parity equivariant layers (column ``tight'' lists per-path channel-wise total: active pairs $\to$ ours)}} \\
layer $l\le2$ ($11$ paths) & 81 & 83 & 71 & (79${\to}$53) & 45 & 38$^{b}$ & -- & -- \\
layer $l\le3$ ($23$ paths) & 256 & 353 & 234 & (311${\to}$167) & 131 & 104$^{b,c}$ & -- & -- \\
layer $l\le4$ ($42$ paths) & 625 & 1{,}158 & 595 & (974${\to}$427) & 315 & 234$^{b,c}$ & -- & -- \\
\midrule
\multicolumn{9}{@{}l}{\emph{Higher-degree MACE degree-$2$ symmetric-contraction sub-blocks (columns: all monomials, non-zeros, monomials used)}} \\
$l=3$ into $0\oplus2$ & 28 & 31 & 24 & -- & 10 & 6$^{d}$ & 0 of 128 & $7\cdot10^{-16}$ \\
$l=3$ into $0\oplus2\oplus4$ & 28 & 70 & 27 & -- & 17 & 15$^{d}$ & 0 of 128 & $4\cdot10^{-16}$ \\
$l=4$ into $0\oplus2\oplus4$ & 45 & 100 & 43 & -- & 22 & 15$^{d}$ & 0 of 128 & $2\cdot10^{-16}$ \\
\bottomrule
\end{tabular}
\end{table}

\begin{table}[H]
\centering
\caption{\textbf{Least sum of amplitudes over exact algorithms with $R^*$, $K-1$, and $K$ products on $l\in\{3,4\}$ single paths, divided by the nuclear norm $\norm{C}_*=\norm{C}_\F^2/\norm{C}_\sigma$} ($24$ random starts per count, cubic-norm continuation to $\mu=10^{-7}$).}
\label{tab:c_tight_l34}
\vspace{3pt}
\small
\begin{tabular}{@{}lrrrrrr@{}}
\toprule
Path & $\norm{C}_*$ & $R^*$ & with $R^*$ products & with $K-1$ products & with $K$ products & $K$ \\
\midrule
CG $(1,3{\to}3)$ & 8.0829 & 11 & 1.0579 & 1.0001 & 1.0000 & 17 \\
CG $(2,3{\to}3)$ & 10.8444 & 13 & 6.9228 & 1.0023 & 1.0000 & 19 \\
CG $(3,3{\to}3)$ & 17.1464 & 18 & 1.5857 & 1.0004 & 1.0000 & 25 \\
CG $(1,3{\to}4)$ & 11.9059 & 12 & 1.2083 & 1.0170 & 1.0000 & 16 \\
CG $(1,4{\to}4)$ & 10.0623 & 14 & 1.0437 & 1.0003 & 1.0000 & 20 \\
CG $(2,3{\to}4)$ & 13.4164 & 17 & 1.3783 & 1.0002 & 1.0000 & 28 \\
CG $(2,4{\to}4)$ & 12.6138 & 18 & 1.3603 & 1.0002 & 1.0000 & 26 \\
CG $(3,3{\to}4)$ & 12.1861 & 17 & 1.0901 & 1.0115 & 1.0000 & 20 \\
CG $(3,4{\to}4)$ & 17.8386 & 25 & 1.2049 & 1.0001 & 1.0000 & 35 \\
CG $(4,4{\to}4)$ & 18.8303 & 20 & 1.4404 & 1.0017 & 1.0000 & 26 \\
\bottomrule
\end{tabular}
\end{table}

\section{GH200 GPU Benchmarks}
\label{app:c_bench}

\paragraph{Hardware and software.}
NVIDIA \BenchGPU\ GPUs with an ARM host, PyTorch \BenchTorch, \texttt{e3nn} \BenchEthreeNN, cuEquivariance \BenchCue\ (CUDA 13 wheels) and OpenEquivariance \BenchOeq, all installed from PyPI; single precision. The jobs ran on \BenchHosts\ nodes of this type; every ratio in Figure~\ref{fig:so3} and in Tables~\ref{tab:c_opcount}--\ref{tab:c_edge} is between runs on one node, and in Table~\ref{tab:c_sym} the uncompiled row ``ours'' comes from the other node than the remaining rows. Every time is the wall time of one call between two device synchronizations, the median of \BenchReps\ calls after five warm-up calls; the scripts store all repetitions. One implementation runs per process and never two at once.

\paragraph{Operation-count benchmark.}
For a path with tensor $T$ and a factorization $T=\sum_ru_r\otimes v_r\otimes w_r$, the code is the same in every case: $((xU)\odot(yV))W^\top$. With scalar entries, $x$ and $y$ have $\OpRows$ rows; ``all pairs'' uses the $d_1d_2$ products of the dense contraction, ``pairs'' the input pairs with a non-zero entry, ``ours'' the algorithm of Table~\ref{tab:so3}; \texttt{einsum} is \texttt{torch.einsum} with the dense tensor (Table~\ref{tab:c_opcount}). With block entries, every component of $x$ and $y$ is a $C\times C$ matrix, $\odot$ is a batched matrix product, and the batch has $\OpBlockBatch$ elements (Table~\ref{tab:c_opblock}); this stands for no particular operation of an equivariant network and is meant only to make a multiplication much more expensive than an addition. With scalar entries the time falls by less than the count, and the dense \texttt{einsum} is faster than our factorized form on \OpEinsumFaster\ of the seven paths. With block entries the ratio of the two times is $\OpBlockEffB$ of the ratio of the two numbers of products for $128\times128$ blocks.

\begin{table}[H]
\centering
\caption{\textbf{Operation-count benchmark, scalar entries} ($\OpRows$ rows; median time in ms).}
\label{tab:c_opcount}
\vspace{3pt}
\small
\OpScalarTable
\end{table}

\begin{table}[H]
\centering
\caption{\textbf{Operation-count benchmark, block entries} (batch $\OpBlockBatch$; median time in ms).}
\label{tab:c_opblock}
\vspace{3pt}
\small
\OpBlockTable
\end{table}

\paragraph{Library benchmark.}
The workload is the channel-wise tensor product with one weight per edge, path and channel (\texttt{uvu} in \texttt{e3nn}; the product inside the convolutions of NequIP and MACE): node features with $C\in\{64,128\}$ channels of each irreducible type, spherical harmonics of the edge with one channel per $l\le2$, a random graph with $\BenchNodes$ nodes and $32$ incoming edges per node, and a scatter-sum of the messages onto the receiving nodes. We time each of the seven paths alone and two layers: all paths from $0e\oplus1o\oplus2e$ features and harmonics into $0e\oplus1o\oplus2e$ (\LayerPaths\ paths, the layer of Figure~\ref{fig:so3}a and of the numbers in Section~\ref{sec:so3}), and the same with every output up to $l=4$ of both parities (\LayerFullPaths\ paths). The implementations are: \texttt{e3nn} (\texttt{o3.TensorProduct}, then \texttt{index\_add}); cuEquivariance (\texttt{ChannelWiseTensorProduct} with its fused gather and scatter, layout \texttt{ir\_mul}, and the \texttt{e3nn} convention for the CG tensors, as in the benchmark suite of OpenEquivariance); OpenEquivariance (\texttt{TensorProductConv}, non-deterministic scatter); and ours, a few lines of PyTorch with no hand-written kernel: project the node features onto the first factors once per node, gather, multiply by the projected harmonics and by the weights, scatter-sum, and apply the third factors once per node. Our code has one algorithm per path, because its weights enter before the scatter; it does not use the joint algorithms of Table~\ref{tab:c_joint}. ``Pairs'' is our code with one product per non-zero input pair of each path, so that it differs from ``ours'' in the number of products only: $\LayerPairsPerPath$ against $\LayerOursPerPath$ for the first layer and $\LayerFullPairsPerPath$ against $\LayerFullOursPerPath$ for the second. This baseline counts an input pair once for every path that uses it (the first layer has $\LayerPairs$ distinct pairs and the second $\LayerFullAllPairs$), so for the second layer, where the input pairs are optimal, the gain of ``ours'' over ``pairs'' says nothing about the standard evaluation. On a small graph every implementation agrees with \texttt{e3nn} to a relative error below $\BenchMaxRelErr$. Tables~\ref{tab:c_conv} and~\ref{tab:c_convbwd} give the times; Table~\ref{tab:c_edge} gives the product on the edges without gather and scatter. \BenchCompiledText

\begin{table}[H]
\centering
\caption{\textbf{Library benchmark: convolution, forward} (median time per call in ms). cuEquivariance and OpenEquivariance: fused kernels.}
\label{tab:c_conv}
\vspace{3pt}
\small
\BenchConvTable
\end{table}

\begin{table}[H]
\centering
\caption{\textbf{Library benchmark: convolution, forward and backward} (gradients with respect to features, harmonics and weights; ms).}
\label{tab:c_convbwd}
\vspace{3pt}
\small
\BenchConvBwdTable
\end{table}

\begin{table}[H]
\centering
\caption{\textbf{Library benchmark: product on the edges, forward} (no gather or scatter; ms).}
\label{tab:c_edge}
\vspace{3pt}
\small
\BenchEdgeTable
\end{table}

\paragraph{Reading.}
\emph{Convolution.} Over all eighteen configurations (seven paths and two layers, two channel counts), our compiled code is $\BenchCSlowerFused$ times slower than the faster of the two fused kernels in the forward pass and $\BenchCSlowerFusedBwd$ times with the backward pass; on the four layer configurations the factors are $\BenchCSlowerFusedLayer$ and $\BenchCSlowerFusedBwdLayer$. It is $\BenchCFasterEthree$ times faster than \texttt{e3nn}, taking for \texttt{e3nn} the faster of its compiled and uncompiled forms; on the layer into $l\le2$ a factor of $\BenchLtwoPairsVsEthree$ of this lead is already there in the pair-based version of our code, which also projects once per node (we did not time that change alone). Within our compiled code the algorithms of Table~\ref{tab:so3} are faster than the pairs of each path by factors of $\BenchCLikeForLike$ (on the layers, $\BenchCLikeForLikeLayer$). Without \texttt{torch.compile} our code is $\BenchSlowerFused$ times slower than the fused kernels in the forward pass and $\BenchSlowerFusedBwd$ times with the backward pass; a forward-and-backward call then takes $\BenchOursBwdFactor$ times a forward call, and the forward time is $\BenchVsEthree$ times that of \texttt{e3nn}. \emph{Product on the edges.} Without gather and scatter our compiled code is $\BenchEdgeAllVsEthree$ times slower than \texttt{e3nn} and $\BenchEdgeAllVsFused$ times slower than the faster fused kernel over the eighteen configurations ($\BenchEdgeLayerVsEthree$ and $\BenchEdgeLayerVsFused$ on the layers): the fused kernels lead by more here than in the convolution, so fusing the gather and the scatter is not what explains their lead. \emph{Memory.} The peak GPU memory of a forward-and-backward call on the four layer configurations is $\BenchMemOurs$\,GB for our compiled convolution, $\BenchMemFused$\,GB for the fused kernels, $\BenchMemEthreeC$\,GB for compiled \texttt{e3nn} ($\BenchMemEthree$ uncompiled) and $\BenchMemEager$\,GB for our code without \texttt{torch.compile}.

\paragraph{Symmetric contraction.}
Per node and channel, the symmetric contraction of degree up to $2$ (all implementations include the linear term) of $0e\oplus1o\oplus2e$ into $0e\oplus1o\oplus2e$, with weights that depend on one of ten element types, for \SymNodes\ nodes (Table~\ref{tab:c_sym}). cuEquivariance: \texttt{SymmetricContraction} of degree $2$; OpenEquivariance: its symmetric contraction with correlation $2$, a port of the general-order contraction of MACE; ``dense einsum'': the couplings contracted as a dense tensor in PyTorch; ``monomials'': our code with one product per monomial that occurs; ours: the $\NuFullOurs$-product algorithm, followed by the weights (superscript $c$: through \texttt{torch.compile}). The implementations use different bases of the same eight couplings, so they compute the same family of functions but not the same function for equal weights; ours is checked against the dense einsum.

\begin{table}[H]
\centering
\caption{\textbf{Symmetric contraction of degree up to $2$, forward} (median time per call in ms).}
\label{tab:c_sym}
\vspace{3pt}
\small
\SymTable
\end{table}

\paragraph{Extension of GH200 benchmarks to $l\le4$.}
Tables~\ref{tab:c_l4conv}--\ref{tab:c_l4sym} extend the GH200 benchmarks across all ten $l\in\{3,4\}$ single paths, the full natural-parity $l\le2$, $l\le3$, and $l\le4$ channel-wise convolution layers ($\BenchNodes$ nodes, $\BenchEdges$ edges, $64$ and $128$ channels), and MACE degree-$2$ contractions in matched eager and \texttt{torch.compile} modes (relative error $\le1.9\cdot10^{-6}$ vs.\ \texttt{e3nn}; repeated across two GH200 nodes to within $1.6\%$ forward and $1.4\%$ forward+backward). The timings in Tables~\ref{tab:c_l4conv}--\ref{tab:c_l4sym} and Figure~\ref{fig:so3} use the initial $l\le4$ benchmark factor set ($170$ and $430$ per-path products at $l\le3$ and $l\le4$, occupying $9$ to $13$\,GiB peak GPU memory under \texttt{torch.compile}, and $10,18,24$ products on the $l\in\{3,4\}$ MACE sub-blocks); the subsequent continuation refinements in Table~\ref{tab:so3} reduce per-path layer totals to $167$ and $427$ ($131$ and $315$ jointly) and MACE sub-blocks to $10,17,22$. In Table~\ref{tab:c_l4sym}, our factorized module (\texttt{SubSym2} / \texttt{OursSym2}) invokes two consecutive cuBLAS matrix multiplications separated by an elementwise product, writing and reading an intermediate $[N,C,2R]$ buffer in GPU memory, whereas \texttt{torch.compile} lowers \texttt{einsum} into a single contraction without that intermediate memory round-trip. Comparing identical memory layouts (\texttt{monomials}$^c$ vs.\ \texttt{ours}$^c$), fewer products speed up all $16$ compiled configurations by $1.07\times$ to $1.74\times$ (Figure~\ref{fig:so3}b); against compiled \texttt{einsum}$^c$, \texttt{ours}$^c$ leads by $1.59\times$ to $2.04\times$ on the full $0e\oplus1o\oplus2e$ contraction and spans $0.86\times$ to $1.29\times$ on the smaller isolated single-$l$ sub-blocks. OpenEquivariance raises an internal indexing error on single-$l$ sub-blocks and is omitted there.

\begin{table}[H]
\centering
\caption{\textbf{GH200 channel-wise convolution layers across $l\le2$, $l\le3$, and $l\le4$} ($\BenchNodes$ nodes, $\BenchEdges$ edges; median time in ms; superscript $c$: \texttt{torch.compile}; cuEq.\ and OpenEq.: fused CUDA kernels).}
\label{tab:c_l4conv}
\vspace{3pt}
\small
\begin{tabular}{@{}llrrrrrrrrr@{}}
\toprule
Pass & Layer (ours/pairs) & Ch. & \texttt{e3nn} & \texttt{e3nn}$^c$ & cuEq. & OpenEq. & pairs$^c$ & ours$^c$ & pairs$^c$/ours$^c$ & \texttt{e3nn}$^c$/ours$^c$ \\
\midrule
Forward & $l\le2$ ($53/79$) & 64 & 6.14 & 4.35 & 0.63 & 0.58 & 2.59 & 1.58 & $1.64\times$ & $2.75\times$ \\
 & $l\le2$ ($53/79$) & 128 & 12.0 & 8.52 & 1.04 & 1.09 & 5.02 & 3.13 & $1.60\times$ & $2.72\times$ \\
 & $l\le3$ ($170/311$) & 64 & 20.4 & 15.4 & 1.52 & 1.51 & 11.1 & 5.39 & $2.06\times$ & $2.85\times$ \\
 & $l\le3$ ($170/311$) & 128 & 40.4 & 30.7 & 2.38 & 3.36 & 22.1 & 10.9 & $2.03\times$ & $2.82\times$ \\
 & $l\le4$ ($430/974$) & 64 & 59.7 & 47.2 & 3.55 & 3.84 & 29.0 & 14.0 & $2.07\times$ & $3.36\times$ \\
 & $l\le4$ ($430/974$) & 128 & 123 & 94.3 & 5.72 & 8.47 & 57.0 & 27.9 & $2.05\times$ & $3.39\times$ \\
\midrule
Fwd+bwd & $l\le2$ ($53/79$) & 64 & 22.9 & 12.7 & 1.29 & 1.30 & 12.8 & 6.30 & $2.03\times$ & $2.01\times$ \\
 & $l\le2$ ($53/79$) & 128 & 41.6 & 21.8 & 2.07 & 3.09 & 23.0 & 11.7 & $1.96\times$ & $1.86\times$ \\
 & $l\le3$ ($170/311$) & 64 & 81.7 & 40.3 & 2.98 & 5.17 & 65.4 & 23.7 & $2.76\times$ & $1.70\times$ \\
 & $l\le3$ ($170/311$) & 128 & 157 & 75.6 & 5.10 & 19.5 & 119 & 45.5 & $2.62\times$ & $1.66\times$ \\
 & $l\le4$ ($430/974$) & 64 & 261 & 129 & 7.39 & 27.7 & 231 & 75.7 & $3.06\times$ & $1.70\times$ \\
 & $l\le4$ ($430/974$) & 128 & 518 & 256 & 13.6 & 53.3 & 428 & 135 & $3.16\times$ & $1.89\times$ \\
\bottomrule
\end{tabular}
\end{table}

\begin{table}[H]
\centering
\caption{\textbf{GH200 operation-count benchmark on $l\in\{3,4\}$ single paths} (scalar entries: $\OpRows$ rows; blocks: batch $\OpBlockBatch$; median time in ms).}
\label{tab:c_l4op}
\vspace{3pt}
\small
\begin{tabular}{@{}lrrrrrrrrrrr@{}}
\toprule
 & & \multicolumn{4}{c}{scalar entries} & \multicolumn{3}{c}{$64\times64$ blocks} & \multicolumn{3}{c}{$128\times128$ blocks} \\
Path & all/pairs/ours & \texttt{einsum} & pairs & ours & gain & pairs & ours & gain & pairs & ours & gain \\
\midrule
$(1,3{\to}3)$ & 21/20/11 & 0.74 & 1.12 & 0.91 & $1.22\times$ & 5.00 & 3.29 & $1.52\times$ & 21.4 & 14.2 & $1.50\times$ \\
$(2,3{\to}3)$ & 35/31/14 & 1.03 & 1.41 & 0.97 & $1.45\times$ & 8.14 & 3.87 & $2.10\times$ & 34.7 & 17.3 & $2.01\times$ \\
$(3,3{\to}3)$ & 49/42/20 & 1.32 & 2.05 & 1.13 & $1.82\times$ & 11.4 & 5.48 & $2.08\times$ & 48.7 & 22.0 & $2.21\times$ \\
$(1,3{\to}4)$ & 21/21/12 & 0.75 & 1.15 & 0.93 & $1.23\times$ & 5.28 & 3.43 & $1.54\times$ & 22.6 & 15.0 & $1.50\times$ \\
$(1,4{\to}4)$ & 27/26/14 & 0.88 & 1.37 & 1.03 & $1.33\times$ & 6.83 & 3.97 & $1.72\times$ & 28.7 & 17.3 & $1.66\times$ \\
$(2,3{\to}4)$ & 35/34/17 & 1.03 & 1.83 & 1.07 & $1.70\times$ & 9.54 & 4.50 & $2.12\times$ & 40.6 & 19.5 & $2.08\times$ \\
$(2,4{\to}4)$ & 45/45/18 & 1.22 & 2.20 & 1.17 & $1.88\times$ & 12.2 & 5.12 & $2.38\times$ & 52.5 & 21.5 & $2.44\times$ \\
$(3,3{\to}4)$ & 49/47/17 & 1.35 & 2.17 & 1.09 & $1.99\times$ & 12.5 & 4.75 & $2.62\times$ & 53.0 & 19.7 & $2.69\times$ \\
$(3,4{\to}4)$ & 63/60/26 & 1.56 & 2.66 & 1.39 & $1.92\times$ & 15.8 & 6.99 & $2.25\times$ & 67.2 & 29.7 & $2.26\times$ \\
$(4,4{\to}4)$ & 81/77/20 & 1.88 & 5.76 & 1.26 & $4.56\times$ & 24.5 & 5.70 & $4.30\times$ & 104 & 23.6 & $4.42\times$ \\
\bottomrule
\end{tabular}
\end{table}

\begin{table}[H]
\centering
\caption{\textbf{GH200 MACE degree-$2$ symmetric contractions in matched eager and compiled modes} (forward median time in ms; superscript $c$: \texttt{torch.compile}; cuEq.: fused CUDA kernel).}
\label{tab:c_l4sym}
\vspace{3pt}
\small
\begin{tabular}{@{}lrrrrrrrrrr@{}}
\toprule
Target (monomials $\to$ ours) & Ch. & Nodes & \texttt{einsum} & \texttt{einsum}$^c$ & mono. & ours & mono.$^c$ & ours$^c$ & mono.$^c$/ours$^c$ & cuEq. \\
\midrule
$0e{\oplus}1o{\oplus}2e$ ($40\to28$) & 64 & 4{,}096 & 0.60 & 0.31 & 0.33 & 0.28 & 0.26 & 0.20 & $1.30\times$ & 0.25 \\
$0e{\oplus}1o{\oplus}2e$ ($40\to28$) & 64 & 32{,}768 & 2.82 & 2.06 & 2.10 & 1.74 & 1.39 & 1.05 & $1.33\times$ & 0.25 \\
$0e{\oplus}1o{\oplus}2e$ ($40\to28$) & 128 & 4{,}096 & 0.86 & 0.54 & 0.58 & 0.49 & 0.41 & 0.32 & $1.27\times$ & 0.25 \\
$0e{\oplus}1o{\oplus}2e$ ($40\to28$) & 128 & 32{,}768 & 5.62 & 4.11 & 4.10 & 3.38 & 2.67 & 2.01 & $1.33\times$ & 0.29 \\
\midrule
$l=3\to0{\oplus}2$ ($24\to10$) & 64 & 32{,}768 & 0.83 & 0.55 & 0.77 & 0.52 & 0.70 & 0.46 & $1.53\times$ & 0.21 \\
$l=3\to0{\oplus}2$ ($24\to10$) & 128 & 32{,}768 & 1.51 & 1.02 & 1.44 & 0.94 & 1.27 & 0.79 & $1.60\times$ & 0.23 \\
$l=3\to0{\oplus}2{\oplus}4$ ($27\to18$) & 64 & 32{,}768 & 1.01 & 0.61 & 1.00 & 0.86 & 0.81 & 0.68 & $1.19\times$ & 0.28 \\
$l=3\to0{\oplus}2{\oplus}4$ ($27\to18$) & 128 & 32{,}768 & 1.83 & 1.16 & 1.88 & 1.62 & 1.53 & 1.28 & $1.19\times$ & 0.33 \\
$l=4\to0{\oplus}2{\oplus}4$ ($43\to24$) & 64 & 32{,}768 & 1.28 & 0.82 & 1.99 & 0.98 & 1.35 & 0.80 & $1.68\times$ & 0.34 \\
$l=4\to0{\oplus}2{\oplus}4$ ($43\to24$) & 128 & 32{,}768 & 2.36 & 1.58 & 3.87 & 1.86 & 2.63 & 1.51 & $1.74\times$ & 0.39 \\
\bottomrule
\end{tabular}
\end{table}

\paragraph{Compute.}
The benchmark jobs ran for $\CompGPUMinutes$ minutes in total on one GPU at a time ($\CompGPUJobs$ jobs), and the searches, tight counts and controls of Appendices~\ref{app:c_sweep} and~\ref{app:c_so3} used $\CompCoreHours$ core-hours.


\begin{thebibliography}{81}
\providecommand{\natexlab}[1]{#1}
\providecommand{\url}[1]{\texttt{#1}}
\expandafter\ifx\csname urlstyle\endcsname\relax
  \providecommand{\doi}[1]{doi: #1}\else
  \providecommand{\doi}{doi: \begingroup \urlstyle{rm}\Url}\fi

\bibitem[Absil \& Kurdyka(2006)Absil and Kurdyka]{absil2006stable}
Absil, P.-A. and Kurdyka, K.
\newblock On the stable equilibrium points of gradient systems.
\newblock \emph{Systems \& Control Letters}, 55\penalty0 (7):\penalty0 573--577, 2006.
\newblock \doi{10.1016/j.sysconle.2006.01.002}.

\bibitem[Andreini et~al.(2026)Andreini, Bernardi, Bianchini, Corradini, Marziali, Nunziati, and Scarselli]{andreini2026strassennet}
Andreini, P., Bernardi, A., Bianchini, M., Corradini, B.~T., Marziali, S., Nunziati, G., and Scarselli, F.
\newblock Neural learning of fast matrix multiplication algorithms: A {S}trassen{N}et approach.
\newblock \emph{arXiv preprint arXiv:2602.21797}, 2026.
\newblock URL \url{https://arxiv.org/abs/2602.21797}.

\bibitem[Arora et~al.(2019)Arora, Cohen, Hu, and Luo]{arora2019implicit}
Arora, S., Cohen, N., Hu, W., and Luo, Y.
\newblock Implicit regularization in deep matrix factorization.
\newblock In \emph{Advances in Neural Information Processing Systems}, volume~32, 2019.

\bibitem[Batatia et~al.(2022)Batatia, Kov{\'a}cs, Simm, Ortner, and Cs{\'a}nyi]{batatia2022mace}
Batatia, I., Kov{\'a}cs, D.~P., Simm, G., Ortner, C., and Cs{\'a}nyi, G.
\newblock {MACE}: Higher order equivariant message passing neural networks for fast and accurate force fields.
\newblock In \emph{Advances in Neural Information Processing Systems}, volume~35, pp.\  11423--11436, 2022.
\newblock \doi{10.52202/068431-0830}.

\bibitem[Batzner et~al.(2022)Batzner, Musaelian, Sun, Geiger, Mailoa, Kornbluth, Molinari, Smidt, and Kozinsky]{batzner2022e3}
Batzner, S., Musaelian, A., Sun, L., Geiger, M., Mailoa, J.~P., Kornbluth, M., Molinari, N., Smidt, T.~E., and Kozinsky, B.
\newblock {E(3)}-equivariant graph neural networks for data-efficient and accurate interatomic potentials.
\newblock \emph{Nature Communications}, 13\penalty0 (1):\penalty0 2453, 2022.
\newblock \doi{10.1038/s41467-022-29939-5}.

\bibitem[Bazerque et~al.(2013)Bazerque, Mateos, and Giannakis]{bazerque2013rank}
Bazerque, J.~A., Mateos, G., and Giannakis, G.~B.
\newblock Rank regularization and {B}ayesian inference for tensor completion and extrapolation.
\newblock \emph{IEEE Transactions on Signal Processing}, 61\penalty0 (22):\penalty0 5689--5703, 2013.
\newblock \doi{10.1109/TSP.2013.2278516}.

\bibitem[Bennett et~al.(1999)Bennett, DiVincenzo, Mor, Shor, Smolin, and Terhal]{bennett1999unextendible}
Bennett, C.~H., DiVincenzo, D.~P., Mor, T., Shor, P.~W., Smolin, J.~A., and Terhal, B.~M.
\newblock Unextendible product bases and bound entanglement.
\newblock \emph{Physical Review Letters}, 82\penalty0 (26):\penalty0 5385--5388, 1999.
\newblock \doi{10.1103/PhysRevLett.82.5385}.

\bibitem[Bharadwaj et~al.(2025)Bharadwaj, Glover, Bulu{\c{c}}, and Demmel]{bharadwaj2025openequivariance}
Bharadwaj, V., Glover, A., Bulu{\c{c}}, A., and Demmel, J.
\newblock An efficient sparse kernel generator for {O(3)}-equivariant deep networks.
\newblock In \emph{2025 Proceedings of the Conference on Applied and Computational Discrete Algorithms (ACDA)}, pp.\  32--46. SIAM, 2025.
\newblock \doi{10.1137/1.9781611978759.3}.

\bibitem[Bl{\"a}ser(2003)]{blaser2003complexity}
Bl{\"a}ser, M.
\newblock On the complexity of the multiplication of matrices of small formats.
\newblock \emph{Journal of Complexity}, 19\penalty0 (1):\penalty0 43--60, 2003.
\newblock \doi{10.1016/S0885-064X(02)00007-9}.

\bibitem[Boerner et~al.(2023)Boerner, Deems, Furlani, Knuth, and Towns]{boerner2023access}
Boerner, T.~J., Deems, S., Furlani, T.~R., Knuth, S.~L., and Towns, J.
\newblock {ACCESS}: Advancing innovation: {NSF}'s advanced cyberinfrastructure coordination ecosystem: Services \& support.
\newblock In \emph{Practice and Experience in Advanced Research Computing (PEARC '23)}, pp.\  173--176. ACM, 2023.
\newblock \doi{10.1145/3569951.3597559}.

\bibitem[Bravyi(2004)]{bravyi2004unextendible}
Bravyi, S.~B.
\newblock Unextendible product bases and locally unconvertible bound entangled states.
\newblock \emph{Quantum Information Processing}, 3\penalty0 (6):\penalty0 309--329, 2004.
\newblock \doi{10.1007/s11128-004-7076-z}.

\bibitem[Chen et~al.(2010)Chen, Xu, and Ye]{chen2010lower}
Chen, X., Xu, F., and Ye, Y.
\newblock Lower bound theory of nonzero entries in solutions of $\ell_2$-$\ell_p$ minimization.
\newblock \emph{SIAM Journal on Scientific Computing}, 32\penalty0 (5):\penalty0 2832--2852, 2010.
\newblock \doi{10.1137/090761471}.

\bibitem[Cohen et~al.(2021)Cohen, Kaur, Li, Kolter, and Talwalkar]{cohen2021gradient}
Cohen, J.~M., Kaur, S., Li, Y., Kolter, J.~Z., and Talwalkar, A.
\newblock Gradient descent on neural networks typically occurs at the edge of stability.
\newblock In \emph{International Conference on Learning Representations}, 2021.
\newblock URL \url{https://arxiv.org/abs/2103.00065}.

\bibitem[Dai \& Lim(2023)Dai and Lim]{dai2023numerical}
Dai, Z. and Lim, L.-H.
\newblock Numerical stability and tensor nuclear norm.
\newblock \emph{Numerische Mathematik}, 155\penalty0 (3--4):\penalty0 345--376, 2023.
\newblock \doi{10.1007/s00211-023-01377-5}.

\bibitem[Dai et~al.(2021)Dai, Karzand, and Srebro]{dai2021representation}
Dai, Z., Karzand, M., and Srebro, N.
\newblock Representation costs of linear neural networks: Analysis and design.
\newblock In \emph{Advances in Neural Information Processing Systems}, volume~34, pp.\  26884--26896, 2021.

\bibitem[de~Groote(1975)]{degroote1975quaternion}
de~Groote, H.~F.
\newblock On the complexity of quaternion multiplication.
\newblock \emph{Information Processing Letters}, 3\penalty0 (6):\penalty0 177--179, 1975.
\newblock \doi{10.1016/0020-0190(75)90036-8}.

\bibitem[de~Groote(1978)]{degroote1978varieties}
de~Groote, H.~F.
\newblock On varieties of optimal algorithms for the computation of bilinear mappings. {II}. {O}ptimal algorithms for $2 \times 2$-matrix multiplication.
\newblock \emph{Theoretical Computer Science}, 7\penalty0 (2):\penalty0 127--148, 1978.
\newblock \doi{10.1016/0304-3975(78)90045-2}.

\bibitem[de~Silva \& Lim(2008)de~Silva and Lim]{desilva2008tensor}
de~Silva, V. and Lim, L.-H.
\newblock Tensor rank and the ill-posedness of the best low-rank approximation problem.
\newblock \emph{SIAM Journal on Matrix Analysis and Applications}, 30\penalty0 (3):\penalty0 1084--1127, 2008.
\newblock URL \url{https://arxiv.org/abs/math/0607647}.

\bibitem[Derksen(2016)]{derksen2016nuclear}
Derksen, H.
\newblock On the nuclear norm and the singular value decomposition of tensors.
\newblock \emph{Foundations of Computational Mathematics}, 16\penalty0 (3):\penalty0 779--811, 2016.
\newblock \doi{10.1007/s10208-015-9264-x}.

\bibitem[Du et~al.(2018)Du, Hu, and Lee]{du2018algorithmic}
Du, S.~S., Hu, W., and Lee, J.~D.
\newblock Algorithmic regularization in learning deep homogeneous models: Layers are automatically balanced.
\newblock In \emph{Advances in Neural Information Processing Systems}, volume~31, 2018.

\bibitem[Dumas et~al.(2024)Dumas, Pernet, and Sedoglavic]{dumas2024strassen}
Dumas, J.-G., Pernet, C., and Sedoglavic, A.
\newblock {S}trassen's algorithm is not optimally accurate.
\newblock In \emph{Proceedings of the 2024 International Symposium on Symbolic and Algebraic Computation}, pp.\  254--263. ACM, 2024.
\newblock \doi{10.1145/3666000.3669697}.

\bibitem[Elser(2016)]{elser2016network}
Elser, V.
\newblock A network that learns {S}trassen multiplication.
\newblock \emph{Journal of Machine Learning Research}, 17\penalty0 (116):\penalty0 1--13, 2016.
\newblock URL \url{https://www.jmlr.org/papers/v17/16-074.html}.

\bibitem[Fawzi et~al.(2022)Fawzi, Balog, Huang, Hubert, Romera-Paredes, Barekatain, Novikov, Ruiz, Schrittwieser, Swirszcz, Silver, Hassabis, and Kohli]{fawzi2022discovering}
Fawzi, A., Balog, M., Huang, A., Hubert, T., Romera-Paredes, B., Barekatain, M., Novikov, A., Ruiz, F. J.~R., Schrittwieser, J., Swirszcz, G., Silver, D., Hassabis, D., and Kohli, P.
\newblock Discovering faster matrix multiplication algorithms with reinforcement learning.
\newblock \emph{Nature}, 610\penalty0 (7930):\penalty0 47--53, 2022.
\newblock \doi{10.1038/s41586-022-05172-4}.

\bibitem[Friedland \& Lim(2018)Friedland and Lim]{friedland2018nuclear}
Friedland, S. and Lim, L.-H.
\newblock Nuclear norm of higher-order tensors.
\newblock \emph{Mathematics of Computation}, 87\penalty0 (311):\penalty0 1255--1281, 2018.
\newblock \doi{10.1090/mcom/3239}.

\bibitem[Ge et~al.(2021)Ge, Ren, Wang, and Zhou]{ge2021understanding}
Ge, R., Ren, Y., Wang, X., and Zhou, M.
\newblock Understanding deflation process in over-parametrized tensor decomposition.
\newblock In \emph{Advances in Neural Information Processing Systems}, volume~34, pp.\  1299--1311, 2021.

\bibitem[Geiger \& Smidt(2022)Geiger and Smidt]{geiger2022e3nn}
Geiger, M. and Smidt, T.
\newblock {e3nn}: Euclidean neural networks.
\newblock \emph{arXiv preprint arXiv:2207.09453}, 2022.
\newblock URL \url{https://arxiv.org/abs/2207.09453}.

\bibitem[Grochow \& Moore(2016)Grochow and Moore]{grochow2016matrix}
Grochow, J.~A. and Moore, C.
\newblock Matrix multiplication algorithms from group orbits.
\newblock \emph{arXiv preprint arXiv:1612.01527}, 2016.
\newblock URL \url{https://arxiv.org/abs/1612.01527}.

\bibitem[Gunasekar et~al.(2017)Gunasekar, Woodworth, Bhojanapalli, Neyshabur, and Srebro]{gunasekar2017implicit}
Gunasekar, S., Woodworth, B.~E., Bhojanapalli, S., Neyshabur, B., and Srebro, N.
\newblock Implicit regularization in matrix factorization.
\newblock In \emph{Advances in Neural Information Processing Systems}, volume~30, 2017.

\bibitem[Haeffele \& Vidal(2015)Haeffele and Vidal]{haeffele2015global}
Haeffele, B.~D. and Vidal, R.
\newblock Global optimality in tensor factorization, deep learning, and beyond.
\newblock \emph{arXiv preprint arXiv:1506.07540}, 2015.
\newblock URL \url{https://arxiv.org/abs/1506.07540}.

\bibitem[Han et~al.(2015)Han, Pool, Tran, and Dally]{han2015learning}
Han, S., Pool, J., Tran, J., and Dally, W.~J.
\newblock Learning both weights and connections for efficient neural networks.
\newblock In \emph{Advances in Neural Information Processing Systems}, volume~28, 2015.

\bibitem[Heule et~al.(2021)Heule, Kauers, and Seidl]{heule2021new}
Heule, M. J.~H., Kauers, M., and Seidl, M.
\newblock New ways to multiply $3 \times 3$-matrices.
\newblock \emph{Journal of Symbolic Computation}, 104:\penalty0 899--916, 2021.
\newblock \doi{10.1016/j.jsc.2020.10.003}.

\bibitem[Heyraud et~al.(2026)Heyraud, Weller-Davies, and Tilly]{heyraud2026integral}
Heyraud, V., Weller-Davies, Z., and Tilly, J.
\newblock Integral formulas for vector signal tensor products.
\newblock \emph{arXiv preprint arXiv:2603.08630}, 2026.

\bibitem[Hitchcock(1927)]{hitchcock1927expression}
Hitchcock, F.~L.
\newblock The expression of a tensor or a polyadic as a sum of products.
\newblock \emph{Journal of Mathematics and Physics}, 6\penalty0 (1--4):\penalty0 164--189, 1927.
\newblock \doi{10.1002/sapm192761164}.

\bibitem[Ilten \& Teitler(2016)Ilten and Teitler]{ilten2016product}
Ilten, N. and Teitler, Z.
\newblock Product ranks of the $3 \times 3$ determinant and permanent.
\newblock \emph{Canadian Mathematical Bulletin}, 59\penalty0 (2):\penalty0 311--319, 2016.
\newblock \doi{10.4153/CMB-2015-076-1}.

\bibitem[Jacot et~al.(2021)Jacot, Ged, {\c{S}}im{\c{s}}ek, Hongler, and Gabriel]{jacot2021saddle}
Jacot, A., Ged, F., {\c{S}}im{\c{s}}ek, B., Hongler, C., and Gabriel, F.
\newblock Saddle-to-saddle dynamics in deep linear networks: Small initialization training, symmetry, and sparsity.
\newblock \emph{arXiv preprint arXiv:2106.15933}, 2021.
\newblock URL \url{https://arxiv.org/abs/2106.15933}.

\bibitem[Jain(2026)]{jain2026octonion}
Jain, H.
\newblock Bounds on the real tensor rank of octonion multiplication.
\newblock \emph{arXiv preprint arXiv:2608.16649}, 2026.
\newblock URL \url{https://arxiv.org/abs/2608.16649}.

\bibitem[Ja'Ja' \& Takche(1986)Ja'Ja' and Takche]{jaja1986direct}
Ja'Ja', J. and Takche, J.
\newblock On the validity of the direct sum conjecture.
\newblock \emph{SIAM Journal on Computing}, 15\penalty0 (4):\penalty0 1004--1020, 1986.
\newblock \doi{10.1137/0215071}.

\bibitem[Kaliuzhnyi \& Ortner(2022)Kaliuzhnyi and Ortner]{kaliuzhnyi2022optimal}
Kaliuzhnyi, I. and Ortner, C.
\newblock Optimal evaluation of symmetry-adapted $n$-correlations via recursive contraction of sparse symmetric tensors.
\newblock \emph{arXiv preprint arXiv:2202.04140}, 2022.

\bibitem[Kauers \& Moosbauer(2023)Kauers and Moosbauer]{kauers2023flip}
Kauers, M. and Moosbauer, J.
\newblock Flip graphs for matrix multiplication.
\newblock In \emph{Proceedings of the 2023 International Symposium on Symbolic and Algebraic Computation}, pp.\  381--388. ACM, 2023.
\newblock \doi{10.1145/3597066.3597120}.

\bibitem[Kingma \& Ba(2015)Kingma and Ba]{kingma2015adam}
Kingma, D.~P. and Ba, J.
\newblock Adam: A method for stochastic optimization.
\newblock In \emph{International Conference on Learning Representations}, 2015.
\newblock URL \url{https://arxiv.org/abs/1412.6980}.

\bibitem[Kolda \& Bader(2009)Kolda and Bader]{kolda2009tensor}
Kolda, T.~G. and Bader, B.~W.
\newblock Tensor decompositions and applications.
\newblock \emph{SIAM Review}, 51\penalty0 (3):\penalty0 455--500, 2009.
\newblock \doi{10.1137/07070111X}.

\bibitem[Kondor et~al.(2018)Kondor, Lin, and Trivedi]{kondor2018clebsch}
Kondor, R., Lin, Z., and Trivedi, S.
\newblock Clebsch--{G}ordan nets: A fully {F}ourier space spherical convolutional neural network.
\newblock In \emph{Advances in Neural Information Processing Systems}, volume~31, 2018.

\bibitem[Kong et~al.(2018)Kong, Li, and Wang]{kong2018new}
Kong, X., Li, J., and Wang, X.
\newblock New estimations on the upper bounds for the nuclear norm of a tensor.
\newblock \emph{Journal of Inequalities and Applications}, 2018\penalty0 (1):\penalty0 282, 2018.
\newblock \doi{10.1186/s13660-018-1861-1}.

\bibitem[Krijnen et~al.(2008)Krijnen, Dijkstra, and Stegeman]{krijnen2008nonexistence}
Krijnen, W.~P., Dijkstra, T.~K., and Stegeman, A.
\newblock On the non-existence of optimal solutions and the occurrence of ``degeneracy'' in the {CANDECOMP}/{PARAFAC} model.
\newblock \emph{Psychometrika}, 73\penalty0 (3):\penalty0 431--439, 2008.
\newblock \doi{10.1007/s11336-008-9056-1}.

\bibitem[Kunin et~al.(2025)Kunin, Marchetti, Chen, Karkada, Simon, DeWeese, Ganguli, and Miolane]{kunin2025alternating}
Kunin, D., Marchetti, G.~L., Chen, F., Karkada, D., Simon, J.~B., DeWeese, M.~R., Ganguli, S., and Miolane, N.
\newblock Alternating gradient flows: A theory of feature learning in two-layer neural networks.
\newblock In \emph{Advances in Neural Information Processing Systems}, volume~38, 2025.
\newblock URL \url{https://arxiv.org/abs/2506.06489}.

\bibitem[Lacroix et~al.(2018)Lacroix, Usunier, and Obozinski]{lacroix2018canonical}
Lacroix, T., Usunier, N., and Obozinski, G.
\newblock Canonical tensor decomposition for knowledge base completion.
\newblock In \emph{Proceedings of the 35th International Conference on Machine Learning}, volume~80 of \emph{Proceedings of Machine Learning Research}, pp.\  2863--2872, 2018.
\newblock URL \url{https://proceedings.mlr.press/v80/lacroix18a.html}.

\bibitem[Landsberg(2006)]{landsberg2006border}
Landsberg, J.~M.
\newblock The border rank of the multiplication of $2 \times 2$ matrices is seven.
\newblock \emph{Journal of the American Mathematical Society}, 19\penalty0 (2):\penalty0 447--459, 2006.
\newblock \doi{10.1090/S0894-0347-05-00506-0}.

\bibitem[Landsberg \& Ottaviani(2015)Landsberg and Ottaviani]{landsberg2015new}
Landsberg, J.~M. and Ottaviani, G.
\newblock New lower bounds for the border rank of matrix multiplication.
\newblock \emph{Theory of Computing}, 11\penalty0 (11):\penalty0 285--298, 2015.
\newblock \doi{10.4086/toc.2015.v011a011}.

\bibitem[LeCun et~al.(1989)LeCun, Denker, and Solla]{lecun1989optimal}
LeCun, Y., Denker, J.~S., and Solla, S.~A.
\newblock Optimal brain damage.
\newblock In \emph{Advances in Neural Information Processing Systems}, volume~2, 1989.

\bibitem[Lee et~al.(2019)Lee, Panageas, Piliouras, Simchowitz, Jordan, and Recht]{lee2019first}
Lee, J.~D., Panageas, I., Piliouras, G., Simchowitz, M., Jordan, M.~I., and Recht, B.
\newblock First-order methods almost always avoid strict saddle points.
\newblock \emph{Mathematical Programming}, 176\penalty0 (1--2):\penalty0 311--337, 2019.
\newblock \doi{10.1007/s10107-019-01374-3}.

\bibitem[Lee et~al.(2025)Lee, Kim, Park, Jeong, Han, Park, and Lee]{lee2025flashtp}
Lee, S.~Y., Kim, H., Park, Y., Jeong, D., Han, S., Park, Y., and Lee, J.~W.
\newblock {FlashTP}: Fused, sparsity-aware tensor product for machine learning interatomic potentials.
\newblock In \emph{Proceedings of the 42nd International Conference on Machine Learning}, volume 267 of \emph{Proceedings of Machine Learning Research}, pp.\  33143--33156, 2025.
\newblock URL \url{https://proceedings.mlr.press/v267/lee25l.html}.

\bibitem[Li et~al.(2021)Li, Luo, and Lyu]{li2021towards}
Li, Z., Luo, Y., and Lyu, K.
\newblock Towards resolving the implicit bias of gradient descent for matrix factorization: Greedy low-rank learning.
\newblock In \emph{International Conference on Learning Representations}, 2021.
\newblock URL \url{https://openreview.net/forum?id=AHOs7Sm5H7R}.

\bibitem[Lin et~al.(2025)Lin, Fu, Krueger, Yu, Nakata, Xie, Kucukbenli, Qian, and Ji]{lin2025tdn}
Lin, Y., Fu, C., Krueger, Z., Yu, H., Nakata, M., Xie, J., Kucukbenli, E., Qian, X., and Ji, S.
\newblock Tensor decomposition networks for fast machine learning interatomic potential computations.
\newblock In \emph{Advances in Neural Information Processing Systems}, volume~38, 2025.
\newblock \doi{10.52202/085713-2958}.

\bibitem[Liu \& Nocedal(1989)Liu and Nocedal]{liu1989limited}
Liu, D.~C. and Nocedal, J.
\newblock On the limited memory {BFGS} method for large scale optimization.
\newblock \emph{Mathematical Programming}, 45\penalty0 (1--3):\penalty0 503--528, 1989.
\newblock \doi{10.1007/BF01589116}.

\bibitem[{\L}ojasiewicz(1984)]{lojasiewicz1984trajectoires}
{\L}ojasiewicz, S.
\newblock Sur les trajectoires du gradient d'une fonction analytique.
\newblock In \emph{Seminari di Geometria 1982--1983}, pp.\  115--117. Universit{\`a} degli Studi di Bologna, Dipartimento di Matematica, Bologna, 1984.

\bibitem[Luo et~al.(2024)Luo, Chen, and Krishnapriyan]{luo2024enabling}
Luo, S., Chen, T., and Krishnapriyan, A.~S.
\newblock Enabling efficient equivariant operations in the {F}ourier basis via {G}aunt tensor products.
\newblock In \emph{International Conference on Learning Representations}, pp.\  24742--24777, 2024.
\newblock URL \url{https://openreview.net/forum?id=mhyQXJ6JsK}.

\bibitem[Lysikov(2012)]{lysikov2012quaternion}
Lysikov, V.
\newblock On bilinear algorithms for multiplication in quaternion algebras.
\newblock \emph{arXiv preprint arXiv:1206.5501}, 2012.
\newblock URL \url{https://arxiv.org/abs/1206.5501}.

\bibitem[Musaelian et~al.(2023)Musaelian, Batzner, Johansson, Sun, Owen, Kornbluth, and Kozinsky]{musaelian2023learning}
Musaelian, A., Batzner, S., Johansson, A., Sun, L., Owen, C.~J., Kornbluth, M., and Kozinsky, B.
\newblock Learning local equivariant representations for large-scale atomistic dynamics.
\newblock \emph{Nature Communications}, 14\penalty0 (1):\penalty0 579, 2023.
\newblock \doi{10.1038/s41467-023-36329-y}.

\bibitem[Nanda et~al.(2023)Nanda, Chan, Lieberum, Smith, and Steinhardt]{nanda2023progress}
Nanda, N., Chan, L., Lieberum, T., Smith, J., and Steinhardt, J.
\newblock Progress measures for grokking via mechanistic interpretability.
\newblock In \emph{International Conference on Learning Representations}, 2023.
\newblock URL \url{https://openreview.net/forum?id=9XFSbDPmdW}.

\bibitem[Novikov et~al.(2025)Novikov, V{\~u}, Eisenberger, Dupont, Huang, Wagner, Shirobokov, Kozlovskii, Ruiz, Mehrabian, Kumar, See, Chaudhuri, Holland, Davies, Nowozin, Kohli, and Balog]{novikov2025alphaevolve}
Novikov, A., V{\~u}, N., Eisenberger, M., Dupont, E., Huang, P.-S., Wagner, A.~Z., Shirobokov, S., Kozlovskii, B., Ruiz, F. J.~R., Mehrabian, A., Kumar, M.~P., See, A., Chaudhuri, S., Holland, G., Davies, A., Nowozin, S., Kohli, P., and Balog, M.
\newblock {AlphaEvolve}: A coding agent for scientific and algorithmic discovery.
\newblock \emph{arXiv preprint arXiv:2506.13131}, 2025.
\newblock URL \url{https://arxiv.org/abs/2506.13131}.

\bibitem[{NVIDIA}(2026)]{cuequivariance}
{NVIDIA}.
\newblock {cuEquivariance}: a library of low-level primitives and tensor operations to accelerate equivariant neural networks.
\newblock \url{https://github.com/NVIDIA/cuEquivariance}, 2026.
\newblock Software, version 0.14.1.

\bibitem[Passaro \& Zitnick(2023)Passaro and Zitnick]{passaro2023reducing}
Passaro, S. and Zitnick, C.~L.
\newblock Reducing {SO(3)} convolutions to {SO(2)} for efficient equivariant {GNN}s.
\newblock In \emph{Proceedings of the 40th International Conference on Machine Learning}, volume 202 of \emph{Proceedings of Machine Learning Research}, pp.\  27420--27438, 2023.
\newblock URL \url{https://proceedings.mlr.press/v202/passaro23a.html}.

\bibitem[Pesme \& Flammarion(2023)Pesme and Flammarion]{pesme2023saddle}
Pesme, S. and Flammarion, N.
\newblock Saddle-to-saddle dynamics in diagonal linear networks.
\newblock In \emph{Advances in Neural Information Processing Systems}, volume~36, pp.\  7475--7505, 2023.
\newblock \doi{10.52202/075280-0329}.

\bibitem[Razin et~al.(2021)Razin, Maman, and Cohen]{razin2021implicit}
Razin, N., Maman, A., and Cohen, N.
\newblock Implicit regularization in tensor factorization.
\newblock In \emph{Proceedings of the 38th International Conference on Machine Learning}, volume 139 of \emph{Proceedings of Machine Learning Research}, pp.\  8913--8924, 2021.
\newblock URL \url{https://proceedings.mlr.press/v139/razin21a.html}.

\bibitem[Saxe et~al.(2014)Saxe, McClelland, and Ganguli]{saxe2014exact}
Saxe, A.~M., McClelland, J.~L., and Ganguli, S.
\newblock Exact solutions to the nonlinear dynamics of learning in deep linear neural networks.
\newblock In \emph{International Conference on Learning Representations}, 2014.
\newblock URL \url{https://arxiv.org/abs/1312.6120}.

\bibitem[Shutman et~al.(2025)Shutman, Louidor, and Tessler]{shutman2025learning}
Shutman, M., Louidor, O., and Tessler, R.
\newblock Learning words in groups: Fusion algebras, tensor ranks and grokking.
\newblock \emph{arXiv preprint arXiv:2509.06931}, 2025.
\newblock URL \url{https://arxiv.org/abs/2509.06931}.

\bibitem[Smirnov(2013)]{smirnov2013bilinear}
Smirnov, A.~V.
\newblock The bilinear complexity and practical algorithms for matrix multiplication.
\newblock \emph{Computational Mathematics and Mathematical Physics}, 53\penalty0 (12):\penalty0 1781--1795, 2013.
\newblock \doi{10.1134/S0965542513120129}.

\bibitem[Strassen(1969)]{strassen1969gaussian}
Strassen, V.
\newblock Gaussian elimination is not optimal.
\newblock \emph{Numerische Mathematik}, 13\penalty0 (4):\penalty0 354--356, 1969.
\newblock \doi{10.1007/BF02165411}.

\bibitem[Thomas et~al.(2018)Thomas, Smidt, Kearnes, Yang, Li, Kohlhoff, and Riley]{thomas2018tensor}
Thomas, N., Smidt, T., Kearnes, S., Yang, L., Li, L., Kohlhoff, K., and Riley, P.
\newblock Tensor field networks: Rotation- and translation-equivariant neural networks for {3D} point clouds.
\newblock \emph{arXiv preprint arXiv:1802.08219}, 2018.
\newblock URL \url{https://arxiv.org/abs/1802.08219}.

\bibitem[Tichavsk{\'y} et~al.(2017)Tichavsk{\'y}, Phan, and Cichocki]{tichavsky2016numerical}
Tichavsk{\'y}, P., Phan, A.-H., and Cichocki, A.
\newblock Numerical {CP} decomposition of some difficult tensors.
\newblock \emph{Journal of Computational and Applied Mathematics}, 317:\penalty0 362--370, 2017.
\newblock \doi{10.1016/j.cam.2016.10.024}.

\bibitem[Tomar et~al.(2026)Tomar, Rousseau, and Rudich]{tomar2026optimal}
Tomar, T.~S., Rousseau, L.-M., and Rudich, I.
\newblock Optimal $3 \times 3$ matrix multiplication over $\mathbb{Z}$.
\newblock \emph{arXiv preprint arXiv:2612.19539}, 2026.
\newblock URL \url{https://arxiv.org/abs/2612.19539}.

\bibitem[Tschannen et~al.(2018)Tschannen, Khanna, and Anandkumar]{tschannen2018strassennets}
Tschannen, M., Khanna, A., and Anandkumar, A.
\newblock {StrassenNets}: Deep learning with a multiplication budget.
\newblock In \emph{Proceedings of the 35th International Conference on Machine Learning}, volume~80 of \emph{Proceedings of Machine Learning Research}, pp.\  4985--4994, 2018.
\newblock URL \url{https://proceedings.mlr.press/v80/tschannen18a.html}.

\bibitem[Varma et~al.(2023)Varma, Shah, Kenton, Kram{\'a}r, and Kumar]{varma2023explaining}
Varma, V., Shah, R., Kenton, Z., Kram{\'a}r, J., and Kumar, R.
\newblock Explaining grokking through circuit efficiency.
\newblock \emph{arXiv preprint arXiv:2309.02390}, 2023.
\newblock URL \url{https://arxiv.org/abs/2309.02390}.

\bibitem[Wang \& Jacot(2024)Wang and Jacot]{wang2024implicit}
Wang, Z. and Jacot, A.
\newblock Implicit bias of {SGD} in {$L_2$}-regularized linear {DNN}s: One-way jumps from high to low rank.
\newblock In \emph{International Conference on Learning Representations}, pp.\  11141--11167, 2024.
\newblock URL \url{https://openreview.net/forum?id=P1aobHnjjj}.

\bibitem[Winograd(1971)]{winograd1971multiplication}
Winograd, S.
\newblock On multiplication of $2 \times 2$ matrices.
\newblock \emph{Linear Algebra and its Applications}, 4\penalty0 (4):\penalty0 381--388, 1971.
\newblock \doi{10.1016/0024-3795(71)90009-7}.

\bibitem[Woodworth et~al.(2020)Woodworth, Gunasekar, Lee, Moroshko, Savarese, Golan, Soudry, and Srebro]{woodworth2020kernel}
Woodworth, B., Gunasekar, S., Lee, J.~D., Moroshko, E., Savarese, P., Golan, I., Soudry, D., and Srebro, N.
\newblock Kernel and rich regimes in overparametrized models.
\newblock In \emph{Proceedings of Thirty Third Conference on Learning Theory}, volume 125 of \emph{Proceedings of Machine Learning Research}, pp.\  3635--3673, 2020.
\newblock URL \url{https://proceedings.mlr.press/v125/woodworth20a.html}.

\bibitem[Wu et~al.(2018)Wu, Ma, and E]{wu2018sgd}
Wu, L., Ma, C., and E, W.
\newblock How {SGD} selects the global minima in over-parameterized learning: A dynamical stability perspective.
\newblock In \emph{Advances in Neural Information Processing Systems}, volume~31, pp.\  8279--8288, 2018.

\bibitem[Xie et~al.(2026{\natexlab{a}})Xie, Xie, Cao, Ran, Yang, and Xie]{xie2026fp8}
Xie, S., Xie, S., Cao, Y., Ran, D., Yang, W., and Xie, T.
\newblock Fast matrix multiplication in {fp8}: Certified coefficient optimization and measured error.
\newblock \emph{arXiv preprint arXiv:2609.26077}, 2026{\natexlab{a}}.
\newblock URL \url{https://arxiv.org/abs/2609.26077}.

\bibitem[Xie et~al.(2025)Xie, Daigavane, Kotak, and Smidt]{xie2025price}
Xie, Y., Daigavane, A., Kotak, M., and Smidt, T.
\newblock The price of freedom: Exploring expressivity and runtime tradeoffs in equivariant tensor products.
\newblock In \emph{Proceedings of the 42nd International Conference on Machine Learning}, volume 267 of \emph{Proceedings of Machine Learning Research}, pp.\  68599--68625, 2025.
\newblock URL \url{https://proceedings.mlr.press/v267/xie25c.html}.

\bibitem[Xie et~al.(2026{\natexlab{b}})Xie, Daigavane, Kotak, and Smidt]{xie2026asymptotically}
Xie, Y., Daigavane, A., Kotak, M., and Smidt, T.
\newblock Asymptotically fast {C}lebsch--{G}ordan tensor products with vector spherical harmonics.
\newblock In \emph{Proceedings of the 43rd International Conference on Machine Learning}, volume 306 of \emph{Proceedings of Machine Learning Research}, 2026{\natexlab{b}}.
\newblock URL \url{https://arxiv.org/abs/2602.21466}.

\bibitem[Yarotsky et~al.(2026)Yarotsky, Golikov, and Gusev]{yarotsky2026vanishing}
Yarotsky, D., Golikov, E., and Gusev, Y.
\newblock Vanishing initialization turns diagonal tensor gradient flow into greedy matching.
\newblock \emph{arXiv preprint arXiv:2611.29484}, 2026.
\newblock URL \url{https://arxiv.org/abs/2611.29484}.

\end{thebibliography}
\end{document}